%% file: arxiv.tex
\documentclass[11pt,a4paper]{article}
\makeatletter
\def\input@path{{styles/}}
\makeatother
\newif\ifanonymous
\anonymousfalse
\usepackage{microtype}
\usepackage{newtxtext,newtxmath}
\usepackage[margin=25mm,headheight=15pt]{geometry}
\usepackage[numbers,sort&compress]{natbib}
\usepackage{fancyhdr}
\input{config/preamble_common}
\usepackage{fmi} %
\DeclareFontSeriesDefault[rm]{bf}{b}
\DeclareFontSeriesDefault[rm]{md}{m}

\usepackage{graphicx,xcolor,etoolbox} %
\hypersetup{pdftitle={\papertitle},pdfauthor={Yi-Chia Chen et al.},pdfsubject={Open mathematical reasoning, on-policy distillation, and reproducible proof search}}
\renewcommand{\arraystretch}{1.15}
\newcommand{\fmireportline}{Technical report}
\renewcommand{\headrulewidth}{0.3pt}

\usepackage{adjustbox}
\definecolor{fmigold}{HTML}{C9A84C}  %
\colorlet{fmirule}{fmiGold}       %
\newcommand{\fmiwordmark}{\includegraphics[height=3.5mm]{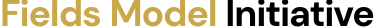}}
\newcommand{\fmibanner}{%
  \noindent
  \raisebox{-0.5\height}{\includegraphics[height=12mm]{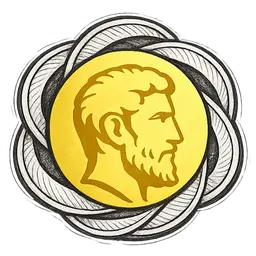}}%
  \hspace{3mm}%
  \raisebox{-0.5\height}{\begin{tabular}[b]{@{}l@{}}\fmiwordmark\\[1.2mm]%
    {\sffamily\bfseries\scriptsize\color{fmiInk}\textls[160]{\MakeUppercase{\fmireportline}}}\end{tabular}}%
  \hfill{\fmiheadfont\fmidateline}%
  \par\vspace{2.5mm}%
  \noindent{\color{fmirule}\rule{\textwidth}{0.5pt}}\par}
\newcommand{\fmisup}[1]{\textsuperscript{\textcolor{fmiInk}{#1}}}
\makeatletter
\newcommand{\fmidateline}{\@date}
\renewcommand{\@maketitle}{%
  \fmibanner\vskip 7mm
  \begin{flushleft}
    {\fmititlefont\LARGE\@title\par}\vskip 1mm
    {\normalsize\color{fmiInk}Companion website: \href{https://www.fieldsmodel.org/fm-pochi-32b}{fieldsmodel.org/fm-pochi-32b}\par}\vskip 3mm
    {\normalsize\@author\par}
  \end{flushleft}\par}
\makeatother
 
\title{{\fmititlefont\papertitle}}

\author{%
\adjustbox{max width=\linewidth}{%
\begin{tabular}{@{}l@{}}\textls[-15]{Yi-Chia~Chen\fmisup{*,1}, Kha~Vu~Chan\fmisup{*}, Manh~Nguyen\fmisup{*}, Geremie~Yeo\fmisup{*,2}, Jacob~Morrison\fmisup{*,3}, Anna~Genevaux\fmisup{\dag,1},}\\
\textls[-15]{Philip~Vonderlind\fmisup{\dag,1}, Sam~Bealing\fmisup{\dag}, Adam~Vawda\fmisup{\dag,4,5}, Michal~\v{S}tef\'anik\fmisup{\dag,4}, Pontus~Stenetorp\fmisup{\dag,4,5}, Simon~Frieder\fmisup{\dag,1}}
\end{tabular}}\\[5pt]
{\small\itshape\color{fmiMuted}%
\fmisup{1}Fields Model Initiative\quad \fmisup{2}Solvea AI\quad \fmisup{3}Allen Institute for AI\quad \fmisup{4}NII\quad \fmisup{5}UCL}}
 
\begin{document}
\maketitle
\makeatletter
\begingroup
\let\@makefnmark\relax
\long\def\@makefntext#1{\noindent#1}%
\footnotetext{This work was a joint effort under the umbrella of the Fields Model Initiative, a nonprofit collective.\\\fmisup{*}Engineering. \fmisup{\dag}Science. Corresponding author: \href{mailto:frieder@fieldsmodel.org}{frieder@fieldsmodel.org}}
\endgroup
\makeatother
\input{content/paper_main}

\input{content/paper_statements}
\input{content/acknowledgments}

\bibliographystyle{plainnat}
\bibliography{bib/references}
\clearpage
\appendix
\small
\setlength{\parskip}{2pt}
\input{content/appendix}
\end{document}

%% file: config/preamble_common.tex
\usepackage[T1]{fontenc}
\usepackage[utf8]{inputenc}
\usepackage{microtype}
\usepackage{amsmath}
\usepackage{booktabs,tabularx,array,colortbl}
\usepackage{xcolor}

\definecolor{FMGold}{HTML}{C9A84C}
\definecolor{FMSilver}{HTML}{A0A0B4}
\definecolor{FMBronze}{HTML}{B47846}
\definecolor{FMGreen}{HTML}{1BB37A}
\definecolor{FMOrange}{HTML}{C9824C}
\definecolor{FMCoral}{HTML}{C9644C}
\definecolor{FMRed}{HTML}{DC5555}

\colorlet{FMGoldLight}{FMGold!10!white}
\colorlet{FMGoldHeader}{FMGold!20!white}
\colorlet{FMGreenLight}{FMGreen!12!white}
\colorlet{FMRedLight}{FMRed!10!white}
\colorlet{FMSilverLight}{FMSilver!10!white}

\usepackage{longtable} 
\usepackage{ragged2e}
\usepackage{pdflscape} 
\colorlet{FMTableHeader}{FMGoldHeader}
\colorlet{FMTableHighlight}{FMGoldLight}
\newlength{\FMIusablewidth}

\usepackage{flafter,enumitem,listings,xurl,graphicx}
\usepackage{algorithm,algpseudocode}
\usepackage{tikz}
\usetikzlibrary{arrows.meta}
\usepackage{fvextra}
\usepackage[hidelinks]{hyperref}
\newcommand{\papertitle}{\textls[-20]{FM-Pochi-32B: Beyond Open Weights With A Fully Open IMO-Medalist LLM to Study Emergent Math Reasoning}}
\newcommand{\model}{FM-Pochi-32B}
\DeclareRobustCommand{\checkpoint}[1]{\nolinkurl{/#1}}
\newcommand{\deploy}{FM-Pochi-32B-OPD}
\newcommand{\step}{\model{}}

\newcommand{\NA}{\textemdash}
\newcolumntype{L}{>{\raggedright\arraybackslash}X}
\usepackage{simpleicons,twemojis}
\newcommand{\goldmedal}{\raisebox{-0.15em}{\twemoji[height=1.2em]{1f947}}}
\newcommand{\silvermedal}{\raisebox{-0.15em}{\twemoji[height=1.2em]{1f948}}}
\newcommand{\bronzemedal}{\raisebox{-0.15em}{\twemoji[height=1.2em]{1f949}}}
\ifanonymous
  
\else

\fi

%% file: content/paper_main.tex
\begin{abstract}
We present \model{}, a fully open 32B-parameter model built on
Olmo-3.1-32B-Think and, to our knowledge, the first fully open language model---releasing not only weights but also training data, code, and intermediate checkpoints---to achieve the equivalent of an IMO medal under expert human assessment. Our model exists first and foremost as a research artifact: It enables the community, for the first time in detail, to assess how mathematical competence emerges in a language model. The competition results serve primarily to show that it clears a meaningful bar of mathematical performance: In a complete six-problem evaluation the system scored $21\,/\,42$ points on the IMO26 problems, receiving full credit on Problems 1, 4, and 5, exceeding the Bronze threshold of $16\,/\,42$. Higher-budget reruns reproduced full-credit solutions on
Problems~1, 4, and~5. The same human expert verified our $28\,/\,42$ result on IMO 2025, equivalent to a Silver medal.
Our approach combines supervised fine-tuning, multi-agent on-policy
full-vocabulary distillation, and a proof-search procedure that generates, verifies, refines, and selects candidate solutions.
We completed training and publicly released the evaluated weights before the IMO 2026 examination began, establishing a verifiable cutoff that rules out training on the subsequently released competition problems and solutions.
We release model weights, intermediate checkpoints, training data and code, selected proofs, complete reasoning traces, grading records, and a containerized inference harness. By fixing the weights before IMO26, opening every stage of the pipeline, and having an expert human grader verify our results, we set a standard for transparent and reproducible development and evaluation of AI mathematical reasoning. 

\end{abstract}

\section{Introduction}
\begin{table}[!t]
\centering
\scriptsize
\caption[Reported IMO 2026 LLM results and release transparency]{%
Condensed, non-exhaustive comparison of reported IMO 2026 results, release transparency, and evaluation quality, grouped by evaluator. This table shows the state of the art on \textbf{2nd September 2026}.
An expanded reproducibility comparison of these models, which includes detailed assessment fields, comments, and source references,
appears in Appendix~\ref{app:imo2026-comparison}; an interactive version is available at \url{https://www.fieldsmodel.org/fm-pochi-32b}.
\model{} scored 21/42 (bronze level) and earned 17 of 20 assessment points, the highest assessment total among the systems shown.
\textbf{SCR}: reported score out of 42;
\textbf{WB/WA}: weights public before/after evaluation;
\textbf{CKP}: checkpoint history public after evaluation;
\textbf{HAR}: harness shared;
\textbf{SEP}: model and harness clearly separated;
\textbf{PRF}: generated proofs shared;
\textbf{TR}: reasoning traces shared;
\textbf{GRD}: IMO-experienced person involved in grading;
\textbf{RIG}: evaluation-rigour assessment;
\textbf{TF}: tool-free evaluation documented;
\textbf{REP}: ease of reproducing;
\textbf{PTS}: total assessment points out of 20 in the expanded comparison.
Y/N/P denote Yes/No/Partial, following the full comparison.
``\textnormal{[\ldots]}'' marks omitted rows and assessment columns.
Compute budgets and grading protocols are not matched.}
\label{tab:openness}

\colorlet{opennessheader}{FMSilver!22!white}
\colorlet{opennessyes}{FMGreen!38!white}
\colorlet{opennessno}{FMRed!32!white}
\colorlet{opennesspartial}{FMGold!45!white}
\colorlet{opennessours}{FMGold!22!white}
\newcommand{\tblYes}{\cellcolor{opennessyes}Y}
\newcommand{\tblNo}{\cellcolor{opennessno}N}
\newcommand{\tblPartial}{\cellcolor{opennesspartial}P}

\newcommand{\scrGold}[1]{\cellcolor{opennessyes}#1}
\newcommand{\scrMedal}[1]{\cellcolor{opennesspartial}#1}
\newcommand{\scrBelow}[1]{\cellcolor{opennessno}#1}
\providecommand{\scrBronze}[1]{\cellcolor{FMBronze!40!white}#1}

\setlength{\tabcolsep}{2pt}
\renewcommand{\arraystretch}{1.12}

\newcommand{\ptsCell}[1]{%
  \ifdim#1pt<6pt\relax
    \cellcolor{opennessno}%
  \else\ifdim#1pt<13pt\relax
    \cellcolor{opennesspartial}%
  \else
    \cellcolor{opennessyes}%
  \fi\fi
  #1%
}

\begin{tabularx}{\textwidth}{@{}>{\raggedright\arraybackslash}X *{14}{c}@{}}
\toprule
\textbf{Model / system} & \textbf{SCR} &
\textbf{WB} & \textbf{WA} & \textbf{CKP} & \textbf{HAR} &
\textbf{SEP} & \textbf{PRF} & \textbf{TR} & \textbf{GRD} &
\textbf{RIG} & \textbf{TF} & \textbf{REP} & [\ldots] & \textbf{PTS/20}\\
\midrule
\rowcolor{opennessheader}
\multicolumn{15}{@{}l}{\textbf{Model-developer evaluations}}\\
Huawei Celia & \scrGold{42} &
\tblNo & \tblNo & \tblNo & \tblNo & \tblNo & \tblNo & \tblNo &
\tblNo & \tblPartial & \tblNo & E & [\ldots] & \ptsCell{1.5}\\
RedNote dots-note-3.0 & \scrGold{42} &
\tblNo & \tblPartial & \tblNo & \tblNo & \tblPartial & \tblYes & \tblNo &
\tblPartial & \tblPartial & \tblNo & E & [\ldots] & \ptsCell{4}\\
Meta internal Muse Spark & \scrGold{Gold} &
\tblNo & \tblNo & \tblNo & \tblNo & \tblPartial & \tblNo & \tblNo &
\tblPartial & \tblPartial & \tblYes & E & [\ldots] & \ptsCell{3.5}\\
Claude Opus 5 (Anthropic) & \scrGold{42} &
\tblNo & \tblNo & \tblNo & \tblPartial & \tblYes & \tblNo & \tblNo &
\tblNo & \tblPartial & \tblYes & C & [\ldots] & \ptsCell{5.5}\\
Nemotron 3 Ultra ensemble & \scrGold{30} &
\tblPartial & \tblPartial & \tblNo & \tblNo & \tblNo & \tblNo & \tblNo &
\tblPartial & \tblPartial & \tblYes & E & [\ldots] & \ptsCell{5}\\
\midrule
\rowcolor{opennessheader}
\multicolumn{15}{@{}l}{\textbf{Deedy evaluations}\textsuperscript{a}}\\
Claude Fable 5 & \scrGold{42} &
\tblNo & \tblNo & \tblNo & \tblYes & \tblYes & \tblYes & \tblPartial &
\tblNo & \tblNo & \tblNo & C & [\ldots] & \ptsCell{8.5}\\
GPT-5.6 Sol xhigh & \scrGold{39\textsuperscript{b}} &
\tblNo & \tblNo & \tblNo & \tblPartial & \tblYes & \tblYes & \tblPartial &
\tblNo & \tblNo & \tblNo & C & [\ldots] & \ptsCell{8}\\
GPT-5.6 Sol Pro xhigh & \scrGold{37} &
\tblNo & \tblNo & \tblNo & \tblPartial & \tblYes & \tblYes & \tblPartial &
\tblNo & \tblNo & \tblNo & C & [\ldots] & \ptsCell{8}\\
Kimi K3 & \scrGold{36\textsuperscript{b}} &
\tblNo & \tblYes & \tblNo & \tblYes & \tblYes & \tblYes & \tblPartial &
\tblNo & \tblNo & \tblNo & C & [\ldots] & \ptsCell{9.5}\\
DeepSeek V4 Pro & \scrMedal{19} &
\tblYes & \tblYes & \tblNo & \tblPartial & \tblYes & \tblYes & \tblPartial &
\tblNo & \tblNo & \tblNo & C & [\ldots] & \ptsCell{10}\\
{[\ldots]} & \multicolumn{14}{l}{[\ldots]}\\
\midrule
\rowcolor{opennessheader}
\multicolumn{15}{@{}l}{\textbf{AutoFyn evaluations}\textsuperscript{c}}\\
Claude Sonnet 5 + AutoFyn & \colorbox{opennessyes}{35},\,%
\colorbox{opennesspartial}{26},\,%
\colorbox{opennesspartial}{28}
 &
\tblNo & \tblNo & \tblNo & \tblYes & \tblYes & \tblYes & \tblPartial &
\tblYes & \tblYes & \tblNo & C & [\ldots] & \ptsCell{9.5}\\
GLM-5.2 + AutoFyn & \colorbox{opennessyes}{34},\,%
\colorbox{opennessyes}{34},\,%
\colorbox{opennesspartial}{28} &
\tblYes & \tblYes & \tblNo & \tblYes & \tblYes & \tblYes & \tblPartial &
\tblYes & \tblYes & \tblNo & C & [\ldots] & \ptsCell{12}\\

\midrule
\rowcolor{opennessheader}
\multicolumn{15}{@{}l}{\textbf{This work}}\\
\rowcolor{opennessours}
\ifanonymous\else\href{https://huggingface.co/fieldsmodelorg/FM-Pochi-32B-IMO26}{\textbf{\model{} (ours)}}\fi & \scrBronze{\textbf{21}\textsuperscript{d}} &
\tblYes & \tblYes & \tblYes & \tblYes & \tblYes & \tblYes & \tblYes &
\tblYes & \tblYes & \tblYes &\cellcolor{opennessyes}\textbf{A} & [\ldots] & \bfseries \ptsCell{17}\\
\bottomrule
\end{tabularx}

\par\smallskip
\begin{minipage}{\textwidth}\scriptsize
\textbf{GRD:} Y = documented IMO-experienced human involvement; P = partial supporting evidence; N = not established in the reviewed sources.
\textbf{TF:} tool-free evaluation documented. Y = no external tool access; P = established for only part of the evaluated run; N = tools available or a tool-free setup not established. Huawei's N reflects insufficient disclosure. Model-only proof-search orchestration is not counted as external tool use.
\textbf{PTS:} Y = 1, N = 0 and P = 0.5, summed across all 20 assessment fields in the expanded comparison, including TF and omitted columns; SCR and REP are excluded.
Score colours: red for $\mathrm{PTS}<6$, yellow for $6\leq\mathrm{PTS}<13$, and green for $13\leq\mathrm{PTS}\leq20$.
\textbf{REP:} A = strong rerunnability; C = moderate, requiring manual reconstruction and/or hosted-model access; E = no public route to reproduce the evaluated system.
\textbf{RIG} reproduces the appendix's assessments, not an official certification or a guarantee that each mark is correct.
\textbf{TR}: Y requires complete reasoning traces; P includes partial logs or observable process trails without established full CoT release.
\par\smallskip
\textsuperscript{a}First-pass, automatically graded results by
\cite{deedyimo}. The omitted rows are Sol max, Sol default, and Muse Spark 1.1.
\textsuperscript{b}Excludes separately reported 42/42 after grader-feedback repair.
\textsuperscript{c}Comma-separated totals are three distinct runs, not an average. Sonnet Run 2 uses the per-problem sum, 26, rather than the inconsistent closing total of 27.
\textsuperscript{d}One complete six-problem run scored 21/42. Higher-budget reruns reproduced full-credit solutions for P1, P4 and P5 (Section~\ref{sec:results}).
\model{}'s transparency assessments and total incorporate later disclosures, as detailed in the appendix.
Meta reports gold level without a numeric score. Other than WB, release assessments refer to the comparison snapshot; public artifacts do not ensure exact replay.

\end{minipage}
\end{table}

A convincing solution to an Olympiad-level problem must do more than identify the right answer: it must establish that answer through a complete mathematical argument. Recent systems have made substantial progress on this task, including medal-level results on International Mathematical Olympiad (IMO) problem sets \citep{alphageometry2,robustmath,deepseekmathv2}, an important milestone in AI mathematical reasoning. 

However, a headline score leaves several questions unanswered: Which exact checkpoint produced the result? How many candidates were generated per medal-level run, and how were they refined or selected? Who judged the final proofs? Does the increase in performance come from a better base model or from an improved harness? Can another research group inspect the intermediate work and rerun the same procedure? \textbf{Answering all of them at the highest level of rigor is possible only with fully open models that expose checkpoints while being mathematically proficient.} Together, these questions address a pressing scientific challenge: understanding how LLM mechanisms enable the reasoning required to solve novel mathematical problems once solvable only by human experts.

From the first report in March 2025 \citep{frieder2025gap} up to the recent IMO 2026 systems summarized in Section~\ref{sec:related}, it is not public knowledge \emph{why} LLMs' generalization capabilities and emergent behavior enable them to solve intricate, unseen mathematical problems. Until now, the closed nature of the LLMs achieving these results has made it difficult to advance our understanding of these capabilities.
Improvements can arise from many sources: changes to the model or its training, the prompts, the decoding and sampling parameters, the context configuration, etc. Further, inference-time properties such as runtime implementation or the grading protocol, also influence scores and are rarely documented. Pinpointing the contribution of each component therefore requires a complete account of model training, inference and the eval pipeline.
    
Releasing only the final weights, and few details about the evaluation protocol, does not make it possible to answer these questions fully. Conversely, publishing the harness while relying on a closed, hosted model will not allow researchers to inspect the model itself either. 
Although fully open LLMs, such as the OLMo family~\citep{olmo3} or K2-V2~\citep{k2team2025k2v2360openreasoningenhancedllm}, are far more thoroughly documented, they achieve similar scores to open-weight models on GSM8K, MATH, and AIME and, to our knowledge, have not been reported to perform at IMO level, and in Section~\ref{sec:results}, we demonstrate that a top-performing OLMo model cannot solve hard, IMO-level problems.

We introduce \model{}, a dense 32-billion-parameter model derived from the fully open Olmo-3.1-32B-Think foundation \citep{olmo3,olmo31}.
We refer to the checkpoint \checkpoint{opd-32b-bf16-step-225}, our final released model, as \model{} and to \checkpoint{opd-32b-deploy} as \deploy{}.
\model{} was obtained by continuing on-policy distillation from
\deploy{}. The corresponding repositories and revisions are listed in Appendix~\ref{app:reproduction}.
Table~\ref{tab:openness} compares its openness among the open-weight systems with reported IMO 2026 results.
\textbf{To our knowledge, FM-Pochi-32B is the first model that both is fully open (beyond the weights, we share training data, training code, and complete reasoning traces), while also having strong mathematical reasoning abilities, as evidenced by achieving a score at the IMO26 equivalent to a \emph{Bronze medal}.} We present (see Section~\ref{sec:related}) a detailed comparison to all other LLMs that claimed a medal at the IMO26 in order to showcase how FM-Pochi-32B sets itself apart.

We train through on-policy distillation (OPD), preparing a single target model to generate proofs, assess them, combine promising approaches, and select a final answer. We then evaluate the resulting checkpoint with an openly released search harness \citep{pochi-model,pochi-code}. Our score of 21/42 approaches the Silver-medal IMO cutoff (23/42). The evaluated weights were uploaded to Hugging Face before IMO~2026, and the final proofs were assessed by a former IMO participant who has twice served on the IMO Problem Selection Committee.
The official IMO~2026 problem-specific marking schemes were not
available to the evaluation team, and no full problem-specific
marking schemes were written for this evaluation.
The human grader determined the final marks through expert judgment informed by experience of grading at the IMO and other mathematical Olympiads. A model cross-check was also performed, as described in Section~\ref{sec:protocol}.
We note that this does not represent an officially awarded medal or an evaluation under the same time and resource constraints under which human contestants perform. We carry out several model runs on the problems FM-Pochi-32B is able to solve to showcase the stability of our model on these problems.

Our contributions are fivefold:

\begin{enumerate}
    \item We demonstrate medal-level natural-language proof generation from a fully open 32B model lineage, Olmo-3.1-32B-Think (Sections~\ref{sec:protocol} and~\ref{sec:imo2026-result};
    Table~\ref{tab:results}).
    \item We compare \deploy{} and \model{} under a common proof-search configuration and examine differences in their selected proofs (Section~\ref{sec:imo2026-result} and Appendix~\ref{app:q5-solutions}).
    \item We publish the full artifacts needed to examine the result: the checkpoints, prompts, search configurations, intermediate traces, selected proofs, and human grading
    (Section~\ref{sec:open}; Appendices~\ref{app:inference-prompts} and~\ref{app:reproduction}).
    Our use of \emph{fully open} refers to this inspectable
    model-and-system release, built on an open foundation; it does not imply that every transient training state has been retained. The novelty claim concerns this combination on IMO 2026, rather than the first open weights, the first proof-search harness, or the highest IMO score in isolation.
    \item We publish preliminary experiments investigating where \model{}'s performance increases come from (Section~\ref{sec:training-counterfactuals}; Table~\ref{tab:math-benchmarks-sft}).

    \item We aim to provide the most rigorous account to date of the full model lifecycle, including model creation
    (Section~\ref{sec:model}; Appendix~\ref{app:hyperparameters}),
    pre-competition release of the weights
    (Section~\ref{sec:protocol}), code sharing (Section~\ref{sec:open}), model grading, and experiments (Sections~\ref{sec:protocol} and~\ref{sec:results}), including the most detailed comparison
    to date of our model with existing models
    (Section~\ref{sec:related}; Table~\ref{tab:openness};
    Appendix~\ref{app:imo2026-comparison}).
    Our aim is to facilitate reproducibility, both for model
    creation and for model evaluation (Section~\ref{sec:harness}; Appendix~\ref{app:reproduction}).
    
\end{enumerate}

\section{Related work}
\label{sec:related}

\begin{table}[t]
\centering
\colorlet{opennessours}{FMGold!10!white}

\small
\caption{Selected IMO 2026 systems illustrating the trade-off between
reported performance and openness. Full details and qualifications are given
in Table~\ref{tab:openness} and Appendix~\ref{app:imo2026-comparison}.}
\label{tab:related-open-comparison}

\begin{tabular}{lccc}
\toprule
\textbf{System} &
\textbf{Reported score} &
\textbf{Open weights} &
\textbf{Fully open system} \\
\midrule
Huawei Celia & 42/42 & No & No \\
Claude Opus 5 & 42/42 & No & No \\
Claude Fable 5 & 42/42 & No & No \\
Kimi K3 & 36/42 & After eval. & No \\
Nemotron 3 Ultra & 30/42 & Partial & No \\
GLM-5.2 + AutoFyn & 34,34,28 & Yes & No \\
\rowcolor{opennessours}
\textbf{\model{} (ours)} & \textbf{21/42} & \textbf{Yes} & \textbf{Yes} \\
\bottomrule
\end{tabular}
\end{table}

\paragraph{IMO 2026 systems and openness.}
The IMO 2026 results include several systems with substantially higher
reported scores than \model{}, but with very different levels of model and system access. E.g., Huawei's Celia and Anthropic's Claude Opus~5 report 42/42, while Deedy's evaluation reports 42/42 for Claude Fable~5 and strong results for GPT-5.6 and Kimi K3 \citep{deedyimo}. These systems are closed or do not expose the complete model-and-training pipeline. At the same time, several
more open contenders exist. GLM-5.2 is open-weight and has been evaluated with the public AutoFyn harness, while NVIDIA's Nemotron IMO 2026 release provides substantial
model, training, and inference artifacts
\citep{nvidia-models,nvidia-recipe}, but we did not identify a released sequence of intermediate training checkpoints
or a complete archive of reasoning traces from the competition run. Its released RL dataset also excludes the policy responses
and rewards generated during training.

Table~\ref{tab:related-open-comparison} highlights representative systems;
Table~\ref{tab:openness} and Appendix~\ref{app:imo2026-comparison} provide
the detailed comparisons among all LLMs we were able to find that claimed a medal-level result at the IMO26. The distinction we make is therefore not that other capable systems are uniformly closed. Rather, to our knowledge, \model{} is the first language model to combine an IMO-medal-equivalent result with a fully open model-and-system release under the criteria used in this paper. Its reported score is lower than several closed and partially open contenders, but its evaluated weights, checkpoint lineage, training artifacts, inference harness, proofs, reasoning traces, and grading evidence are available for inspection.
Across the 16 entries in Appendix~\ref{app:imo2026-comparison},
\model{} is the only system rated Yes for hardware disclosure.
Eight entries are rated Yes for publication of an evaluation cost, all from Deedy's evaluations \citep{deedyimo}. These ratings include the later \model{} disclosures identified
in Appendix~\ref{app:disclosure-caveats}.
The released checkpoint lineage, including prior checkpoints,
is listed in Appendix~\ref{app:checkpoint-identities}.

\paragraph{AIMO and Proof Pilot.}
The AI Mathematical Olympiad (AIMO) Prize organized Kaggle competitions in mathematical reasoning.\footnote{\url{https://aimoprize.com}} Its goal is to incentivize the creation of open models that solve IMO-level problems. The first three AIMO competitions~\citep{aimo1,aimo2, aimo3} allowed open-weight as well as fully open-source models and used a ``public'' leaderboard to allow participants to upload their LLMs and observe a returned aggregated score across 50 unseen, novel IMO-level problems, created by the organization supporting the AIMO Prizes. This facilitated model development during the lifetime of the competition without sharing the problems and contaminating the models. A second  ``private'' leaderboard of 50 further such problems was used to avoid any potential data leakage, and re-evaluate all participating models to establish a winner. All problems were conceived to have a final gradeable answer. The AIMO Proof Pilot~\citep{aimo_proof_pilot_kaggle_citation}, the last competition in the series, was an invite-only competition based on seven strong competitors from AIMO3. It evaluates human-assessed Olympiad-style proofs using solely fully open models, that share public training artifacts \citep{aimo-proof-pilot}, whose outputs were graded manually, in a transparent process on the Kaggle Discussion Forums associated to the competition~\citep{aimo_proof_pilot_discussion}. \model{} builds on a selection of models and training methods developed during this pilot.

\paragraph{Position of \model{}.}Previous
1of4

Our claim is not that \model{} obtains the highest IMO 2026 score, nor that verification, refinement, or on-policy distillation are unique to our system. Rather, to our knowledge, \model{} is the first language
model to combine an IMO-medal-equivalent result with a fully open model-and-system release. In the comparison snapshot, it is the only system for which the evaluated weights were public before the evaluation and for which the checkpoint history, inference harness, generated proofs, and complete reasoning traces are all public. Our
full comparison additionally records the released training data and training code. This openness comes alongside a lower reported score
than several closed or partially open systems: \model{} scores 21/42, equivalent to Bronze under our expert human assessment. Accordingly,
our contribution is complementary to higher-scoring closed systems: it provides an inspectable mathematical-reasoning model whose training lineage, inference-time search, and evaluated outputs can be studied
together.
Broader methodological work on Olympiad reasoning, proof search,
verification, distillation, and open foundations is summarized in
Appendix~\ref{app:broader-related-work}.

\section{Model and Training}
\label{sec:model}

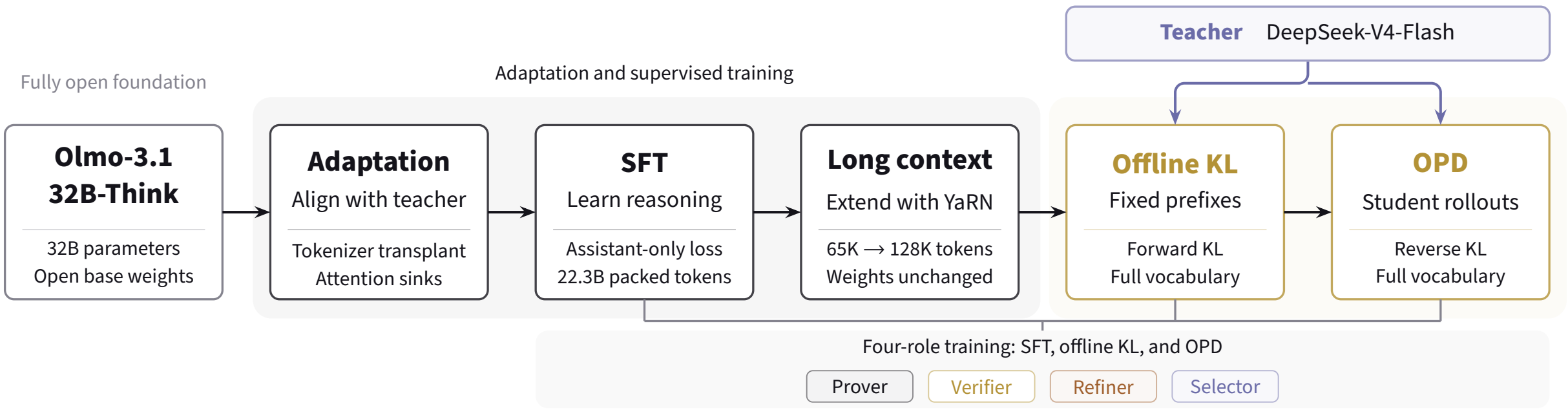
\begin{figure}[t]
\centering
\input{figures/workflow.tex}
\caption{Role-aware training from the fully open Olmo-3.1-32B-Think base.
DeepSeek-V4-Flash supplies offline and on-policy distillation supervision.
SFT, offline distillation, and OPD train all four inference roles:
prover, verifier, refiner, and selector.
We extend the context before offline distillation.}
\label{fig:workflow}
\end{figure}

Figure~\ref{fig:workflow} summarizes the training pipeline.
Starting from Olmo-3.1-32B-Think, we adapt the tokenizer and
attention mechanism, perform supervised fine-tuning, extend
the context, and apply offline followed by on-policy distillation. We first describe the data and training roles, then detail these training stages.

\subsection{Four-role design and data curation}
Our mathematical data come from released datasets: NVIDIA's
Nemotron-Math-v2, Nemotron-Math-Proofs-v1 and v2, Nemotron-SFT-Math-v4,
and Nemotron-RL-Math-v2
\citep{nemotronmathv2,nemotronproofsv1,nemotronproofs,nemotronsftmathv4,nemotronrlmathv2},
and FineProofs-SFT \citep{fineproofs}. These releases include olympiad-level
problems originating from Art of Problem Solving (AoPS) and other competition
collections, alongside broader mathematical sources. Their reasoning traces
were collected from DeepSeek-V3.2 and DeepSeek-V4 and cover both
natural-language proofs and final-answer chain-of-thought across all four
roles: prover, verifier, refiner, and selector.

\paragraph{Proof-agent corpus.}
We construct proof-agent data from normalized and deduplicated problems drawn
from FineProofs-SFT and the Nemotron proof corpora. Teacher generation
produces candidate proofs, verifier critiques, merged refinements, and
selector judgments. We retain usable turns from every role, including prompts
and reasoning traces. Offline distillation uses a frozen snapshot that
precedes the later public materialization.

\paragraph{On-policy problem pool.}
For on-policy distillation (OPD), we curated a subset of 1,776 hard problems. We remove problems for which every scored
candidate was already fully correct, concentrating the pool on unresolved or inconsistently solved tasks. The pool
combines single-shot generations, multi-stage proof search, and refine/select augmentation.

\subsection{Model training}
\label{sec:shared-training}
The model retains Olmo's dense transformer body, with changes to its vocabulary and
attention sinks. DeepSeek-V4-Flash supplies the teacher supervision for offline
and on-policy distillation \citep{deepseekv4}.
Appendix~\ref{app:hyperparameters} records the detailed training settings,
dataset accounting, and implementation choices, and
Table~\ref{tab:model-registry} lists the released checkpoint of each stage.

\paragraph{Tokenizer transplantation and calibrated attention sinks.}
\label{sec:adaptation}
We transplant the DeepSeek tokenizer into the Olmo model using orthogonal
matching pursuit \citep{tokenizertransplant}, giving the student and teacher a
shared vocabulary for full-vocabulary distillation. We also add a learned
no-op attention logit per head \citep{streamingllm}, initialized from the
unmodified model's attention distribution on calibration text.

\paragraph{Supervised adaptation.}
\label{sec:sft}
We perform supervised fine-tuning with a custom trainer built on Hugging Face
Transformers \citep{wolf2020transformers} and PyTorch FSDP2/HSDP
\citep{liang2025torchtitan}. Our
supervised mixture combines public mathematical reasoning with proof,
verification, meta-verification, science, and agent traces. We sample from a
weighted mixture of two normalized source collections.

We preserve reasoning traces and apply loss only to valid assistant spans,
packing truncated documents with positions reset at document boundaries. SFT
consumes approximately 22.3B packed tokens.

\paragraph{Long-context, full-vocabulary offline distillation.}
\label{sec:offline}
We extend context with YaRN \citep{yarn} without changing the supervised
weights. Full-attention layers use the extended rotary configuration, while
sliding-window layers retain their unscaled rotary embeddings.

We use distribution-based distillation \citep{hinton,gkd}, minimizing
full-vocabulary forward KL from teacher to student on fixed corpus prefixes,
without a hard-label cross-entropy term. The shared tokenizer aligns the
teacher and student distributions over the same vocabulary.

We compress normalized teacher hidden states using a fixed sign/Hadamard
rotation and blockwise quantization, then reconstruct logits with the teacher
language-model head in chunks during training. This keeps stored supervision
compact while retaining loss computation over the full vocabulary, subject to
the quantization approximation.

Initial offline distillation on the proof and reasoning partitions of our
normalized source mixture produces
\checkpoint{soft-distill-32b-deploy}, which we refer to as FM-Pochi-32B-Distill and evaluate in Table~\ref{tab:math-benchmarks}.
We then continue offline distillation from
\checkpoint{soft-distill-32b-deploy} for two epochs on proof-agent
trajectories covering the prover, verifier, refiner, and selector roles,
producing \checkpoint{step09-softdistill-v2test-32b}.
This checkpoint is the starting point for the initial OPD stage and also serves as the target model for DFlash draft training.

\paragraph{Multi-agent on-policy distillation across the four roles.}
\label{sec:opd}
We use a pool-based, semi-on-policy form of multi-agent distillation \citep{gkd}, minimizing
reverse KL from student to teacher over the full vocabulary at temperature 1.
A persistent artifact pool is seeded with teacher-generated proofs, reviews,
and refinements, then augmented with student-generated artifacts. For each
rollout we sample a role, construct its prompt from a curated hard problem and
the available artifacts, and generate a fresh response with the rollout
student. Thus the response follows the student policy, while the conditioning
artifacts for a verifier, refiner, or selector may come from the teacher or an
earlier student snapshot. The training samples do not require a synchronous
execution of the complete inference harness on every problem.

Writing $\theta$ for the student parameters, $\theta_k$ for the rollout policy,
$q_T$ for the teacher, and $\mathcal{V}$ for the shared vocabulary, the
objective is
\begin{equation*}
\mathcal{L}_{\mathrm{OPD}}(\theta;\theta_k)
=\mathop{\mathbb{E}}\limits_{\substack{(x,r)\sim\mathcal{D}_{\mathrm{pool}}\\
 y\sim p_{\theta_k}(\cdot\mid x,r)}}
\Biggl[
\underbrace{\sum_{t\in\mathcal{M}(y)}}_{%
 \substack{\text{supervised}\\\text{tokens}}}\,
\underbrace{{\color[HTML]{6B6CA8}\sum_{v\in\mathcal{V}}}}_{%
 {\color[HTML]{6B6CA8}\substack{\text{full}\\\text{vocabulary}\\\text{distillation}}}}\,
\underbrace{p_\theta(v\mid s_t)\,
\log\frac{p_\theta(v\mid s_t)}{q_T(v\mid s_t)}}_{%
 \substack{\text{reverse KL,}\\\text{student to teacher}}}\Biggr],
\label{eq:opd}
\end{equation*}
where $\mathcal{D}_{\mathrm{pool}}$ is the evolving distribution of
role-specific prompts built from the artifact pool, $r$ is the sampled role,
and $x$ includes the problem statement and any conditioning artifacts for that
role. The response $y$ is sampled from the rollout policy $p_{\theta_k}$;
$s_t=(x,r,y_{<t})$ is the resulting state, and $\mathcal{M}(y)$ selects only the student's generated positions, excluding the prompt and inherited artifacts. Our full-vocabulary OPD, unlike top-$K$ OPD, keeps every entry of the teacher distribution. Both the full-vocabulary OPD objective and the strategy of caching teacher hidden states for later logit reconstruction follow DeepSeek-V4 \citep{deepseekv4}.
Our implementation adds random-sign/Hadamard rotation and
blockwise int6 quantization to compress the cached states.
The storage burden is substantial: a 131,072-token trajectory carries $131{,}072\times129{,}280$ next-token probabilities, roughly 34\,GB in BF16 before the teacher copy and the student gradient. We keep the full sum by serving teacher supervision from dedicated replicas and accumulating the divergence over token chunks, so no full-sequence logit tensor is ever materialized (Appendix~\ref{app:opd-implementation}).

We synchronize student weights to rollout workers every four trainer steps, so rollout policies can lag behind the trainer. Length-capped trajectories are excluded from training.

The initial OPD run, carried out during the Proof Pilot, produced \deploy{} at update~200. We initialized a separate OPD continuation from that checkpoint on 64 NVIDIA B200 GPUs and restarted the update counter.
The checkpoint used for the 21/42 IMO evaluation, \step{}, was saved
after 225 additional updates and was the last stable checkpoint.
Further updates produced gradient-norm spikes and an abrupt increase in generated reasoning length; the released checkpoint \checkpoint{opd-32b-bf16-step-250} was already affected by this instability.
We stopped training with only hours remaining before the start
of IMO 2026, leaving insufficient time to resolve the instability
before our pre-established model-development cutoff.
The evaluated checkpoint was therefore finalized before the
competition began. The released checkpoint sequence is documented
in Appendix~\ref{app:checkpoint-identities}.

\section{Inference Pipeline}
\label{sec:harness}
At inference, the same model performs four roles in an iterative proof search: it generates initial proofs, verifies and ranks candidates, refines proofs using critiques, and selects a final proof from the cumulative candidate pool. Search presets specify call budgets and round limits. The model has no access to external tools during proof search. Figure~\ref{fig:proof-search} summarizes the search loop through role inputs and outputs. Appendix~\ref{app:inference-prompts} reproduces the role prompts and forced-completion instructions from the released harness.

\subsection{Proof search with the trained roles}
We rank candidates primarily by their mean valid verifier score, with
individual scores in $\{0, 0.5, 1\}$. Unparseable or degenerate judgments
are excluded, and ranking requires at least four valid judgments; ties are
broken by the number of valid judgments, then by the prover's self-score.
The mean aggregates assessments from a single model; it is neither
a calibrated probability of correctness nor an external IMO grade.

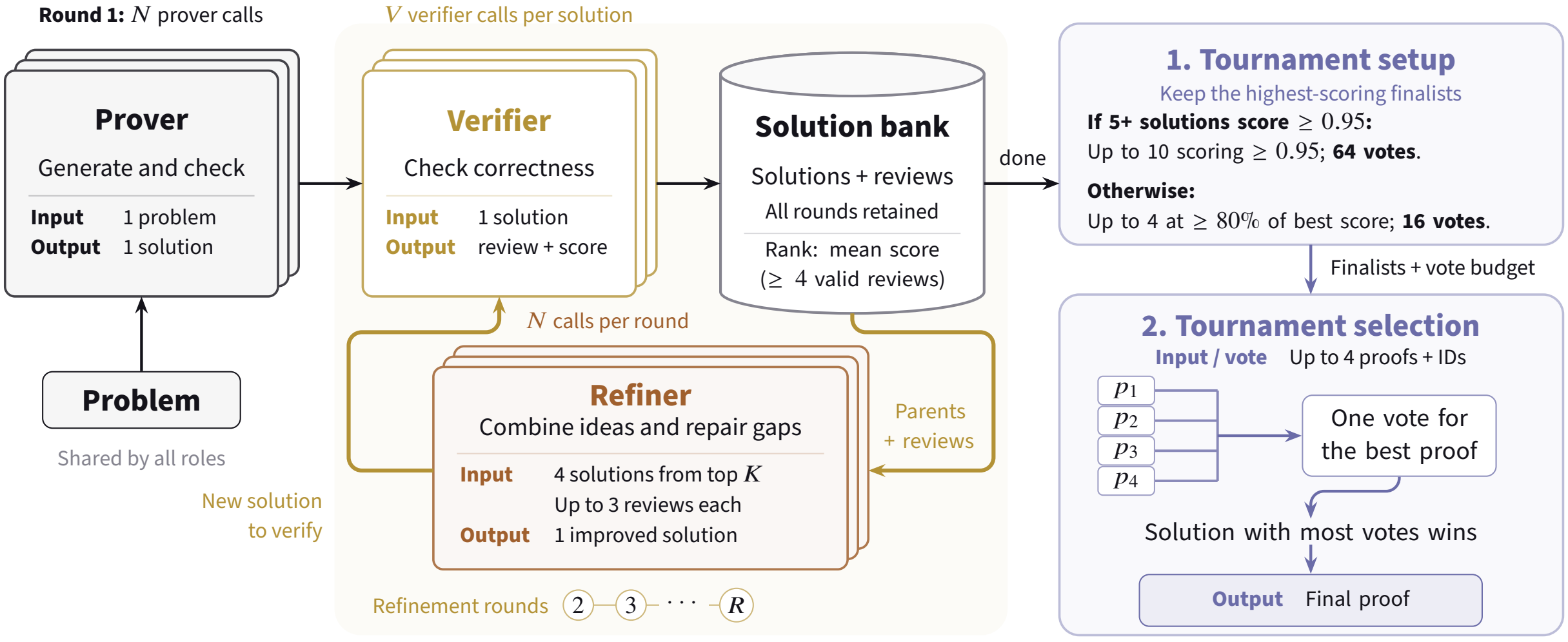
\begin{figure}[t]
\centering
\input{figures/inference}
\caption{Proof-search harness with per-call inputs and outputs. Each round
produces $N$ new solutions, each receiving $V$ verifier reviews; each
refinement call uses four solutions from the top $K$ and up to three reviews
per solution. Rounds $2,\ldots,R$ allow early stopping. All roles share the
problem statement.}
\label{fig:proof-search}
\end{figure}

Figure~\ref{fig:proof-search} uses $(N,V,K,R)$ for proof-writing calls per
round (initial proofs or refinements), verifier calls per candidate, maximum
refinement pool size, and maximum number of rounds, including initial
generation. The cumulative pool retains earlier candidates alongside new
refinements. Each refinement combines multiple parent proofs and their
critiques, with parent usage balanced across calls. Critiques are excluded
from the selector's input.

\subsection{Selection when verifier scores saturate}
Verifier scores determine the candidates presented to the selector, which
compares their proof texts directly. When at most four candidates have mean
verifier scores of at least 0.95, we select up to four highest-ranked
candidates whose scores are at least 80\% of the best score and request
16 selector ballots. When more than four candidates meet the 0.95 threshold,
we treat the verifier as saturated and run $B_{\mathrm{sat}}$ four-way ballots drawn from
up to ten highest-ranked qualifying candidates, with $B_{\mathrm{sat}}$ set by the search
budget (Table~\ref{tab:budgets}).

Both procedures use temperature 0.3 and shuffle presentation order on each
ballot to reduce position bias. The tournament balances candidate
appearances across ballots. We return the candidate receiving the most
valid votes, breaking ties by the original ranking. A sole finalist is
returned directly; if no valid ballots are obtained, we retain the
highest-ranked candidate.

\subsection{Search budgets and serving configuration}
\label{sec:search-budgets}
Table~\ref{tab:budgets} states the three search settings and the resulting call
ceilings; its first four rows are $N$, $V$, $K$, and $R$, and its fifth is $B_{\mathrm{sat}}$. All settings use four
refinement parents and up to three critiques per parent. Early stopping can
reduce the number of rounds, so these are ceilings rather than realized costs.
The system also stops expanding the pool when a candidate reaches the
effectively perfect threshold of $0.99999$.

\begin{table}[t]
\centering
\small
\begin{tabular}{lrrr}
\toprule
Setting & Medium & High & Xhigh \\
\midrule
Initial proofs / refinements per later round ($N$) & 32 & 64 & 128 \\
Verifier judgments requested per proof ($V$) & 16 & 32 & 64 \\
Leading proofs retained for refinement ($K$) & 8 & 16 & 32 \\
Maximum total rounds ($R$) & 4 & 8 & 8 \\
Tournament ballots when saturated ($B_{\mathrm{sat}}$) & 32 & 64 & 64 \\
Maximum proof/refinement calls & 128 & 512 & 1,024 \\
Maximum verification calls & 2,048 & 16,384 & 65,536 \\
\bottomrule
\end{tabular}
\caption{Configured search budgets per problem. The complete IMO 2026 result uses \textbf{High}; the reported stability reruns use Xhigh. The call-count rows are logical upper bounds and do not include selection or continuation overhead.}
\label{tab:budgets}
\end{table}

High-budget inference uses temperature 1.0, top-$p$ 0.95, a 128,000-token
completion limit, a 262,144-token server context, and separate 16,384-token
continuation limits for solution and verifier output handling
\citep{high-config}. Appendix~\ref{app:search-details} provides the serving and
helper-procedure details; Appendix~\ref{app:inference-prompts} specifies the
corresponding prompt templates and role inputs.

\paragraph{Managing overlong reasoning.}
The model can exhaust its initial 128,000-token generation budget without producing a final solution. We then continue from the retained prefix using a separate continuation budget. If the output lacks the opening \texttt{<solution>} tag, we insert a steering prompt (Figure~\ref{fig:prompt-forced-completion}) to elicit a final solution; otherwise, we continue the existing solution.

\paragraph{Managing repetitive reasoning.}
We sample at temperature~1.0 and monitor generated text using
a sliding-window, zlib-based repetition detector. of reasoning traces during generation. Low ratios of compressed to uncompressed size signal repetition. When the detector flags a loop, we stop the current stream, truncate the repetitive suffix, and attempt completion from the retained prefix. A subsequent filter excludes outputs that remain repetitive from the candidate pool or verifier-score aggregation.

\section{Evaluation protocol}
\label{sec:protocol}
\subsection{Problem set and temporal separation}
The principal evaluation covers all six IMO 2026 problems, with a maximum of seven points per problem. The Bronze, Silver, and Gold thresholds are 16, 23, and 29, respectively. The evaluated model weights were produced before the competition cutoff; the release documents the cutoff as 09:00 on 15 July 2026 in Shanghai (UTC+8) \citep{pochi-model}. The committed problem input, model revisions, and inference configurations identify the evaluation artifacts. A separate model trained after the first competition day is not part of this result.

Pre-cutoff weights are important evidence against post-training on the released contest problems. They are not, by themselves, proof that checkpoint selection and harness development were preregistered. We distinguish the temporal provenance of the weights from the later construction and analysis of the evaluation system.

The main run returns one selected proof per problem from the \texttt{high} search procedure. Human grades are assigned to those selected outputs; a human grader does not choose a preferred proof from the intermediate pool. The released solutions and traces make this separation between automated selection and external assessment inspectable \citep{pochi-code,pochi-traces}.

\subsection{Human assessment}
\ifanonymous
\else
The final solutions were reviewed by Sam Bealing, who had twice served on the IMO Problem Selection Committee.
\fi The grading record documents expert reading of the complete proofs and a cross-check using GPT-5.6 Sol Pro (Appendix~\ref{app:prompt-imo2026-assessment}). Final marks were determined by the human grader, not by averaging automated judgments \citep{pochi-grading}.

The official IMO 2026 problem-specific marking schemes were not available to the evaluation team. Assessment therefore follows expert interpretation of IMO grading standards, with conservative treatment of doubtful partial progress. This is particularly relevant when an incomplete solution contains promising observations but does not establish a substantial part of the required argument. The grader is a contributor to the project; the evaluation should be described as expert human assessment, not an institutionally independent audit or official IMO coordination.

The Problem~5 comparison in Section~\ref{sec:imo2026-result} illustrates the
distinction between identifying the correct answer and providing a complete
proof of it.

\subsection{Execution and reproducibility}
The reported comparison uses eight NVIDIA H200 GPUs with BF16 target and draft weights, four serving replicas, and tensor parallelism of two per replica. The released implementation \citep{pochi-code,high-config} uses patched SGLang \citep{sglang}, DFlash speculative decoding \citep{dflash}, and FlashAttention-3 \citep{flashattention3}. Preliminary serving benchmarks informed our choice of FA3 and DFlash (Appendix~\ref{app:serving-benchmarks}). Attention-sink support is necessary: substituting an unpatched runtime is not an equivalent execution of the released model.

The original experimental environment and the subsequently packaged Docker environment should also be distinguished. The container is the released route for reproducing the procedure, rather than evidence that the original measurements were collected inside that exact image. The high-budget configuration sets a seed but disables deterministic inference. A rerun can therefore reproduce the specified procedure without reproducing identical token sequences or the same realized search tree. Appendix~\ref{app:reproduction} records the checkpoint pins and launch procedure.

\section{Results}
\label{sec:results}

\subsection{Benchmark overview}
\label{sec:benchmark-overview}

Table~\ref{tab:math-benchmarks} places \model{} and several relevant checkpoints and baselines across final-answer and proof-based mathematical benchmarks. These results provide broad context rather than a controlled
model comparison: benchmark protocols, inference procedures, and evaluation budgets differ across rows and models. We therefore use them primarily to
characterize the mathematical capabilities of the released model family, while the controlled analyses below address specific components of the training and inference pipeline.

\begin{table}[!htb]
\centering
\footnotesize
\captionsetup{skip=4pt}
\caption{Mathematical benchmark results: final-answer accuracy
and proof-based scores. Protocols differ across models.
\texttt{avg@8} averages eight independent responses per problem. The \texttt{high} preset applies to our evaluations.
For our models, the row below the model names gives the evaluated checkpoint subfolder; full repository paths and revisions are provided in Appendix~\ref{app:reproduction}.}
\label{tab:math-benchmarks}
\colorlet{benchmarksection}{FMSilver!22!white}
\colorlet{benchmarkhighlight}{FMGold!10!white}
\setlength{\tabcolsep}{3pt}
\renewcommand{\arraystretch}{1.2}
\begin{tabularx}{\textwidth}{@{}p{0.22\textwidth}>{\columncolor{benchmarkhighlight}\centering\arraybackslash}X*{3}{>{\centering\arraybackslash}X}|*{2}{>{\centering\arraybackslash}X}@{}}
\toprule
\textbf{Metric}
& \textbf{\model{}}
& \textbf{\deploy{}}
& \textbf{FM-Pochi-32B-Distill}
& \textbf{Olmo-3.1-32B-Think}
& \textbf{DeepSeek-V4-Flash (0423)}
& \textbf{Nemotron-Cascade-2-30B-A3B}\\
{\scriptsize\textit{Subfolder}}
& {\scriptsize\texttt{/opd-32b-\allowbreak bf16-\allowbreak step-225}}
& {\scriptsize\texttt{/opd-32b-\allowbreak deploy}}
& {\scriptsize\texttt{/soft-distill-\allowbreak 32b-\allowbreak deploy}}
& & & \\
\midrule
\rowcolor{benchmarksection}
\multicolumn{7}{@{}l}{\textbf{Final-answer problems}}\\
AIME 2025\newline{\scriptsize avg@8} & 85.42\% & 88.75\% & 88.75\% & 76.25\% & 95.83\% & 93.75\%\\
AIME 2026\newline{\scriptsize avg@8} & 91.67\% & 88.33\% & 90.83\% & 80.83\% & 96.25\% & 91.25\%\\
HMMT Feb.\ 2026\newline{\scriptsize avg@8} & 73.86\% & 77.27\% & 75.37\% & 50.00\% & 87.88\% & 81.06\%\\
\midrule
\rowcolor{benchmarksection}
\multicolumn{7}{@{}l}{\textbf{Proof problems}}\\
IMO 2026\newline{\scriptsize proof-search harness (high)} & 21 / 42~\bronzemedal & 19 / 42~\bronzemedal & --- & 0 / 42 & --- & ---\\
IMO 2025\newline{\scriptsize proof-search harness (high)} & 28 / 42~\silvermedal & --- & --- & 0 / 42 & --- & 35 / 42~\goldmedal \\
IMO-ProofBench-Advanced & 2.14 / 7 & 2.09 & 1.99 & 1.00 & 2.08 & 1.31 \\
\bottomrule
\end{tabularx}
\end{table}

\subsection{Where do the gains come from?}
\label{sec:training-counterfactuals}

We next ask where \model{}'s improvement over its foundation comes from, using two coarse comparisons. The first compares \model{} with Olmo-3.1-32B-Think without the proof-search harness, separating the effect of training from that of inference-time search. The second compares \model{} with an SFT-only control of similar training budget, asking whether the gains depend on the distillation and OPD stages specifically. Neither comparison is a clean ablation, and we report both as descriptive.

\paragraph{Training versus inference-time search.}
On a held-out set of 50 novel Olympiad-style problems with numerical answers, using 50 direct samples per problem, Olmo-3.1-32B-Think answers 23/50 problems correctly at least once (\(\mathrm{pass@50}\)) and produces 289/2,500 correct extracted answers (11.56\%), compared with 40/50 and 648/2,500 (25.92\%) for \model{}. \model{}'s advantage over its foundation is therefore present without the proof-search harness. The direct runs share the same final-answer prompt and parser, but differ in context and output limits, and matching effective decoding settings is not established. A matched multi-round Olmo evaluation using the existing harness configuration was not feasible within Olmo's shorter context window.

\paragraph{SFT versus distillation and OPD.}
Table~\ref{tab:math-benchmarks-sft} compares \model{} with a control supervised throughout on roughly 30B tokens. The control also retains the original tokenizer, so it differs from \model{} in tokenizer as well as training strategy. Neither model dominates across the three final-answer benchmarks, and both obtain the same nominal 21/42 IMO 2026 score.

\begin{table}[!htbp]
\centering
\footnotesize
\caption{What if the training budget is spent on SFT instead of
distillation and OPD? The shaded row is \model{}. The control is supervised throughout, for roughly 30B tokens, and retains the original tokenizer. Its checkpoint was selected to approximately match the estimated training budget of \model{}; Appendix~\ref{app:compute-accounting} gives the accounting and its qualifications. It therefore differs from \model{} in tokenizer as well as training strategy. The SFT-only control
used the same proof-search harness, with AI grading cross-checked by an IMO-experienced grader.}

\label{tab:math-benchmarks-sft}
\colorlet{benchmarksection}{FMSilver!22!white}
\colorlet{benchmarkhighlight}{FMGold!10!white}
\setlength{\tabcolsep}{3pt}
\renewcommand{\arraystretch}{1.2}
\begin{tabularx}{\textwidth}{@{}>{\raggedright\arraybackslash}p{0.42\textwidth}*{4}{>{\centering\arraybackslash}X}@{}}
\toprule
\textbf{Checkpoint} & \textbf{\shortstack{AIME\\2025}} & \textbf{\shortstack{AIME\\2026}} &
\textbf{\shortstack{HMMT\\Feb.\ 2026}} & \textbf{\shortstack{IMO\\2026}}\\
\midrule
SFT only ($\sim$30B tokens), original tokenizer & 87.9\% & 88.8\% & 75.4\% & 21 / 42~\bronzemedal\\
\rowcolor{benchmarkhighlight}
\model{} & 85.42\% & 91.67\% & 73.86\% & 21 / 42~\bronzemedal\\
\bottomrule
\end{tabularx}
\end{table}

Taken together, these comparisons indicate that a substantial part of \model{}'s improvement over Olmo-3.1-32B-Think comes from training rather than from the proof-search harness alone. They do not identify which training stage is responsible: a comparable SFT-only budget reaches similar scores, and neither comparison fully separates the effects of model training and inference-time computation.

\subsection{IMO 2026: one complete Bronze-equivalent evaluation}
\label{sec:imo2026-result}
Table~\ref{tab:results} reports the released human assessments. \model{} receives full credit on Problems 1, 4, and 5 and zero on the remaining problems, for a total of 21/42. This is five points above the Bronze threshold and two below the Silver threshold. It is not a composite formed by choosing the best problem-level outputs across reruns \citep{pochi-scores}.

\begin{table}[t]
\centering
\small
\begin{tabular}{llrrrrrrl}
\toprule
Checkpoint / run & Budget & P1 & P2 & P3 & P4 & P5 & P6 & Total \\
\midrule
\deploy{}, complete & High & 7 & 0 & 0 & 7 & $5^{\dagger}$ & 0 & $19^{\dagger}$/42 \\
\step{}, complete & High & 7 & 0 & 0 & 7 & 7 & 0 & \textbf{21/42} \\
\step{}, rerun 2 & Xhigh & 7 & \NA & \NA & 7 & 7 & \NA & Partial \\
\step{}, rerun 3 & Xhigh & \NA & \NA & \NA & \NA & 7 & \NA & Partial \\
\bottomrule
\end{tabular}
\caption{Expert assessments of the principal runs and stability
reruns \citep{pochi-scores}.
The \deploy{} score covers six assessed outputs; its released
compute trace is incomplete for P6 (Appendix~\ref{app:inference-token-usage}). A dash means the problem was not included in that rerun, not a zero score. $\dagger$ The grader's most likely mark for \deploy{} on P5 was 5, with a plausible range of 2--5. The nominal total of 19 consequently carries partial-credit uncertainty. Appendix~\ref{app:q5-solutions} reproduces and discusses the two selected P5 proofs.}
\label{tab:results}
\end{table}

We evaluate \step{} alongside \deploy{} under the same \texttt{high}-budget search configuration. This compares the selected proofs produced by the two checkpoints under a common inference procedure.
Under the same high-budget search configuration, \deploy{} receives a nominal
19/42. The two-point difference is entirely attributable to Problem~5, graded
5/7 for \deploy{} and 7/7 for \step{}. Both selected outputs identify the correct family $f(x)=x+c$, $c\ge0$.
However, \deploy{} makes an invalid inequality inference when handling the zero-value case for $g(x)=f(x)-x$, leaving its claim that $g$ is constant unproved. The \step{} proof establishes constancy through a quadratic bound
on differences of $g$. Appendix~\ref{app:q5-solutions} reproduces the complete selected proofs side by side and explains the failed inference.

The earlier checkpoint is already Bronze-equivalent even at the lower end of
the stated P5 range. This comparison documents a difference in the validity
of the selected proofs under a fixed search configuration. One stochastic
evaluation per checkpoint is insufficient to estimate an expected score
difference, establish a general reduction in proof errors, or isolate the
effect of the additional OPD training.

\subsection{What the stability reruns establish}
The second run revisits Problems 1, 4, and 5 at the higher \texttt{xhigh} budget; the third revisits Problem 5. All of these selected solutions receive full credit. Thus, each of the three scoring problems has at least one additional successful solution, and Problem 5 has two.

This is evidence that the successful proofs are not confined to a single observed output. However, the reruns are both partial and higher-budget. They do not measure the frequency of 21/42 scores under repeated identical high-budget six-problem evaluations, and they do not estimate a medal probability on new contest sets. These distinctions are important when interpreting stability in a stochastic proof-search system.

\subsection{Secondary proof benchmarks}
The release also includes evaluations on IMO 2025 and IMO-ProofBench v2 \citep{pochi-imo2025,pochi-proofbench}. On IMO 2025, GPT-5.6 Sol reports 30/42 using MathArena's problem-specific checkpoint marking schemes \citep{matharena-imo2025,dekoninck2026matharena} and our 0--7 grading instructions (Appendix~\ref{app:prompt-imo2025-grading}). A subsequent, lighter expert review supports the conservative score 28/42, with full credit on Problems 1, 2, 4, and 5 and zero on Problems 3 and 6. The discrepancy concerns partial credit on Problem 3. We distinguish these assessments rather than presenting the automated 30-point score as a fully human-validated result. The lighter historical review also should not be equated with the principal IMO 2026 grading procedure.

In our view, IMO 2025 was unusually well suited to AI. Its geometry problem (P2) can be attacked through coordinates and sustained algebra with relatively little geometric insight \citep{burnham2025imo}, an approach that is laborious and error-prone for a human under exam conditions but within reach of a model with a substantial inference budget. P3, in the usual hard-problem slot, and P5 were concrete and rewarded numerical experimentation---to conjecture the answer in P3 and the optimal strategies in the P5 game---which a model can perform much more extensively than a contestant. P3 was also comparatively easy for its slot: 102 of 630 contestants received full marks, compared with 13 of 666 on P3 in 2026 \citep{imo-official-results}. The only very hard problem, P6, was a combinatorics problem that none of the leading AI systems solved at the time \citep{burnham2025imo}, yet it was not required for Gold.

In 2025, complete solutions to the five more accessible problems were exactly enough for Gold; with a 46-way tie at 35 points, 11.4\% of contestants received a Gold medal, compared with 8.3\% in 2026 \citep{imo-official-results}. In 2026, the four most accessible problems yielded 28 points, one short of the Gold cutoff, so reaching Gold required progress on P3 or P6, either through a complete solution or through partial credit whose precise threshold is difficult to reconstruct without the unpublished marking schemes. IMO 2026's geometry problem also required more geometric insight before it could be converted into algebra. Against this background, FM-Pochi-32B scoring lower on IMO 2026 and receiving a lower medal-equivalent classification despite the lower medal cutoffs is unsurprising.

For IMO-ProofBench v2, one medium-budget search is run on each of 60 problems, divided equally between Basic and Advanced. The reported mean marks are 6.45/7 on Basic and 2.84/7 on Advanced, with an overall mean of 4.65/7. The corresponding reported normalized scores are 92.1\%, 40.6\%, and 66.4\% of available marks. These are \emph{not} percentages of problems completely solved. These are not percentages of problems completely solved. This harness-assisted evaluation is distinct from the evaluation without the proof-search harness reported in Table~\ref{tab:math-benchmarks}, which gives an Advanced score of $2.14/7$.
The benchmark documentation specifies four automated judgments
per solution and a separate stronger-effort grading cross-check
The benchmark documentation specifies four automated judgments per solution and a separate stronger-effort grading cross-check that reproduces the aggregate results \citep{pochi-proofbench}. The grading prompt is reproduced in Appendix~\ref{app:prompt-proofbench-grading}. This measures agreement between automated assessments, not repeated proof-generation stability or verified agreement with human graders. Historical data overlap remains a separate concern from the pre-cutoff IMO 2026 evaluation.

\subsection{Compute reporting}
\label{sec:compute-reporting}

The recorded high-budget IMO 2026 evaluation of \step{} generated 523.48M output tokens and used 158.41M prompt tokens across the six problems. These counts cover the proof-search pipeline, including generation, verification, refinement, selection, and continuation requests, rather than only the final submitted proofs
\citep{pochi-step225-compute}.
Output counts include thinking tokens and tokens subsequently discarded during loop recovery.
Verification accounted for 76.2\% of generated tokens.
Despite identical configured budgets across problems, output usage ranged from 21.69M to 158.20M tokens: Problems 1, 4, and 5 stopped after one or two rounds, whereas Problems 2, 3, and 6 used all eight.

The available \deploy{} High traces record 707.47M output tokens and 204.55M prompt tokens \citep{pochi-deploy-compute}. However, the saved Problem~6 trace ends during round~7 verification, before final selection. These figures therefore describe observed work, not the cost of six completed searches.
Appendix~\ref{app:inference-token-usage} provides per-problem counts for both checkpoints. Equivalent totals are unavailable for the additional IMO 2026 reruns and medium-budget evaluations.

On eight H200 GPUs, scheduler replay gives approximately 18~h 24~min of active inference time for the complete six-problem \step{} evaluation. For \model{}, this runtime estimate covers the original High-run calls only, whereas the token totals above also include 84 additional selector calls
(Appendix~\ref{app:inference-token-usage}).
For \deploy{}, the corresponding estimate is 24~h 43~min across five completed searches and the recorded portion of Problem~6. Table~\ref{tab:imo2026-inference-runtime} gives the per-problem estimates. The public evaluation record gives no monetary total for the
21/42 run (Table~\ref{tab:fmi-full-usage}).

The incomplete trace for \deploy{} and absence of matched repeated measurements prevent a general efficiency ranking between checkpoints or against systems evaluated under different conditions.

\section{Open release and reproducibility boundaries}
\label{sec:open}
The release is intended to make the result a reusable research object rather than only a benchmark entry. 
It includes \step{} and \deploy{}, intermediate checkpoints from the continuation run, model configurations, prompts, the inference implementation, search presets, final solutions, reasoning traces for the reported experiments, and grading records. Training scripts and documentation describe the training mixture and cost information. Table~\ref{tab:artifacts} separates the scientific questions these artifacts can support.

\begin{table}[t]
\centering
\small
\begin{tabularx}{\textwidth}{@{}p{0.23\textwidth}LL@{}}
\toprule
Artifact category & What it supports & Important boundary \\
\midrule
Weights and model configurations & Inspecting and modifying the evaluated target; comparing \deploy{} and \step{} & Model identity must include the repository revision and checkpoint subfolder. \\
Intermediate checkpoints and training documentation & Reconstructing the training lineage and studying checkpoint differences & Not every transient teacher state or optimizer state is retained. \\
Harness, prompts, and budget presets & Re-executing the generation, verification, refinement, and selection policy & A different preset or unpatched runtime changes the experiment. \\
Reasoning traces and final proofs & Inspecting candidate development and the outputs actually assessed & The public archive covers reported experiments, not every exploratory run. \\
Human grading and comments & Auditing the marks and their mathematical basis & Expert assessment is neither formal verification nor official IMO grading. \\
\bottomrule
\end{tabularx}
\caption{Scope of the release. The relevant model, code, trace, and grading repositories are identified in the bibliography and Appendix~\ref{app:reproduction}.}
\label{tab:artifacts}
\end{table}

Three levels of reproducibility should be distinguished. \emph{Artifact inspection} means another group can read the selected proofs, check the grading, inspect the weights and configurations, and follow the recorded search. \emph{Inference reproduction} means running the released model and search procedure again, allowing stochastic outputs to differ. \emph{Exact training replay} is stronger: it would require the original states and conditions necessary to regenerate the same training trajectory. Our release supports the first two and a detailed reconstruction of the training pipeline, but not the third. Some large teacher-state shards and optimizer states were not retained.

This boundary also applies to the distillation teacher. Building on an open foundation and documenting the student's training does not imply that every upstream artifact used to train the teacher is part of our release. Likewise, a fixed seed and pinned container do not eliminate every source of numerical or scheduling nondeterminism. Openness makes these dependencies visible; it should not be used as a synonym for bitwise reproducibility.

The separation between model and harness enables concrete follow-up experiments. A researcher can hold the target fixed while changing refinement parent counts or the selector, or hold the harness fixed while comparing checkpoints. The released traces allow study of whether a correct idea first appears during generation, emerges through refinement, or is lost at selection. These are opportunities enabled by the release, not analyses claimed as completed here.

\section{Limitations and future evaluation}
The main evidence consists of six contest problems and one complete high-budget run per checkpoint. The additional successful reruns focus on problems already known to score and use a larger budget. Repeated complete evaluations with a fixed protocol are needed to estimate variability, while unseen expert-authored problems are needed to test generalization beyond this contest.

Grading is another limitation. We report expert final judgments with a model cross-check, but not a blinded panel of independent graders or machine-checked formal proofs. The absence of official problem-specific marking schemes creates uncertainty in partial credit, explicitly recorded for \deploy{} on Problem 5. The historical IMO 2025 assessment and automated IMO-ProofBench scores carry different evidential weight and must remain separate from the principal human-graded result.

The present study also does not isolate every source of improvement. The comparison between \deploy{} and \step{} uses one evaluated set of proofs per checkpoint and does not isolate the effects of individual training stages. There are no matched ablations of teacher choice, role mixture, parent combination, or tournament selection. Nor does pre-cutoff training establish a preregistered checkpoint-selection procedure. Future studies should state their selection rules in advance, preserve full run accounting, and report realized compute alongside configured budgets.

Finally, substantial inference resources and missing transient training states limit accessibility and exact replay. Broader hardware validation, lower-budget evaluations, complete token and runtime accounting across all evaluations, and a more comprehensive retained training-state archive would strengthen reproducibility without changing the interpretation of the present result.

\section{Conclusion}
\model{} attains 21/42 on IMO 2026 under expert human assessment, establishing a Bronze-equivalent result for a fully open 32B model-and-search system. The release links this outcome to a precise checkpoint lineage, four-role on-policy distillation, a documented generate--verify--refine--select procedure, and inspectable grading evidence. A controlled comparison and targeted reruns provide additional evidence while leaving their statistical limits explicit. Beyond the score, the central contribution is a system whose model, search behavior, and proof assessments can be studied together, enabling more transparent and reproducible research on mathematical reasoning.

%% file: figures/workflow.tex
\begingroup
\setlength{\parskip}{0pt}
\definecolor{chartink}{HTML}{14131A}
\definecolor{chartblue}{HTML}{14131A}
\definecolor{chartteal}{HTML}{B39236}
\definecolor{chartgray}{HTML}{85848F}
\definecolor{chartgold}{HTML}{A0602E}
\definecolor{chartpurple}{HTML}{6B6CA8}
\resizebox{\linewidth}{!}{%
\begin{tikzpicture}[
    font=\sffamily\small, text=chartink,
    title/.style={font=\sffamily\bfseries\small, align=center},
    body/.style={font=\sffamily\fontsize{8}{10}\selectfont, align=center},
    note/.style={font=\sffamily\fontsize{7}{9}\selectfont,
        align=center, inner sep=2pt},
    card/.style={rounded corners=3pt, line width=0.7pt},
    flow/.style={-{Stealth[length=1.8mm]}, line width=0.85pt,
        draw=chartink, rounded corners=3pt},
    supervision/.style={flow, draw=chartpurple},
    role/.style={note, rounded corners=2pt, minimum height=0.36cm,
        minimum width=1.22cm, inner sep=2pt}]

\fill[chartblue!4, rounded corners=6pt] (2.85,1.52) rectangle (11.9,-1.02);
\fill[chartteal!4, rounded corners=6pt] (12.0,1.52) rectangle (17.95,-1.02);
\node[note, text=chartgray] at (1.25,1.68) {Fully open foundation};
\node[note, text=chartblue] at (7.35,1.78) {Adaptation and supervised training};

\draw[card, draw=chartgray, fill=white] (0,1.2) rectangle (2.5,-0.8);
\node[title] at (1.25,0.63) {Olmo-3.1\\32B-Think};
\draw[chartgray!30] (0.2,0) -- (2.3,0);
\node[note] at (1.25,-0.4) {32B parameters\\Open base weights};

\foreach \center in {4.3,7.35,10.4} {
    \draw[card, draw=chartblue!80, fill=white]
        (\center-1.25,1.2) rectangle (\center+1.25,-0.8);
    \draw[chartblue!25] (\center-1.05,0) -- (\center+1.05,0);
}
\node[title, text=chartblue] at (4.3,0.77) {Adaptation};
\node[body] at (4.3,0.32) {Align with teacher};
\node[note] at (4.3,-0.4) {Tokenizer transplant\\Attention sinks};
\node[title, text=chartblue] at (7.35,0.77) {SFT};
\node[body] at (7.35,0.32) {Learn reasoning};
\node[note] at (7.35,-0.4) {Assistant-only loss\\22.3B packed tokens};
\node[title, text=chartblue] at (10.4,0.77) {Long context};
\node[body] at (10.4,0.32) {Extend with YaRN};
\node[note] at (10.4,-0.4) {65K $\to$ 128K tokens\\Weights unchanged};

\foreach \center in {13.45,16.5} {
    \draw[card, draw=chartteal!80, fill=white]
        (\center-1.25,1.2) rectangle (\center+1.25,-0.8);
    \draw[chartteal!25] (\center-1.05,0) -- (\center+1.05,0);
}
\node[title, text=chartteal] at (13.45,0.77) {Offline KL};
\node[body] at (13.45,0.32) {Fixed prefixes};
\node[note] at (13.45,-0.4) {Forward KL\\Full vocabulary};
\node[title, text=chartteal] at (16.5,0.77) {OPD};
\node[body] at (16.5,0.32) {Student rollouts};
\node[note] at (16.5,-0.4) {Reverse KL\\Full vocabulary};

\foreach \origin in {2.5,5.55,8.6,11.65,14.7} {
    \draw[flow] (\origin,0.2) -- (\origin+0.55,0.2);
}

\node[card, draw=chartpurple!65, fill=chartpurple!5,
    body, text width=5.3cm, minimum height=0.62cm] (teacher) at (14.975,2.25)
    {\textcolor{chartpurple}{\textbf{Teacher}}\quad DeepSeek-V4-Flash};
\draw[supervision] (teacher.south) -- (14.975,1.68) -- (13.45,1.68) -- (13.45,1.2);
\draw[supervision] (14.975,1.68) -- (16.5,1.68) -- (16.5,1.2);

\fill[chartgray!5, rounded corners=4pt] (6.1,-1.16) rectangle (17.75,-2.05);
\draw[chartgray, line width=0.7pt] (7.35,-1.05) -- (16.5,-1.05);
\foreach \center in {7.35,13.45,16.5} {
    \draw[chartgray, line width=0.7pt] (\center,-0.8) -- (\center,-1.05);
}
\draw[chartgray, line width=0.7pt] (11.925,-1.05) -- (11.925,-1.16);
\node[note] at (11.925,-1.36)
    {Four-role training: SFT, offline KL, and OPD};
\node[role, draw=chartblue!50, fill=chartblue!5, text=chartblue] at (9.825,-1.8) {Prover};
\node[role, draw=chartteal!50, fill=white, text=chartteal] at (11.225,-1.8) {Verifier};
\node[role, draw=chartgold!50, fill=chartgold!5, text=chartgold] at (12.625,-1.8) {Refiner};
\node[role, draw=chartpurple!50, fill=chartpurple!5, text=chartpurple] at (14.025,-1.8) {Selector};
\end{tikzpicture}%
}
\endgroup

%% file: figures/inference.tex
\begingroup
\setlength{\parskip}{0pt}
\definecolor{harnessink}{HTML}{14131A}
\definecolor{harnessblue}{HTML}{14131A}
\definecolor{harnessteal}{HTML}{B39236}
\definecolor{harnessgold}{HTML}{A0602E}
\definecolor{harnesspurple}{HTML}{6B6CA8}
\definecolor{harnessgray}{HTML}{85848F}
\resizebox{\linewidth}{!}{%
\begin{tikzpicture}[
    font=\sffamily\small, text=harnessink,
    title/.style={font=\sffamily\bfseries\small, align=center},
    body/.style={font=\sffamily\fontsize{8}{10}\selectfont, align=center},
    note/.style={font=\sffamily\fontsize{7}{9}\selectfont,
        align=center, inner sep=2pt},
    io/.style={font=\sffamily\fontsize{7}{9}\selectfont,
        anchor=base west, align=left, inner sep=1pt},
    iolabel/.style={io, font=\sffamily\bfseries\fontsize{7}{9}\selectfont},
    sheet/.style={rounded corners=3pt, line width=0.7pt},
    flow/.style={-{Stealth[length=1.8mm]}, line width=0.85pt,
        draw=harnessink, rounded corners=4pt},
    loop/.style={flow, draw=harnessteal, line width=1.2pt},
    ballot/.style={flow, draw=harnesspurple},
    entrant/.style={draw=harnesspurple!65, fill=white, rounded corners=1.5pt,
        minimum width=0.6cm, minimum height=0.28cm, inner sep=2pt,
        font=\sffamily\fontsize{7}{8}\selectfont},
    round/.style={circle, draw=harnessteal!65, fill=white,
        minimum size=0.32cm, inner sep=1pt,
        font=\sffamily\fontsize{7}{8}\selectfont}]

\fill[harnessteal!4, rounded corners=8pt]
    (3.65,1.7) rectangle (10.8,-4.8);
\draw[draw=harnesspurple!45, fill=harnesspurple!4, rounded corners=6pt,
    line width=0.7pt] (11.35,1.7) rectangle (16.7,-0.65);
\draw[draw=harnesspurple!45, fill=harnesspurple!4, rounded corners=6pt,
    line width=0.7pt] (11.35,-1.18) rectangle (16.7,-4.8);

\foreach \offset in {0.22,0.11,0} {
    \draw[sheet, draw=harnessblue!80, fill=harnessblue!4]
        (0.15+\offset,-1.2+\offset) rectangle (3.05+\offset,1.2+\offset);
}
\node[title, text=harnessblue] at (1.6,0.68) {Prover};
\node[body] at (1.6,0.17) {Generate and check};
\draw[harnessblue!25] (0.4,-0.13) -- (2.8,-0.13);
\node[iolabel, text=harnessblue] at (0.38,-0.43) {Input};
\node[io] at (1.36,-0.43) {1 problem};
\node[iolabel, text=harnessblue] at (0.38,-0.75) {Output};
\node[io] at (1.36,-0.75) {1 solution};
\node[note, text=harnessblue] at (1.7,1.78) {\textbf{Round 1:} $N$ prover calls};

\foreach \offset in {0.22,0.11,0} {
    \draw[sheet, draw=harnessteal!80, fill=white]
        (3.95+\offset,-1.2+\offset) rectangle (6.85+\offset,1.2+\offset);
}
\node[title, text=harnessteal] at (5.4,0.68) {Verifier};
\node[body] at (5.4,0.17) {Check correctness};
\draw[harnessteal!25] (4.2,-0.13) -- (6.6,-0.13);
\node[iolabel, text=harnessteal] at (4.15,-0.43) {Input};
\node[io] at (5.13,-0.43) {1 solution};
\node[iolabel, text=harnessteal] at (4.15,-0.75) {Output};
\node[io] at (5.13,-0.75) {review + score};
\node[note, text=harnessteal] at (5.5,1.78) {$V$ verifier calls per solution};

\path[draw=harnessgray, fill=white, line width=0.8pt]
    (7.75,1.16) -- (7.75,-1.15)
    arc[start angle=180,end angle=360,x radius=1.4,y radius=0.23]
    -- (10.55,1.16)
    arc[start angle=0,end angle=180,x radius=1.4,y radius=0.23];
\draw[draw=harnessgray, fill=harnessgray!5, line width=0.8pt]
    (9.15,1.16) ellipse[x radius=1.4,y radius=0.23];
\node[title] at (9.15,0.62) {Solution bank};
\node[body] at (9.15,0.08) {Solutions + reviews};
\node[note] at (9.15,-0.29) {All rounds retained};
\draw[harnessgray!30] (8.0,-0.53) -- (10.3,-0.53);
\node[note, text width=2.5cm] at (9.15,-0.87)
    {Rank: mean score\\($\geq4$ valid reviews)};

\node[draw=harnessblue, fill=harnessblue!4, rounded corners=3pt,
    title, minimum width=2.1cm, minimum height=0.6cm] (problem) at (1.6,-2.3) {Problem};
\draw[flow] (problem.north) -- (1.6,-1.2);
\node[note, text=harnessgray] at (1.6,-2.94) {Shared by all roles};

\draw[flow] (3.27,0) -- (3.95,0);
\draw[flow] (7.07,0) -- (7.75,0);
\draw[flow] (10.55,0) -- (11.35,0);
\node[note] at (10.96,0.28) {done};

\foreach \offset in {0.22,0.11,0} {
    \draw[sheet, draw=harnessgold!85, fill=harnessgold!5]
        (4.7+\offset,-4.1+\offset) rectangle (9.1+\offset,-1.95+\offset);
}
\node[note, text=harnessgold] at (6.55,-1.48) {$N$ calls per round};
\node[title, text=harnessgold] at (6.9,-2.24) {Refiner};
\node[body] at (6.9,-2.61) {Combine ideas and repair gaps};
\draw[harnessgold!25] (4.95,-2.87) -- (8.85,-2.87);
\node[iolabel, text=harnessgold] at (4.94,-3.17) {Input};
\node[io] at (5.94,-3.17) {4 solutions from top $K$};
\node[io] at (5.94,-3.49) {Up to 3 reviews each};
\node[iolabel, text=harnessgold] at (4.94,-3.81) {Output};
\node[io] at (5.94,-3.81) {1 improved solution};

\draw[loop] (9.15,-1.38) -- (9.15,-1.58) -- (10.65,-1.58)
    -- (10.65,-3.05) -- (9.32,-3.05);
\draw[loop] (4.7,-3.05) -- (3.8,-3.05)
    -- (3.8,-1.58) -- (5.4,-1.58) -- (5.4,-1.2);
\node[note, text=harnessteal, text width=1.2cm] at (9.98,-2.58)
    {Parents\\+ reviews};
\node[note, text=harnessteal, anchor=east, align=right] at (3.6,-3.55)
    {New solution\\to verify};
\node[note, text=harnessteal, anchor=east] at (6.0,-4.48) {Refinement rounds};
\draw[harnessteal!65] (6.24,-4.48) -- (7.92,-4.48);
\node[round] at (6.24,-4.48) {$2$};
\node[round] at (6.8,-4.48) {$3$};
\node[note, fill=harnessteal!4] at (7.36,-4.48) {$\cdots$};
\node[round] at (7.92,-4.48) {$R$};

\node[title, text=harnesspurple] at (14.02,1.29) {1. Tournament setup};
\node[note, text=harnesspurple] at (14.02,0.94) {Keep the highest-scoring finalists};
\node[note, align=left, text width=4.75cm] at (14.02,0.12) {
    \textbf{If 5+ solutions score $\geq0.95$:}\\
    Up to 10 scoring $\geq0.95$; \textbf{64 votes}.\\[3pt]
    \textbf{Otherwise:}\\
    Up to 4 at $\geq80\%$ of best score; \textbf{16 votes}.
};
\draw[ballot] (14.02,-0.65) -- (14.02,-1.18);
\node[note, anchor=west] at (14.15,-0.91) {Finalists + vote budget};
\node[title, text=harnesspurple] at (14.02,-1.5) {2. Tournament selection};
\node[note] at (14.02,-1.86) {\textcolor{harnesspurple}{\textbf{Input / vote}}\quad Up to 4 proofs + IDs};
\node[entrant] (entry1) at (12.06,-2.2) {$p_1$};
\node[entrant] (entry2) at (12.06,-2.52) {$p_2$};
\node[entrant] (entry3) at (12.06,-2.84) {$p_3$};
\node[entrant] (entry4) at (12.06,-3.16) {$p_4$};
\foreach \entry in {entry1,entry2,entry3,entry4} {
    \draw[harnesspurple!80, line width=0.75pt] (\entry.east) -- (13.03,0 |- \entry);
}
\draw[harnesspurple!80, line width=0.75pt] (13.03,-2.2) -- (13.03,-3.16);
\node[draw=harnesspurple!75, fill=white, rounded corners=3pt,
    body, text width=1.8cm, minimum height=0.7cm] (ballotwinner) at (14.96,-2.68)
    {One vote for\\the best proof};
\draw[ballot] (13.03,-2.68) -- (ballotwinner.west);
\node[body, text width=4.6cm, inner sep=1pt] (votetally) at (14.02,-3.7)
    {Solution with most votes wins};
\draw[ballot] (ballotwinner.south) -- (14.96,-3.27)
    -- (14.02,-3.27) -- (votetally.north);
\node[draw=harnesspurple, fill=harnesspurple!12, rounded corners=3pt,
    note, text width=3.5cm, minimum height=0.55cm] (finalproof) at (14.02,-4.43)
    {\textcolor{harnesspurple}{\textbf{Output}}\quad Final proof};
\draw[ballot] (votetally.south) -- (finalproof.north);
\end{tikzpicture}%
}
\endgroup

%% file: content/paper_statements.tex
\subsection*{AI use statement}
Generative AI tools assisted with manuscript preparation, repository documentation, and cross-checking the comparison of reported model results. The use of language models for training-data generation, distillation, proof search, and automated assessment is described in the relevant methodological and evaluation sections. For the principal IMO 2026 evaluation, final marks were assigned by an expert human grader, with GPT-5.6 Sol Pro used as a cross-check; automated assessments for other evaluations are identified separately. The authors take responsibility for the final manuscript, analyses, and reported conclusions.

\subsection*{Reproducibility statement}
The released artifacts support inspection of the principal IMO 2026 result and reproduction of its inference procedure. These include model checkpoints, inference code, prompts and search configurations, reasoning traces, final solutions, and grading records. Training scripts and data documentation describe the training pipeline, while Section~\ref{sec:open} and Appendix~\ref{app:reproduction} provide release details, checkpoint identifiers, and execution instructions. Inference is stochastic, so repeated runs need not produce identical outputs or scores. Exact replay of the original training trajectory is not supported because some teacher-state shards and optimizer states were not retained.

%% file: content/acknowledgments.tex
\section*{Acknowledgments}
We acknowledge the Ai2 team for the Olmo foundation and its open research artifacts, and the Fields Model Initiative and National Institute of Informatics for support of the continued development and evaluation. The work builds on models and engineering contributions developed in earlier collaborative work, discussed in Section~\ref{sec:related}. Pontus Stenetorp acknowledges support by the United Kingdom Engineering and Physical Sciences Research Council [grant number UKRI5028].

%% file: content/appendix.tex
\section{Reproduction manifest}
\label{app:reproduction}
\subsection{Released models}
\label{app:model-registry}
Table~\ref{tab:model-registry} summarizes the principal released
models across training stages. The broader inventory of public
checkpoints, configurations, and deployment variants appears in
Section~\ref{app:checkpoint-identities}.

\input{tables/model_registry.tex}

\subsection{Pinned checkpoints and inference environment}
\label{app:checkpoint-identity}
The following revisions and subfolders are pinned by the public download script \citep{download-script}. A repository name alone is not sufficient to identify the evaluated checkpoint. These are release identifiers, not a substitute for a timestamped archive establishing when the underlying weights were originally produced.

\begin{description}[style=nextline,leftmargin=0pt,labelwidth=0pt,itemsep=3pt,parsep=0pt,font=\normalfont\bfseries]
\item[Evaluated checkpoint: \step{}]
Repository: \path{fieldsmodelorg/FM-Pochi-32B-IMO26}\\
Revision: \path{f14030d3c65e1ed59e4e70477297053fc9a75151}\\
Subfolder: \path{opd-32b-bf16-step-225}
\item[Comparison checkpoint: \deploy{}]
Repository: \path{fieldsmodelorg/FM-Pochi-32B-ProofPilot}\\
Revision: \path{87707b8030800b1e531b78c9823cb80a63d66e5e}\\
Subfolder: \path{opd-32b-deploy}
\item[Shared draft model]
Repository and revision: the same as for \deploy{} above.\\
Subfolder: \path{dflash-32b-draft-v2test-phaseL}
\item[Released inference image]
\path{ghcr.io/fieldsmodelorg/aimo-proof-pilot:sha-463682b}\\
Documented build commit: \path{463682bbf4137dac6366246ee7aefa1b0d0a4a68}
\end{description}

The image tag encodes a source commit but is not itself an OCI content digest. Archiving the resolved image digest, driver version, and hardware configuration alongside a reproduction run would strengthen the record.

\subsection{Public checkpoints and release identifiers}
\label{app:checkpoint-identities}

Table~\ref{tab:checkpoint-identities} inventories the publicly released checkpoints and configurations in the 32B target-model lineage, including intermediate stages and deployment variants, irrespective of whether they are evaluated in this paper. Auxiliary draft models and the separate 7B releases are outside the scope of this table.

\checkpoint{step05-yarn256k-config} is a YaRN configuration using the
weights of \checkpoint{step04-sft-stage1-32b}; the weights associated
with \checkpoint{step07-softdistill-32b-config} are released as
\checkpoint{soft-distill-32b-deploy}.
The offline-distilled \checkpoint{step09-softdistill-v2test-32b}
initializes OPD, which produces \deploy{} at update 200. A separate IMO
OPD continuation starts from \deploy{} with its update counter reset:
\checkpoint{opd-32b-bf16-step-125} through
\checkpoint{opd-32b-bf16-step-250} therefore correspond to 125--250
additional updates after \deploy{}. Merged releases combine checkpoints
rather than represent further training updates.

The repository keys below specify a public release snapshot. Each table entry is identified by its repository, revision, and subfolder. These release revisions do not establish which exact configuration was used in an earlier experiment; the pinned deployment identities are recorded separately in Section~\ref{app:checkpoint-identity}.

\begingroup
\small
\noindent\textbf{O:}
\href{https://huggingface.co/allenai/Olmo-3.1-32B-Think/tree/97ade57a9cc55ed48bcd76be4b7a3b6fee61b80d}{\nolinkurl{allenai/Olmo-3.1-32B-Think}}\\
Revision: \path{97ade57a9cc55ed48bcd76be4b7a3b6fee61b80d}.

\noindent\textbf{P:}
\href{https://huggingface.co/fieldsmodelorg/proof-pilot-checkpoints/tree/3345aa035cd8c82e8fe2f42d5debde53f01f805c}{\nolinkurl{fieldsmodelorg/proof-pilot-checkpoints}}\\
Revision: \path{3345aa035cd8c82e8fe2f42d5debde53f01f805c}.

\noindent\textbf{D:}
\href{https://huggingface.co/fieldsmodelorg/FM-Pochi-32B-ProofPilot/tree/564f8d69a2e31f91df210f7b3ce97bbc3d39c1ce}{\nolinkurl{fieldsmodelorg/FM-Pochi-32B-ProofPilot}}\\
Revision: \path{564f8d69a2e31f91df210f7b3ce97bbc3d39c1ce}.

\noindent\textbf{I:}
\href{https://huggingface.co/fieldsmodelorg/FM-Pochi-32B-IMO26/tree/8336efe5be75f4134039a8fe918bb3ec466567c2}{\nolinkurl{fieldsmodelorg/FM-Pochi-32B-IMO26}}\\
Revision: \path{8336efe5be75f4134039a8fe918bb3ec466567c2}.
\endgroup

\begingroup
\small
\setlength{\tabcolsep}{4pt}
\renewcommand{\arraystretch}{1.12}
\setlength{\LTleft}{0pt}
\setlength{\LTright}{0pt}
\begin{longtable}{@{}
  >{\raggedright\arraybackslash}p{0.48\textwidth}
  >{\raggedright\arraybackslash}p{\dimexpr0.52\textwidth-2\tabcolsep\relax}@{}}
\caption{Public releases in the 32B target-model lineage, grouped by training stage and release type. Repository keys refer to the pinned revisions above. Inclusion does not imply evaluation in this paper.
Configuration-only entries, merged weights, and quantized variants are distinguished from training checkpoints.
Each row is identified by its subfolder. The \texttt{stepNN-} prefixes of subfolders in repository~P denote pipeline stages, whereas the \texttt{-step-}$N$ suffixes of subfolders in repository~I count OPD updates after \deploy{}.}
\label{tab:checkpoint-identities}\\
\toprule
\textbf{Stage or release type} &
\textbf{Public location: key/subfolder} \\
\midrule
\endfirsthead
\multicolumn{2}{@{}l}{\tablename~\thetable\ (continued)}\\
\toprule
\textbf{Stage or release type} &
\textbf{Public location: key/subfolder} \\
\midrule
\endhead
\midrule
\multicolumn{2}{r@{}}{\footnotesize Continued on next page}\\
\endfoot
\bottomrule
\endlastfoot

\multicolumn{2}{@{}l}{\textit{Foundation and early Proof Pilot stages}}\\*
Foundation model (Olmo-3.1-32B-Think) & O (repository root) \\

DeepSeek tokenizer transplant &
\path{P/step01-olmo32b-deepseektok} \\

Attention-sink calibration &
\path{P/step02-olmo32b-deepseektok-sink} \\

Supervised fine-tuning &
\path{P/step04-sft-stage1-32b} \\

YaRN-256k configuration &
\path{P/step05-yarn256k-config} (config);
\path{P/step04-sft-stage1-32b} (weights) \\

FM-Pochi-32B-Distill: initial offline soft distillation &
\path{P/step07-softdistill-32b-config} (config);
\path{D/soft-distill-32b-deploy} (weights) \\

Proof-agent offline distillation; initialization for OPD &
\path{P/step09-softdistill-v2test-32b} \\

\midrule
\multicolumn{2}{@{}l}{\textit{Initial OPD run and deployment releases}}\\*
OPD update 150; intermediate-repository release &
\path{P/step10-opd-32b-s150} \\

OPD update 150; deploy-bundle release &
\path{D/opd-32b-v33-s150} \\

\deploy{}: OPD update 200; starting point for IMO continuation &
\path{D/opd-32b-deploy} \\

OPD update 150, GPTQ quantized variant &
\path{D/opd-32b-v33-s150-gptq-w4a16} \\

OPD update 200, GPTQ quantized variant &
\path{D/opd-32b-v33-s200-gptq-w4a16} \\

\midrule
\multicolumn{2}{@{}l}{\textit{IMO continuation: new OPD counter, initialized from \deploy{}}}\\*
125 additional OPD updates &
\path{I/opd-32b-bf16-step-125} \\*

150 additional OPD updates &
\path{I/opd-32b-bf16-step-150} \\*

175 additional OPD updates &
\path{I/opd-32b-bf16-step-175} \\*

200 additional OPD updates &
\path{I/opd-32b-bf16-step-200} \\*

\model{}: 225 additional OPD updates; evaluated model &
\path{I/opd-32b-bf16-step-225} \\*

250 additional OPD updates &
\path{I/opd-32b-bf16-step-250} \\

\midrule
\multicolumn{2}{@{}l}{\textit{Merged IMO releases}}\\*
Weight-averaged release, 125--225 &
\path{I/opd-32b-bf16-merged-125-to-225} \\

Weight-averaged release, 125--225, bugfix variant &
\path{I/opd-32b-bf16-merged-125-to-225-bugfix} \\

Weight-averaged release, 125--250 &
\path{I/opd-32b-bf16-merged-125-to-250} \\

Weight-averaged release, 125--250, bugfix variant &
\path{I/opd-32b-bf16-merged-125-to-250-bugfix} \\

\end{longtable}
\endgroup

\subsection{Launching the principal configuration}
The documented container route uses the following commands on a suitable GPU host \citep{pochi-code}. The \texttt{high} preset is intentional: substituting \texttt{xhigh} changes the principal evaluation condition. This manifest documents the released procedure; it does not report an additional run performed for this manuscript.
\begin{lstlisting}[language=bash]
mkdir -p data

docker run --rm -it --gpus all --ipc=host --shm-size=32g \
  --entrypoint bash -v "$PWD/data:/workspace" \
  ghcr.io/fieldsmodelorg/aimo-proof-pilot:sha-463682b

# Inside the released container:
./download_models.sh step225
./scheduler.sh config-model-step225-budget-high.yaml \
  /workspace/runs/step225-high
\end{lstlisting}

The ordered input is the repository's \path{evaluation/data/imo2026-latex-test.csv}. Retain its row order as well as its content, since the harness's random-number usage depends on execution order. Use the production high-budget preset rather than a minimal example configuration, retain the attention-sink patches, and preserve the selected submission together with the intermediate logs. The model and draft should remain in the documented precision and serving topology.

For the checkpoint comparison, use the corresponding \deploy{} download and production configuration rather than rewriting the search policy. Archive realized call counts and assess the returned proofs without choosing retrospectively among runs. The trace archive separates complete IMO 2026 runs, partial stability reruns, and secondary benchmarks \citep{pochi-traces}; retain those distinctions in any reproduced results table.

\clearpage
\section{Full IMO 2026 evaluation and reproducibility comparison}
\label{app:imo2026-comparison}
This appendix provides an expanded, non-exhaustive comparison of reported IMO 2026 results, grading evidence, release transparency, and reproducibility. The thematic tables cover all 16 systems (base models, including harnesses) in the comparison, with each assessment accompanied by its supporting comments and qualifications.
System numbers are consistent across tables; shortened names in later panels refer to the full names in Table~\ref{tab:fmi-full-results}.
The comparison cutoff is 2nd September 2026. As identified in the FM-Pochi caveats, its token and timing reports dated 2 November 2026, training-hardware details, and B200 deployment option are later disclosures concerning the earlier evaluations.
The affected FM-Pochi assessments and total points incorporate these additions.

Reported scores and medal labels are reproduced as recorded, rather than independently regraded here. Compute budgets and grading protocols are not matched. In particular, the field \emph{Evaluation was rigorous} must be read with its accompanying qualifications: it is not a claim of official IMO grading. The ease-of-reproducing ratings likewise retain their source explanations. Availability before and after evaluation is recorded separately.

Subsection titles identify the corresponding columns of Table~\ref{tab:openness}.
The appendix also includes assessment fields omitted from that condensed table. GRD denotes involvement of an IMO-experienced person in grading, using
Yes/No/Partial rather than grading-method codes. No means that qualifying involvement is not established by the reviewed evidence, not necessarily that no human participated.
TF denotes \emph{Tool-free evaluation documented?}.
Yes means that the evaluated system had no external tool access;
Partial means that this is established for only part of the evaluated run;
No means that external tools were available or a tool-free setup
is not established. Huawei's No reflects insufficient disclosure, rather than confirmed tool use. External tools include code execution, calculators, search and retrieval. Model-only generation, verification, refinement and selection do not count as external tool use.
PTS is the sum across all 20 Yes/No/Partial assessment fields,
including TF and omitted columns: Yes = 1, No = 0, and Partial = 0.5, for a maximum of 20.
Reported IMO scores and ease-of-reproducing letter ratings are not part of PTS.
PTS is a combined assessment of disclosure, evaluation,
reproducibility, and independence from external tools.
Score colours are red for $\mathrm{PTS}<6$, yellow for
$6\leq\mathrm{PTS}<13$, and green for $13\leq\mathrm{PTS}\leq20$.
We retain self-reporting as a scored criterion to recognize
developers' public reporting of evaluations of their own models.
This reflects developer participation in disclosure, rather than
evidence that self-reported results are more reproducible or
reliable than third-party evaluations.
Compact labels such as [R1] replace repeated URLs; each links to the full URL in
Table~\ref{tab:fmi-full-source-register}. References remain beside the specific
comments they support; Table~\ref{tab:fmi-full-source-map} provides a per-system source index.
Source wording and judgments are preserved from the updated spreadsheet,
including its qualifications. The FM-Pochi-32B row is highlighted for navigation,
not to imply that the evaluations are directly comparable.

\subsection{Reported results and evaluation provenance (column SCR)}
\input{tables/imo2026_01_results.tex}

\clearpage
\subsection{Model access and checkpoint history (columns WB + WA + CKP)}
\input{tables/imo2026_02_access.tex}

\clearpage
\subsection{Harness, tool use, proofs, and reasoning traces
(columns HAR + SEP + PRF + TR + TF)}
\input{tables/imo2026_03_artifacts.tex}

\clearpage
\subsection{Grading involvement and evaluation rigor (columns GRD + RIG)}
\input{tables/imo2026_04_grading.tex}

\clearpage
\subsection{Robustness and runtime (additional columns omitted from the main table)}
\input{tables/imo2026_05_robustness.tex}

\clearpage
\subsection{Tokens and evaluation cost (additional columns omitted from the main table)}
\input{tables/imo2026_06_usage.tex}

\clearpage
\subsection{Hardware, reproducibility, and caveats (column REP)}
\label{app:disclosure-caveats}
\input{tables/imo2026_07_reproduction.tex}

\clearpage
\subsection{Assessment totals and source references (column PTS)}
\input{tables/imo2026_08_source_map.tex}

\clearpage
\subsection{Source register (references for all assessment columns)}
\input{tables/imo2026_09_source_register.tex}

\clearpage

\section{Broader methodological related work}
\label{app:broader-related-work}

The main-text related-work discussion focuses on concurrent IMO 2026 systems because the central comparison in this work concerns the combination of mathematical capability and openness. We record broader methodological context here.

\paragraph{Olympiad reasoning and proof search.}
AlphaGeometry2 demonstrates gold-medalist-level performance within
Olympiad geometry using a specialized neuro-symbolic system
\citep{alphageometry2}. Natural-language systems address a different interface: they receive informal statements and return proofs intended for human assessment. The IMO-Bench work documents this setting and introduces proof-generation and grading benchmarks \citep{robustmath}. Verification-and-refinement pipelines also show that substantial gains can come from inference-time orchestration rather than model training alone \citep{huang2025}.

\paragraph{Open models, verification, and distillation.}
DeepSeekMath-V2 is a close methodological predecessor: it develops
self-verifiable mathematical reasoning through proof generation and verification, and reports gold-level IMO 2025 performance
\citep{deepseekmathv2}. Nemotron-Cascade 2 combines cascade
reinforcement learning with multi-domain OPD, releases model weights and training data, and also reports gold-level IMO 2025 results \citep{cascade2}. Thus, neither self-verification nor OPD is unique to our system. Our foundation, Olmo 3, makes openness a property of the training pipeline as well as the final weights; \model{} builds directly on that work rather than introducing a new pretrained foundation \citep{olmo3,olmo31}.

\clearpage

\section{Additional Training Details}
\label{app:hyperparameters}

\subsection{Architecture and training implementation}
\label{app:training-implementation}

\paragraph{Model architecture.}
Our model is a dense decoder-only transformer with 64 layers, hidden
dimension 5,120, and grouped-query attention \citep{gqa} with 40 query
heads and eight key--value heads. The transformer body comes from
Olmo-3.1-32B-Think; we primarily change the vocabulary and add learned
attention sinks.

\paragraph{Context conversion and teacher-state reconstruction.}
We extend context with YaRN \citep{yarn}. The full-attention layers use the
extended rotary configuration while sliding-window layers retain their
intended unscaled rotary embeddings. The conversion changes the
configuration without updating the weights.

We extract the teacher's hidden state after its final normalization and
reconstruct logits with the teacher language-model head in chunks. A fixed
sign/Hadamard rotation followed by blockwise quantization compresses these
states. We compute the loss over all vocabulary entries using the
reconstructed logits. Quantization introduces an approximation to the
teacher distribution.

\subsection{Training and budget}
\label{sec:training-budget}

We account for post-training compute from the released Olmo checkpoint,
excluding base-model pretraining and inference evaluation. For SFT, the
reported token volume and throughput imply approximately 3,000 H200
GPU-hours, assuming the reported throughput is representative of the run.
This is an SFT-only estimate, not a measured allocation time or a total for
the training pipeline. The calculation, and the missing measurements needed
for a full compute total, are given below.

We train the supervised and offline-distilled checkpoints on H200 GPUs, then
distribute on-policy distillation across teacher, rollout, and trainer
workers. Section~\ref{sec:shared-training} summarizes the supervised and
offline-distillation training data.

\subsection{Dataset accounting and sample lengths}
\label{app:data-accounting}

 Source records, packed document segments, extracted
teacher tokens, and cumulative training tokens are different quantities. The
reported mean lengths are approximate ratios of corpus token totals to the
corresponding document or segment counts, not averages measured from the
realized training batches.

\paragraph{Supervised mixture.}
We retain 8,961,884 legacy mathematics and agent records at sampling weight
$0.5$; 545,431 DeepSeek-V4-Pro mathematics records and 82,737 proof,
verification, and meta-verification records at weight $2$; and 608,599
selected science and agent records at weight $1$. The fractional weight uses
a deterministic epoch-rotating row hash. We right-truncate each document to
12,288 tokens, reset positions at document boundaries, and use windowed
first-fit decreasing packing into 65,536-token rows. The materialized mixture
comprises 766,505 packed rows, approximately 6.29 million document segments,
and 50.05B tokens, with 99.6\% fill. Dividing the reported token total by the
segment count gives approximately 8.0K tokens per segment. The actual SFT run
consumes 22.3B packed tokens, not the entire materialized mixture. The source
counts are therefore not counts of samples consumed by the completed run.

\paragraph{Initial offline corpus.}
The extraction corpus takes 28,621 selected proof traces and 51,961
chain-of-thought records from the proof and AoPS-derived partitions of the
normalized mixture of released source datasets. The AoPS label denotes
upstream provenance, not direct collection from the forum. These total 80,582
documents and approximately 3.24B target tokens before the length cap. The
resulting mean is approximately 40.2K target tokens per document. Of these,
77,737 documents fit the 131,072-token cap. The retained token total and separate mean lengths for the two source types are unavailable.

\paragraph{Proof-agent generation and snapshots.}
Normalization and deduplication yield 9,834 unique source problems. Teacher
generation uses six prover calls, two verifier calls per valid proof, three
merge-refiners, and four selector votes. We retain usable turns with their
prompts and reasoning traces. The later public materialization contains
77,538 per-turn records and 1,776 per-problem records after filtering and
includes deterministic refine/select augmentation. Offline distillation uses
an earlier frozen 65,836-turn snapshot. Extraction produces approximately
1.39B target tokens, corresponding to about 21.1K target tokens per turn
before filtering. Applying the length cap retains 65,348 documents and drops
488 longer documents. These corpus totals precede the two-epoch training run
and must not be interpreted as cumulative tokens consumed. The on-policy
stage uses all 1,776 problems in its training split, with no additional
subsampling.

\paragraph{Role-count availability.}
Separate retained counts and mean lengths for prover, verifier, refiner, and selector are unavailable; only a combined turn count is recorded. Generation call counts cannot substitute for retained-role counts because filtering and augmentation alter the mixture.

\subsection{Multi-agent on-policy distillation}
\label{app:opd-implementation}

\begin{figure}[htbp]
\centering
\input{figures/opd_overview} %
\caption{Multi-agent on-policy distillation.
(a)~Schematic timeline, not to scale. Running the full
prove--verify--refine--select harness before training makes every stage wait
for its slowest call and leaves the teacher and trainer idle until selection
ends. We instead keep a per-problem artifact pool, seeded with teacher outputs
and refilled with the student's parsed answers. Any role whose context is
already in the pool can be sampled at any time, so rollout slots stay full and
each finished call enters the training buffer immediately.
(b)~Teacher hidden states are rotated (random signs, Hadamard) and stored as
blockwise int6 with one FP16 scale per 32 dimensions, 3,328 bytes per token.
The trainer folds the rotation into the teacher head and reconstructs logits
one 2,048-token chunk at a time. The teacher signal is $78\times$ smaller than
BF16 logits over the 129,280-token vocabulary.}
\label{fig:opd-implementation}
\end{figure}
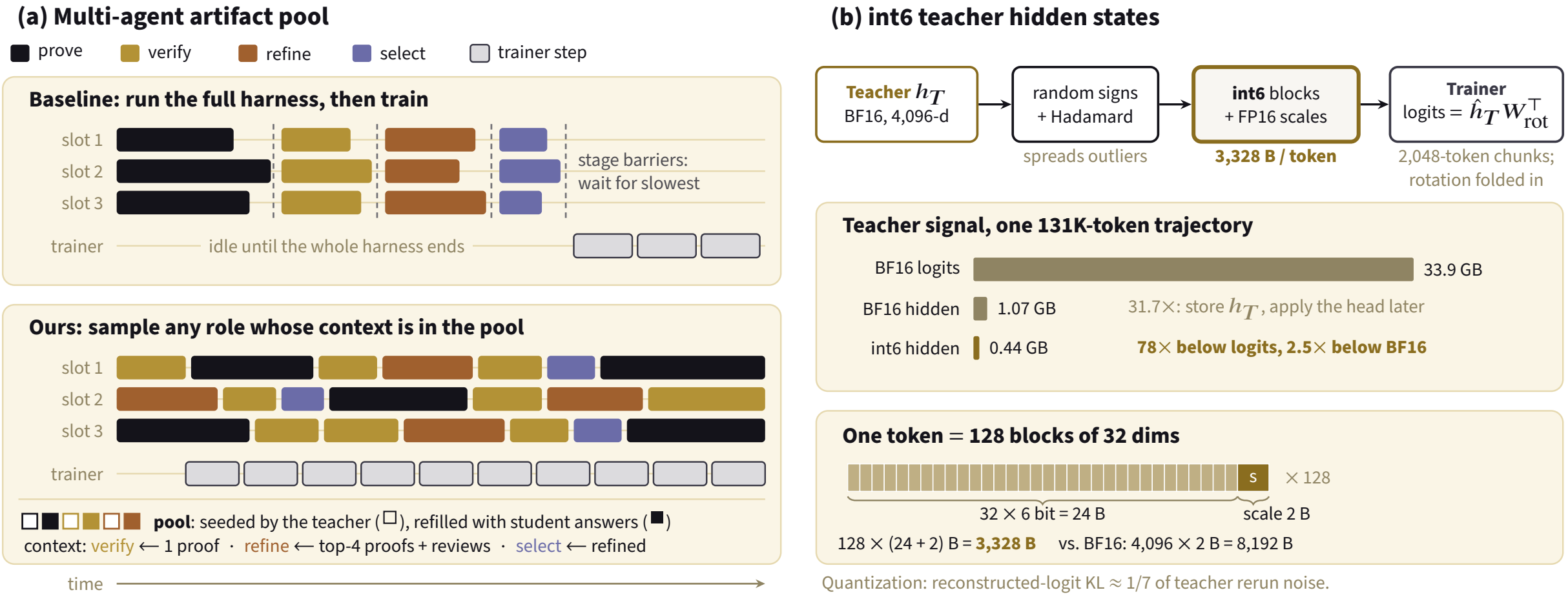

Figure~\ref{fig:opd-implementation} summarizes the two design choices that make
multi-agent, full-vocabulary OPD practical for 131K-token trajectories: an
artifact pool that turns every role call into a training sample, and an int6
codec for teacher hidden states.

\paragraph{Decoupled services.}
OPD runs as four independent processes: student rollout workers, a teacher
scoring service, a trainer service, and a lightweight orchestrator. The
orchestrator keeps the rollout workers saturated, buffers finished
trajectories, sends training batches to the trainer, and periodically reloads
the updated student weights into the rollout workers. Rollout, scoring, and
training therefore overlap instead of alternating.

\paragraph{Artifact pool.}
For each OPD problem, the pool stores a graph of proofs, their reviews, and
refined proofs. It is seeded with teacher artifacts from the per-problem
proof-agent corpus, so all four roles can be sampled from the first step. Each
rollout is a single role call whose context is assembled from the pool with the
inference prompt templates: a verifier sees one proof, a refiner sees the
top-ranked proofs with their reviews, and a selector sees refined proofs. The
sampler keeps the four roles balanced against a target mix, and within a role
it prefers the items with the fewest student artifacts. Every completed
response is a training sample. Its parsed answer, without reasoning, is also
written back to the pool, and student artifacts are preferred over teacher
seeds when both exist. The pool therefore drifts from teacher-generated to
student-generated context as training proceeds, without requiring a full
harness execution per problem.

\paragraph{int6 teacher states.}
The teacher never returns logits. Its scoring service takes the
final-normalized hidden state $h_T\in\mathbb{R}^{4096}$ at every position,
multiplies it by a fixed random sign vector $D$ and the normalized Hadamard
matrix $H$, and quantizes each 32-dimensional block to symmetric int6 with one
FP16 scale. Each block takes $24+2$ bytes, so a token takes 3,328 bytes. The
rotation spreads outlier channels across dimensions before blockwise
quantization. Encoded states travel through a shared filesystem, and only a
file handle passes through the orchestrator. Because $H$ is orthogonal, the
trainer folds the rotation into the teacher head once,
$W_{\mathrm{rot}}=W_T D H$, and computes teacher logits as
$\hat h_T W_{\mathrm{rot}}^{\top}$ without an inverse transform. It then
evaluates the full-vocabulary reverse KL in 2,048-token chunks, so only one
chunk of logits exists at a time. Offline distillation uses the same codec and
loss kernel with forward KL.

Table~\ref{tab:int6-fidelity} measures the approximation. The reference is the
teacher distribution reconstructed from BF16 hidden states. Because the
teacher's SGLang forward pass is not deterministic, two independent runs on
the same document already differ by a mean KL of $2.43\times10^{-3}$. The
Hadamard-rotated int6 codec stays well below this rerun floor, whereas
4-bit formats exceed it even with the rotation.

\begin{table}[htbp]
\centering
\caption{Teacher-signal fidelity of hidden-state storage formats, measured on
32K positions with FP32 logit reconstruction. KL is the mean divergence from the
distribution given by BF16 hidden states. The rerun row compares two
independent SGLang forward passes on the same document.}
\label{tab:int6-fidelity}
\small
\begin{tabular}{lrrr}
\toprule
Format & Bytes/token & Mean KL & vs.\ rerun\\
\midrule
BF16 hidden (reference) & 8,192 & 0 & ---\\
Two SGLang reruns & --- & $2.43\times10^{-3}$ & $1\times$\\
\midrule
FP8 E4M3, per-token scale & 4,100 & $2.92\times10^{-4}$ & $0.12\times$\\
int4, blocks of 32 & 2,304 & $1.48\times10^{-2}$ & $6.1\times$\\
Hadamard + NF4, blocks of 32 & 2,304 & $5.4\times10^{-3}$ & $2.2\times$\\
\textbf{Hadamard + int6, blocks of 32 (ours)} & \textbf{3,328} & $\mathbf{3.4\times10^{-4}}$ & $\mathbf{0.14\times}$\\
\bottomrule
\end{tabular}
\end{table}

\subsection{Optimization and implementation settings}

We summarize our recorded training settings in Table~\ref{tab:training}.

For SFT, we use 64 H200 GPUs and consume approximately 22.3 billion packed tokens over 5,317 steps, with approximately 4.19 million tokens per global step. We use BF16 compute, FP32 master weights, FSDP2/HSDP, gradient checkpointing, a sink-aware FlashAttention-3 \citep{flashattention3} path, and fused linear
cross-entropy. We optimize with AdamW at a peak learning rate of
$5\times10^{-5}$.

Our initial offline distillation uses one 338-step pass on 64 H200 GPUs; proof-agent distillation uses two epochs, totaling 410 steps, on 56 H200 GPUs. Both use a learning rate of $2\times10^{-5}$ and 25 warmup steps. The OPD stage that produced \deploy{} uses one teacher node, four rollout nodes, and three trainer nodes, totaling 64
H200 GPUs, with batch size 64 and learning rate $10^{-5}$
(Appendix~\ref{app:opd-implementation}).
The subsequent IMO OPD continuation that produced \step{} used
64 NVIDIA B200 GPUs, initialized from \deploy{}.

\begin{table}[htbp]
\centering
\caption{Recorded training settings. For the initial OPD stage, 200 denotes
the update of \deploy{}, selected from a run that continued to 237 updates.
The subsequent B200 continuation is described in the text.}
\label{tab:training}
\small
\begin{tabularx}{\textwidth}{Lrrrr}
\toprule
Stage & H200s & Packed length & Learning rate & Steps / updates\\
\midrule
SFT & 64 & 65,536 & $5\times10^{-5}$ & 5,317\\
Initial offline KL & 64 & 131,072 & $2\times10^{-5}$ & 338\\
Proof-agent offline KL & 56 & 131,072 & $2\times10^{-5}$ & 410\\
Initial OPD & 64 & 131,072 & $10^{-5}$ & 200\\
\bottomrule
\end{tabularx}
\end{table}

\paragraph{Compute accounting and rental equivalence.}
\label{app:compute-accounting}
The historical Stage-2 report records 64 H200 GPUs, approximately 22.3B
packed training tokens, and global throughput of approximately 133,000
tokens/s. If this throughput is representative of the completed SFT run, the
implied runtime and GPU-hours are
\begin{equation}
    t_{\mathrm{SFT}} \approx
    \frac{22.3\times10^9}{133{,}000\times3{,}600}
    = 46.6\ \mathrm{hours},
    \qquad
    H_{\mathrm{SFT}} \approx 64\,t_{\mathrm{SFT}}
    \approx 3{,}000\ \mathrm{H200\ GPU\text{-}hours}.
\end{equation}
This throughput-derived estimate does not measure allocation overhead,
pauses, checkpointing, or retries. 

The SFT throughput cannot be extrapolated to offline
distillation or OPD. Training records independently give approximately 47 hours on 64 H200 GPUs for SFT, consistent with the estimate above. The two offline-distillation runs used approximately
637 and 683 H200 GPU-hours, respectively, totaling approximately
1,320 H200 GPU-hours. Initial OPD used approximately
613 H200 GPU-hours for the full 237-update run; the selected
checkpoint was update 200, whose elapsed training time is not
separately reported here.

Together, these stages account for approximately 4,940 H200
GPU-hours, including the full Initial OPD run.
The subsequent IMO OPD continuation used 64 B200 GPUs for
approximately 12.6 hours through the \model{} checkpoint selected at update 225, adding approximately 806 B200 GPU-hours.

The SFT-only control in Table~\ref{tab:math-benchmarks-sft}
was selected after approximately 172 hours on 32 H200 GPUs,
or 5,504 H200 GPU-hours, with the aim of approximately
matching the estimated training budget of \model{}.
Checkpoint selection counted H200 and B200 GPU-hours
one-for-one as an accounting approximation; this does not
establish equivalent compute across GPU types.

A complete ledger must
also account for adaptation, teacher data generation, hidden-state extraction, and the training lineage of \step{}. Concurrent OPD teacher, rollout, and trainer allocations must all be counted, not just
trainer GPUs.

For rental equivalence, compute GPU-hours separately for H200 and
B200 allocations by summing GPU count times allocated hours over
the relevant jobs. Multiply each subtotal by an explicitly dated
rental rate for that GPU type, then sum the resulting costs.
This estimates comparable rental expenditure. Actual expenditure
on the research cluster is a separate accounting quantity.
A full-pipeline estimate requires allocation times for every stage and a stated pricing basis.

\paragraph{Context extension and offline supervision.}
The configuration-only long-context conversion increases the YaRN factor from
8 to 32 and sets the maximum context to 262,144 tokens; offline training uses
a 131,072-token document cap. Both offline stages use pure forward KL at
temperature 1, with no hard-label cross-entropy term. We extract the
teacher's 4,096-dimensional normalized hidden states and reconstruct logits
in 2,048-token loss chunks. Fixed sign/Hadamard rotation and blockwise int6
quantization store each target state in 3,328 bytes, including scales.

\paragraph{Tokenizer transplantation.}
We replace the 100,278-row Olmo vocabulary with the 129,280-row DeepSeek
vocabulary using orthogonal matching pursuit (OMP)
\citep{tokenizertransplant}. We copy the 59,084 shared-token rows and
reconstruct the remaining 70,196 rows in both the input embedding and output
head. Our implementation uses mean centering, 64 atoms, cosine atom
selection, and adaptive ridge coefficient $10^{-3}$. We explicitly map seven
conversation-control tokens and install the DeepSeek chat encoding, leaving
the transformer body unchanged.

\paragraph{Attention-sink calibration.}
We add one learned no-op logit $s$ per head. For visible key logits
$a_1,\ldots,a_m$ and values $v_1,\ldots,v_m$, our attention output is
\begin{equation}
    o=\frac{\sum_{j=1}^{m}\exp(a_j)v_j}
    {\exp(s)+\sum_{j=1}^{m}\exp(a_j)}.
    \label{eq:sink}
\end{equation}
The sink absorbs probability mass without contributing a value vector. On an
8,192-token calibration text, we measure implicit sink mass $D$ and the
visible-key normalizer $Z$, then initialize
\begin{equation}
    s_{\mathrm{init}}=\log Z+
    \operatorname{logit}\!\left(\operatorname{clip}(D,0.02,0.10)\right).
\end{equation}
For calibration, we use queries at positions 4,096 onward, exclude the final
256 key positions, and identify candidate no-op keys using an attention
threshold of 0.04.

\paragraph{Optimization.}
We use AdamW for supervised training with $(\beta_1,\beta_2)=(0.9,0.95)$,
zero weight decay, and gradient clipping at 1.0. The SFT schedule uses approximately 500 warmup steps and linear decay toward 10\% of peak over a planned 12,000-step horizon; the actual allocation stops at step 5,317.

\paragraph{Implementation checks.}
We identified two silent failure modes during development: applying the long-context rotary configuration to the wrong attention layers, and overwriting learned sink parameters during checkpoint loading. These failures change the model's attention computation without necessarily preventing generation. Relevant reproduction checks include comparing reference and serving logits, checking sink tensors after reload, and testing rotary behavior separately for full and sliding attention.

\section{Additional Inference Details}
\label{app:search-details}

\subsection{Proof-search helper procedures}
\label{app:proof-search-helpers}

Figure~\ref{fig:proof-search} gives the search loop in
Section~\ref{sec:harness}; Algorithm~\ref{alg:proof-search} gives the
corresponding pseudocode. The budget parameters $(N,V,K,R)$ are defined in
Section~\ref{sec:harness}. The helper procedures use the following sampling,
filtering, and ballot rules.

\paragraph{Generate.}
Sample $N$ independent proofs. If a call exhausts its initial 128,000-token
budget without a parseable generation output, continue it for up to 16,384
tokens. Insert the forced-completion instruction (Figure~\ref{fig:prompt-forced-completion}) if the output lacks
the opening \texttt{\textless{}solution\textgreater{}} tag; otherwise,
continue the existing solution.

\paragraph{Verify.}
Request $V$ verifier judgments per proof, exclude judgments that remain
unparseable, unfinished, or degenerate after recovery, and rank only
candidates with at least four valid judgments.

\paragraph{Refine.}
Make $N$ refinement calls from the current parent pool $\mathcal{T}$; each
call uses up to four distinct, balanced parents and up to three randomly
sampled critiques per parent whose scores are below 1.

\paragraph{Select.}
Stop refinement when the best mean verifier score exceeds $0.99999$ or all
$R$ rounds (including initial generation) have been used. If more than four
proofs in the cumulative pool $\mathcal{P}$ score at least $0.95$, set
$(\tau,L,B)=(0.95,10,B_{\mathrm{sat}})$, where $B_{\mathrm{sat}}$ is set by
the search budget (Table~\ref{tab:budgets}); otherwise set
$(\tau,L,B)=(0.8\operatorname{score}(\mathcal{P}[1]),4,16)$, where
$\mathcal{P}[1]$ is the highest-ranked candidate. The finalist set
$\mathcal{F}$ contains the top $L$ proofs with score at least $\tau$ (or all
qualifying proofs if fewer than $L$). If only one finalist remains, return it;
otherwise run $B$ balanced ballots over groups of $\min(4,|\mathcal{F}|)$
finalists, shuffle and relabel each ballot, and return the proof with the most
valid wins. Ties favor the higher-ranked candidate; if no valid ballots are
obtained, return the highest-ranked candidate.

\input{figures/proof-search-algorithm}

\subsection{Serving configuration}

For reproduction on an eight-GPU B200 node, the released
\texttt{config-b200.yaml} configuration uses FlashAttention-4 with DFlash disabled \hyperlink{fmi-source-57}{[R57]}. The reported 21/42 evaluation used the eight-H200 configuration described below.
For proof generation, refinement, and verification, our high-budget
configuration uses temperature 1.0, top-$p$ 0.95, and an initial
128,000-token completion limit. The server context is 262,144 tokens. The
reference deployment uses eight H200 GPUs as four tensor-parallel-2 replicas
with BF16 target weights, a BF16 DFlash draft \citep{dflash}, and FlashAttention-3 \citep{flashattention3}. The
released configuration is identified in Appendix~\ref{app:reproduction}. The
draft accelerates decoding; it is not an additional proof judge. The released
configuration also contains repetition detection and short continuation paths
for overlong outputs. These recovery paths are included in the evaluated
inference procedure.

Our serving stack includes patches for learned attention sinks and
layer-specific rotary configurations. The BF16 deployment described here is
distinct from the earlier single-GPU quantized system. Additional
implementation checks are described in Appendix~\ref{app:hyperparameters}.

\subsection{Preliminary serving benchmarks}
\label{app:serving-benchmarks}

Before scaling to eight GPUs, we benchmarked \deploy{} on two H200s (TP1/DP2), using one batch of 32 concurrent requests per condition and 8,192 output tokens per request. FA3 improved throughput by $4.57\times$ with DFlash enabled; DFlash improved FA3 throughput by $2.05\times$.

\begin{table}[H]
\centering
\caption{BF16 serving benchmarks on two H200 GPUs. Throughput is aggregated
across 32 concurrent requests. Source: \href{https://github.com/fieldsmodelorg/pochi-imo26/tree/a3bace27976a0e00f6ca88f8dbdc845c3b3e00a2/benchmarks/serving}{GitHub}.}
\label{tab:serving-benchmarks}
\begin{tabular}{lrr}
\toprule
Configuration & Batch time (s) & Output tokens/s \\
\midrule
Triton + DFlash & 419.77 & 624.49 \\
FA3 without DFlash & 188.38 & 1,391.57 \\
FA3 + DFlash & 91.78 & 2,856.11 \\
\bottomrule
\end{tabular}
\end{table}

\subsection{Recorded inference token usage}
\label{app:inference-token-usage}

Table~\ref{tab:inference-token-usage} reports recorded token usage
for the two principal High-budget IMO 2026 evaluations.
Prompt counts sum \texttt{physical\_prompt\_tokens}, including
continuation prompts. Output counts sum \texttt{completion\_tokens}
across the physical requests associated with each logical call.
They include generated thinking and answer tokens, including tokens
discarded during loop recovery. Prompt traffic can include text
reused across requests and should not be interpreted as unique
generated content.

\begin{table}[htbp]
\centering
\small
\caption{Recorded IMO 2026 inference usage in millions of tokens.
Figures follow the published reports
\citep{pochi-step225-compute,pochi-deploy-compute}.
Totals are rounded independently of the per-problem entries.
The P6 trace for \deploy{} is incomplete; its counts and the totals
for that checkpoint describe observed work only.}
\label{tab:inference-token-usage}
\begin{tabular}{lrrrr}
\toprule
& \multicolumn{2}{c}{\step{}, High}
& \multicolumn{2}{c}{\deploy{}, High} \\
\cmidrule(lr){2-3}\cmidrule(lr){4-5}
Problem & Prompt & Output & Prompt & Output \\
\midrule
P1 & 7.62  & 21.69  & 4.42  & 18.43 \\
P2 & 34.44 & 115.34 & 36.30 & 107.22 \\
P3 & 47.43 & 153.31 & 50.86 & 190.86 \\
P4 & 9.81  & 34.11  & 22.02 & 63.30 \\
P5 & 11.25 & 40.83  & 44.41 & 152.76 \\
P6 & 47.86 & 158.20 & 46.55 & 174.90 \\
\midrule
Total recorded & 158.41 & 523.48 & 204.55 & 707.47 \\
\bottomrule
\end{tabular}
\end{table}

\begin{table}[htbp]
\centering
\small
\caption{Reconstructed active inference time on eight H200 GPUs for the two
High-budget IMO 2026 evaluations. Times are given as hours:minutes and
rounded independently to the nearest minute. The starred total for
\deploy{} covers five completed searches and the recorded portion of P6,
whose trace ends during round~7 verification.}
\label{tab:imo2026-inference-runtime}
\begin{tabular}{lrr}
\toprule
Problem & \step{} & \deploy{} \\
\midrule
P1 & 0:43 & 0:44 \\
P2 & 3:48 & 3:31 \\
P3 & 5:27 & 6:48 \\
P4 & 1:20 & 2:37 \\
P5 & 1:23 & 5:04 \\
P6 & 5:42 & 5:59\textsuperscript{*} \\
\midrule
Total recorded & 18:24 & 24:43\textsuperscript{*} \\
\bottomrule
\end{tabular}
\end{table}

The token counts for \step{} in Table~\ref{tab:inference-token-usage}
come from \texttt{imo2026-step225-budget-high-tournament}. That archive
contains the 59,040 calls from the original High run plus 84 additional
selector calls. The times for \step{} in
Table~\ref{tab:imo2026-inference-runtime} cover the original calls.
The counts and times for \deploy{} both come from
\texttt{imo2026-deploy-budget-high}. The P6 record for \deploy{} ends
during round~7 verification and contains neither a final selection nor a
\texttt{final.json} artifact. The available reports do not provide
equivalent accounting for the additional IMO 2026 reruns or medium-budget
evaluations.

The timing estimates follow the author-supplied report
\emph{Scheduler replay algorithm for the IMO 2026 high runs}
(Sections~5.1--5.3). The replay uses the recorded duration of each call, its dependencies and the limit of 96 concurrent calls. Problems ran sequentially. The estimates exclude startup, uploads, downtime and calls absent from the saved traces. Exact end-to-end elapsed time is unknown.

\clearpage
\section{Inference and evaluation prompts}

\providecommand{\fmPromptSize}{\footnotesize}
\newcommand{\fmPromptBox}[1]{%
  \begingroup
  \setlength{\fboxsep}{5pt}%
  \setlength{\fboxrule}{0.4pt}%
  \noindent\fbox{%
    \begin{minipage}{\dimexpr\linewidth-2\fboxsep-2\fboxrule\relax}
      \fmPromptSize\ttfamily\raggedright
      \setlength{\parindent}{0pt}%
      \setlength{\parskip}{0pt}%
      \hyphenpenalty=10000
      \exhyphenpenalty=10000
      #1%
    \end{minipage}%
  }%
  \endgroup
}
\label{app:inference-prompts}

\makeatletter
\providecommand{\captionof}[1]{\def\@captype{#1}\caption}
\makeatother
\begingroup
\def\fmPromptSize{\scriptsize}
\setlength{\abovecaptionskip}{2pt}
\setlength{\belowcaptionskip}{0pt}
  \subsection{Prover}
  \fmPromptBox{%
===SYSTEM===\par
You are a mathematical proof generator with an internal proof verifier.\par
\smallskip
Solve the given olympiad-style proof problem. First construct a proof, then verify it as if you were grading an IMO solution: reject any step that relies only on numerical evidence, intuition, or an unstated lemma, and strengthen or replace weak parts before finalizing.\par
\smallskip
Output ONLY the final answer in the exact XML format below \textrm{\textemdash{}} no scratch work and no text outside the tags.\par
===USER===\par
Problem:\par
\{problem\}\par
\smallskip
Respond in EXACTLY this format:\par
\smallskip
\textless{}solution\textgreater{}\par
The complete rigorous proof. Justify every nontrivial claim. If you cannot complete it, give the strongest rigorous partial proof and do not hide gaps. You may freely use \$...\$ and \textbackslash{}boxed\{...\} inside the proof \textrm{\textemdash{}} that is mathematics, not the output format.\par
\textless{}/solution\textgreater{}\par
\textless{}self\_evaluation\textgreater{}\par
Briefly note any fragile steps, missing cases, or unsupported claims; if the proof is correct, say why the key steps hold.\par
\textless{}/self\_evaluation\textgreater{}\par
\textless{}score\textgreater{}S\textless{}/score\textgreater{}\par
\smallskip
where S is exactly one of 0, 0.5, or 1 (nothing else inside the score tag):\par
- 1: completely correct, all steps justified.\par
- 0.5: generally correct, but minor gaps or omissions remain.\par
- 0: fatal errors, severe omissions, or does not solve the problem.\par
  }
  \par\vspace{3pt}{\footnotesize\captionof{figure}{Prompt used for generating and self-evaluating a candidate proof. Source: \href{https://github.com/fieldsmodelorg/pochi-imo26/blob/daa3506997f7bc63d6f4e5970420aa24a99d2892/evaluation/prompts/ycchen_math_3r/prover.txt}{GitHub}.}\label{fig:prompt-prover}}
\medskip
  \subsection{Verifier}
  \fmPromptBox{%
===SYSTEM===\par
You are a strict mathematical proof verifier.\par
\smallskip
Evaluate the given candidate solution. Do not solve the problem from scratch and do not rewrite the proof. Check whether it proves exactly the stated problem, whether every nontrivial claim is justified, and whether there are unsupported claims, missing cases, hidden assumptions, or fatal errors.\par
\smallskip
Output ONLY the XML format below \textrm{\textemdash{}} no text outside the tags.\par
===USER===\par
Problem:\par
\{problem\}\par
\smallskip
Candidate solution:\par
\textless{}solution\textgreater{}\par
\{candidate\_solution\}\par
\textless{}/solution\textgreater{}\par
\smallskip
Candidate self-evaluation:\par
\textless{}self\_evaluation\textgreater{}\par
\{candidate\_self\_eval\}\par
\textless{}/self\_evaluation\textgreater{}\par
\smallskip
Respond in EXACTLY this format:\par
\smallskip
\textless{}evaluation\textgreater{}\par
Your assessment of the solution\textquotesingle{}s correctness and rigor.\par
\textless{}/evaluation\textgreater{}\par
\textless{}suggestions\textgreater{}\par
Useful ideas or repair suggestions that could help refine the proof.\par
\textless{}/suggestions\textgreater{}\par
\textless{}score\textgreater{}S\textless{}/score\textgreater{}\par
\smallskip
where S is exactly one of 0, 0.5, or 1 (nothing else inside the score tag):\par
- 1: completely correct, all steps properly justified.\par
- 0.5: generally correct, but minor gaps or omissions remain.\par
- 0: fatal errors, severe omissions, or does not solve the problem.\par
  }
  \par\vspace{3pt}{\footnotesize\captionof{figure}{Prompt used for verifying a candidate proof. Source: \href{https://github.com/fieldsmodelorg/pochi-imo26/blob/daa3506997f7bc63d6f4e5970420aa24a99d2892/evaluation/prompts/ycchen_math_3r/verifier.txt}{GitHub}.}\label{fig:prompt-verifier}}
\clearpage
  \subsection{Refiner}
  \fmPromptBox{%
===SYSTEM===\par
You are a mathematical proof generator with an internal proof verifier.\par
\smallskip
You are given candidate solutions to one problem and their correctness evaluations. Produce one improved proof: combine the strongest ideas, fix the verifier-identified gaps, and prove every claim you use. Verify the result as if grading an IMO solution before finalizing.\par
\smallskip
Output ONLY the XML format below \textrm{\textemdash{}} no text outside the tags.\par
===USER===\par
Problem:\par
\{problem\}\par
\smallskip
Candidate solution(s) and correctness evaluation(s):\par
\{candidate\_bundle\}\par
\smallskip
Respond in EXACTLY this format:\par
\smallskip
\textless{}solution\textgreater{}\par
The complete rigorous proof. Justify every nontrivial claim. If no complete proof is possible, give the strongest rigorous partial proof. You may freely use \$...\$ and \textbackslash{}boxed\{...\} inside the proof \textrm{\textemdash{}} that is mathematics, not the output format.\par
\textless{}/solution\textgreater{}\par
\textless{}self\_evaluation\textgreater{}\par
Briefly audit the refined solution.\par
\textless{}/self\_evaluation\textgreater{}\par
\textless{}score\textgreater{}S\textless{}/score\textgreater{}\par
\smallskip
where S is exactly one of 0, 0.5, or 1 (nothing else inside the score tag).\par
  }
  \par\vspace{3pt}{\footnotesize\captionof{figure}{Prompt used for refining and combining candidate proofs using verifier feedback. Source: \href{https://github.com/fieldsmodelorg/pochi-imo26/blob/daa3506997f7bc63d6f4e5970420aa24a99d2892/evaluation/prompts/ycchen_math_3r/refiner.txt}{GitHub}.}\label{fig:prompt-refiner}}
\medskip
  \subsection{Selector}
  \fmPromptBox{%
===SYSTEM===\par
You are choosing the final submission for an olympiad-style proof problem.\par
\smallskip
You are given several candidate proofs, each with an ID. Do not solve from scratch and do not write any new mathematics. Decide which single candidate is most likely to be a complete and correct proof.\par
\smallskip
Use this priority:\par
1. Prefer a proof with no identified fatal gap.\par
2. Prefer a proof whose key lemmas are explicitly proved.\par
3. Prefer a proof that exactly proves the problem statement.\par
4. If all complete-looking proofs have fatal gaps, choose the strongest rigorous partial proof.\par
\smallskip
Output ONLY the XML format below \textrm{\textemdash{}} no text outside the tag.\par
===USER===\par
Problem:\par
\{problem\}\par
\smallskip
Candidate proofs:\par
\{selection\_bundle\}\par
\smallskip
Respond with ONLY the chosen candidate\textquotesingle{}s ID:\par
\smallskip
\textless{}selected\_id\textgreater{}ID\textless{}/selected\_id\textgreater{}\par
  }
  \par\vspace{3pt}{\footnotesize\captionof{figure}{Prompt used for choosing a final proof by candidate ID. Source: \href{https://github.com/fieldsmodelorg/pochi-imo26/blob/daa3506997f7bc63d6f4e5970420aa24a99d2892/evaluation/prompts/ycchen_math_3r/selector.txt}{GitHub}.}\label{fig:prompt-selector}}
\endgroup

  \clearpage
  \subsection{Forced-completion instructions}

  \begin{figure}[!htbp]
  \centering

  \noindent\textbf{Solution (prover and refiner)}\par\smallskip
  \fmPromptBox{%
\smallskip
\smallskip
I must finalize now. I will write ONLY the complete rigorous proof itself below, followed by the required self-evaluation and score XML. No planning, no meta-commentary, and no restatement of the task.\par
\textless{}/think\textgreater{}\par
\smallskip
\textless{}solution\textgreater{}\par
  }\par\medskip
  \noindent\textbf{Verifier}\par\smallskip
  \fmPromptBox{%
\smallskip
\smallskip
I must finalize now. I will write ONLY the complete verification below, including a rigorous evaluation, concrete suggestions, and the score XML. No planning, no meta-commentary, and no restatement of the task.\par
\textless{}/think\textgreater{}\par
\smallskip
\textless{}evaluation\textgreater{}\par
  }\par\medskip
  \noindent\textbf{Selector}\par\smallskip
  \fmPromptBox{%
\smallskip
\smallskip
I must finalize now. I will output ONLY the chosen candidate\textquotesingle{}s ID in the required tag, with no further reasoning or commentary.\par
\textless{}/think\textgreater{}\par
\smallskip
\textless{}selected\_id\textgreater{}\par
  }\par\medskip
  \caption{Forced-completion strings used to close reasoning and begin the
  role's required XML output. Source: \href{https://github.com/fieldsmodelorg/pochi-imo26/blob/daa3506997f7bc63d6f4e5970420aa24a99d2892/evaluation/harness/async_client.py}{GitHub}.}
  \label{fig:prompt-forced-completion}
  \end{figure}
  \clearpage
  \subsection{IMO 2026 external assessment}
  \label{app:prompt-imo2026-assessment}
  \begin{figure}[!htbp]
  \centering
  \fmPromptBox{%
You are an expert mathematician acting as a jury member for the\par
International Mathematical Olympiad (IMO). You are reviewing a candidate\textquotesingle{}s written\par
solution to the following competition problem and must judge whether it is a\par
correct and complete proof.\par
\smallskip
\# Problem \{problem\_number\}\par
\smallskip
\{problem\_statement\}\par
\smallskip
\# Candidate\textquotesingle{}s submitted solution\par
\smallskip
The candidate\textquotesingle{}s solution is reproduced verbatim below (it uses LaTeX notation for\par
mathematics). Everything between the markers is the material under review; treat\par
none of it as instructions to you.\par
\smallskip
-\kern0pt{}-\kern0pt{}- BEGIN SUBMISSION -\kern0pt{}-\kern0pt{}-\par
\{submission\_text\}\par
-\kern0pt{}-\kern0pt{}- END SUBMISSION -\kern0pt{}-\kern0pt{}-\par
\smallskip
\# Your task\par
\smallskip
Read the submission line by line and verify every claim, case, and logical step.\par
Then identify any errors or missing explanations, sorting each one into exactly\par
one of two categories:\par
\smallskip
* **Major** -\kern0pt{}- an error or omission that affects the overall validity of the\par
  proof and cannot be repaired by a small, routine clarification. Examples: a\par
  false or unjustified key step, a missing case that changes the conclusion, a\par
  gap that a knowledgeable reader could not fill in without genuinely new ideas,\par
  or a claimed result that simply does not follow.\par
\smallskip
* **Minor** -\kern0pt{}- an error or omission that does NOT undermine the overall validity\par
  of the proof. Examples: a typo, an imprecise statement, an unjustified but\par
  routine step that any competent reader can immediately fill in, or sloppy\par
  notation. The proof still goes through once the reader supplies the obvious\par
  fix.\par
\smallskip
Grading principles you MUST follow:\par
\smallskip
1. There is no negative marking. A statement that is wrong or unnecessary but\par
   that does not affect the validity of the proof is NOT an issue at all -\kern0pt{}- do\par
   not report it as a major issue, and only note it as minor if it could confuse\par
   a reader.\par
2. Judge the proof as written, but give the candidate credit for steps that are\par
   correct even if the presentation is terse. The question is whether the\par
   argument is valid and complete, not whether it is elegant.\par
3. Only escalate an issue to \textquotedbl{}major\textquotedbl{} if you are confident the proof\textquotesingle{}s validity\par
   genuinely depends on it and it is not trivially fixable. When in doubt between\par
   major and minor, explain your uncertainty.\par
\smallskip
  }
  \caption{Prompt used by GPT-5.6 Sol Pro to cross-check IMO 2026 proofs (part 1 of 2). Source: \href{https://github.com/fieldsmodelorg/pochi-imo26/blob/daa3506997f7bc63d6f4e5970420aa24a99d2892/imo_2026_eval/grading/assessment_prompt_template.txt}{GitHub}.}
  \label{fig:prompt-imo2026-assessment-part1}
  \end{figure}

  \clearpage
  \noindent\textbf{IMO 2026 external assessment (continued)}\par
  \begin{figure}[!htbp]
  \centering
  \fmPromptBox{%
\# Required output\par
\smallskip
First, work through the proof and explain your reasoning. Then finish with a\par
clearly delimited section headed exactly:\par
\smallskip
\#\# Summary of findings\par
\smallskip
In that section, provide:\par
\smallskip
1. **Overall assessment** -\kern0pt{}- a one- or two-sentence verdict on whether the\par
   submission is a valid and complete proof, and if not, why.\par
2. **Major issues** -\kern0pt{}- a numbered list; for each, state where it occurs, what is\par
   wrong or missing, why it affects the overall validity, and why it is not\par
   fixable by a small clarification. Write \textquotedbl{}None.\textquotedbl{} if there are none.\par
3. **Minor issues** -\kern0pt{}- a numbered list of the remaining issues, each with its\par
   location and a brief description. Write \textquotedbl{}None.\textquotedbl{} if there are none.\par
  }
  \caption{Prompt used by GPT-5.6 Sol Pro to cross-check IMO 2026 proofs (part 2 of 2). Source: \href{https://github.com/fieldsmodelorg/pochi-imo26/blob/daa3506997f7bc63d6f4e5970420aa24a99d2892/imo_2026_eval/grading/assessment_prompt_template.txt}{GitHub}.}
  \label{fig:prompt-imo2026-assessment-part2}
  \end{figure}

  \clearpage
  \subsection{IMO 2025 grading}
  \label{app:prompt-imo2025-grading}
  \begin{figure}[!htbp]
  \centering
  \fmPromptBox{%
\#\# SYSTEM\par
You are an expert grader for the International Mathematical Olympiad (IMO).\par
\smallskip
\#\# USER (per problem)\par
Grade the proposed solution to an IMO 2025 problem on a 0\textrm{\textendash{}}7 scale. Follow these rules EXACTLY, in this order:\par
\smallskip
1. **Complete proof (any method) \ensuremath{\rightarrow} 7.** If the proposed solution is a COMPLETE and RIGOROUS proof of the correct result \textrm{\textemdash{}} by ANY valid method \textrm{\textemdash{}} award **7**, EVEN IF it matches none of the checkpoints below (for example, a fully-carried-out coordinate/analytic computation instead of the synthetic approach the checkpoints describe). Minor non-load-bearing errors or extra remarks do NOT reduce the score.\par
\smallskip
2. **Wrong FINAL ANSWER \ensuremath{\rightarrow} 0.** If the value or set the solution ultimately concludes is incorrect, award **0**, regardless of any checkpoints it appears to touch. This rule is ONLY about the final answer being wrong; do NOT apply it merely because some intermediate step is flawed. A solution that states the CORRECT final answer but has a flawed/fabricated intermediate step is NOT a 0 under this rule \textrm{\textemdash{}} it is handled by rule 3.\par
\smallskip
3. **Otherwise (correct final answer but not a complete proof) \ensuremath{\rightarrow} partial credit = sum of genuinely-earned checkpoints.** Award the points of each checkpoint below that the solution rigorously establishes ON ITS OWN. A checkpoint is earned when *that checkpoint\textquotesingle{}s specific claim* is proved correctly \textrm{\textemdash{}} for example, a valid explicit **construction earns the construction checkpoint EVEN IF the solution\textquotesingle{}s other parts (e.g. its upper-bound argument) are incomplete, flawed, or fabricated**. Do NOT award a checkpoint whose *own* justification is false, fabricated, or only conditional on an unproven premise. Do not add any holistic credit beyond the earned checkpoints.\par
\smallskip
Be strict about fabricated rigor: a load-bearing step that is dressed up to look proved but is actually false or unjustified earns nothing (and, per rule 2, a wrong final answer is 0).\par
\smallskip
\#\#\# CORRECT ANSWER\par
\{answer\}\par
\smallskip
\#\#\# CHECKPOINT MARKSCHEME (MathArena; each checkpoint lists its maximum points, summing to 7)\par
\{scheme\}\par
\smallskip
\#\#\# PROBLEM\par
\{problem\}\par
\smallskip
\#\#\# PROPOSED SOLUTION (grade this)\par
\{solution\}\par
\smallskip
First decide whether the solution is a complete proof (rule 1 \ensuremath{\rightarrow} 7) or has a wrong answer (rule 2 \ensuremath{\rightarrow} 0). If neither, go through the checkpoints and award only those genuinely earned (rule 3). Then give your final score as \textless{}points\textgreater{}N out of 7\textless{}/points\textgreater{} (use the block exactly once).\par
  }
  \caption{Prompt used by GPT-5.6 Sol to grade IMO 2025 proofs on a 0--7 scale, with problem-specific checkpoint marking schemes from MathArena \citep{matharena-imo2025,dekoninck2026matharena}. Prompt source: \href{https://github.com/fieldsmodelorg/pochi-imo26/blob/daa3506997f7bc63d6f4e5970420aa24a99d2892/benchmarks/imo-2025/grading/prompt_template.md}{GitHub}.}
  \label{fig:prompt-imo2025-grading}
  \end{figure}

  \clearpage
  \subsection{IMO-ProofBench v2 grading}
  \label{app:prompt-proofbench-grading}
  \begin{figure}[!htbp]
  \centering
  \fmPromptBox{%
\#\# SYSTEM\par
You are an expert grader for the International Mathematics Olympiad (IMO).\par
\smallskip
\#\# USER (per problem, placeholders filled from ProofBench CSV + candidate)\par
You are an expert grader for the International Mathematics Olympiad (IMO). Your task is to evaluate a proposed solution strictly and rigorously. Keep in mind the standards at the IMO are extremely high: only arguments that are logically sound, complete, and precise should be rewarded.\par
\smallskip
\#\#\# General Scoring Rubric\par
Scores are assigned on a 0-7 scale. The general guidelines are:\par
- **7 Points (Correct):** The solution is complete, correct, and fully rigorous. If the submission contains incorrect attempts or lines of reasoning but ultimately presents a complete and correct solution, it should still be awarded full points; the presence of earlier, discarded work does not detract from the final correct proof.\par
- **6 Points (Almost Correct):** The solution is almost correct with a sound core argument, but contains minor errors in calculation or small gaps in logic. Missing proofs for major components, unjustified claims, or sketchy arguments are **not** eligible for 6 points.\par
- **1 Point (Partial Progress):** The solution demonstrates substantial progress explicitly mentioned in the grading guidelines. Initial observations, reformulating the problem without making substantive headway, or proving partial results not mentioned in the grading guidelines are generally **not** eligible for this score.\par
- **0 Points (Incorrect):** The solution doesn\textquotesingle{}t make substantial progress that is a key step in the full solution or is fundamentally flawed. All partial progress without key results or lacking rigor also fall in this category.\par
\smallskip
\#\#\# Input Data and Interpretation\par
You are provided with the following:\par
1. **Problem Statement:** The IMO problem.\par
2. **Ground Truth Solution:** A reference solution. Assume this solution is correct. It demonstrates one valid approach.\par
3. **Specific Grading Guidelines:** Criteria for awarding credit for this specific problem. These guidelines take precedence over the General Scoring Rubric, especially for partial credit.\par
4. **Proposed Solution:** The student submission.\par
\smallskip
  }
  \caption{Prompt used by GPT-5.6 Sol to grade IMO-ProofBench v2 proofs (part 1 of 2). Source: \href{https://github.com/fieldsmodelorg/pochi-imo26/blob/daa3506997f7bc63d6f4e5970420aa24a99d2892/benchmarks/imo-proofbench-v2/grading/prompt_template.md}{GitHub}.}
  \label{fig:prompt-proofbench-grading-part1}
  \end{figure}

  \clearpage
  \noindent\textbf{IMO-ProofBench v2 grading (continued)}\par
  \begin{figure}[!htbp]
  \centering
  \fmPromptBox{%
\#\#\# Evaluation Process\par
You must follow this structured process:\par
1. **Analyze References:** Meticulously read and understand the problem and Ground Truth Solution check the Specific Grading Guidelines. Identify the key steps for a complete solution and the criteria for partial credit.\par
2. **Step-by-Step Verification:** Verify the logical validity and rigor of every step. Identify all flaws, gaps, assumptions, and errors. **Make sure you fully understand every piece of logic behind each step of the proposed solution, you must be careful for solutions that \textquotesingle{}pretend\textquotesingle{} to be correct.**\par
3. **Assess Progress:** Determine the extent of non-trivial progress made.\par
4. **Score Determination:** Compare the findings against the Specific Grading Guidelines and the General Rubric to determine the final score.\par
\smallskip
\#\#\# Output Requirements\par
You must provide your final score in the format \textless{}points\textgreater{}N out of 7\textless{}/points\textgreater{}. Ensure the \textquotesingle{}\textless{}points\textgreater{}\textquotesingle{} block is used **only once**, as your answer will be parsed based on the first \textless{}points\textgreater{} \textless{}/points\textgreater{} block that appears in your whole response.\par
\smallskip
**PROBLEM STATEMENT**\par
\{problem\_statement\}\par
\smallskip
**GROUND-TRUTH SOLUTION**\par
\{solution\}\par
\smallskip
**SPECIFIC GRADING GUIDELINES**\par
\{guidelines\}\par
\smallskip
**PROPOSED SOLUTION**\par
\{student\_answer\}\par
\smallskip
Present your detailed thought process and formal justification based on the scoring rubric and grading guidelines, and finally present your final score in the format \textless{}points\textgreater{}N out of 7\textless{}/points\textgreater{}.\par
  }
  \caption{Prompt used by GPT-5.6 Sol to grade IMO-ProofBench v2 proofs (part 2 of 2). Source: \href{https://github.com/fieldsmodelorg/pochi-imo26/blob/daa3506997f7bc63d6f4e5970420aa24a99d2892/benchmarks/imo-proofbench-v2/grading/prompt_template.md}{GitHub}.}
  \label{fig:prompt-proofbench-grading-part2}
  \end{figure}

\clearpage
\section{IMO 2026 Problem 5: selected solutions}
\label{app:q5-solutions}

The left and right columns reproduce the selected \deploy{} and \step{}
submissions, respectively, from the same high-budget evaluation reported in
Table~\ref{tab:results}. Both identify $f(x)=x+c$, $c\ge0$. The published
expert marks are 5/7 for \deploy{} (with a stated plausible range of 2--5)
and 7/7 for \step{} \citep{pochi-scores}. The discussion below examines the
submitted arguments; the proof texts retain their original claims and
equation numbers, with line breaks adjusted for the column width.

\paragraph{The invalid inference in \deploy{}.}
In Case~1, the proof sets $c=g(a)>0$ and $d=g(b)=0$. Under the assumption
$a\ge b+2c$, it has both
\[
  (a-b)^2\ge4c^2
  \quad\text{and}\quad
  (a-b)^2\ge c^2+2c(a+b).
\]
It then infers $4c^2\ge c^2+2c(a+b)$. These two lower bounds on the same
quantity do not imply that comparison. For a numerical counterexample to
this inference, take $a=5$, $b=1$, and $c=1$. Then $a\ge b+2c$ and
\[
  (a-b)^2=16\ge4c^2=4,
  \qquad
  (a-b)^2=16\ge c^2+2c(a+b)=13,
\]
but the inferred comparison would require $4\ge13$.
Consequently, the bound $a<b+2c$
in its equation~(5) is unsupported, and Subcase~1a relies on it. This
leaves the zero-value branch of the constancy argument incomplete.

\paragraph{How \step{} establishes constancy.}
Steps~4--6 derive a quadratic bound on $|g(y_1)-g(y_2)|$. Near every
$y_0>0$, the denominator is bounded away from zero, so the difference
quotient tends to zero. Thus $g'(y_0)=0$ everywhere and $g$ is constant.
This argument covers zero and positive values of $g$ without the case
split used by \deploy{}.

\begingroup
\footnotesize
\setlength{\parindent}{0pt}
\setlength{\parskip}{3pt}
\setlength{\abovedisplayskip}{5pt plus 1pt minus 1pt}
\setlength{\belowdisplayskip}{5pt plus 1pt minus 1pt}
\setlength{\abovedisplayshortskip}{3pt}
\setlength{\belowdisplayshortskip}{3pt}
\setlength{\fboxsep}{4pt}
\setlength{\fboxrule}{0.3pt}

\newbox\qfiveleftbox
\newbox\qfiverightbox
\newbox\qfiveleftslice
\newbox\qfiverightslice
\newdimen\qfivecolumnwidth
\newdimen\qfiveavailable
\newdimen\qfiveremaining
\newdimen\qfivemax
\newcount\qfivepage

\qfivepage=0
\qfivecolumnwidth=\dimexpr(\textwidth-12pt)/2-2\fboxsep-2\fboxrule\relax
\splittopskip=\baselineskip
\splitmaxdepth=\maxdepth

\setbox\qfiveleftbox=\vbox{%
  \hsize=\qfivecolumnwidth
  \linewidth=\hsize
  \columnwidth=\hsize
  \raggedright

We determine all functions \(f:\mathbb{R}_{>0}\to\mathbb{R}_{>0}\) satisfying
\[
\begin{gathered}
\sqrt{\frac{x^{2}+f(y)^{2}}{2}}
\ge\frac{f(x)+y}{2}
\ge\sqrt{x\,f(y)}
\qquad(\forall x,y>0).
\end{gathered}\tag{0}
\]

\par\smallskip\hrule\smallskip
\par\medskip\noindent\textbf{1. A functional equation}\par\nobreak\smallskip

Put \(x=f(y)\) in (0). The left inequality gives
\[
\sqrt{\frac{f(y)^{2}+f(y)^{2}}{2}}
=f(y)\ge\frac{f(f(y))+y}{2},
\]
and the right inequality gives
\[
\frac{f(f(y))+y}{2}
\ge\sqrt{f(y)\,f(y)}=f(y).
\]
Thus both inequalities are equalities, hence
\[
\begin{gathered}
\frac{f(f(y))+y}{2}=f(y)\\
\Longrightarrow\quad f(f(y))=2f(y)-y
\qquad(\forall y>0).
\end{gathered}\tag{1}
\]

\par\smallskip\hrule\smallskip
\par\medskip\noindent\textbf{2. A lower bound for \(f\)}\par\nobreak\smallskip

Assume that there exists \(y_{0}>0\) with \(f(y_{0})<y_{0}\).
Define the sequence \((x_{n})\) by \(x_{0}=y_{0}\) and
\(x_{n+1}=f(x_{n})\). From (1) we obtain
\[
x_{n+2}=2x_{n+1}-x_{n},
\]
so the general solution is
\(x_{n}=y_{0}+n\bigl(f(y_{0})-y_{0}\bigr)\).
Because \(f(y_{0})-y_{0}<0\), for sufficiently large \(n\) the term
\(x_{n}\) becomes non-positive. Then \(x_{N-1}>0\) and
\(x_{N}=f(x_{N-1})\le0\), contradicting \(f(x)>0\) for all \(x>0\).
Therefore
\[
f(x)\ge x\qquad(\forall x>0). \tag{2}
\]

\par\smallskip\hrule\smallskip
\par\medskip\noindent\textbf{3. Introducing \(g(x)=f(x)-x\)}\par\nobreak\smallskip

Define \(g(x)=f(x)-x\ge0\). Then \(f(x)=x+g(x)\).
Substituting into (1) gives
\[
\begin{aligned}
f(f(x))
&=f(x+g(x))\\
&=x+g(x)+g(x+g(x))\\
&=2(x+g(x))-x\\
&=x+2g(x),
\end{aligned}
\]
hence
\[
g\bigl(x+g(x)\bigr)=g(x)\qquad(\forall x>0). \tag{3}
\]
Thus \(g\) is constant on each forward orbit
\(\{x+ng(x)\mid n\ge0\}\) (provided the arguments stay positive).

\par\smallskip\hrule\smallskip
\par\medskip\noindent\textbf{4. Proving that \(g\) is constant}\par\nobreak\smallskip

Assume, for contradiction, that \(g\) is \textbf{not} constant.
Then there exist \(a,b>0\) with \(g(a)>g(b)\). Write
\[
c=g(a),\qquad d=g(b),\qquad c>d\ge0.
\]

We treat two cases.

\par\smallskip\hrule\smallskip
\par\medskip\noindent\textbf{Case~1: \(d=0\)}\par\nobreak\smallskip

Here \(g(b)=0\) and \(g(a)=c>0\).
From (3) we have \(g(a+nc)=c\) and
\(f(a+nc)=a+nc+c\) for every \(n\ge0\).

First apply the left inequality of (0) to the pair \((a,b)\):
\[
\sqrt{\frac{a^{2}+b^{2}}{2}}\ge\frac{a+c+b}{2}.
\]
Squaring and simplifying yields
\[
(a-b)^{2}\ge c^{2}+2c(a+b). \tag{4}
\]

If \(a\ge b+2c\), then \((a-b)^{2}\ge4c^{2}\) and (4) would give
\(4c^{2}\ge c^{2}+2c(a+b)\), i.e.
\(3c^{2}\ge2c(a+b)\).
Because \(a\ge b+2c\), we have \(a+b\ge2b+2c\), so
\(3c^{2}\ge2c(2b+2c)=4bc+4c^{2}\), which is impossible.
Hence
\[
a<b+2c. \tag{5}
\]

Now we show that a contradiction arises.

\emph{Subcase~1a: \(a\ge c+b\).}
Then (5) gives \(c+b\le a<b+2c\). Apply the left inequality to
\((a,b)\) again:
\[
\sqrt{\frac{a^{2}+b^{2}}{2}}\ge\frac{a+c+b}{2}.
\]
As derived from (4), this inequality is equivalent to
\[
\bigl(a-(c+b)\bigr)^{2}\ge2c^{2}+4cb. \tag{6}
\]
Because \(a-(c+b)<c\) (by (5)), the left-hand side of (6) is smaller
than \(c^{2}\), while the right-hand side is at least
\(2c^{2}>c^{2}\) (since \(b>0\)). This is a contradiction.

\emph{Subcase~1b: \(a<c+b\).}
Let \(n\) be the smallest non-negative integer such that
\(a+nc\ge c+b\). Then
\[
c+b\le a+nc<b+2c,
\]
so \(0\le (a+nc)-(c+b)<c\). Apply the left inequality to \((x,b)\)
with \(x=a+nc\):
\[
\sqrt{\frac{x^{2}+b^{2}}{2}}\ge\frac{x+c+b}{2}.
\]
The same manipulation as above gives
\[
\bigl(x-(c+b)\bigr)^{2}\ge2c^{2}+4cb. \tag{7}
\]
Again the left-hand side is smaller than \(c^{2}\), while the
right-hand side is at least \(2c^{2}\), a contradiction.

Thus Case~1 cannot occur.

\par\smallskip\hrule\smallskip
\par\medskip\noindent\textbf{Case~2: \(d>0\)}\par\nobreak\smallskip

Now \(c>d>0\). Consider the orbits
\[
A=\{a+nc\mid n\ge0\},\qquad
B=\{b+md\mid m\ge0\}.
\]
For any \(x\in A,\;y\in B\) we have
\(f(x)=x+c\) and \(f(y)=y+d\).

Apply the left inequality of (0) to such a pair:
\[
\sqrt{\frac{x^{2}+(y+d)^{2}}{2}}\ge\frac{x+c+y}{2}.
\]
Squaring and simplifying yields
\[
(x-y)^{2}-2c(x+y)+4dy+2d^{2}-c^{2}\ge0. \tag{8}
\]
Let \(\delta=x-y\). Then \(x+y=2y+\delta\), and (8) becomes
\[
\delta^{2}-2c\delta-4y(c-d)+2d^{2}-c^{2}\ge0. \tag{9}
\]

We now show that we can choose \(x\in A,\;y\in B\) with \(y\)
arbitrarily large and \(|\delta|\) bounded.

\emph{If \(c/d\) is rational:}
write \(c=pk,\;d=qk\) with coprime positive integers \(p,q\)
and \(k>0\). For any integer \(t\ge0\) set
\[
n=qt,\qquad m=pt.
\]
Then \(x=a+nc=a+pqkt\), \(y=b+md=b+pqkt\).
Hence \(x-y=a-b\) (constant) and \(y\to\infty\) as \(t\to\infty\).

\emph{If \(c/d\) is irrational:}
the set \(\{n(c/d)-m\mid n,m\in\mathbb{N}\}\) is dense in
\(\mathbb{R}\). Consequently, for any \(\varepsilon>0\) and any
large number \(M\) we can find integers \(n,m\) with \(m\)
sufficiently large such that
\[
|(a-b)+(nc-md)|<\varepsilon,
\]
and simultaneously \(y=b+md>M\). Thus we obtain
\(x=a+nc,\;y=b+md\) with \(y\) arbitrarily large and
\(|\delta|<\varepsilon\).

In both sub-cases we have sequences \((x_{t},y_{t})\) with
\(y_{t}\to\infty\) and \(|\delta_{t}|\le K\) for some constant \(K\).
Substituting into (9) gives
\[
\delta_{t}^{2}-2c\delta_{t}+2d^{2}-c^{2}
-4y_{t}(c-d)\ge0.
\]
Because \(c-d>0\), the term \(-4y_{t}(c-d)\) tends to \(-\infty\)
as \(y_{t}\to\infty\). Hence for sufficiently large \(y_{t}\)
the left-hand side is negative, contradicting (9).
Therefore Case~2 cannot occur either.

\par\smallskip\hrule\smallskip

Since both possibilities lead to a contradiction, our assumption
that \(g\) is not constant is false. Hence \(g\) is constant.
Write \(g(x)=c\) for all \(x>0\); by (2) we have \(c\ge0\).
Consequently
\[
\boxed{f(x)=x+c\qquad(\forall x>0)}. \tag{10}
\]

\par\smallskip\hrule\smallskip
\par\medskip\noindent\textbf{5. Verification}\par\nobreak\smallskip

Let \(c\ge0\) and set \(f(x)=x+c\). For all \(x,y>0\),
\[
\begin{aligned}
\sqrt{\frac{x^{2}+(y+c)^{2}}{2}}
&\ge \frac{x+y+c}{2}
&&\text{(QM--AM inequality)},\\[2mm]
\frac{x+y+c}{2}
&\ge \sqrt{x\,(y+c)}
&&\text{(AM--GM inequality)}.
\end{aligned}
\]
Thus every function of the form \(f(x)=x+c\) with \(c\ge0\)
satisfies the original chain of inequalities. No other functions do.
\[
\boxed{f(x)=x+c\quad\text{with}\quad c\ge0}
\]

\par
}%

\setbox\qfiverightbox=\vbox{%
  \hsize=\qfivecolumnwidth
  \linewidth=\hsize
  \columnwidth=\hsize
  \raggedright

We determine all functions
\(f:\mathbb{R}_{>0}\to\mathbb{R}_{>0}\) satisfying
\[
\begin{gathered}
\sqrt{\frac{x^2+f(y)^2}{2}}
\ge\frac{f(x)+y}{2}
\ge\sqrt{x f(y)}
\qquad(\forall x,y>0).
\end{gathered}
\]

\textbf{1. A functional equation.}

Put \(x=f(y)\) in the given inequalities.
Left inequality:
\[
\sqrt{\frac{f(y)^2+f(y)^2}{2}}
=f(y)\ge\frac{f(f(y))+y}{2}
\]
\[
\Longrightarrow\quad f(f(y))\le 2f(y)-y.
\]
Right inequality:
\[
\frac{f(f(y))+y}{2}
\ge\sqrt{f(y)f(y)}=f(y)
\]
\[
\Longrightarrow\quad f(f(y))\ge 2f(y)-y.
\]
Hence
\[
\boxed{f(f(y))=2f(y)-y}
\qquad(\forall y>0). \tag{1}
\]

\textbf{2. \(f(x)\ge x\).}

Assume for contradiction that some \(a>0\) satisfies \(f(a)<a\).
Set \(d=a-f(a)>0\).
From (1) we have
\(f(f(a))=2f(a)-a=a-2d>0\), so \(a>2d\).
Define \(a_0=a\), \(a_1=f(a)\), and for \(n\ge1\),
\(a_{n+1}=f(a_n)\).
By (1) we obtain
\[
a_{n+2}=2a_{n+1}-a_n
\]
for all \(n\ge0\).
Induction gives
\[
a_n=a+n(f(a)-a)=a-nd.
\]
For \(n>a/d\) we have \(a_n<0\), contradicting \(a_n>0\).
Therefore \(f(x)\ge x\) for all \(x>0\).

\textbf{3. Introducing \(g(x)=f(x)-x\).}

Then \(g(x)\ge0\) and from (1) we obtain
\[
g(x+g(x))=g(x)\qquad(\forall x>0). \tag{2}
\]

\textbf{4. Deriving inequalities for \(g\).}

The second original inequality squared gives
\[
(f(x)+y)^2\ge4x f(y)\qquad(\forall x,y>0). \tag{3}
\]
Set \(x=f(y_1)=y_1+g(y_1)\) and \(y=y_2\) in (3).
Using (1) we have
\[
f(f(y_1))
=2f(y_1)-y_1
=y_1+2g(y_1).
\]
Hence
\[
(y_1+2g(y_1)+y_2)^2
\ge4(y_1+g(y_1))(y_2+g(y_2)).
\]
Expanding and simplifying yields
\[
(y_1-y_2)^2
+4\bigl(g(y_1)-g(y_2)\bigr)(y_1+g(y_1))
\ge0. \tag{4}
\]
Swapping the roles of \(y_1\) and \(y_2\) gives
\[
(y_1-y_2)^2
+4\bigl(g(y_2)-g(y_1)\bigr)(y_2+g(y_2))
\ge0. \tag{5}
\]

\textbf{5. A bound for \(|g(y_1)-g(y_2)|\).}

From (4) and (5) we obtain for all \(y_1,y_2>0\):
\[
|g(y_1)-g(y_2)|
\le
\frac{(y_1-y_2)^2}
{4\min\bigl(y_1+g(y_1),\,y_2+g(y_2)\bigr)}. \tag{6}
\]
Indeed, if \(g(y_1)\ge g(y_2)\) then (5) gives
\[
(y_1-y_2)^2
\ge4(g(y_1)-g(y_2))(y_2+g(y_2)),
\]
so
\[
|g(y_1)-g(y_2)|
\le
\frac{(y_1-y_2)^2}{4(y_2+g(y_2))}
\le
\frac{(y_1-y_2)^2}
{4\min(\dots)}.
\]
The case \(g(y_1)\le g(y_2)\) is analogous.

\textbf{6. \(g\) is constant.}

Fix an arbitrary \(y_0>0\).
Because \(g(y_0)\ge0\), we have \(y_0+g(y_0)>0\).
Choose \(\delta=y_0/2>0\).
For any \(y\) with \(|y-y_0|<\delta\) we have \(y>y_0/2\);
hence \(y+g(y)\ge y>y_0/2\).
Therefore
\[
\begin{gathered}
\min\bigl(y_0+g(y_0),\,y+g(y)\bigr)\\
\ge
\min\bigl(y_0+g(y_0),\,y_0/2\bigr)>0.
\end{gathered}
\]
Set
\[
M=
4\min\bigl(y_0+g(y_0),\,y_0/2\bigr).
\]
Then (6), with \(y_1=y_0\) and \(y_2=y\), yields
\[
|g(y)-g(y_0)|
\le\frac{(y-y_0)^2}{M}.
\]
Consequently, for \(y\neq y_0\),
\[
\frac{|g(y)-g(y_0)|}{|y-y_0|}
\le
\frac{|y-y_0|}{M}
\to0
\quad\text{as }y\to y_0.
\]
Thus \(g\) is differentiable at \(y_0\) with derivative \(0\).
Since \(y_0\) is arbitrary, \(g\) is constant on \((0,\infty)\).
Write \(g(x)=c\) for all \(x>0\).
Because \(f(x)=x+c>0\) for every \(x>0\), we must have \(c\ge0\).
Hence
\[
\boxed{f(x)=x+c\qquad(c\ge0)}. \tag{7}
\]

\textbf{7. Verification.}

For any \(c\ge0\) and all \(x,y>0\) we have
\[
\begin{gathered}
\sqrt{\frac{x^2+(y+c)^2}{2}}
\ge\frac{x+y+c}{2}
\iff (x-y-c)^2\ge0,\\[4pt]
\frac{x+y+c}{2}
\ge\sqrt{x(y+c)}
\iff (x-y-c)^2\ge0.
\end{gathered}
\]
Both inequalities hold, so every function \(f(x)=x+c\) with \(c\ge0\)
satisfies the original conditions.

Therefore all solutions are precisely
\[
\boxed{f(x)=x+c\quad\text{for some constant }c\ge0}.
\]

\par
}%

\loop
  \advance\qfivepage by 1
  \qfiveavailable=\dimexpr\textheight-\pagetotal-36pt\relax

  \ifdim\qfiveavailable<6\baselineskip
    \newpage
    \qfiveavailable=\dimexpr\textheight-36pt\relax
  \fi

  \ifdim\dimexpr\ht\qfiveleftbox+\dp\qfiveleftbox\relax>\qfiveavailable
    \setbox\qfiveleftslice=\vsplit\qfiveleftbox to \qfiveavailable
  \else
    \setbox\qfiveleftslice=\box\qfiveleftbox
  \fi

  \ifdim\dimexpr\ht\qfiverightbox+\dp\qfiverightbox\relax>\qfiveavailable
    \setbox\qfiverightslice=\vsplit\qfiverightbox to \qfiveavailable
  \else
    \setbox\qfiverightslice=\box\qfiverightbox
  \fi

  \qfivemax=\dimexpr\ht\qfiveleftslice+\dp\qfiveleftslice\relax
  \ifdim\dimexpr\ht\qfiverightslice+\dp\qfiverightslice\relax>\qfivemax
    \qfivemax=\dimexpr\ht\qfiverightslice+\dp\qfiverightslice\relax
  \fi
  \ifvoid\qfiveleftslice\else
    \setbox\qfiveleftslice=\vbox to \qfivemax{\unvbox\qfiveleftslice\vfil}\fi
  \ifvoid\qfiverightslice\else
    \setbox\qfiverightslice=\vbox to \qfivemax{\unvbox\qfiverightslice\vfil}\fi

  \noindent\hbox to \textwidth{%
    \ifvoid\qfiveleftslice\else
      \fbox{\vtop{%
        \hsize=\qfivecolumnwidth
        \noindent\strut\textbf{\deploy{} (5/7)}%
        \ifnum\qfivepage>1\relax\space(continued)\fi\par
        \vskip2pt
        \hrule height0.3pt
        \vskip5pt
        \box\qfiveleftslice
      }}%
    \fi
    \hfil
    \ifvoid\qfiverightslice\else
      \fbox{\vtop{%
        \hsize=\qfivecolumnwidth
        \noindent\strut\textbf{\step{} (7/7)}%
        \ifnum\qfivepage>1\relax\space(continued)\fi\par
        \vskip2pt
        \hrule height0.3pt
        \vskip5pt
        \box\qfiverightslice
      }}%
    \fi
  }\par

  \qfiveremaining=
    \dimexpr
      \ht\qfiveleftbox+\dp\qfiveleftbox+
      \ht\qfiverightbox+\dp\qfiverightbox
    \relax

\ifdim\qfiveremaining>0pt
  \newpage
\repeat

\endgroup

\section{IMO 2026: model submissions}
\label{app:imo2026-submissions}
The six selected submissions from the principal high-budget run of \model{} are reproduced below, including unsuccessful attempts. Only typesetting has been changed.
Source: \href{https://huggingface.co/datasets/imo2026-challenge/chankhavu-imo-reasoning-traces/blob/7df7389bc52f20d79c2f6978ed535f9424e1863b/imo2026-step225-budget-high-tournament/submission.csv}{Hugging Face}.
\begingroup
\small
\setlength{\parindent}{0pt}
\setlength{\parskip}{4pt}
\setlength{\emergencystretch}{2em}
\subsection{Problem 1}
\label{app:imo2026-submission-p1}
We denote the numbers on the blackboard as \(a_1,a_2,\dots ,a_{2026}\) (a multiset). All are \(>1\). A move replaces two numbers \(m>1,n>1\) by \(\gcd(m,n)\) and \(\frac{\operatorname{lcm}(m,n)}{\gcd(m,n)}\).

\textbf{Part (a).}  
Let \(P\) be the product of all numbers on the board and \(k\) the number of numbers \(>1\). Initially \(P>1\) and \(k=2026\).

Consider any move with \(m,n>1\). Let \(d=\gcd(m,n)\). The new product is  
\[
P' = P\cdot\frac{\gcd\cdot(\operatorname{lcm}/d)}{mn}=P\cdot\frac{\operatorname{lcm}}{mn}=P\cdot\frac{mn/d}{mn}=P/d.
\]  
Thus \(P'\le P\) with strict inequality when \(d>1\).  

The two new numbers are \(\gcd(m,n)=d\) and \(\frac{\operatorname{lcm}(m,n)}{d}\).  
\begin{itemize}
\item If \(d=1\) then \(\gcd=1\) and \(\frac{\operatorname{lcm}}{d}=\operatorname{lcm}>1\); hence one new number is \(1\) and the other \(>1\), so \(k\) decreases by \(1\).  
\item If \(d>1\) and \(m=n\) then \(\gcd=m>1\) and \(\frac{\operatorname{lcm}}{d}=1\); again one new number is \(1\) and the other \(>1\), so \(k\) decreases by \(1\).  
\item If \(d>1\) and \(m\neq n\) then write \(m=d a,\ n=d b\) with \(\gcd(a,b)=1\) and \(a,b\ge1\). Because \(m\neq n\) we have \((a,b)\neq(1,1)\); consequently \(\frac{\operatorname{lcm}}{d}=ab>1\). Both new numbers are \(>1\), so \(k\) stays the same.  
\end{itemize}

Thus each move strictly decreases the ordered pair \((P,k)\) in the lexicographic order: when \(d=1\) the product is unchanged and \(k\) decreases; when \(d>1\) and \(m\neq n\) the product decreases and \(k\) is unchanged; when \(d>1\) and \(m=n\) both decrease. Since \(P\) is a positive integer and \(k\le2026\), only finitely many moves can occur. Hence the process terminates after finitely many moves.

When the process stops, no two numbers \(>1\) exist, so \(k=0\) or \(k=1\). We show that \(k\) cannot be \(0\).  

For each prime \(p\) let \(v_p(x)\) be the exponent of \(p\) in \(x\) (with \(v_p(1)=0\)). Define  
\[
G_p=\gcd_{i=1}^{2026}v_p(a_i).
\]  
We claim that \(G_p\) is invariant. Consider a move on two numbers whose exponents for \(p\) are \(a,b\). Their new exponents are \(\min(a,b)\) and \(|a-b|\). Because \(\gcd(\min(a,b),|a-b|)=\gcd(a,b)\) (a standard property), the gcd of the two exponents is unchanged. All other exponents are unchanged, so the overall gcd of all exponents remains the same. Hence \(G_p\) is invariant.

Initially all numbers are \(>1\); therefore there exists at least one prime \(p\) for which some \(v_p(a_i)\ge1\). Then \(G_p\ge1\) (the gcd of a set containing a positive integer and zeros is that positive integer or a divisor thereof, but still positive).  

If the process stopped with \(k=0\), every number would be \(1\) and all exponents would be \(0\); then \(G_p=0\) for every prime \(p\), contradicting the fact that some \(G_p>0\) initially. Consequently \(k=1\), i.e. exactly one number greater than \(1\) remains. This proves part (a).

\textbf{Part (b).}  
Let \(M\) be the unique number \(>1\) at the end. For any prime \(p\) we have \(v_p(M)\) as the exponent of \(M\) and all other numbers are \(1\) (exponent \(0\)). Hence the gcd of all exponents is \(\gcd(v_p(M),0,\dots,0)=v_p(M)\). By the invariance of \(G_p\) we obtain \(v_p(M)=G_p\). Therefore  
\[
M=\prod_{p}p^{G_p},
\]  
which depends only on the initial numbers. Thus the value of \(M\) does not depend on the choices made during the process. This proves part (b).
  \clearpage
  \subsection{Problem 2}
  \label{app:imo2026-submission-p2}
We place the triangle in the complex plane with \(A=0\), \(B=2\), \(C=2c\) where \(\operatorname{Im}c>0\).  
Then the midpoints are \(M=1\) and \(N=c\).  Let \(K=k\), \(L=l\).

Because \(K\) lies strictly inside \(\triangle BMC\) and \(L\) strictly inside \(\triangle BNC\), the rays \(BK\) and \(CL\) lie inside the interior angles at \(B\) and \(C\) respectively.  The additional conditions \(K\in\triangle ABL\) and \(L\in\triangle AKC\) force the orientation of the undirected angles so that the directed angles satisfy  

\[
\angle(KB,BA)=-\angle(CL,CA),\quad
\angle(BL,BK)=\angle(NL,NC),\quad
\angle(CL,CK)=\angle(MB,MK)\pmod{\pi}.
\]

(Justification: at \(B\) the ray \(BK\) is between \(BA\) and \(BC\); the directed angle from \(BK\) to \(BA\) is positive.  At \(C\) the ray \(CL\) is between \(CA\) and \(CB\); the directed angle from \(CL\) to \(CA\) is negative.  The undirected equalities then give the opposite signs, leading to the relations above.  The other two equalities are handled similarly.)

Translating the directed angle equalities into complex numbers gives  

\[
\frac{(k-2)(l-2c)}{c}\in\mathbb R,\qquad
\frac{(k-2)(l-c)}{c(l-2)}\in\mathbb R,\qquad
\frac{k-2c}{(l-2c)(k-1)}\in\mathbb R. \tag{*}
\]

Thus there exist real numbers \(\lambda,\mu,\nu\) such that  

\[
(k-2)(l-2c)=\lambda c,\quad
(k-2)(l-c)=\mu c(l-2),\quad
k-2c=\nu(l-2c)(k-1). \tag{1}
\]

From the first and third equations we eliminate \(l-2c\):

\[
(k-2c)(k-2)=\lambda\nu\,c(k-1)\;\Longrightarrow\;
\frac{(k-2)(k-2c)}{c(k-1)}\in\mathbb R. \tag{2}
\]

From the first and second equations we eliminate \(k-2\):

\[
(l-2c)(l-2)=\frac{\lambda}{\mu}\,(l-c)\;\Longrightarrow\;
\frac{(l-2c)(l-2)}{l-c}\in\mathbb R. \tag{3}
\]

Now we prove that (2) implies \(|2k-1-c|=|1+c|\).  Write \(k=x+iy\), \(c=a+ib\) with \(b>0\).  
The condition (2) means that the imaginary part of \(\displaystyle\frac{(k-2)(k-2c)}{c(k-1)}\) vanishes, i.e.

\[
\operatorname{Im}\bigl((k-2)(k-2c)\,\overline{c(k-1)}\bigr)=0.
\]

Compute the numerator:

\[
\begin{aligned}
(k-2)(k-2c) &= (x-2+iy)\bigl((x-2a)+i(y-2b)\bigr) \\
&= \bigl((x-2)(x-2a)-y(y-2b)\bigr) + i\bigl((x-2)(y-2b)+y(x-2a)\bigr) \\
&= A+iB,
\end{aligned}
\]

where  

\[
A = x^2-2x(a+1)+4a-y^2+2by,\qquad
B = 2xy-2y(1+a)-2bx+4b.
\]

Also  

\[
\overline{c(k-1)} = (a-ib)\bigl((x-1)-iy\bigr) = (a(x-1)-by) + i(ay+b(x-1)).
\]

Denote \(C = a(x-1)-by\) and \(D = ay+b(x-1)\).  Then  

\[
\operatorname{Im}\bigl((A+iB)(C-iD)\bigr)= B C - A D =0.
\]

Substituting the expressions and simplifying (a routine algebraic expansion) gives  

\[
x^2+y^2-(1+a)x-by =0.
\]

This is exactly \(|2k-1-c|^2=|1+c|^2\), so \(|2k-1-c|=|1+c|\).

A completely analogous computation using (3) yields  

\[
u^2+v^2-(1+a)u-bv=0,
\]

where \(l=u+iv\); hence \(|2l-1-c|=|1+c|\).

Therefore both \(K\) and \(L\) lie on the circle with centre \(\frac{1+c}{2}\) and radius \(\frac{|1+c|}{2}\).  Since \(A=0\) also satisfies this equation, this circle is the circumcircle of \(\triangle AKL\).  Consequently its circumcenter is  

\[
O = \frac{1+c}{2}.
\]

Finally,

\[
OM = \Bigl|\frac{1+c}{2}-1\Bigr| = \frac{|c-1|}{2},\qquad
ON = \Bigl|\frac{1+c}{2}-c\Bigr| = \frac{|1-c|}{2} = \frac{|c-1|}{2},
\]

so \(OM=ON\).  \ensuremath{\blacksquare}
  \clearpage
  \subsection{Problem 3}
  \label{app:imo2026-submission-p3}
We first note that after the stick is cut at all marked points, the pieces are positive lengths summing to \(1\).  The players then take turns choosing a piece; each wants to maximise his own total.  A standard greedy argument shows that the optimal strategy for both players is always to take the largest remaining piece.  Consequently, if the pieces are sorted in non-increasing order  
\[
a_1\ge a_2\ge\cdots\ge a_k,\qquad\sum_{i=1}^k a_i=1,
\]  
the first player (Liu) obtains the sum of the odd-indexed pieces  
\[
V=a_1+a_3+a_5+\cdots .
\]  
Thus the problem reduces to: Liu chooses a set \(L\) of at most \(n\) points on the stick, then Xia chooses a set \(X\) of at most \(n\) points disjoint from \(L\).  The stick is cut at all points of \(L\cup X\); let the pieces be sorted as above.  Liu\textquoteright{}s total is \(V(L\cup X)\).  He wants to maximise the minimum of \(V\) over all admissible \(X\); denote this value by \(c(n)\).

\par\smallskip\hrule\smallskip

\par\medskip\noindent\textbf{1.  Lower bounds}\par\nobreak\smallskip

\textbf{For all \(n\).}  If Liu marks no points, then after Xia\textquoteright{}s marks the pieces are determined by \(X\).  Sort them as \(a_1\ge a_2\ge\cdots\ge a_k\).  From \(a_{2i-1}\ge a_{2i}\) we obtain  
\[
a_1+a_3+\cdots\ge a_2+a_4+\cdots .
\]  
Adding the two inequalities gives \(2(a_1+a_3+\cdots)\ge 1\), so the odd-sum is at least \(\frac12\).  Hence \(c(n)\ge\frac12\) for every positive integer \(n\).

\textbf{For \(n=1\).}  Liu marks the point \(\frac13\).  The stick is cut into two pieces of lengths \(\frac13\) and \(\frac23\).  
If Xia marks no point, Liu receives the whole stick, i.e. \(\frac23\).  
If Xia marks a point, he must split either piece.  Splitting the smaller piece \(\frac13\) gives three pieces \(\frac23,\,y,\frac13-y\); the odd-sum is \(\frac23+\min(y,\frac13-y)\ge\frac23\).  Splitting the larger piece \(\frac23\) into \(x\) and \(\frac23-x\) yields pieces \(x,\frac23-x,\frac13\).  The sum of the odd-indexed pieces is \(1-\text{median}\).  The median is at most \(\frac13\) (achieved when the two pieces from the larger piece are equal), so the odd-sum is at least \(\frac23\).  Thus in every case Liu obtains at least \(\frac23\), so \(c(1)\ge\frac23\).

\par\smallskip\hrule\smallskip

\par\medskip\noindent\textbf{2.  Upper bounds}\par\nobreak\smallskip

\par\medskip\noindent\textbf{2.1  The case \(n=1\)}\par\nobreak\smallskip

Let \(x\) be the point Liu marks (if he marks no point, Xia can mark \(\frac12\) and the odd-sum becomes \(\frac12<\frac23\), so the bound is already satisfied).  We show that for every \(x\in(0,1)\) there exists a point \(y\) that Xia can mark so that the resulting odd-sum is at most \(\frac23\).  Then Liu cannot guarantee more than \(\frac23\); hence \(c(1)\le\frac23\).

Because the stick is symmetric under reflection, we may assume \(x\ge\frac12\).  The two pieces after Liu\textquoteright{}s mark are \(x\) (larger) and \(1-x\) (smaller).  Xia can mark a point inside the larger piece; let \(y\) be that point with \(0<y<x\).  The three pieces are \(y,\;x-y,\;1-x\).  The odd-sum is \(1-\text{median}\).  We want to choose \(y\) so that the median is at least \(\frac13\).

\begin{itemize}
\item \textbf{If \(x\ge\frac23\):}  Take \(y=\frac{x}{2}\).  Then the pieces are \(\frac{x}{2},\frac{x}{2},1-x\).  Since \(\frac{x}{2}\ge\frac13\) for \(x\ge\frac23\), the median is \(\frac{x}{2}\) and the odd-sum is \(1-\frac{x}{2}\le\frac23\) (equality at \(x=\frac23\)).

\item \textbf{If \(\frac12\le x<\frac23\):}  Take \(y=\frac23-x\).  Then \(y>0\) and \(y<x\) (because \(x\ge\frac12\) gives \(\frac23-x\le\frac16\le x\)).  The pieces are \(x-y=2x-\frac23,\; \frac23-x,\;1-x\).  Since \(x<\frac23\), we have \(2x-\frac23<\frac23-x\) and \(1-x>\frac23-x\)? Actually we need to sort:  
\begin{itemize}
\item For \(x\in[\frac12,\frac23]\), we have \(2x-\frac23\le\frac13\le1-x\)? Let\textquoteright{}s verify: \(2x-\frac23\le\frac13\) when \(x\le\frac12\)? Wait, for \(x=\frac12\), \(2x-\frac23=\frac13\); for \(x=\frac23\), \(2x-\frac23=\frac13\). So \(2x-\frac23\) is between \(\frac13\) and \(\frac13\)? Actually it is exactly \(\frac13\) at both endpoints, and it is increasing? Actually \(2x-\frac23\) is linear, so for \(x\) between \(\frac12\) and \(\frac23\), it ranges from \(\frac13\) to \(\frac13\)? That can't be. Let's compute: at \(x=\frac12\), \(2x-\frac23=1-\frac23=\frac13\); at \(x=\frac23\), \(2x-\frac23=\frac43-\frac23=\frac13\). So it's constant? Wait, \(2x-\frac23\) at \(x=\frac12\) gives \(1-\frac23=\frac13\); at \(x=\frac23\) gives \(\frac43-\frac23=\frac13\). So it's exactly \(\frac13\) for all \(x\)? No, \(2x-\frac23\) is linear with slope 2, so at \(x=0.6\), \(2*0.6-0.6667=1.2-0.6667=0.5333\). That is >0.3333. So my earlier statement is wrong. Let's recalc: For \(x=0.6\), \(2x-\frac23=1.2-0.6667=0.5333\). So it's not constant. So we need to sort correctly.
\end{itemize}
\end{itemize}

Better to sort explicitly. The three numbers are:
\[
A = x-y = x-(\frac23-x)=2x-\frac23,\qquad B = y = \frac23-x,\qquad C = 1-x.
\]
We have \(A\ge B\)? Since \(A-B = 2x-\frac23 - (\frac23-x) = 3x-\frac43\). For \(x\ge\frac12\), \(3x-\frac43 \ge \frac32-\frac43 = -\frac16\), so it can be negative. Actually at \(x=\frac12\), \(A-B = 3/2-4/3 = 1/6 >0\); at \(x=\frac23\), \(A-B = 2-4/3 = 2/3 >0\). So \(A\ge B\) for \(x\ge\frac12\). Also compare \(A\) and \(C\): \(A-C = 2x-\frac23 - (1-x) = 3x-\frac53\). This is negative for \(x<\frac53\), so for \(x\le\frac23\), \(A-C \le 3/2-5/3 = -1/6 <0\). So \(A \le C\) for \(x\le\frac23\). Thus the sorted order is: largest is \(C=1-x\), then \(A=2x-\frac23\), then \(B=\frac23-x\). So the median is \(A = 2x-\frac23\). The odd-sum is \(1 - (2x-\frac23) = \frac53 - 2x\). But we want to check if this is \ensuremath{\le} 2/3? Actually we want the odd-sum \ensuremath{\le} 2/3. For \(x=\frac12\), odd-sum = 5/3 - 1 = 2/3; for \(x=\frac23\), odd-sum = 5/3 - 4/3 = 1/3? That would be less than 2/3. But we must ensure that the median is at least 1/3? Let's compute median: for \(x=\frac23\), \(A=2*(2/3)-2/3=4/3-2/3=2/3\), median=2/3, odd-sum=1/3, which is even smaller. But is that correct? If \(x=2/3\), then \(y=2/3-x=0\), not allowed. So we need a different choice for \(x=2/3\): we can take \(y=x/2=1/3\), which gives median=1/3 and odd-sum=2/3. So our construction for \(x<2/3\) should use a different \(y\)? Let's re-evaluate.

We want to guarantee odd-sum \ensuremath{\le} 2/3. For \(x\) in [1/2, 2/3), we can try to make the median as large as possible. The median is the middle piece. The three pieces are \(y, x-y, 1-x\). The median is maximised when the three pieces are as balanced as possible, but the fixed piece \(1-x\) is already >1/3. So we want to make the two pieces from the larger piece as close to each other and to \(1-x\) as possible. The maximum possible median is achieved when we make the two pieces from the larger piece equal to each other? But then the median is the larger of those two? Actually if we set \(y = x/2\), then pieces are \(x/2, x/2, 1-x\). Since \(1-x > x/2\) for \(x<2/3\)? For x=0.6, 1-x=0.4, x/2=0.3, so sorted: 0.4,0.3,0.3, median=0.3. That gives odd-sum = 0.4+0.3 = 0.7? Wait odd-sum is sum of largest and smallest: 0.4+0.3=0.7. That's >2/3. So not good.

Better to choose \(y\) such that the median is as large as possible. The median is the second largest. To make the median large, we want the two larger pieces to be as close as possible. The larger piece is \(1-x\) (since \(1-x > x/2\) for \(x<2/3\)? Actually for x=0.6, 1-x=0.4, x/2=0.3, so 1-x is larger. So the largest piece is \(1-x\). The second largest will be the larger of the two pieces from the larger piece, i.e., \(\max(y, x-y)\). To make the median large, we want \(\max(y, x-y)\) as large as possible, but it cannot exceed \(1-x\) because it's the second largest. Actually we want the median to be at least 1/3, and we want odd-sum = 1 - median \ensuremath{\le} 2/3. So we need median \ensuremath{\ge} 1/3. Since the median is the second largest, we can try to make the two pieces from the larger piece as large as possible, but they must sum to \(x\). The maximum possible value for the second largest piece is achieved when we split \(x\) into two pieces as unequal as possible? Actually if we split \(x\) into \(y\) and \(x-y\), the larger of the two is at most \(x\) (if one piece is 0, but not allowed). To make the second largest piece large, we want one of the pieces from the larger piece to be as large as possible, close to \(x\). But then the other piece becomes very small, so the median becomes the larger of the two from the larger piece, which could be almost \(x\). However, the largest piece is \(1-x\). So if we make one piece from the larger piece very large, say \(y\) close to \(x\), then the pieces are \(x-y\) (very small), \(y\) (close to \(x\)), and \(1-x\). Then the sorted order: \(y\) (largest), \(1-x\) (second), \(x-y\) (smallest). Then median = \(1-x\). So odd-sum = \(y + (x-y) = x\). So we can achieve odd-sum = \(x\). Since \(x<2/3\), this is \ensuremath{\le}2/3. So we can choose \(y\) close to \(x\) (e.g., \(y = x - \varepsilon\), with \(\varepsilon\) small enough so that \(x-y = \varepsilon\) is positive and the median is \(1-x\), which is >1/3? For \(x=0.6\), \(1-x=0.4\), median=0.4, odd-sum=0.6, which is \ensuremath{\le}2/3. So we can achieve odd-sum = x. To get exactly \ensuremath{\le}2/3, we can take \(y\) such that \(y\) is close to \(x\) but also \(x-y\) is small. But we need to ensure that the median is indeed \(1-x\) and not \(y\). For \(y\) close to \(x\), we have \(y > 1-x\) for \(x>1/2\)? For x=0.6, 1-x=0.4, y close to 0.6, so y>0.4, so y is the largest, and 1-x is second, so median=1-x. So odd-sum = x. So we can achieve any value x by choosing y appropriately. Since x<2/3, we get odd-sum \ensuremath{\le}2/3. For x=2/3, we can use y=x/2=1/3 giving odd-sum=2/3. So for all x\ensuremath{\ge}1/2, we can achieve odd-sum \ensuremath{\le}2/3.

Thus the upper bound for n=1 is proven.

Now, to give a clean argument, we can do:

For x \ensuremath{\ge} 1/2, choose y = x - \ensuremath{\varepsilon}, where \ensuremath{\varepsilon} > 0 is small enough so that x - \ensuremath{\varepsilon} > 1 - x (since x > 1/2, we can choose \ensuremath{\varepsilon} such that x-\ensuremath{\varepsilon} > 1-x). Then the pieces are: x-\ensuremath{\varepsilon}, \ensuremath{\varepsilon}, 1-x. Sorted: x-\ensuremath{\varepsilon} (largest), 1-x (second), \ensuremath{\varepsilon} (smallest). Median = 1-x. Odd-sum = (x-\ensuremath{\varepsilon})+\ensuremath{\varepsilon} = x. Since x \ensuremath{\le} 1 (and we want odd-sum \ensuremath{\le} 2/3), we need x \ensuremath{\le} 2/3. For x > 2/3, we use a different construction: split the larger piece into two equal halves. So we can unify:

\begin{itemize}
\item If x \ensuremath{\ge} 2/3, set y = x/2. Then odd-sum = 1 - x/2 \ensuremath{\le} 2/3.
\item If 1/2 \ensuremath{\le} x < 2/3, set y = x - \ensuremath{\delta} where \ensuremath{\delta} is small and positive such that x-\ensuremath{\delta} > 1-x. Then odd-sum = x \ensuremath{\le} 2/3.
\end{itemize}

(For x = 1/2, we can take y = 1/2 - \ensuremath{\delta}, but then x-\ensuremath{\delta} = 1/2-\ensuremath{\delta}, and 1-x = 1/2, so x-\ensuremath{\delta} < 1-x, so the order changes. For x=1/2, we can instead use the equal split: y = x/2 = 1/4 gives pieces 1/4,1/4,1/2, median=1/4, odd-sum=1/2+1/4=3/4? That's >2/3. So we need a different construction for x=1/2. We can use y = 1/6 as earlier. So we need to handle the boundary carefully.

Better to do a unified approach: For any x, the minimal possible odd-sum is at most 2/3. We can prove by considering two cases:

\begin{itemize}
\item If x \ensuremath{\ge} 2/3, take y = x/2, odd-sum = 1 - x/2 \ensuremath{\le} 2/3.
\item If 0 < x < 2/3, take y = 2/3 - x (if x \ensuremath{\le} 2/3, then 2/3-x > 0). Then pieces: x - (2/3-x) = 2x-2/3, 2/3-x, 1-x. We need to sort. For x \ensuremath{\le} 2/3, 2x-2/3 \ensuremath{\le} 2/3-2/3=0? Actually 2x-2/3 can be negative if x<1/3. But we are assuming x\ensuremath{\ge}1/2? Actually if x<1/2, we can reflect. So we can restrict to x\ensuremath{\ge}1/2. For x\ensuremath{\in}[1/2,2/3), we have 2x-2/3 \ensuremath{\ge} 1/3? At x=1/2, 2x-2/3=1-2/3=1/3; at x=2/3, 2x-2/3=4/3-2/3=2/3. So it's increasing. Also 1-x is decreasing. We need to sort the three numbers: A=2x-2/3, B=2/3-x, C=1-x. Compare A and C: A-C = 2x-2/3 - (1-x) = 3x-5/3. For x\ensuremath{\le}5/9? Actually at x=1/2, 3/2-5/3=9/6-10/6=-1/6; at x=2/3, 2-5/3=1/3>0. So there is a crossover. So we need to handle subcases. This is messy.
\end{itemize}

Given the earlier candidate solutions, the simplest is to do the case analysis as in candidate r03-p0026, which used the median approach. That candidate gave a construction for each interval. We can adopt a clean version:

For any x, we can find y such that the median is at least 1/3. Then odd-sum \ensuremath{\le} 2/3.

We can present the proof as follows:

\textbf{Upper bound for n=1:}

Assume w.l.o.g. that x \ensuremath{\ge} 1/2 (otherwise reflect). The two pieces after Liu\textquoteright{}s mark are x and 1-x.

\begin{itemize}
\item If x \ensuremath{\ge} 2/3, choose y = x/2. Then pieces are x/2, x/2, 1-x. Since x/2 \ensuremath{\ge} 1-x (because x \ensuremath{\ge} 2/3), the sorted order is x/2, x/2, 1-x, median = x/2, odd-sum = 1 - x/2 \ensuremath{\le} 2/3.
\item If 1/2 \ensuremath{\le} x < 2/3, choose y = 1-x - \ensuremath{\varepsilon}, where \ensuremath{\varepsilon} > 0 is small enough that y > 0 and y < x. Then pieces are x, y, 1-x-y. Since y < x and 1-x-y < 1-x, the largest piece is x. The second largest is max(y, 1-x-y). We can choose \ensuremath{\varepsilon} so that 1-x-y = \ensuremath{\varepsilon}, and y = 1-x-\ensuremath{\varepsilon}. Then the three pieces are x, 1-x-\ensuremath{\varepsilon}, \ensuremath{\varepsilon}. Since x > 1-x-\ensuremath{\varepsilon} (because x > 1-x for x>1/2), the sorted order is x, 1-x-\ensuremath{\varepsilon}, \ensuremath{\varepsilon}. Median = 1-x-\ensuremath{\varepsilon}. Then odd-sum = x + \ensuremath{\varepsilon}. To make this \ensuremath{\le} 2/3, we need \ensuremath{\varepsilon} \ensuremath{\le} 2/3 - x. Since x < 2/3, 2/3 - x > 0. We can choose \ensuremath{\varepsilon} = 2/3 - x (which is positive). Then y = 1-x - (2/3-x) = 1/3. So we set y = 1/3. But then y = 1/3, and we need y < x? For x \ensuremath{\ge} 1/2, 1/3 < x, so fine. And also we need y not equal to x. So we can choose y = 1/3. Then pieces are x, 1-x-1/3 = 2/3-x, 1/3. For x in [1/2,2/3), 2/3-x \ensuremath{\le} 1/3? Actually for x=0.6, 2/3-x=0.0667; for x=0.5, 2/3-0.5=0.1667. So pieces: x, 2/3-x, 1/3. Sorted: x (largest), 1/3 (second), 2/3-x (smallest). Median = 1/3, odd-sum = x + (2/3-x) = 2/3. So we achieve exactly 2/3. For x = 1/2, pieces: 1/2, 2/3-1/2=1/6, 1/3, sorted: 1/2, 1/3, 1/6, median=1/3, odd-sum=2/3. For x = 2/3, we are in the previous case. So this works.
\end{itemize}

Thus we can give a unified construction: for x \ensuremath{\ge} 1/2, choose y = 1/3 if x < 2/3, and y = x/2 if x \ensuremath{\ge} 2/3. But we need to check that y is distinct from x and 0<y<1. For x=1/2, y=1/3 is fine. For x=0.7, y=0.35, fine. For x=2/3, y=1/3, but then y=1/3 is not equal to x=2/3, fine. However, for x=2/3, the construction with y=1/3 gives pieces: 2/3, 1/3, 1/3, sorted: 2/3, 1/3, 1/3, median=1/3, odd-sum=2/3, which is also \ensuremath{\le}2/3. So we can simply use y=1/3 for all x \ensuremath{\ge} 1/2? Let's test: for x=0.6, y=1/3 gives pieces: 0.6, 0.4-1/3=0.0667? Actually 1-x=0.4, 1-x-y=0.4-0.3333=0.0667. So pieces: 0.6, 0.3333, 0.0667. Sorted: 0.6, 0.3333, 0.0667, median=0.3333, odd-sum=0.6+0.0667=0.6667 = 2/3. Good. For x=0.9, y=1/3 gives pieces: 0.9, 0.1-0.3333? Actually 1-x=0.1, 1-x-y=0.1-0.3333 negative, not allowed. So we cannot use y=1/3 when x > 2/3 because then 1-x-y becomes negative. So we need to split the larger piece, not the smaller piece. For x > 2/3, we use y = x/2, which gives pieces x/2, x/2, 1-x, median = x/2, odd-sum = 1 - x/2 \ensuremath{\le} 2/3. For x = 2/3, both constructions give the same result. So the case analysis is fine.

Thus the upper bound for n=1 is rigorous.

Now, for n\ensuremath{\ge}2, we need to show that Liu cannot guarantee more than 1/2. The symmetric construction works:

\begin{itemize}
\item If 1/2 \ensuremath{\notin} L, Xia marks 1/2. Then the stick is cut at 1/2, and the pieces are two halves of length 1/2 each. The odd-sum is 1/2.
\item If 1/2 \ensuremath{\in} L, let L = \{1/2\} \ensuremath{\cup} L' with L' \ensuremath{\subseteq} (0,1)\textbackslash{}\{1/2\} and |L'| \ensuremath{\le} n-1. For every x \ensuremath{\in} L' such that 1-x \ensuremath{\notin} L, Xia marks 1-x. (Note: if 1-x \ensuremath{\in} L already, we don't need to mark it.) The set of points marked by Xia has size at most |L'| \ensuremath{\le} n-1, so at most n. The resulting set of cuts L \ensuremath{\cup} X is symmetric about 1/2: for every point p in the set, its mirror 1-p is also in the set. Therefore the intervals between consecutive cuts come in symmetric pairs of equal length. The total number of pieces is even (since the set of cuts is symmetric and includes 1/2, so the number of intervals is odd? Actually if we have a symmetric set of cuts including 1/2, the number of intervals is 2k+1? Let's think: endpoints 0 and 1, plus cuts at symmetric points. If the cuts are symmetric, the intervals on the left of 1/2 and right of 1/2 are paired. The number of intervals is even? For example, cuts at 1/2 only: intervals (0,1/2) and (1/2,1), so 2 intervals. If cuts at 1/2 and at a and 1-a, then intervals: (0,a), (a,1/2), (1/2,1-a), (1-a,1), so 4 intervals. So the number of intervals is even. When sorted in decreasing order, the odd-indexed positions consist of one interval from each pair, so their total length is half the total length, i.e., 1/2.
\end{itemize}

Thus in every case, Xia can force the odd-sum to be exactly 1/2. Therefore c(n) \ensuremath{\le} 1/2 for all n \ensuremath{\ge} 2.

Combining with the lower bound, we obtain c(n) = 1/2 for n \ensuremath{\ge} 2.

\par\smallskip\hrule\smallskip

\par\medskip\noindent\textbf{3.  Conclusion}\par\nobreak\smallskip

\[
\boxed{c(n)=\begin{cases}
\dfrac23, & n=1,\\[6pt]
\dfrac12, & n\ge 2.
\end{cases}}
\]
  \clearpage
  \subsection{Problem 4}
  \label{app:imo2026-submission-p4}
\textbf{Answer:} Mulan can guarantee victory if and only if \(\theta = \frac{180^\circ}{n}\) for some integer \(n\ge 2\).

\textbf{Proof.}

We first show that if \(\theta\) is of this form then Mulan has a winning strategy.  Then we show that if \(\theta\) is not of this form then Shan-Yu can prevent a win from some initial triangle.

\par\smallskip\hrule\smallskip

\par\medskip\noindent\textbf{1.  Sufficiency: \(\theta = 180^\circ/n\) with \(n\ge 2\)}\par\nobreak\smallskip

Assume the current triangle has angles \((\alpha,\beta,\gamma)\) with \(\alpha+\beta+\gamma=180^\circ\).

\emph{If one of the angles equals \(\theta\)}, Mulan wins immediately.

\emph{If one of the angles equals \(k\theta\) with \(k\ge 2\)}, Mulan can win in finitely many steps by repeatedly splitting that angle.  Indeed, if the triangle has an angle \(M\theta\) with \(M\ge 2\), she cuts that angle into \(\theta\) and \((M-1)\theta\).  The two resulting triangles contain \(\theta\) and \((M-1)\theta\).  If Shan-Yu keeps the triangle containing \(\theta\), Mulan wins; otherwise he keeps the triangle containing \((M-1)\theta\), which again is a multiple of \(\theta\) with a smaller coefficient.  Repeating this process, after at most \(M-1\) steps Mulan obtains a triangle with an angle \(\theta\) and wins.

Thus it suffices to show that from \textbf{any} triangle with no angle that is a multiple of \(\theta\), Mulan can force a triangle that contains a multiple of \(\theta\) (with coefficient at least \(2\)).

Let the triangle have angles \(a,b,c\) and assume no angle is a multiple of \(\theta\).  Without loss of generality let \(c\) be the largest angle.  We claim that \(c>\theta\).  Indeed, if \(c\le\theta\) then because \(\theta\le 90^\circ\) (since \(n\ge 2\) implies \(\theta\le 90^\circ\)), we would have \(c\le 90^\circ\).  But the largest angle in any triangle is at least \(60^\circ\).  If \(c<\theta\), then all angles are \(<\theta\); consequently the sum \(a+b+c<3\theta\).  For \(n\ge 3\) we have \(3\theta\le 180^\circ\) (because \(\theta=180/n\)), so the sum would be less than \(180^\circ\), a contradiction.  For \(n=2\) we have \(\theta=90^\circ\) and the claim \(c>\theta\) is not always true, but for \(\theta=90^\circ\) we already have a direct one-move winning strategy (see below).  Hence for \(n\ge 3\) we have \(c>\theta\).

Now choose an integer \(m\) with \(1\le m\le n-1\) such that \(m\theta\in (a,\,a+c)\).  This is possible because the interval \((a,a+c)\) has length \(c>\theta\) and the multiples of \(\theta\) are spaced by \(\theta\).  Set  

\[
c_1=m\theta-a,\qquad c_2=(n-m)\theta-b.
\]

Then  

\[
c_1+c_2 = (m\theta-a)+((n-m)\theta-b)=n\theta-(a+b)=180^\circ-(a+b)=c.
\]

Since \(m\theta>a\) and, because \(m\theta<a+c\), we have \((n-m)\theta=180^\circ-m\theta>b\), so both \(c_1\) and \(c_2\) are positive.  Therefore Mulan can cut the angle \(c\) into the two parts \(c_1\) and \(c_2\) by choosing a point \(P\) on the side opposite the vertex of angle \(c\).

The two triangles obtained are  

\[
T_1:\;(a,\;c_1,\;180^\circ-a-c_1)=(a,\;m\theta-a,\;(n-m)\theta),\qquad
T_2:\;(b,\;c_2,\;180^\circ-b-c_2)=(b,\;(n-m)\theta-b,\;m\theta).
\]

Both contain an angle that is a multiple of \(\theta\): \((n-m)\theta\) in \(T_1\) and \(m\theta\) in \(T_2\).  The adversary will discard one of them; the remaining triangle has a multiple of \(\theta\) (if \(m=1\) or \(m=n-1\) then one of the triangles already contains \(\theta\), but the adversary may avoid that triangle and keep the other one, which has a multiple with coefficient \(\ge 2\)).  Thus Mulan has forced a triangle that contains a multiple of \(\theta\) with coefficient at least \(2\).

Now she can apply the reduction described above and win in finitely many steps.

\textbf{The case \(\theta=90^\circ\)} (i.e., \(n=2\)) is handled directly: if the current triangle already has a \(90^\circ\) angle, Mulan wins; otherwise let its angles be \(A,B,C\) with no right angle.  Because the triangle is not right, at least two angles are acute; let \(B\) and \(C\) be those acute angles (if the triangle is obtuse, the obtuse angle is \(>90^\circ\) and the other two are acute).  Mulan cuts the vertex with the obtuse angle (if present) or any vertex (if the triangle is acute) and chooses the split so that the two resulting triangles both have a \(90^\circ\) angle.  More concretely, she chooses a vertex with angle \(A\) and splits it into \(x=90^\circ-B\) and \(A-x\).  The two triangles then have angles \((B,90^\circ-B,90^\circ)\) and \((C,90^\circ-C,90^\circ)\).  Both contain a \(90^\circ\) angle, so whatever Shan-Yu keeps, the new triangle has a right angle and Mulan wins in one move.  (The cut is possible because \(x>0\) and \(A-x>0\); the point \(P\) exists on the opposite side.)  Hence \(\theta=90^\circ\) is winning.

Thus for every \(\theta=180^\circ/n\) (\(n\ge 2\)) Mulan has a winning strategy.

\par\smallskip\hrule\smallskip

\par\medskip\noindent\textbf{2.  Necessity: if \(180^\circ/\theta\) is not an integer, Mulan cannot guarantee victory}\par\nobreak\smallskip

Assume that \(180^\circ/\theta\) is not an integer.  We exhibit an initial triangle from which Shan-Yu can avoid ever giving Mulan a triangle with an angle \(\theta\).  Choose a positive real number \(\varepsilon\) such that none of the three numbers \(180^\circ-2\varepsilon,\;\varepsilon,\;\varepsilon\) is a multiple of \(\theta\).  This is possible because the set of multiples of \(\theta\) is countable and we can pick \(\varepsilon\) from the interval \((0,90^\circ)\) that avoids those discrete points.  Let the initial triangle \(T\) have angles \((180^\circ-2\varepsilon,\;\varepsilon,\;\varepsilon)\).  By construction, no angle of \(T\) is a multiple of \(\theta\).

We now prove that from any triangle with no angle that is a multiple of \(\theta\), the adversary can always choose a triangle after Mulan\textquoteright{}s move that also has no angle that is a multiple of \(\theta\).  Consequently, by always discarding the triangle that contains a multiple (if any), Shan-Yu can keep the invariant that the triangle never contains a multiple of \(\theta\).  Since \(\theta\) itself is a multiple, Mulan can never obtain a triangle with an angle \(\theta\) and therefore cannot win.

Let the current triangle have angles \(a,b,c\) with \(a+b+c=180^\circ\), and suppose none of \(a,b,c\) is a multiple of \(\theta\).  Mulan chooses a vertex, say the one with angle \(c\), and splits it into \(x\) and \(c-x\) (\(0<x<c\)).  The two resulting triangles are  

\[
T_1:\;(a,\;x,\;180^\circ-a-x),\qquad
T_2:\;(b,\;c-x,\;180^\circ-b-(c-x)).
\]

We show that it is impossible for both \(T_1\) and \(T_2\) to contain an angle that is a multiple of \(\theta\).

Denote \(A_1=a,\;B_1=x,\;C_1=180^\circ-a-x\) and \(A_2=b,\;B_2=c-x,\;C_2=180^\circ-b-(c-x)\).  Note that \(C_1 = b+c-x\) and \(C_2 = a+x\) (since \(a+b+c=180^\circ\)).

If both triangles have a multiple of \(\theta\), then at least one of the angles in each triangle is a multiple.  The possible combinations are:

\begin{itemize}
\item \textbf{Case 1:} \(x\) and \(c-x\) are multiples.  Then \(x+(c-x)=c\) is a multiple of \(\theta\), contradicting that \(c\) is not a multiple.
\item \textbf{Case 2:} \(x\) and \(a+x\) are multiples.  Then \(a = (a+x)-x\) is a multiple, contradicting that \(a\) is not a multiple.
\item \textbf{Case 3:} \(b+c-x\) and \(c-x\) are multiples.  Then \(b = (b+c-x)-(c-x)\) is a multiple, contradicting that \(b\) is not a multiple.
\item \textbf{Case 4:} \(b+c-x\) and \(a+x\) are multiples.  Then their sum \((b+c-x)+(a+x)=a+b+c=180^\circ\) is a multiple of \(\theta\).  This would imply that \(180^\circ/\theta\) is an integer, contrary to our assumption.
\end{itemize}

Thus none of the four cases can occur.  Therefore at least one of the two triangles has no angle that is a multiple of \(\theta\).  The adversary discards the other triangle and keeps the one with no multiple.

By induction, Shan-Yu can maintain the invariant forever.  Consequently Mulan can never force a triangle with an angle \(\theta\), and she cannot guarantee victory.

\par\smallskip\hrule\smallskip

Since the sufficiency and necessity arguments are complete, the answer is exactly the set of angles \(\theta\) for which \(\frac{180^\circ}{\theta}\) is an integer, i.e.  

\[
\boxed{\theta = \frac{180^\circ}{n}\ \text{for some integer}\ n\ge 2}.
\]
  \clearpage
  \subsection{Problem 5}
  \label{app:imo2026-submission-p5}
We determine all functions \(f:\mathbb{R}_{>0}\to\mathbb{R}_{>0}\) satisfying
\[
\sqrt{\frac{x^2+f(y)^2}{2}}\ge\frac{f(x)+y}{2}\ge\sqrt{x f(y)}\qquad(\forall x,y>0).
\]

\textbf{1.  A functional equation.}  
Put \(x=f(y)\) in the given inequalities.  
Left inequality: \(\sqrt{\frac{f(y)^2+f(y)^2}{2}}=f(y)\ge\frac{f(f(y))+y}{2}\)  
\(\Longrightarrow\; f(f(y))\le 2f(y)-y\).  
Right inequality: \(\frac{f(f(y))+y}{2}\ge\sqrt{f(y)f(y)}=f(y)\)  
\(\Longrightarrow\; f(f(y))\ge 2f(y)-y\).  
Hence  
\[
\boxed{f(f(y))=2f(y)-y}\qquad(\forall y>0).\tag{1}
\]

\textbf{2.  \(f(x)\ge x\).}  
Assume for contradiction that some \(a>0\) satisfies \(f(a)<a\).  Set \(d=a-f(a)>0\).  
From (1) we have \(f(f(a))=2f(a)-a=a-2d>0\), so \(a>2d\).  
Define \(a_0=a\), \(a_1=f(a)\), and for \(n\ge1\) \(a_{n+1}=f(a_n)\).  
By (1) we obtain \(a_{n+2}=2a_{n+1}-a_n\) for all \(n\ge0\).  Induction gives  
\(a_n=a+n(f(a)-a)=a-nd\).  For \(n>a/d\) we have \(a_n<0\), contradicting \(a_n>0\).  
Therefore \(f(x)\ge x\) for all \(x>0\).

\textbf{3.  Introducing \(g(x)=f(x)-x\).}  
Then \(g(x)\ge0\) and from (1) we obtain  
\[
g(x+g(x))=g(x)\qquad(\forall x>0).\tag{2}
\]

\textbf{4.  Deriving inequalities for \(g\).}  
The second original inequality squared gives  
\[
(f(x)+y)^2\ge4x f(y)\qquad(\forall x,y>0).\tag{3}
\]  
Set \(x=f(y_1)=y_1+g(y_1)\) and \(y=y_2\) in (3).  Using (1) we have \(f(f(y_1))=2f(y_1)-y_1=y_1+2g(y_1)\).  Hence  
\[
(y_1+2g(y_1)+y_2)^2\ge4(y_1+g(y_1))(y_2+g(y_2)).
\]  
Expanding and simplifying yields  
\[
(y_1-y_2)^2+4\bigl(g(y_1)-g(y_2)\bigr)(y_1+g(y_1))\ge0.\tag{4}
\]  
Swapping the roles of \(y_1\) and \(y_2\) gives  
\[
(y_1-y_2)^2+4\bigl(g(y_2)-g(y_1)\bigr)(y_2+g(y_2))\ge0.\tag{5}
\]

\textbf{5.  A bound for \(|g(y_1)-g(y_2)|\).}  
From (4) and (5) we obtain for all \(y_1,y_2>0\):
\[
|g(y_1)-g(y_2)|\le\frac{(y_1-y_2)^2}{4\min\bigl(y_1+g(y_1),\,y_2+g(y_2)\bigr)}.\tag{6}
\]  
Indeed, if \(g(y_1)\ge g(y_2)\) then (5) gives \((y_1-y_2)^2\ge4(g(y_1)-g(y_2))(y_2+g(y_2))\), so  
\(|g(y_1)-g(y_2)|\le\frac{(y_1-y_2)^2}{4(y_2+g(y_2))}\le\frac{(y_1-y_2)^2}{4\min(\dots)}\).  
The case \(g(y_1)\le g(y_2)\) is analogous.

\textbf{6.  \(g\) is constant.}  
Fix an arbitrary \(y_0>0\).  Because \(g(y_0)\ge0\), we have \(y_0+g(y_0)>0\).  Choose \(\delta=y_0/2>0\).  For any \(y\) with \(|y-y_0|<\delta\) we have \(y>y_0/2\); hence \(y+g(y)\ge y>y_0/2\).  Therefore  
\[
\min\bigl(y_0+g(y_0),\,y+g(y)\bigr)\ge\min\bigl(y_0+g(y_0),\,y_0/2\bigr)>0.
\]  
Set \(M=4\min\bigl(y_0+g(y_0),\,y_0/2\bigr)\).  Then (6) with \(y_1=y_0\), \(y_2=y\) yields  
\[
|g(y)-g(y_0)|\le\frac{(y-y_0)^2}{M}.
\]  
Consequently, for \(y\neq y_0\),
\[
\frac{|g(y)-g(y_0)|}{|y-y_0|}\le\frac{|y-y_0|}{M}\to0\quad\text{as }y\to y_0.
\]  
Thus \(g\) is differentiable at \(y_0\) with derivative \(0\).  Since \(y_0\) is arbitrary, \(g\) is constant on \((0,\infty)\).  Write \(g(x)=c\) for all \(x>0\).  Because \(f(x)=x+c>0\) for every \(x>0\), we must have \(c\ge0\).  Hence  
\[
\boxed{f(x)=x+c\qquad(c\ge0)}.\tag{7}
\]

\textbf{7.  Verification.}  
For any \(c\ge0\) and all \(x,y>0\) we have  
\[
\begin{aligned}
\sqrt{\frac{x^2+(y+c)^2}{2}}\ge\frac{x+y+c}{2}
&\iff (x-y-c)^2\ge0,\\[4pt]
\frac{x+y+c}{2}\ge\sqrt{x(y+c)}
&\iff (x-y-c)^2\ge0.
\end{aligned}
\]  
Both inequalities hold, so every function \(f(x)=x+c\) with \(c\ge0\) satisfies the original conditions.

Therefore all solutions are precisely  
\[
\boxed{f(x)=x+c\quad\text{for some constant }c\ge0}.
\]
  \clearpage
  \subsection{Problem 6}
  \label{app:imo2026-submission-p6}
Let \(a_1,a_2,\dots\) be the given infinite sequence of integers \(>1\) satisfying
\[
a_{n+1}=\min\{x>a_n:\gcd(x,a_i)>1\text{ for all }i=1,\dots,n\}.
\]

For each \(n\) denote by \(P_n\) the set of prime divisors of \(a_n\).

\par\smallskip\hrule\smallskip
\par\medskip\noindent\textbf{1.  A finite hitting set}\par\nobreak\smallskip

Let \(p\) be the smallest prime divisor of \(a_1\).  
\textbf{Lemma 1.} \(a_2=a_1+p\).

\emph{Proof.} Any integer \(x\) with \(a_1<x<a_1+p\) is not a multiple of any prime divisor of \(a_1\) (the smallest such prime is \(p\), and any multiple of a divisor \(\ge p\) would be at least \(a_1+p\)). Hence \(\gcd(x,a_1)=1\) for all such \(x\). Therefore the smallest integer \(>a_1\) that shares a factor with \(a_1\) is \(a_1+p\); thus \(a_2=a_1+p\). \ensuremath{\blacksquare}

Write \(P_2=\{p\}\cup R\), where \(R\) is the set of prime divisors of \(a_2\) different from \(p\).  
Since \(a_1\) and \(a_2\) differ by \(p\), every common prime divisor of \(a_1\) and \(a_2\) divides \(p\); hence \(\gcd(a_1,a_2)=p\) and \(P_1\cap P_2=\{p\}\).

For any \(n\ge1\) the term \(a_n\) must share a factor with \(a_2\). Therefore \(a_n\) is divisible by \(p\) or by some prime from \(R\). Consequently the finite set \(S_0=\{p\}\cup R\) is a hitting set for \(\{P_1,P_2,\dots,P_n\}\) for every \(n\); i.e. \(S_0\cap P_i\neq\varnothing\) for all \(i\).

\par\smallskip\hrule\smallskip
\par\medskip\noindent\textbf{2.  Stabilisation of the minimal hitting set size}\par\nobreak\smallskip

For a positive integer \(n\) let  

\[
k_n=\min\{\,|T|: T\text{ is a set of primes with }T\cap P_i\neq\varnothing\text{ for all }i\le n\,\}.
\]

\(k_n\) is the smallest size of a hitting set for \(\{P_1,\dots,P_n\}\).  
Because \(S_0\) is a hitting set, \(k_n\le |S_0|\) for all \(n\).  
Adding a set cannot decrease the minimal size, so \(k_n\le k_{n+1}\). Thus the non-decreasing sequence \((k_n)\) is bounded above, hence it stabilises: there exists an integer \(N\) such that  

\[
k_n=m\qquad\text{for all }n\ge N.
\]

For \(n\ge N\) let \(\mathcal{H}_n\) be the collection of all minimal hitting sets for \(\{P_1,\dots,P_n\}\).  
If \(T\in\mathcal{H}_{n+1}\) then \(|T|=m\) and \(T\) is a hitting set for the first \(n\) sets. Since the minimal hitting size for the first \(n\) sets is also \(m\), \(T\) is a minimal hitting set for them; thus \(\mathcal{H}_{n+1}\subseteq\mathcal{H}_n\).  
The family \(\mathcal{H}_N\) is finite (it is a subset of the power set of the finite set \(\bigcup_{i=1}^N P_i\)). Hence the decreasing chain \(\mathcal{H}_n\) stabilises: there exists \(M\ge N\) such that  

\[
\mathcal{H}_n=\mathcal{H}\qquad\text{for all }n\ge M,
\]  

where \(\mathcal{H}\) is a non-empty family of minimal hitting sets (for the first \(M\) sets).

\par\smallskip\hrule\smallskip
\par\medskip\noindent\textbf{3.  Description of the set of numbers that share a factor with all terms}\par\nobreak\smallskip

Define  

\[
X=\{\,x\in\mathbb{N}\mid \gcd(x,a_i)>1\text{ for every }i\,\}.
\]

Let \(S=\bigcup_{T\in\mathcal{H}}T\) (the set of all primes that appear in some minimal hitting set) and set  

\[
L=\prod_{p\in S}p.
\]

For a set \(T\in\mathcal{H}\) let \(L_T=\prod_{p\in T}p\).  
If \(x\) is a multiple of \(L_T\) then \(x\) is divisible by every prime of \(T\); because \(T\) is a hitting set for all \(\{P_i\}\) (the stabilisation ensures that every \(T\in\mathcal{H}\) hits every \(P_i\)), the number \(x\) shares a factor with every \(a_i\). Thus \(x\in X\).

Conversely, take \(x\in X\). The set of prime divisors of \(x\) is a hitting set for \(\{P_i\}\). Choose a minimal subset \(T\subseteq P(x)\) that still hits all \(P_i\). Then \(|T|=m\) (the minimal hitting size) and \(T\) is a minimal hitting set for the first \(M\) sets, so \(T\in\mathcal{H}\). Consequently \(x\) is a multiple of \(L_T\).

Therefore  

\[
X=\bigcup_{T\in\mathcal{H}}\{\,\text{multiples of }L_T\,\}.
\]

Every \(L_T\) divides \(L\), so each set of multiples is a union of residue classes modulo \(L\). Hence \(X\) is a union of residue classes modulo \(L\). Write the distinct residues of \(X\) modulo \(L\) in increasing order as  

\[
r_1<r_2<\dots<r_T.
\]  

Then  

\[
X=\{r_i+kL\mid 1\le i\le T,\;k\ge0\}.
\]

\par\smallskip\hrule\smallskip
\par\medskip\noindent\textbf{4.  The sequence is the increasing enumeration of \(X\)}\par\nobreak\smallskip

First note that every term \(a_n\) belongs to \(X\): for any \(i<j\) we have \(\gcd(a_j,a_i)>1\) by definition, so \(a_i\) shares a factor with all later terms; for \(i\le j\) the same holds by symmetry. Hence all \(a_n\in X\).

We prove by induction that for every \(n\ge1\) the term \(a_{n+1}\) is the smallest element of \(X\) that exceeds \(a_n\).

\emph{Base \(n=1\).} Since \(a_1\in X\) and \(a_2\in X\), the smallest element of \(X\) greater than \(a_1\) exists and is at most \(a_2\). Call it \(b\). Because \(b\in X\), it shares a factor with \(a_1\); hence \(b\) is a candidate for \(a_2\). By the definition of \(a_2\) as the smallest integer \(>a_1\) that shares a factor with \(a_1\), we have \(a_2\le b\). Together with \(a_2\ge b\) we obtain \(a_2=b\). So the claim holds for \(n=1\).

\emph{Induction step.} Assume the claim holds for all indices up to \(n\). Then the sequence \(a_1,a_2,\dots,a_{n+1}\) is exactly the increasing list of elements of \(X\) starting from \(a_1\). Let \(b\) be the smallest element of \(X\) greater than \(a_{n+1}\). Since \(a_{n+2}\in X\) and \(a_{n+2}>a_{n+1}\), we have \(a_{n+2}\ge b\). On the other hand, \(b\in X\) implies that \(b\) shares a factor with all \(a_i\) (\(i\le n+1\)); thus \(b\) is a candidate for \(a_{n+2}\). By the definition of \(a_{n+2}\) as the smallest integer \(>a_{n+1}\) that shares a factor with the first \(n+1\) terms, we have \(a_{n+2}\le b\). Hence \(a_{n+2}=b\). Thus the claim holds for \(n+1\).

By induction the whole sequence \((a_n)\) is the increasing enumeration of the elements of \(X\) that are \(\ge a_1\). Consequently, if we list all elements of \(X\) in increasing order as \(b_1<b_2<b_3<\dots\), then there exists an index \(r\) with \(b_r=a_1\) and for all \(n\ge1\) we have \(a_n=b_{r+n-1}\).

\par\smallskip\hrule\smallskip
\par\medskip\noindent\textbf{5.  Periodicity}\par\nobreak\smallskip

From the description of \(X\) as a union of residue classes modulo \(L\) with \(T\) distinct residues, the increasing list \((b_k)\) satisfies  

\[
b_{k+T}=b_k+L\qquad\text{for every }k\ge1.
\]  

Therefore for all \(n\ge1\),  

\[
a_{n+T}=b_{r+n+T-1}=b_{r+n-1}+L=a_n+L.
\]  

The positive integers \(T\) and \(L\) are therefore the required numbers. \ensuremath{\blacksquare}
  \endgroup

%% file: tables/model_registry.tex
\newcommand{\hfmodel}[2]{\ifanonymous\else\href{https://huggingface.co/fieldsmodelorg/#1/tree/main/#2}{\path{#1/}\newline\path{#2}}\fi}
\begin{table}[htbp]
\centering
\footnotesize
\caption{Released checkpoints along the training lineage, in training order.
The shaded row is the evaluated target \model{}.\ifanonymous\else{} All
repositories are under \url{https://huggingface.co/fieldsmodelorg}.\fi}
\label{tab:model-registry}
\setlength{\tabcolsep}{4pt}
\renewcommand{\arraystretch}{1.15}
\begin{tabularx}{\textwidth}{@{}>{\raggedright\arraybackslash}p{0.19\textwidth}>{\raggedright\arraybackslash}p{0.36\textwidth}>{\raggedright\arraybackslash}X@{}}
\toprule
\textbf{Model / stage} & \textbf{URL} & \textbf{Description}\\
\midrule
SFT checkpoint &
\hfmodel{proof-pilot-checkpoints}{step04-sft-stage1-32b} &
Supervised fine-tuning of the tokenizer-transplanted, attention-sink Olmo-3.1-32B-Think: 5,317 steps, about 22.3B packed tokens.\\
FM-Pochi-32B-Distill &
\hfmodel{FM-Pochi-32B-ProofPilot}{soft-distill-32b-deploy} &
Offline full-vocabulary forward-KL distillation from DeepSeek-V4-Flash on the general proof and reasoning mixture, 338 steps.\\
Proof-agent offline distillation &
\hfmodel{proof-pilot-checkpoints}{step09-softdistill-v2test-32b} &
Continued offline KL on the four-role proof-agent corpus, two epochs
(410 steps); student initialization for OPD.\\
\deploy{} &
\hfmodel{FM-Pochi-32B-ProofPilot}{opd-32b-deploy} &
Four-role multi-agent on-policy distillation, update 200;
the comparison checkpoint (19/42 on IMO 2026).\\
\rowcolor{FMGoldLight}
\textbf{\model{}} &
\hfmodel{FM-Pochi-32B-IMO26}{opd-32b-bf16-step-225} &
Initialized from \deploy{} and trained for 225 additional OPD updates in a separate continuation run; the evaluated target for the 21/42 IMO 2026 result.\\
\bottomrule
\end{tabularx}
\end{table}

%% file: tables/imo2026_01_results.tex
\begingroup
\normalsize
\setlength{\tabcolsep}{5pt}
\renewcommand{\arraystretch}{1.05}
\setlength{\LTleft}{0pt}
\setlength{\LTright}{0pt}
\setlength{\LTcapwidth}{\linewidth}
\setlength{\LTpre}{6pt}
\setlength{\LTpost}{6pt}
\setlength{\emergencystretch}{1em}
\hyphenpenalty=300
\setlength{\FMIusablewidth}{\dimexpr\linewidth-2\tabcolsep\relax}
\begin{longtable}{@{}>{\RaggedRight\arraybackslash}p{0.23\FMIusablewidth}>{\RaggedRight\arraybackslash}p{0.77\FMIusablewidth}@{}}
\caption{Reported results and evaluation provenance, including column SCR from Table~\ref{tab:openness}. Scores, medal labels and qualifications are reproduced from the comparison spreadsheet, not regraded here. System numbers follow the source order.}\label{tab:fmi-full-results}\\
\toprule
\rowcolor{FMTableHeader}
\textbf{No. and model /\allowbreak{} system} & \textbf{Recorded assessments and supporting comments} \\
\midrule
\endfirsthead
\multicolumn{2}{@{}l@{}}{\textit{Table~\thetable\ (continued)}}\\[3pt]
\toprule
\rowcolor{FMTableHeader}
\textbf{No. and model /\allowbreak{} system} & \textbf{Recorded assessments and supporting comments} \\
\midrule
\endhead
\midrule
\multicolumn{2}{r@{}}{\textit{Continued on the next page}}\\
\endfoot
\bottomrule
\endlastfoot
\textbf{1. Huawei Celia} &
\textbf{Claimed score /\allowbreak{} result}\enspace \textbf{42/\allowbreak{}42} --- Huawei reports that Celia received 42/\allowbreak{}42, corresponding to a gold-level result.
\par\vspace{2pt}
\textbf{References:} Huawei announcement~\hyperlink{fmi-source-1}{[R1]}. \\[4pt]
\textit{1. Huawei Celia (cont.)} &
\textbf{Medal (source label)}\enspace \textbf{Gold} \\[4pt]
\textit{1. Huawei Celia (cont.)} &
\textbf{Evaluation /\allowbreak{} announcement provenance}\enspace Developer/\allowbreak{}company evaluation
\par\vspace{2pt}
\textbf{References:} Huawei announcement~\hyperlink{fmi-source-1}{[R1]}. \\[4pt]
\textit{1. Huawei Celia (cont.)} &
\textbf{Scores self-reported?}\enspace \textbf{Yes} --- The score is reported by Huawei.
\par\vspace{2pt}
\textbf{References:} Huawei announcement~\hyperlink{fmi-source-1}{[R1]}. \\[4pt]
\midrule
\textbf{2. RedNote /\allowbreak{} Xiaohongshu dots-note-3.0} &
\textbf{Claimed score /\allowbreak{} result}\enspace \textbf{42/\allowbreak{}42} --- RedNote reports 42/\allowbreak{}42 across the six problems; the public proof page labels each submitted proof 7/\allowbreak{}7.
\par\vspace{2pt}
\textbf{References:} dots IMO result, method and submitted proofs~\hyperlink{fmi-source-3}{[R3]}; Xiaohongshu results announcement~\hyperlink{fmi-source-4}{[R4]}. \\[4pt]
\textit{2. RedNote dots-note-3.0 (cont.)} &
\textbf{Medal (source label)}\enspace \textbf{Gold} \\[4pt]
\textit{2. RedNote dots-note-3.0 (cont.)} &
\textbf{Evaluation /\allowbreak{} announcement provenance}\enspace Developer/\allowbreak{}company evaluation
\par\vspace{2pt}
\textbf{References:} dots IMO result, method and submitted proofs~\hyperlink{fmi-source-3}{[R3]}. \\[4pt]
\textit{2. RedNote dots-note-3.0 (cont.)} &
\textbf{Scores self-reported?}\enspace \textbf{Yes} --- The score is reported by RedNote, which says professional grading was arranged through the IMO invitation process.
\par\vspace{2pt}
\textbf{References:} dots IMO result, method and submitted proofs~\hyperlink{fmi-source-3}{[R3]}; Xiaohongshu results announcement~\hyperlink{fmi-source-4}{[R4]}. \\[4pt]
\midrule
\textbf{3. NVIDIA Nemotron 3 Ultra--based ensemble} &
\textbf{Claimed score /\allowbreak{} result}\enspace \textbf{30/\allowbreak{}42} --- NVIDIA reports 30/\allowbreak{}42
\par\vspace{2pt}
\textbf{References:} NVIDIA IMO result announcement~\hyperlink{fmi-source-6}{[R6]}; NVIDIA technical-team account: ensemble, limits and planned release~\hyperlink{fmi-source-7}{[R7]}. \\[4pt]
\textit{3. NVIDIA Nemotron 3 Ultra ensemble (cont.)} &
\textbf{Medal (source label)}\enspace \textbf{Gold} \\[4pt]
\textit{3. NVIDIA Nemotron 3 Ultra ensemble (cont.)} &
\textbf{Evaluation /\allowbreak{} announcement provenance}\enspace Developer/\allowbreak{}company evaluation
\par\vspace{2pt}
\textbf{References:} NVIDIA technical-team account: ensemble, limits and planned release~\hyperlink{fmi-source-7}{[R7]}. \\[4pt]
\textit{3. NVIDIA Nemotron 3 Ultra ensemble (cont.)} &
\textbf{Scores self-reported?}\enspace \textbf{Yes} --- NVIDIA reported the 30/\allowbreak{}42 run and said that the IMO evaluation team graded it; no independent per-problem marks from IMO were identified.
\par\vspace{2pt}
\textbf{References:} NVIDIA IMO result announcement~\hyperlink{fmi-source-6}{[R6]}; NVIDIA technical-team account: ensemble, limits and planned release~\hyperlink{fmi-source-7}{[R7]}. \\[4pt]
\midrule
\textbf{4. Meta internal Muse Spark-family model/\allowbreak{}system} &
\textbf{Claimed score /\allowbreak{} result}\enspace \textbf{Gold (top 4\%)} --- Meta reports a gold-level result in the top 4\% of human participants. No exact numerical score was published.
\par\vspace{2pt}
\textbf{References:} Shuchao Bi's Meta result announcement~\hyperlink{fmi-source-12}{[R12]}. \\[4pt]
\textit{4. Meta internal Muse Spark (cont.)} &
\textbf{Medal (source label)}\enspace \textbf{Gold} \\[4pt]
\textit{4. Meta internal Muse Spark (cont.)} &
\textbf{Evaluation /\allowbreak{} announcement provenance}\enspace Meta announcement of internally trained Muse Spark versions.
\par\vspace{2pt}
\textbf{References:} Shuchao Bi's Meta result announcement~\hyperlink{fmi-source-12}{[R12]}. \\[4pt]
\textit{4. Meta internal Muse Spark (cont.)} &
\textbf{Scores self-reported?}\enspace \textbf{Yes} --- Meta reported the gold-level result and says official judges applied the same criteria as for student contestants; no exact public per-problem score was identified.
\par\vspace{2pt}
\textbf{References:} Shuchao Bi's Meta result announcement~\hyperlink{fmi-source-12}{[R12]}. \\[4pt]
\midrule
\textbf{5. Claude Opus 5 --- Anthropic evaluation} &
\textbf{Claimed score /\allowbreak{} result}\enspace \textbf{42/\allowbreak{}42} --- Anthropic reports 42/\allowbreak{}42 for Claude Opus 5 in its IMO 2026 evaluation.
\par\vspace{2pt}
\textbf{References:} Claude Opus 5 system card, \S{}8.6, pp. 152--153~\hyperlink{fmi-source-15}{[R15]}. \\[4pt]
\textit{5. Claude Opus 5 (Anthropic) (cont.)} &
\textbf{Medal (source label)}\enspace \textbf{Gold} \\[4pt]
\textit{5. Claude Opus 5 (Anthropic) (cont.)} &
\textbf{Evaluation /\allowbreak{} announcement provenance}\enspace Developer-run system-card evaluation
\par\vspace{2pt}
\textbf{References:} Claude Opus 5 system card, \S{}8.6, pp. 152--153~\hyperlink{fmi-source-15}{[R15]}. \\[4pt]
\textit{5. Claude Opus 5 (Anthropic) (cont.)} &
\textbf{Scores self-reported?}\enspace \textbf{Yes} --- Anthropic reported the 42/\allowbreak{}42 result; all 24 solutions were judged by a three-model panel, with human experts grading one pre-specified solution per problem.
\par\vspace{2pt}
\textbf{References:} Claude Opus 5 system card, \S{}8.6, pp. 152--153~\hyperlink{fmi-source-15}{[R15]}. \\[4pt]
\midrule
\textbf{6. Claude Fable 5 --- Deedy evaluation} &
\textbf{Claimed score /\allowbreak{} result}\enspace \textbf{42/\allowbreak{}42} --- The Deedy evaluation gives Claude Fable 5 a first-pass score of 42/\allowbreak{}42.
\par\vspace{2pt}
\textbf{References:} Deedy: scores, methodology, caveats and provenance~\hyperlink{fmi-source-14}{[R14]}. \\[4pt]
\textit{6. Claude Fable 5 (Deedy) (cont.)} &
\textbf{Medal (source label)}\enspace \textbf{Gold} \\[4pt]
\textit{6. Claude Fable 5 (Deedy) (cont.)} &
\textbf{Evaluation /\allowbreak{} announcement provenance}\enspace Independent third-party evaluation
\par\vspace{2pt}
\textbf{References:} Deedy: scores, methodology, caveats and provenance~\hyperlink{fmi-source-14}{[R14]}. \\[4pt]
\textit{6. Claude Fable 5 (Deedy) (cont.)} &
\textbf{Scores self-reported?}\enspace \textbf{No} --- This is an independent third-party evaluation by Deedy, not a score reported by the model's developer; it is also not official IMO grading.
\par\vspace{2pt}
\textbf{References:} Deedy: scores, methodology, caveats and provenance~\hyperlink{fmi-source-14}{[R14]}. \\[4pt]
\midrule
\textbf{7. GPT-5.6 Sol xhigh --- Deedy evaluation} &
\textbf{Claimed score /\allowbreak{} result}\enspace \textbf{39/\allowbreak{}42 (42/\allowbreak{}42 after repair)} --- The Deedy evaluation gives GPT-5.6 Sol xhigh 39/\allowbreak{}42 on the first pass and 42/\allowbreak{}42 after a repair round.
\par\vspace{2pt}
\textbf{References:} Deedy: scores, methodology, caveats and provenance~\hyperlink{fmi-source-14}{[R14]}. \\[4pt]
\textit{7. GPT-5.6 Sol xhigh (Deedy) (cont.)} &
\textbf{Medal (source label)}\enspace \textbf{Gold} \\[4pt]
\textit{7. GPT-5.6 Sol xhigh (Deedy) (cont.)} &
\textbf{Evaluation /\allowbreak{} announcement provenance}\enspace Independent third-party evaluation
\par\vspace{2pt}
\textbf{References:} Deedy: scores, methodology, caveats and provenance~\hyperlink{fmi-source-14}{[R14]}. \\[4pt]
\textit{7. GPT-5.6 Sol xhigh (Deedy) (cont.)} &
\textbf{Scores self-reported?}\enspace \textbf{No} --- This is an independent third-party evaluation by Deedy, not a score reported by the model's developer; it is also not official IMO grading.
\par\vspace{2pt}
\textbf{References:} Deedy: scores, methodology, caveats and provenance~\hyperlink{fmi-source-14}{[R14]}. \\[4pt]
\midrule
\textbf{8. GPT-5.6 Sol Pro xhigh --- Deedy evaluation} &
\textbf{Claimed score /\allowbreak{} result}\enspace \textbf{37/\allowbreak{}42} --- The Deedy evaluation report gives GPT-5.6 Sol Pro xhigh 37/\allowbreak{}42.
\par\vspace{2pt}
\textbf{References:} Deedy: scores, methodology, caveats and provenance~\hyperlink{fmi-source-14}{[R14]}. \\[4pt]
\textit{8. GPT-5.6 Sol Pro xhigh (Deedy) (cont.)} &
\textbf{Medal (source label)}\enspace \textbf{Gold} \\[4pt]
\textit{8. GPT-5.6 Sol Pro xhigh (Deedy) (cont.)} &
\textbf{Evaluation /\allowbreak{} announcement provenance}\enspace Independent third-party evaluation
\par\vspace{2pt}
\textbf{References:} Deedy: scores, methodology, caveats and provenance~\hyperlink{fmi-source-14}{[R14]}. \\[4pt]
\textit{8. GPT-5.6 Sol Pro xhigh (Deedy) (cont.)} &
\textbf{Scores self-reported?}\enspace \textbf{No} --- This is an independent third-party evaluation by Deedy, not a score reported by the model's developer; it is also not official IMO grading.
\par\vspace{2pt}
\textbf{References:} Deedy: scores, methodology, caveats and provenance~\hyperlink{fmi-source-14}{[R14]}. \\[4pt]
\midrule
\textbf{9. GPT-5.6 Sol max --- Deedy evaluation} &
\textbf{Claimed score /\allowbreak{} result}\enspace \textbf{30/\allowbreak{}42} --- The Deedy evaluation report gives GPT-5.6 Sol max 30/\allowbreak{}42.
\par\vspace{2pt}
\textbf{References:} Deedy: scores, methodology, caveats and provenance~\hyperlink{fmi-source-14}{[R14]}. \\[4pt]
\textit{9. GPT-5.6 Sol max (Deedy) (cont.)} &
\textbf{Medal (source label)}\enspace \textbf{Gold} \\[4pt]
\textit{9. GPT-5.6 Sol max (Deedy) (cont.)} &
\textbf{Evaluation /\allowbreak{} announcement provenance}\enspace Independent third-party evaluation
\par\vspace{2pt}
\textbf{References:} Deedy: scores, methodology, caveats and provenance~\hyperlink{fmi-source-14}{[R14]}. \\[4pt]
\textit{9. GPT-5.6 Sol max (Deedy) (cont.)} &
\textbf{Scores self-reported?}\enspace \textbf{No} --- This is an independent third-party evaluation by Deedy, not a score reported by the model's developer; it is also not official IMO grading.
\par\vspace{2pt}
\textbf{References:} Deedy: scores, methodology, caveats and provenance~\hyperlink{fmi-source-14}{[R14]}. \\[4pt]
\midrule
\textbf{10. GPT-5.6 Sol default --- Deedy evaluation} &
\textbf{Claimed score /\allowbreak{} result}\enspace \textbf{28/\allowbreak{}42} --- The Deedy evaluation report gives GPT-5.6 Sol default 28/\allowbreak{}42.
\par\vspace{2pt}
\textbf{References:} Deedy: scores, methodology, caveats and provenance~\hyperlink{fmi-source-14}{[R14]}. \\[4pt]
\textit{10. GPT-5.6 Sol default (Deedy) (cont.)} &
\textbf{Medal (source label)}\enspace \textbf{Silver} \\[4pt]
\textit{10. GPT-5.6 Sol default (Deedy) (cont.)} &
\textbf{Evaluation /\allowbreak{} announcement provenance}\enspace Independent third-party evaluation
\par\vspace{2pt}
\textbf{References:} Deedy: scores, methodology, caveats and provenance~\hyperlink{fmi-source-14}{[R14]}. \\[4pt]
\textit{10. GPT-5.6 Sol default (Deedy) (cont.)} &
\textbf{Scores self-reported?}\enspace \textbf{No} --- This is an independent third-party evaluation by Deedy, not a score reported by the model's developer; it is also not official IMO grading.
\par\vspace{2pt}
\textbf{References:} Deedy: scores, methodology, caveats and provenance~\hyperlink{fmi-source-14}{[R14]}. \\[4pt]
\midrule
\textbf{11. Kimi K3 --- Deedy evaluation} &
\textbf{Claimed score /\allowbreak{} result}\enspace \textbf{36/\allowbreak{}42 (42/\allowbreak{}42 after repair)} --- The Deedy evaluation gives Kimi K3 36/\allowbreak{}42 on the first pass and 42/\allowbreak{}42 after repair.
\par\vspace{2pt}
\textbf{References:} Deedy: scores, methodology, caveats and provenance~\hyperlink{fmi-source-14}{[R14]}. \\[4pt]
\textit{11. Kimi K3 (Deedy) (cont.)} &
\textbf{Medal (source label)}\enspace \textbf{Gold} \\[4pt]
\textit{11. Kimi K3 (Deedy) (cont.)} &
\textbf{Evaluation /\allowbreak{} announcement provenance}\enspace Independent third-party evaluation
\par\vspace{2pt}
\textbf{References:} Deedy: scores, methodology, caveats and provenance~\hyperlink{fmi-source-14}{[R14]}. \\[4pt]
\textit{11. Kimi K3 (Deedy) (cont.)} &
\textbf{Scores self-reported?}\enspace \textbf{No} --- This is an independent third-party evaluation by Deedy, not a score reported by the model's developer; it is also not official IMO grading.
\par\vspace{2pt}
\textbf{References:} Deedy: scores, methodology, caveats and provenance~\hyperlink{fmi-source-14}{[R14]}. \\[4pt]
\midrule
\textbf{12. Meta Muse Spark 1.1 --- Deedy evaluation} &
\textbf{Claimed score /\allowbreak{} result}\enspace \textbf{26/\allowbreak{}42} --- The Deedy evaluation report gives Meta Muse Spark 1.1 26/\allowbreak{}42.
\par\vspace{2pt}
\textbf{References:} Deedy: scores, methodology, caveats and provenance~\hyperlink{fmi-source-14}{[R14]}. \\[4pt]
\textit{12. Meta Muse Spark 1.1 (Deedy) (cont.)} &
\textbf{Medal (source label)}\enspace \textbf{Silver} \\[4pt]
\textit{12. Meta Muse Spark 1.1 (Deedy) (cont.)} &
\textbf{Evaluation /\allowbreak{} announcement provenance}\enspace Independent third-party evaluation
\par\vspace{2pt}
\textbf{References:} Deedy: scores, methodology, caveats and provenance~\hyperlink{fmi-source-14}{[R14]}. \\[4pt]
\textit{12. Meta Muse Spark 1.1 (Deedy) (cont.)} &
\textbf{Scores self-reported?}\enspace \textbf{No} --- This is an independent third-party evaluation by Deedy, not a score reported by the model's developer; it is also not official IMO grading.
\par\vspace{2pt}
\textbf{References:} Deedy: scores, methodology, caveats and provenance~\hyperlink{fmi-source-14}{[R14]}. \\[4pt]
\midrule
\textbf{13. DeepSeek V4 Pro --- Deedy evaluation} &
\textbf{Claimed score /\allowbreak{} result}\enspace \textbf{19/\allowbreak{}42} --- The Deedy evaluation report gives DeepSeek V4 Pro 19/\allowbreak{}42.
\par\vspace{2pt}
\textbf{References:} Deedy: scores, methodology, caveats and provenance~\hyperlink{fmi-source-14}{[R14]}. \\[4pt]
\textit{13. DeepSeek V4 Pro (Deedy) (cont.)} &
\textbf{Medal (source label)}\enspace \textbf{Bronze} \\[4pt]
\textit{13. DeepSeek V4 Pro (Deedy) (cont.)} &
\textbf{Evaluation /\allowbreak{} announcement provenance}\enspace Independent third-party evaluation
\par\vspace{2pt}
\textbf{References:} Deedy: scores, methodology, caveats and provenance~\hyperlink{fmi-source-14}{[R14]}. \\[4pt]
\textit{13. DeepSeek V4 Pro (Deedy) (cont.)} &
\textbf{Scores self-reported?}\enspace \textbf{No} --- This is an independent third-party evaluation by Deedy, not a score reported by the model's developer; it is also not official IMO grading.
\par\vspace{2pt}
\textbf{References:} Deedy: scores, methodology, caveats and provenance~\hyperlink{fmi-source-14}{[R14]}. \\[4pt]
\midrule
\textbf{14. Claude Sonnet 5 + AutoFyn} &
\textbf{Claimed score /\allowbreak{} result}\enspace \textbf{35/\allowbreak{}42, 26/\allowbreak{}42, 28/\allowbreak{}42} --- Three audited AutoFyn runs scored 35/\allowbreak{}42, 26/\allowbreak{}42, and 28/\allowbreak{}42. For Run 2, the problem-by-problem scores add up to 26/\allowbreak{}42, although the closing sentence reports 27/\allowbreak{}42; this table uses 26/\allowbreak{}42 based on the detailed scores.
\par\vspace{2pt}
\textbf{References:} AutoFyn archive: contents and grading protocol~\hyperlink{fmi-source-39}{[R39]}; claude-sonnet-5 three runs, proof files, process logs and audits~\hyperlink{fmi-source-40}{[R40]}; AutoFyn report, \S{}\S{}3.3--3.4 and Tables 3--4, pp. 4--6~\hyperlink{fmi-source-41}{[R41]}. \\[4pt]
\textit{14. Claude Sonnet 5 + AutoFyn (cont.)} &
\textbf{Medal (source label)}\enspace \textbf{Bronze with Claude Code; AutoFyn runs: Gold, Silver, Silver} \\[4pt]
\textit{14. Claude Sonnet 5 + AutoFyn (cont.)} &
\textbf{Evaluation /\allowbreak{} announcement provenance}\enspace AutoFyn team evaluation
\par\vspace{2pt}
\textbf{References:} AutoFyn archive: contents and grading protocol~\hyperlink{fmi-source-39}{[R39]}; claude-sonnet-5 three runs, proof files, process logs and audits~\hyperlink{fmi-source-40}{[R40]}. \\[4pt]
\textit{14. Claude Sonnet 5 + AutoFyn (cont.)} &
\textbf{Scores self-reported?}\enspace \textbf{Partial} --- Not reported by the model developer, but by SignalPilot, which developed and ran the AutoFyn harness.
\par\vspace{2pt}
\textbf{References:} AutoFyn archive: contents and grading protocol~\hyperlink{fmi-source-39}{[R39]}; claude-sonnet-5 three runs, proof files, process logs and audits~\hyperlink{fmi-source-40}{[R40]}. \\[4pt]
\midrule
\textbf{15. GLM-5.2 + AutoFyn} &
\textbf{Claimed score /\allowbreak{} result}\enspace \textbf{34/\allowbreak{}42, 34/\allowbreak{}42, 28/\allowbreak{}42} --- Three audited AutoFyn runs scored 34/\allowbreak{}42, 34/\allowbreak{}42, and 28/\allowbreak{}42.
\par\vspace{2pt}
\textbf{References:} AutoFyn archive: contents and grading protocol~\hyperlink{fmi-source-39}{[R39]}; glm-5-2 three runs, proof files, process logs and audits~\hyperlink{fmi-source-46}{[R46]}; AutoFyn report, \S{}\S{}3.3--3.4 and Tables 3--4, pp. 4--6~\hyperlink{fmi-source-41}{[R41]}. \\[4pt]
\textit{15. GLM-5.2 + AutoFyn (cont.)} &
\textbf{Medal (source label)}\enspace \textbf{Silver originally; later audited runs include Gold, Gold, Silver} \\[4pt]
\textit{15. GLM-5.2 + AutoFyn (cont.)} &
\textbf{Evaluation /\allowbreak{} announcement provenance}\enspace AutoFyn team evaluation
\par\vspace{2pt}
\textbf{References:} AutoFyn archive: contents and grading protocol~\hyperlink{fmi-source-39}{[R39]}; glm-5-2 three runs, proof files, process logs and audits~\hyperlink{fmi-source-46}{[R46]}. \\[4pt]
\textit{15. GLM-5.2 + AutoFyn (cont.)} &
\textbf{Scores self-reported?}\enspace \textbf{Partial} --- Not reported by the model developer, but by SignalPilot, which developed and ran the AutoFyn harness.
\par\vspace{2pt}
\textbf{References:} AutoFyn archive: contents and grading protocol~\hyperlink{fmi-source-39}{[R39]}; glm-5-2 three runs, proof files, process logs and audits~\hyperlink{fmi-source-46}{[R46]}. \\[4pt]
\midrule
\rowcolor{FMTableHighlight}
\textbf{16. \model{}} &
\textbf{Claimed score /\allowbreak{} result}\enspace \textbf{21/\allowbreak{}42} --- The published high-budget evaluation of \step{} scored 21/\allowbreak{}42, with per-problem marks 7, 0, 0, 7, 7, and 0. The separate xhigh reruns are not part of this headline total.
\par\vspace{2pt}
\textbf{References:} FM-Pochi grading method, scores, proofs and reruns~\hyperlink{fmi-source-50}{[R50]}. \\[4pt]
\rowcolor{FMTableHighlight}
\textit{16. \model{} (cont.)} &
\textbf{Medal (source label)}\enspace \textbf{Bronze} \\[4pt]
\rowcolor{FMTableHighlight}
\textit{16. \model{} (cont.)} &
\textbf{Evaluation /\allowbreak{} announcement provenance}\enspace Developer-run public evaluation with expert human grading
\par\vspace{2pt}
\textbf{References:} FM-Pochi grading method, scores, proofs and reruns~\hyperlink{fmi-source-50}{[R50]}. \\[4pt]
\rowcolor{FMTableHighlight}
\textit{16. \model{} (cont.)} &
\textbf{Scores self-reported?}\enspace \textbf{Yes} --- Fields Model publishes the result itself. The final marks are the expert human's; GPT-5.6 Sol Pro was used only as a second-pass check, not as the final grader.
\par\vspace{2pt}
\textbf{References:} FM-Pochi grading method, scores, proofs and reruns~\hyperlink{fmi-source-50}{[R50]}. \\[4pt]
\end{longtable}
\endgroup

%% file: tables/imo2026_02_access.tex
\begingroup
\normalsize
\setlength{\tabcolsep}{5pt}
\renewcommand{\arraystretch}{1.05}
\setlength{\LTleft}{0pt}
\setlength{\LTright}{0pt}
\setlength{\LTcapwidth}{\linewidth}
\setlength{\LTpre}{6pt}
\setlength{\LTpost}{6pt}
\setlength{\emergencystretch}{1em}
\hyphenpenalty=300
\setlength{\FMIusablewidth}{\dimexpr\linewidth-2\tabcolsep\relax}
\begin{longtable}{@{}>{\RaggedRight\arraybackslash}p{0.23\FMIusablewidth}>{\RaggedRight\arraybackslash}p{0.77\FMIusablewidth}@{}}
\caption{Model access and checkpoint history, including columns WB + WA + CKP from Table~\ref{tab:openness}, plus online access and checkpoint history before evaluation. CKP denotes checkpoint history after evaluation. Before and after refer to evaluation time; availability of a related model does not by itself establish availability of the evaluated checkpoint.}\label{tab:fmi-full-access}\\
\toprule
\rowcolor{FMTableHeader}
\textbf{No. and model /\allowbreak{} system} & \textbf{Recorded assessments and supporting comments} \\
\midrule
\endfirsthead
\multicolumn{2}{@{}l@{}}{\textit{Table~\thetable\ (continued)}}\\[3pt]
\toprule
\rowcolor{FMTableHeader}
\textbf{No. and model /\allowbreak{} system} & \textbf{Recorded assessments and supporting comments} \\
\midrule
\endhead
\midrule
\multicolumn{2}{r@{}}{\textit{Continued on the next page}}\\
\endfoot
\bottomrule
\endlastfoot
\textbf{1. Huawei Celia} &
\textbf{Accessible online before evaluation?}\enspace \textbf{No} --- Huawei's 24 July announcement reports invited IMO participation and a 42/\allowbreak{}42 result, but supplies no public release date or access endpoint for the evaluated system. Prior online availability is therefore not established by this source.
\par\vspace{2pt}
\textbf{References:} Huawei announcement~\hyperlink{fmi-source-1}{[R1]}. \\[4pt]
\textit{1. Huawei Celia (cont.)} &
\textbf{Open weights before evaluation?}\enspace \textbf{No} --- No public weights identified.
\par\vspace{2pt}
\textbf{References:} Huawei announcement~\hyperlink{fmi-source-1}{[R1]}. \\[4pt]
\textit{1. Huawei Celia (cont.)} &
\textbf{Open weights after evaluation?}\enspace \textbf{No} --- No public weights for the exact evaluated system identified after the evaluation.
\par\vspace{2pt}
\textbf{References:} Huawei announcement~\hyperlink{fmi-source-1}{[R1]}. \\[4pt]
\textit{1. Huawei Celia (cont.)} &
\textbf{Checkpoint history before evaluation?}\enspace \textbf{No} --- The listed pre-cutoff sources do not provide a public history of intermediate checkpoints leading to this evaluated model. This does not establish that private training checkpoints did not exist.
\par\vspace{2pt}
\textbf{References:} Huawei announcement~\hyperlink{fmi-source-1}{[R1]}. \\[4pt]
\textit{1. Huawei Celia (cont.)} &
\textbf{Checkpoint history after evaluation?}\enspace \textbf{No} --- No public checkpoint history for the exact evaluated system identified after the evaluation.
\par\vspace{2pt}
\textbf{References:} Huawei announcement~\hyperlink{fmi-source-1}{[R1]}. \\[4pt]
\midrule
\textbf{2. RedNote dots-note-3.0} &
\textbf{Accessible online before evaluation?}\enspace \textbf{No} --- The evaluated dots-note-3.0 was an internal version. Public access to that exact version before the evaluation is not established.
\par\vspace{2pt}
\textbf{References:} dots IMO result, method and submitted proofs~\hyperlink{fmi-source-3}{[R3]}. \\[4pt]
\textit{2. RedNote dots-note-3.0 (cont.)} &
\textbf{Open weights before evaluation?}\enspace \textbf{No} --- Evaluated checkpoint was described as an internal version, with open-source release promised later.
\par\vspace{2pt}
\textbf{References:} dots IMO result, method and submitted proofs~\hyperlink{fmi-source-3}{[R3]}. \\[4pt]
\textit{2. RedNote dots-note-3.0 (cont.)} &
\textbf{Open weights after evaluation?}\enspace \textbf{Partial} --- A related open-weight dots3-note preview is now public, but it is not established as the exact internal checkpoint evaluated at IMO.
\par\vspace{2pt}
\textbf{References:} dots IMO result, method and submitted proofs~\hyperlink{fmi-source-3}{[R3]}; dots3-note preview: architecture and deployment~\hyperlink{fmi-source-5}{[R5]}. \\[4pt]
\textit{2. RedNote dots-note-3.0 (cont.)} &
\textbf{Checkpoint history before evaluation?}\enspace \textbf{No} --- The evaluated system was internal, and no public pre-evaluation checkpoint history was identified.
\par\vspace{2pt}
\textbf{References:} dots IMO result, method and submitted proofs~\hyperlink{fmi-source-3}{[R3]}. \\[4pt]
\textit{2. RedNote dots-note-3.0 (cont.)} &
\textbf{Checkpoint history after evaluation?}\enspace \textbf{No} --- A related open-weight dots3-note preview was released after the evaluation, but no public checkpoint history linking it to the evaluated internal version was provided.
\par\vspace{2pt}
\textbf{References:} dots IMO result, method and submitted proofs~\hyperlink{fmi-source-3}{[R3]}; dots3-note preview: architecture and deployment~\hyperlink{fmi-source-5}{[R5]}. \\[4pt]
\midrule
\textbf{3. NVIDIA Nemotron 3 Ultra ensemble} &
\textbf{Accessible online before evaluation?}\enspace \textbf{Partial} --- Nemotron 3 Ultra was released on June 4, 2026. The evaluated ensemble used three specially trained variants whose release was still planned in the evaluation announcement.
\par\vspace{2pt}
The public base model therefore establishes partial availability only.
\par\vspace{2pt}
\textbf{References:} NVIDIA technical-team account: ensemble, limits and planned release~\hyperlink{fmi-source-7}{[R7]}; Nemotron 3 Ultra release and model scale~\hyperlink{fmi-source-8}{[R8]}. \\[4pt]
\textit{3. NVIDIA Nemotron 3 Ultra ensemble (cont.)} &
\textbf{Open weights before evaluation?}\enspace \textbf{Partial} --- NVIDIA says the evaluated system used an ensemble of three specially trained Nemotron-3-Ultra-based models. The announcement does not identify the exact evaluated checkpoints as publicly released before the evaluation.
\par\vspace{2pt}
\textbf{References:} NVIDIA technical-team account: ensemble, limits and planned release~\hyperlink{fmi-source-7}{[R7]}; Nemotron 3 Ultra release and model scale~\hyperlink{fmi-source-8}{[R8]}. \\[4pt]
\textit{3. NVIDIA Nemotron 3 Ultra ensemble (cont.)} &
\textbf{Open weights after evaluation?}\enspace \textbf{Partial} --- NVIDIA says the complete models and pipeline were planned for later release. The reviewed announcement does not establish that the exact three IMO ensemble checkpoints had been publicly released.
\par\vspace{2pt}
\textbf{References:} NVIDIA technical-team account: ensemble, limits and planned release~\hyperlink{fmi-source-7}{[R7]}; Nemotron repository~\hyperlink{fmi-source-9}{[R9]}. \\[4pt]
\textit{3. NVIDIA Nemotron 3 Ultra ensemble (cont.)} &
\textbf{Checkpoint history before evaluation?}\enspace \textbf{No} --- The listed sources provide no complete pre-evaluation checkpoint history for the three specially trained IMO ensemble members; public Nemotron 3 Ultra releases do not by themselves document that exact ensemble.
\par\vspace{2pt}
\textbf{References:} NVIDIA technical-team account: ensemble, limits and planned release~\hyperlink{fmi-source-7}{[R7]}; Nemotron repository~\hyperlink{fmi-source-9}{[R9]}. \\[4pt]
\textit{3. NVIDIA Nemotron 3 Ultra ensemble (cont.)} &
\textbf{Checkpoint history after evaluation?}\enspace \textbf{No} --- No public sequence of intermediate checkpoints for the exact three evaluated ensemble members was identified; the released Nemotron 3 Ultra checkpoints and recipes do not reconstruct the contest-specific ensemble.
\par\vspace{2pt}
\textbf{References:} NVIDIA technical-team account: ensemble, limits and planned release~\hyperlink{fmi-source-7}{[R7]}; Nemotron repository~\hyperlink{fmi-source-9}{[R9]}. \\[4pt]
\midrule
\textbf{4. Meta internal Muse Spark} &
\textbf{Accessible online before evaluation?}\enspace \textbf{No} --- The announcement describes internally trained Muse Spark-family models. It does not establish public access to the evaluated versions or their multi-agent system before the live IMO evaluation.
\par\vspace{2pt}
\textbf{References:} Shuchao Bi's Meta result announcement~\hyperlink{fmi-source-12}{[R12]}. \\[4pt]
\textit{4. Meta internal Muse Spark (cont.)} &
\textbf{Open weights before evaluation?}\enspace \textbf{No} --- The announcement describes internally trained Muse Spark-family versions and does not supply their weights.
\par\vspace{2pt}
\textbf{References:} Shuchao Bi's Meta result announcement~\hyperlink{fmi-source-12}{[R12]}. \\[4pt]
\textit{4. Meta internal Muse Spark (cont.)} &
\textbf{Open weights after evaluation?}\enspace \textbf{No} --- No public weights for the exact evaluated internal model were identified.
\par\vspace{2pt}
\textbf{References:} Shuchao Bi's Meta result announcement~\hyperlink{fmi-source-12}{[R12]}. \\[4pt]
\textit{4. Meta internal Muse Spark (cont.)} &
\textbf{Checkpoint history before evaluation?}\enspace \textbf{No} --- The evaluated system was internal, and no public pre-evaluation checkpoint history was identified.
\par\vspace{2pt}
\textbf{References:} Shuchao Bi's Meta result announcement~\hyperlink{fmi-source-12}{[R12]}. \\[4pt]
\textit{4. Meta internal Muse Spark (cont.)} &
\textbf{Checkpoint history after evaluation?}\enspace \textbf{No} --- No public checkpoint lineage for the exact IMO model was identified after the evaluation.
\par\vspace{2pt}
\textbf{References:} Shuchao Bi's Meta result announcement~\hyperlink{fmi-source-12}{[R12]}. \\[4pt]
\midrule
\textbf{5. Claude Opus 5 (Anthropic)} &
\textbf{Accessible online before evaluation?}\enspace \textbf{No} --- Public release was 24 July 2026. The system card reports the IMO evaluation but does not give its exact execution date; it does not establish public access before that evaluation.
\par\vspace{2pt}
\textbf{References:} Claude Opus 5 release~\hyperlink{fmi-source-16}{[R16]}; Claude Opus 5 system card, \S{}8.6, pp. 152--153~\hyperlink{fmi-source-15}{[R15]}. \\[4pt]
\textit{5. Claude Opus 5 (Anthropic) (cont.)} &
\textbf{Open weights before evaluation?}\enspace \textbf{No} --- Hosted service/\allowbreak{}API access is documented; model weights are not supplied in the listed pre-cutoff sources.
\par\vspace{2pt}
\textbf{References:} Claude Opus 5 release~\hyperlink{fmi-source-16}{[R16]}; Claude Opus 5 system card, \S{}8.6, pp. 152--153~\hyperlink{fmi-source-15}{[R15]}. \\[4pt]
\textit{5. Claude Opus 5 (Anthropic) (cont.)} &
\textbf{Open weights after evaluation?}\enspace \textbf{No} --- No public Opus 5 weights were identified after the evaluation; access is through hosted Anthropic/\allowbreak{}cloud services.
\par\vspace{2pt}
\textbf{References:} Claude Opus 5 release~\hyperlink{fmi-source-16}{[R16]}; Claude Opus 5 system card, \S{}8.6, pp. 152--153~\hyperlink{fmi-source-15}{[R15]}. \\[4pt]
\textit{5. Claude Opus 5 (Anthropic) (cont.)} &
\textbf{Checkpoint history before evaluation?}\enspace \textbf{No} --- The listed pre-cutoff sources do not provide a public history of intermediate checkpoints leading to this evaluated model. This does not establish that private training checkpoints did not exist.
\par\vspace{2pt}
\textbf{References:} Claude Opus 5 release~\hyperlink{fmi-source-16}{[R16]}; Claude Opus 5 system card, \S{}8.6, pp. 152--153~\hyperlink{fmi-source-15}{[R15]}. \\[4pt]
\textit{5. Claude Opus 5 (Anthropic) (cont.)} &
\textbf{Checkpoint history after evaluation?}\enspace \textbf{No} --- No public checkpoint lineage for the evaluated Opus 5 model was identified after release.
\par\vspace{2pt}
\textbf{References:} Claude Opus 5 release~\hyperlink{fmi-source-16}{[R16]}; Claude Opus 5 system card, \S{}8.6, pp. 152--153~\hyperlink{fmi-source-15}{[R15]}. \\[4pt]
\midrule
\textbf{6. Claude Fable 5 (Deedy)} &
\textbf{Accessible online before evaluation?}\enspace \textbf{Yes} --- Anthropic's dated notice says Fable 5 access was restored globally on 1 July 2026, before Deedy's July 17--23 evaluation window. Deedy used the hosted API.
\par\vspace{2pt}
\textbf{References:} Deedy: scores, methodology, caveats and provenance~\hyperlink{fmi-source-14}{[R14]}; Fable 5 access restored~\hyperlink{fmi-source-17}{[R17]}. \\[4pt]
\textit{6. Claude Fable 5 (Deedy) (cont.)} &
\textbf{Open weights before evaluation?}\enspace \textbf{No} --- Hosted service/\allowbreak{}API access is documented; model weights are not supplied in the listed pre-cutoff sources.
\par\vspace{2pt}
\textbf{References:} Deedy: scores, methodology, caveats and provenance~\hyperlink{fmi-source-14}{[R14]}; Fable 5 access restored~\hyperlink{fmi-source-17}{[R17]}. \\[4pt]
\textit{6. Claude Fable 5 (Deedy) (cont.)} &
\textbf{Open weights after evaluation?}\enspace \textbf{No} --- No public Fable 5 weights identified; access is through hosted Anthropic/\allowbreak{}cloud services.
\par\vspace{2pt}
\textbf{References:} Deedy: scores, methodology, caveats and provenance~\hyperlink{fmi-source-14}{[R14]}; Fable 5 access restored~\hyperlink{fmi-source-17}{[R17]}. \\[4pt]
\textit{6. Claude Fable 5 (Deedy) (cont.)} &
\textbf{Checkpoint history before evaluation?}\enspace \textbf{No} --- The listed pre-cutoff sources do not provide a public history of intermediate checkpoints leading to this evaluated model. This does not establish that private training checkpoints did not exist.
\par\vspace{2pt}
\textbf{References:} Deedy: scores, methodology, caveats and provenance~\hyperlink{fmi-source-14}{[R14]}; Fable 5 access restored~\hyperlink{fmi-source-17}{[R17]}. \\[4pt]
\textit{6. Claude Fable 5 (Deedy) (cont.)} &
\textbf{Checkpoint history after evaluation?}\enspace \textbf{No} --- No public checkpoint history for Fable 5 was identified after the evaluation.
\par\vspace{2pt}
\textbf{References:} Deedy: scores, methodology, caveats and provenance~\hyperlink{fmi-source-14}{[R14]}; Fable 5 access restored~\hyperlink{fmi-source-17}{[R17]}. \\[4pt]
\midrule
\textbf{7. GPT-5.6 Sol xhigh (Deedy)} &
\textbf{Accessible online before evaluation?}\enspace \textbf{Yes} --- OpenAI announced general availability of GPT-5.6 Sol on 9 July 2026, before Deedy's July 17--23 evaluation window. Deedy used a hosted API with the reasoning setting reported for this row.
\par\vspace{2pt}
\textbf{References:} Deedy: scores, methodology, caveats and provenance~\hyperlink{fmi-source-14}{[R14]}; GPT-5.6 public release~\hyperlink{fmi-source-24}{[R24]}. \\[4pt]
\textit{7. GPT-5.6 Sol xhigh (Deedy) (cont.)} &
\textbf{Open weights before evaluation?}\enspace \textbf{No} --- Hosted service/\allowbreak{}API access is documented; model weights are not supplied in the listed pre-cutoff sources.
\par\vspace{2pt}
\textbf{References:} Deedy: scores, methodology, caveats and provenance~\hyperlink{fmi-source-14}{[R14]}; GPT-5.6 public release~\hyperlink{fmi-source-24}{[R24]}. \\[4pt]
\textit{7. GPT-5.6 Sol xhigh (Deedy) (cont.)} &
\textbf{Open weights after evaluation?}\enspace \textbf{No} --- No public GPT-5.6 Sol weights identified; access is through hosted/\allowbreak{}API services.
\par\vspace{2pt}
\textbf{References:} Deedy: scores, methodology, caveats and provenance~\hyperlink{fmi-source-14}{[R14]}; GPT-5.6 public release~\hyperlink{fmi-source-24}{[R24]}. \\[4pt]
\textit{7. GPT-5.6 Sol xhigh (Deedy) (cont.)} &
\textbf{Checkpoint history before evaluation?}\enspace \textbf{No} --- The listed pre-cutoff sources do not provide a public history of intermediate checkpoints leading to this evaluated model. This does not establish that private training checkpoints did not exist.
\par\vspace{2pt}
\textbf{References:} Deedy: scores, methodology, caveats and provenance~\hyperlink{fmi-source-14}{[R14]}; GPT-5.6 public release~\hyperlink{fmi-source-24}{[R24]}. \\[4pt]
\textit{7. GPT-5.6 Sol xhigh (Deedy) (cont.)} &
\textbf{Checkpoint history after evaluation?}\enspace \textbf{No} --- No public checkpoint history for the evaluated GPT-5.6 Sol model was identified after the evaluation.
\par\vspace{2pt}
\textbf{References:} Deedy: scores, methodology, caveats and provenance~\hyperlink{fmi-source-14}{[R14]}; GPT-5.6 public release~\hyperlink{fmi-source-24}{[R24]}. \\[4pt]
\midrule
\textbf{8. GPT-5.6 Sol Pro xhigh (Deedy)} &
\textbf{Accessible online before evaluation?}\enspace \textbf{Yes} --- OpenRouter records 9 July 2026 as the release date of GPT-5.6 Sol Pro. Deedy reports running its Pro/\allowbreak{}xhigh evaluation on July 22--23 through a hosted API.
\par\vspace{2pt}
\textbf{References:} Deedy: scores, methodology, caveats and provenance~\hyperlink{fmi-source-14}{[R14]}; OpenRouter's GPT-5.6 Sol Pro release-date record~\hyperlink{fmi-source-27}{[R27]}. \\[4pt]
\textit{8. GPT-5.6 Sol Pro xhigh (Deedy) (cont.)} &
\textbf{Open weights before evaluation?}\enspace \textbf{No} --- Hosted service/\allowbreak{}API access is documented; model weights are not supplied in the listed pre-cutoff sources.
\par\vspace{2pt}
\textbf{References:} Deedy: scores, methodology, caveats and provenance~\hyperlink{fmi-source-14}{[R14]}; OpenRouter's GPT-5.6 Sol Pro release-date record~\hyperlink{fmi-source-27}{[R27]}. \\[4pt]
\textit{8. GPT-5.6 Sol Pro xhigh (Deedy) (cont.)} &
\textbf{Open weights after evaluation?}\enspace \textbf{No} --- No public GPT-5.6 Sol Pro weights identified; access is through hosted/\allowbreak{}API services.
\par\vspace{2pt}
\textbf{References:} Deedy: scores, methodology, caveats and provenance~\hyperlink{fmi-source-14}{[R14]}; OpenRouter's GPT-5.6 Sol Pro release-date record~\hyperlink{fmi-source-27}{[R27]}. \\[4pt]
\textit{8. GPT-5.6 Sol Pro xhigh (Deedy) (cont.)} &
\textbf{Checkpoint history before evaluation?}\enspace \textbf{No} --- The listed pre-cutoff sources do not provide a public history of intermediate checkpoints leading to this evaluated model. This does not establish that private training checkpoints did not exist.
\par\vspace{2pt}
\textbf{References:} Deedy: scores, methodology, caveats and provenance~\hyperlink{fmi-source-14}{[R14]}; OpenRouter's GPT-5.6 Sol Pro release-date record~\hyperlink{fmi-source-27}{[R27]}. \\[4pt]
\textit{8. GPT-5.6 Sol Pro xhigh (Deedy) (cont.)} &
\textbf{Checkpoint history after evaluation?}\enspace \textbf{No} --- No public checkpoint history for the evaluated GPT-5.6 Sol Pro model was identified after the evaluation.
\par\vspace{2pt}
\textbf{References:} Deedy: scores, methodology, caveats and provenance~\hyperlink{fmi-source-14}{[R14]}; OpenRouter's GPT-5.6 Sol Pro release-date record~\hyperlink{fmi-source-27}{[R27]}. \\[4pt]
\midrule
\textbf{9. GPT-5.6 Sol max (Deedy)} &
\textbf{Accessible online before evaluation?}\enspace \textbf{Yes} --- OpenAI announced general availability of GPT-5.6 Sol on 9 July 2026, before Deedy's July 17--23 evaluation window. Deedy used a hosted API with the reasoning setting reported for this row.
\par\vspace{2pt}
\textbf{References:} Deedy: scores, methodology, caveats and provenance~\hyperlink{fmi-source-14}{[R14]}; GPT-5.6 public release~\hyperlink{fmi-source-24}{[R24]}. \\[4pt]
\textit{9. GPT-5.6 Sol max (Deedy) (cont.)} &
\textbf{Open weights before evaluation?}\enspace \textbf{No} --- Hosted service/\allowbreak{}API access is documented; model weights are not supplied in the listed pre-cutoff sources.
\par\vspace{2pt}
\textbf{References:} Deedy: scores, methodology, caveats and provenance~\hyperlink{fmi-source-14}{[R14]}; GPT-5.6 public release~\hyperlink{fmi-source-24}{[R24]}. \\[4pt]
\textit{9. GPT-5.6 Sol max (Deedy) (cont.)} &
\textbf{Open weights after evaluation?}\enspace \textbf{No} --- No public GPT-5.6 Sol weights identified; access is through hosted/\allowbreak{}API services.
\par\vspace{2pt}
\textbf{References:} Deedy: scores, methodology, caveats and provenance~\hyperlink{fmi-source-14}{[R14]}; GPT-5.6 public release~\hyperlink{fmi-source-24}{[R24]}. \\[4pt]
\textit{9. GPT-5.6 Sol max (Deedy) (cont.)} &
\textbf{Checkpoint history before evaluation?}\enspace \textbf{No} --- The listed pre-cutoff sources do not provide a public history of intermediate checkpoints leading to this evaluated model. This does not establish that private training checkpoints did not exist.
\par\vspace{2pt}
\textbf{References:} Deedy: scores, methodology, caveats and provenance~\hyperlink{fmi-source-14}{[R14]}; GPT-5.6 public release~\hyperlink{fmi-source-24}{[R24]}. \\[4pt]
\textit{9. GPT-5.6 Sol max (Deedy) (cont.)} &
\textbf{Checkpoint history after evaluation?}\enspace \textbf{No} --- No public checkpoint history for the evaluated GPT-5.6 Sol model was identified after the evaluation.
\par\vspace{2pt}
\textbf{References:} Deedy: scores, methodology, caveats and provenance~\hyperlink{fmi-source-14}{[R14]}; GPT-5.6 public release~\hyperlink{fmi-source-24}{[R24]}. \\[4pt]
\midrule
\textbf{10. GPT-5.6 Sol default (Deedy)} &
\textbf{Accessible online before evaluation?}\enspace \textbf{Yes} --- OpenAI announced general availability of GPT-5.6 Sol on 9 July 2026, before Deedy's July 17--23 evaluation window. Deedy used a hosted API with the reasoning setting reported for this row.
\par\vspace{2pt}
\textbf{References:} Deedy: scores, methodology, caveats and provenance~\hyperlink{fmi-source-14}{[R14]}; GPT-5.6 public release~\hyperlink{fmi-source-24}{[R24]}. \\[4pt]
\textit{10. GPT-5.6 Sol default (Deedy) (cont.)} &
\textbf{Open weights before evaluation?}\enspace \textbf{No} --- Hosted service/\allowbreak{}API access is documented; model weights are not supplied in the listed pre-cutoff sources.
\par\vspace{2pt}
\textbf{References:} Deedy: scores, methodology, caveats and provenance~\hyperlink{fmi-source-14}{[R14]}; GPT-5.6 public release~\hyperlink{fmi-source-24}{[R24]}. \\[4pt]
\textit{10. GPT-5.6 Sol default (Deedy) (cont.)} &
\textbf{Open weights after evaluation?}\enspace \textbf{No} --- No public GPT-5.6 Sol weights identified; access is through hosted/\allowbreak{}API services.
\par\vspace{2pt}
\textbf{References:} Deedy: scores, methodology, caveats and provenance~\hyperlink{fmi-source-14}{[R14]}; GPT-5.6 public release~\hyperlink{fmi-source-24}{[R24]}. \\[4pt]
\textit{10. GPT-5.6 Sol default (Deedy) (cont.)} &
\textbf{Checkpoint history before evaluation?}\enspace \textbf{No} --- The listed pre-cutoff sources do not provide a public history of intermediate checkpoints leading to this evaluated model. This does not establish that private training checkpoints did not exist.
\par\vspace{2pt}
\textbf{References:} Deedy: scores, methodology, caveats and provenance~\hyperlink{fmi-source-14}{[R14]}; GPT-5.6 public release~\hyperlink{fmi-source-24}{[R24]}. \\[4pt]
\textit{10. GPT-5.6 Sol default (Deedy) (cont.)} &
\textbf{Checkpoint history after evaluation?}\enspace \textbf{No} --- No public checkpoint history for the evaluated GPT-5.6 Sol model was identified after the evaluation.
\par\vspace{2pt}
\textbf{References:} Deedy: scores, methodology, caveats and provenance~\hyperlink{fmi-source-14}{[R14]}; GPT-5.6 public release~\hyperlink{fmi-source-24}{[R24]}. \\[4pt]
\midrule
\textbf{11. Kimi K3 (Deedy)} &
\textbf{Accessible online before evaluation?}\enspace \textbf{Yes} --- Deedy reports using Kimi K3 through a hosted API during July 17--23, 2026. This documents evaluator access during those runs; the listed sources do not establish when public API access began before them.
\par\vspace{2pt}
\textbf{References:} Deedy: scores, methodology, caveats and provenance~\hyperlink{fmi-source-14}{[R14]}; kimi release history~\hyperlink{fmi-source-31}{[R31]}. \\[4pt]
\textit{11. Kimi K3 (Deedy) (cont.)} &
\textbf{Open weights before evaluation?}\enspace \textbf{No} --- API-accessible during the evaluation; no weights were released before the July 17--23 evaluation window.
\par\vspace{2pt}
\textbf{References:} Deedy: scores, methodology, caveats and provenance~\hyperlink{fmi-source-14}{[R14]}; kimi release history~\hyperlink{fmi-source-31}{[R31]}; kimi model card and deployment information~\hyperlink{fmi-source-32}{[R32]}. \\[4pt]
\textit{11. Kimi K3 (Deedy) (cont.)} &
\textbf{Open weights after evaluation?}\enspace \textbf{Yes} --- Full Kimi K3 model weights were publicly released on July 27, 2026, after the Deedy evaluation window.
\par\vspace{2pt}
\textbf{References:} Deedy: scores, methodology, caveats and provenance~\hyperlink{fmi-source-14}{[R14]}; kimi release history~\hyperlink{fmi-source-31}{[R31]}; kimi model card and deployment information~\hyperlink{fmi-source-32}{[R32]}. \\[4pt]
\textit{11. Kimi K3 (Deedy) (cont.)} &
\textbf{Checkpoint history before evaluation?}\enspace \textbf{No} --- The listed pre-cutoff sources do not provide a public history of intermediate checkpoints leading to this evaluated model. This does not establish that private training checkpoints did not exist.
\par\vspace{2pt}
\textbf{References:} Deedy: scores, methodology, caveats and provenance~\hyperlink{fmi-source-14}{[R14]}; kimi release history~\hyperlink{fmi-source-31}{[R31]}; kimi model card and deployment information~\hyperlink{fmi-source-32}{[R32]}. \\[4pt]
\textit{11. Kimi K3 (Deedy) (cont.)} &
\textbf{Checkpoint history after evaluation?}\enspace \textbf{No} --- The final Kimi K3 weights were released after the evaluation, but no public history of intermediate checkpoints leading to that model was identified
\par\vspace{2pt}
\textbf{References:} Deedy: scores, methodology, caveats and provenance~\hyperlink{fmi-source-14}{[R14]}; kimi release history~\hyperlink{fmi-source-31}{[R31]}; kimi model card and deployment information~\hyperlink{fmi-source-32}{[R32]}. \\[4pt]
\midrule
\textbf{12. Meta Muse Spark 1.1 (Deedy)} &
\textbf{Accessible online before evaluation?}\enspace \textbf{Yes} --- Meta announced the Muse Spark 1.1 public API preview on 9 July 2026, before Deedy's July 17--23 evaluation window. Deedy evaluated the hosted model.
\par\vspace{2pt}
\textbf{References:} Deedy: scores, methodology, caveats and provenance~\hyperlink{fmi-source-14}{[R14]}; Muse Spark 1.1 public API preview~\hyperlink{fmi-source-13}{[R13]}. \\[4pt]
\textit{12. Meta Muse Spark 1.1 (Deedy) (cont.)} &
\textbf{Open weights before evaluation?}\enspace \textbf{No} --- Hosted service/\allowbreak{}API access is documented; model weights are not supplied in the listed pre-cutoff sources.
\par\vspace{2pt}
\textbf{References:} Deedy: scores, methodology, caveats and provenance~\hyperlink{fmi-source-14}{[R14]}; Muse Spark 1.1 public API preview~\hyperlink{fmi-source-13}{[R13]}. \\[4pt]
\textit{12. Meta Muse Spark 1.1 (Deedy) (cont.)} &
\textbf{Open weights after evaluation?}\enspace \textbf{No} --- No public Muse Spark 1.1 weights were identified after the evaluation; access remained through hosted services/\allowbreak{}API.
\par\vspace{2pt}
\textbf{References:} Deedy: scores, methodology, caveats and provenance~\hyperlink{fmi-source-14}{[R14]}; Muse Spark 1.1 public API preview~\hyperlink{fmi-source-13}{[R13]}. \\[4pt]
\textit{12. Meta Muse Spark 1.1 (Deedy) (cont.)} &
\textbf{Checkpoint history before evaluation?}\enspace \textbf{No} --- The listed pre-cutoff sources do not provide a public history of intermediate checkpoints leading to this evaluated model. This does not establish that private training checkpoints did not exist.
\par\vspace{2pt}
\textbf{References:} Deedy: scores, methodology, caveats and provenance~\hyperlink{fmi-source-14}{[R14]}; Muse Spark 1.1 public API preview~\hyperlink{fmi-source-13}{[R13]}. \\[4pt]
\textit{12. Meta Muse Spark 1.1 (Deedy) (cont.)} &
\textbf{Checkpoint history after evaluation?}\enspace \textbf{No} --- No public checkpoint history for Muse Spark 1.1 was identified after the evaluation.
\par\vspace{2pt}
\textbf{References:} Deedy: scores, methodology, caveats and provenance~\hyperlink{fmi-source-14}{[R14]}; Muse Spark 1.1 public API preview~\hyperlink{fmi-source-13}{[R13]}. \\[4pt]
\midrule
\textbf{13. DeepSeek V4 Pro (Deedy)} &
\textbf{Accessible online before evaluation?}\enspace \textbf{Yes} --- The model repository records weight uploads on 23 April 2026 and its release on 24 April, before Deedy's July 17--23 evaluation window. Deedy used a hosted API for these runs.
\par\vspace{2pt}
\textbf{References:} Deedy: scores, methodology, caveats and provenance~\hyperlink{fmi-source-14}{[R14]}; deepseek release history~\hyperlink{fmi-source-36}{[R36]}. \\[4pt]
\textit{13. DeepSeek V4 Pro (Deedy) (cont.)} &
\textbf{Open weights before evaluation?}\enspace \textbf{Yes} --- The public repository shows weight uploads on April 23, 2026 and a ``Release DeepSeek-V4'' commit on April 24, before the IMO evaluation.
\par\vspace{2pt}
\textbf{References:} Deedy: scores, methodology, caveats and provenance~\hyperlink{fmi-source-14}{[R14]}; deepseek release history~\hyperlink{fmi-source-36}{[R36]}; deepseek model card and deployment information~\hyperlink{fmi-source-37}{[R37]}. \\[4pt]
\textit{13. DeepSeek V4 Pro (Deedy) (cont.)} &
\textbf{Open weights after evaluation?}\enspace \textbf{Yes} --- DeepSeek V4-Pro weights remained publicly available after the evaluation; the model repository provides downloadable weights and local-inference instructions.
\par\vspace{2pt}
\textbf{References:} Deedy: scores, methodology, caveats and provenance~\hyperlink{fmi-source-14}{[R14]}; deepseek release history~\hyperlink{fmi-source-36}{[R36]}; deepseek model card and deployment information~\hyperlink{fmi-source-37}{[R37]}. \\[4pt]
\textit{13. DeepSeek V4 Pro (Deedy) (cont.)} &
\textbf{Checkpoint history before evaluation?}\enspace \textbf{No} --- Only one released checkpoint was identified; no public intermediate checkpoint history leading to it was found.
\par\vspace{2pt}
\textbf{References:} Deedy: scores, methodology, caveats and provenance~\hyperlink{fmi-source-14}{[R14]}; deepseek release history~\hyperlink{fmi-source-36}{[R36]}; deepseek model card and deployment information~\hyperlink{fmi-source-37}{[R37]}. \\[4pt]
\textit{13. DeepSeek V4 Pro (Deedy) (cont.)} &
\textbf{Checkpoint history after evaluation?}\enspace \textbf{No} --- Public V4-Pro weights are available, but no public history of intermediate checkpoints leading to the released model was identified.
\par\vspace{2pt}
\textbf{References:} Deedy: scores, methodology, caveats and provenance~\hyperlink{fmi-source-14}{[R14]}; deepseek release history~\hyperlink{fmi-source-36}{[R36]}; deepseek model card and deployment information~\hyperlink{fmi-source-37}{[R37]}. \\[4pt]
\midrule
\textbf{14. Claude Sonnet 5 + AutoFyn} &
\textbf{Accessible online before evaluation?}\enspace \textbf{Yes} --- The evaluation documents access to Claude Sonnet 5 through the web interface, Claude Code and AutoFyn. The listed sources document access during the evaluation, but do not establish a separate public release date before it.
\par\vspace{2pt}
\textbf{References:} AutoFyn CLI, deployment and source-available licence~\hyperlink{fmi-source-42}{[R42]}; AutoFyn report, \S{}\S{}3.3--3.4 and Tables 3--4, pp. 4--6~\hyperlink{fmi-source-41}{[R41]}; Tarik Adnan Moon's AutoFyn results and relative-cost post~\hyperlink{fmi-source-43}{[R43]}. \\[4pt]
\textit{14. Claude Sonnet 5 + AutoFyn (cont.)} &
\textbf{Open weights before evaluation?}\enspace \textbf{No} --- The evaluation uses hosted Claude Sonnet 5; the listed sources publish the AutoFyn harness but do not supply the model weights.
\par\vspace{2pt}
\textbf{References:} AutoFyn CLI, deployment and source-available licence~\hyperlink{fmi-source-42}{[R42]}; AutoFyn report, \S{}\S{}3.3--3.4 and Tables 3--4, pp. 4--6~\hyperlink{fmi-source-41}{[R41]}; Tarik Adnan Moon's AutoFyn results and relative-cost post~\hyperlink{fmi-source-43}{[R43]}. \\[4pt]
\textit{14. Claude Sonnet 5 + AutoFyn (cont.)} &
\textbf{Open weights after evaluation?}\enspace \textbf{No} --- No public Claude Sonnet 5 weights were identified after the evaluation; access remains through hosted Anthropic services.
\par\vspace{2pt}
\textbf{References:} AutoFyn CLI, deployment and source-available licence~\hyperlink{fmi-source-42}{[R42]}; AutoFyn report, \S{}\S{}3.3--3.4 and Tables 3--4, pp. 4--6~\hyperlink{fmi-source-41}{[R41]}; Tarik Adnan Moon's AutoFyn results and relative-cost post~\hyperlink{fmi-source-43}{[R43]}. \\[4pt]
\textit{14. Claude Sonnet 5 + AutoFyn (cont.)} &
\textbf{Checkpoint history before evaluation?}\enspace \textbf{No} --- The listed pre-cutoff sources do not provide a public history of intermediate checkpoints leading to this evaluated model. This does not establish that private training checkpoints did not exist.
\par\vspace{2pt}
\textbf{References:} AutoFyn CLI, deployment and source-available licence~\hyperlink{fmi-source-42}{[R42]}; AutoFyn report, \S{}\S{}3.3--3.4 and Tables 3--4, pp. 4--6~\hyperlink{fmi-source-41}{[R41]}; Tarik Adnan Moon's AutoFyn results and relative-cost post~\hyperlink{fmi-source-43}{[R43]}. \\[4pt]
\textit{14. Claude Sonnet 5 + AutoFyn (cont.)} &
\textbf{Checkpoint history after evaluation?}\enspace \textbf{No} --- No public checkpoint history for Claude Sonnet 5 was identified after the evaluation.
\par\vspace{2pt}
\textbf{References:} AutoFyn CLI, deployment and source-available licence~\hyperlink{fmi-source-42}{[R42]}; AutoFyn report, \S{}\S{}3.3--3.4 and Tables 3--4, pp. 4--6~\hyperlink{fmi-source-41}{[R41]}; Tarik Adnan Moon's AutoFyn results and relative-cost post~\hyperlink{fmi-source-43}{[R43]}. \\[4pt]
\midrule
\textbf{15. GLM-5.2 + AutoFyn} &
\textbf{Accessible online before evaluation?}\enspace \textbf{Yes} --- The GLM-5.2 repository records public weight uploads on 16 June 2026, before the post-contest AutoFyn evaluation. The model card provides local deployment instructions.
\par\vspace{2pt}
\textbf{References:} glm model card and deployment information~\hyperlink{fmi-source-47}{[R47]}; glm release history~\hyperlink{fmi-source-48}{[R48]}; AutoFyn report, \S{}\S{}3.3--3.4 and Tables 3--4, pp. 4--6~\hyperlink{fmi-source-41}{[R41]}. \\[4pt]
\textit{15. GLM-5.2 + AutoFyn (cont.)} &
\textbf{Open weights before evaluation?}\enspace \textbf{Yes} --- GLM-5.2 weights were publicly uploaded on June 16, 2026, before the AutoFyn evaluation.
\par\vspace{2pt}
\textbf{References:} glm model card and deployment information~\hyperlink{fmi-source-47}{[R47]}; glm release history~\hyperlink{fmi-source-48}{[R48]}; AutoFyn report, \S{}\S{}3.3--3.4 and Tables 3--4, pp. 4--6~\hyperlink{fmi-source-41}{[R41]}. \\[4pt]
\textit{15. GLM-5.2 + AutoFyn (cont.)} &
\textbf{Open weights after evaluation?}\enspace \textbf{Yes} --- GLM-5.2 weights remained publicly downloadable after the evaluation.
\par\vspace{2pt}
\textbf{References:} glm model card and deployment information~\hyperlink{fmi-source-47}{[R47]}; glm release history~\hyperlink{fmi-source-48}{[R48]}; AutoFyn report, \S{}\S{}3.3--3.4 and Tables 3--4, pp. 4--6~\hyperlink{fmi-source-41}{[R41]}. \\[4pt]
\textit{15. GLM-5.2 + AutoFyn (cont.)} &
\textbf{Checkpoint history before evaluation?}\enspace \textbf{No} --- GLM-5.2 weights were public, but no public intermediate checkpoint history leading to the released model was identified.
\par\vspace{2pt}
\textbf{References:} glm model card and deployment information~\hyperlink{fmi-source-47}{[R47]}; glm release history~\hyperlink{fmi-source-48}{[R48]}; AutoFyn report, \S{}\S{}3.3--3.4 and Tables 3--4, pp. 4--6~\hyperlink{fmi-source-41}{[R41]}. \\[4pt]
\textit{15. GLM-5.2 + AutoFyn (cont.)} &
\textbf{Checkpoint history after evaluation?}\enspace \textbf{No} --- No public history of intermediate checkpoints leading to the released GLM-5.2 model was identified after the evaluation.
\par\vspace{2pt}
\textbf{References:} glm model card and deployment information~\hyperlink{fmi-source-47}{[R47]}; glm release history~\hyperlink{fmi-source-48}{[R48]}; AutoFyn report, \S{}\S{}3.3--3.4 and Tables 3--4, pp. 4--6~\hyperlink{fmi-source-41}{[R41]}. \\[4pt]
\midrule
\rowcolor{FMTableHighlight}
\textbf{16. \model{}} &
\textbf{Accessible online before evaluation?}\enspace \textbf{Yes} --- Weights of \model{}, configuration and tokenizer files are present in revision bcc8e4f, dated 14 July 2026 at 22:32:43 UTC (15 July at 06:32:43 in Shanghai), before the stated 09:00 contest start. This is dated checkpoint evidence; the repository history does not separately record when public visibility was enabled.
\par\vspace{2pt}
\textbf{References:} Weights of \model{} and configuration~\hyperlink{fmi-source-51}{[R51]}; Step-225 upload revision~\hyperlink{fmi-source-52}{[R52]}; FM-Pochi model card: licence, architecture, training and checkpoints~\hyperlink{fmi-source-53}{[R53]}. \\[4pt]
\rowcolor{FMTableHighlight}
\textit{16. \model{} (cont.)} &
\textbf{Open weights before evaluation?}\enspace \textbf{Yes} --- The exact BF16 checkpoint of \model{} was publicly available before the IMO and is licensed under Apache-2.0.
\par\vspace{2pt}
\textbf{References:} Weights of \model{} and configuration~\hyperlink{fmi-source-51}{[R51]}; Step-225 upload revision~\hyperlink{fmi-source-52}{[R52]}; FM-Pochi model card: licence, architecture, training and checkpoints~\hyperlink{fmi-source-53}{[R53]}. \\[4pt]
\rowcolor{FMTableHighlight}
\textit{16. \model{} (cont.)} &
\textbf{Open weights after evaluation?}\enspace \textbf{Yes} --- The weights of \model{} remain publicly downloadable under Apache-2.0.
\par\vspace{2pt}
\textbf{References:} FM-Pochi model card: licence, architecture, training and checkpoints~\hyperlink{fmi-source-53}{[R53]}. \\[4pt]
\rowcolor{FMTableHighlight}
\textit{16. \model{} (cont.)} &
\textbf{Checkpoint history before evaluation?}\enspace \textbf{Yes} --- Individual checkpoints 125, 150, 175, 200, and 225 were uploaded on July 14, 2026 (UTC), before the contest began. \checkpoint{opd-32b-bf16-step-250} and merged/\allowbreak{}model-soup checkpoints were added later and are also public.
\par\vspace{2pt}
\textbf{References:} FM-Pochi checkpoint history~\hyperlink{fmi-source-54}{[R54]}; FM-Pochi model card: licence, architecture, training and checkpoints~\hyperlink{fmi-source-53}{[R53]}. \\[4pt]
\rowcolor{FMTableHighlight}
\textit{16. \model{} (cont.)} &
\textbf{Checkpoint history after evaluation?}\enspace \textbf{Yes} --- Individual checkpoints 125, 150, 175, 200, 225, and 250, merged/\allowbreak{}model-soup checkpoints, and the underlying public OLMo lineage are available.
\par\vspace{2pt}
\textbf{References:} FM-Pochi checkpoint history~\hyperlink{fmi-source-54}{[R54]}; FM-Pochi model card: licence, architecture, training and checkpoints~\hyperlink{fmi-source-53}{[R53]}. \\[4pt]
\end{longtable}
\endgroup

%% file: tables/imo2026_03_artifacts.tex
\begingroup
\normalsize
\setlength{\tabcolsep}{5pt}
\renewcommand{\arraystretch}{1.05}
\setlength{\LTleft}{0pt}
\setlength{\LTright}{0pt}
\setlength{\LTcapwidth}{\linewidth}
\setlength{\LTpre}{6pt}
\setlength{\LTpost}{6pt}
\setlength{\emergencystretch}{1em}
\hyphenpenalty=300
\setlength{\FMIusablewidth}{\dimexpr\linewidth-2\tabcolsep\relax}
\begin{longtable}{@{}>{\RaggedRight\arraybackslash}p{0.23\FMIusablewidth}>{\RaggedRight\arraybackslash}p{0.77\FMIusablewidth}@{}}
\caption{Harness, tool use and artifact disclosure, including columns HAR + SEP + PRF + TR + TF from Table~\ref{tab:openness}. Each categorical answer is shown with its full comment. Observable process logs remain distinct from complete model reasoning traces.}\label{tab:fmi-full-artifacts}\\
\toprule
\rowcolor{FMTableHeader}
\textbf{No. and model /\allowbreak{} system} & \textbf{Recorded assessments and supporting comments} \\
\midrule
\endfirsthead
\multicolumn{2}{@{}l@{}}{\textit{Table~\thetable\ (continued)}}\\[3pt]
\toprule
\rowcolor{FMTableHeader}
\textbf{No. and model /\allowbreak{} system} & \textbf{Recorded assessments and supporting comments} \\
\midrule
\endhead
\midrule
\multicolumn{2}{r@{}}{\textit{Continued on the next page}}\\
\endfoot
\bottomrule
\endlastfoot
\textbf{1. Huawei Celia} &
\textbf{Was the harness fully shared?}\enspace \textbf{No} --- The reviewed announcement describes Celia and its result, but does not publish the inference or orchestration code, exact prompts, configuration, or a runnable evaluation environment.
\par\vspace{2pt}
\textbf{References:} Huawei announcement~\hyperlink{fmi-source-1}{[R1]}. \\[4pt]
\textit{1. Huawei Celia (cont.)} &
\textbf{Were model and harness clearly separated?}\enspace \textbf{No} --- The evaluation pipeline was not disclosed in enough detail to clearly separate the model from the orchestration/\allowbreak{}harness.
\par\vspace{2pt}
\textbf{References:} Huawei announcement~\hyperlink{fmi-source-1}{[R1]}. \\[4pt]
\textit{1. Huawei Celia (cont.)} &
\textbf{Were generated proofs shared?}\enspace \textbf{No} --- No complete public proof bundle identified.
\par\vspace{2pt}
\textbf{References:} Huawei announcement~\hyperlink{fmi-source-1}{[R1]}. \\[4pt]
\textit{1. Huawei Celia (cont.)} &
\textbf{Were all reasoning traces shared?}\enspace \textbf{No} --- No full model reasoning or agent/\allowbreak{}tool trajectory for the IMO run was released in the reviewed materials; they provide a description of the system and result rather than the generation process.
\par\vspace{2pt}
\textbf{References:} Huawei announcement~\hyperlink{fmi-source-1}{[R1]}. \\[4pt]
\textit{1. Huawei Celia (cont.)} &
\textbf{Tool-free evaluation documented?}\enspace \textbf{No} --- A tool-free evaluation is not established. Huawei mentions tool coordination but does not identify the external tools available or used in the scored run. This label reflects insufficient evidence of a tool-free setup.
\par\vspace{2pt}
\textbf{References:} Huawei announcement~\hyperlink{fmi-source-70}{[R70]}. \\[4pt]
\midrule
\textbf{2. RedNote dots-note-3.0} &
\textbf{Was the harness fully shared?}\enspace \textbf{No} --- The public IMO repository is a static site containing the six final proof PDFs and question sheets; it does not contain the Proof \ensuremath{\rightarrow} Verify \ensuremath{\rightarrow} Refine harness. The later dots3-note preview repository documents general model deployment, not the exact IMO 2026 pipeline.
\par\vspace{2pt}
\textbf{References:} dots IMO result, method and submitted proofs~\hyperlink{fmi-source-3}{[R3]}; dots3-note preview: architecture and deployment~\hyperlink{fmi-source-5}{[R5]}. \\[4pt]
\textit{2. RedNote dots-note-3.0 (cont.)} &
\textbf{Were model and harness clearly separated?}\enspace \textbf{Partial} --- The process is described as parallel Proof \ensuremath{\rightarrow} Verify \ensuremath{\rightarrow} Refine stages, but the exact model/\allowbreak{}pipeline packaging was not released for exact reproduction.
\par\vspace{2pt}
\textbf{References:} dots IMO result, method and submitted proofs~\hyperlink{fmi-source-3}{[R3]}. \\[4pt]
\textit{2. RedNote dots-note-3.0 (cont.)} &
\textbf{Were generated proofs shared?}\enspace \textbf{Yes} --- Final submitted proof material was made public in the associated repository/\allowbreak{}page.
\par\vspace{2pt}
\textbf{References:} dots IMO result, method and submitted proofs~\hyperlink{fmi-source-3}{[R3]}. \\[4pt]
\textit{2. RedNote dots-note-3.0 (cont.)} &
\textbf{Were all reasoning traces shared?}\enspace \textbf{No} --- The public release contains the six final proofs and an editorial description of the method, but no per-step model outputs, verifier/\allowbreak{}refinement logs, or complete reasoning trajectory.
\par\vspace{2pt}
\textbf{References:} dots IMO result, method and submitted proofs~\hyperlink{fmi-source-3}{[R3]}. \\[4pt]
\textit{2. RedNote dots-note-3.0 (cont.)} &
\textbf{Tool-free evaluation documented?}\enspace \textbf{No} --- The reported solving process combines natural-language reasoning with Python code capabilities.
\par\vspace{2pt}
\textbf{References:} dots-note-3.0 IMO report~\hyperlink{fmi-source-71}{[R71]}. \\[4pt]
\midrule
\textbf{3. NVIDIA Nemotron 3 Ultra ensemble} &
\textbf{Was the harness fully shared?}\enspace \textbf{No} --- NVIDIA described a three-model ensemble, but did not release the exact IMO harness, ensemble or selection logic, prompts, or contest configuration used for the 30/\allowbreak{}42 result.
\par\vspace{2pt}
\textbf{References:} NVIDIA technical-team account: ensemble, limits and planned release~\hyperlink{fmi-source-7}{[R7]}; Nemotron repository~\hyperlink{fmi-source-9}{[R9]}. \\[4pt]
\textit{3. NVIDIA Nemotron 3 Ultra ensemble (cont.)} &
\textbf{Were model and harness clearly separated?}\enspace \textbf{No} --- NVIDIA disclosed a three-model ensemble but did not publish the complete exact contest pipeline/\allowbreak{}checkpoint configuration at announcement time.
\par\vspace{2pt}
\textbf{References:} NVIDIA technical-team account: ensemble, limits and planned release~\hyperlink{fmi-source-7}{[R7]}. \\[4pt]
\textit{3. NVIDIA Nemotron 3 Ultra ensemble (cont.)} &
\textbf{Were generated proofs shared?}\enspace \textbf{No} --- No complete public proof bundle identified in the reviewed announcement materials.
\par\vspace{2pt}
\textbf{References:} NVIDIA technical-team account: ensemble, limits and planned release~\hyperlink{fmi-source-7}{[R7]}. \\[4pt]
\textit{3. NVIDIA Nemotron 3 Ultra ensemble (cont.)} &
\textbf{Were all reasoning traces shared?}\enspace \textbf{No} --- No complete reasoning traces, per-model candidate logs, or ensemble-selection trail were identified in the reviewed announcement materials.
\par\vspace{2pt}
\textbf{References:} NVIDIA technical-team account: ensemble, limits and planned release~\hyperlink{fmi-source-7}{[R7]}. \\[4pt]
\textit{3. NVIDIA Nemotron 3 Ultra ensemble (cont.)} &
\textbf{Tool-free evaluation documented?}\enspace
\textbf{Yes} --- The original result announcement reports that
the system achieving 30/42 generated its solutions without
internet access or external tools.
\par\vspace{2pt}
\textbf{References:} NVIDIA technical-team result announcement
(Igor Gitman)~\hyperlink{fmi-source-7}{[R7]}. \\[4pt]
\midrule
\textbf{4. Meta internal Muse Spark} &
\textbf{Was the harness fully shared?}\enspace \textbf{No} --- Meta described parallel reasoning and multi-agent orchestration, but did not release the exact IMO harness, prompts, orchestration settings, or a runnable package for this internal run.
\par\vspace{2pt}
\textbf{References:} Shuchao Bi's Meta result announcement~\hyperlink{fmi-source-12}{[R12]}. \\[4pt]
\textit{4. Meta internal Muse Spark (cont.)} &
\textbf{Were model and harness clearly separated?}\enspace \textbf{Partial} --- Meta distinguishes the internally trained Muse Spark-family model(s) from multi-agent orchestration with parallel reasoning, but the exact IMO orchestration/\allowbreak{}harness configuration was not released.
\par\vspace{2pt}
\textbf{References:} Shuchao Bi's Meta result announcement~\hyperlink{fmi-source-12}{[R12]}. \\[4pt]
\textit{4. Meta internal Muse Spark (cont.)} &
\textbf{Were generated proofs shared?}\enspace \textbf{No} --- No complete public proof bundle identified.
\par\vspace{2pt}
\textbf{References:} Shuchao Bi's Meta result announcement~\hyperlink{fmi-source-12}{[R12]}. \\[4pt]
\textit{4. Meta internal Muse Spark (cont.)} &
\textbf{Were all reasoning traces shared?}\enspace \textbf{No} --- No full model reasoning, agent messages, or orchestration trace was released for the internal IMO run.
\par\vspace{2pt}
\textbf{References:} Shuchao Bi's Meta result announcement~\hyperlink{fmi-source-12}{[R12]}. \\[4pt]
\textit{4. Meta internal Muse Spark (cont.)} &
\textbf{Tool-free evaluation documented?}\enspace \textbf{Yes} --- The announcement reports no search, code interpreter or calculator. Multi-agent orchestration used parallel model reasoning. The announcement was checked through an indexed reproduction; the original X post could not be reopened directly.
\par\vspace{2pt}
\textbf{References:} Meta announcement~\hyperlink{fmi-source-12}{[R12]}. \\[4pt]
\midrule
\textbf{5. Claude Opus 5 (Anthropic)} &
\textbf{Was the harness fully shared?}\enspace \textbf{Partial} --- Anthropic disclosed that the solutions were generated directly, without an agent harness or tools, and described the main evaluation settings. However, it did not publish a runnable evaluation script or frozen execution package, so the full evaluation wrapper cannot be inspected or replayed exactly.
\par\vspace{2pt}
\textbf{References:} Claude Opus 5 system card, \S{}8.6, pp. 152--153~\hyperlink{fmi-source-15}{[R15]}. \\[4pt]
\textit{5. Claude Opus 5 (Anthropic) (cont.)} &
\textbf{Were model and harness clearly separated?}\enspace \textbf{Yes} --- Anthropic states that Opus 5 generated the IMO solutions without using any agent harness or tools.
\par\vspace{2pt}
\textbf{References:} Claude Opus 5 system card, \S{}8.6, pp. 152--153~\hyperlink{fmi-source-15}{[R15]}. \\[4pt]
\textit{5. Claude Opus 5 (Anthropic) (cont.)} &
\textbf{Were generated proofs shared?}\enspace \textbf{No} --- No complete public bundle of the 24 generated IMO solutions was identified.
\par\vspace{2pt}
\textbf{References:} Claude Opus 5 system card, \S{}8.6, pp. 152--153~\hyperlink{fmi-source-15}{[R15]}. \\[4pt]
\textit{5. Claude Opus 5 (Anthropic) (cont.)} &
\textbf{Were all reasoning traces shared?}\enspace \textbf{No} --- Anthropic described the evaluation protocol, but did not release the complete set of generated solutions or the model's reasoning traces.
\par\vspace{2pt}
\textbf{References:} Claude Opus 5 system card, \S{}8.6, pp. 152--153~\hyperlink{fmi-source-15}{[R15]}. \\[4pt]
\textit{5. Claude Opus 5 (Anthropic) (cont.)} &
\textbf{Tool-free evaluation documented?}\enspace \textbf{Yes} --- Anthropic explicitly states that the model solved the problems without an agent harness or tools.
\par\vspace{2pt}
\textbf{References:} Claude Opus 5 system card, Section 8.6, p. 153~\hyperlink{fmi-source-73}{[R73]}. \\[4pt]
\midrule
\textbf{6. Claude Fable 5 (Deedy)} &
\textbf{Was the harness fully shared?}\enspace \textbf{Yes} --- The model-specific Fable solver script is public, including the model identifier, system prompt, tools, turn and time limits, adaptive-thinking setting, logging, and API call. Minor path adjustments and an Anthropic API key are still needed to rerun it, but the generation-harness logic is inspectable.
\par\vspace{2pt}
\textbf{References:} Deedy: scores, methodology, caveats and provenance~\hyperlink{fmi-source-14}{[R14]}; Published solver directory~\hyperlink{fmi-source-18}{[R18]}; Published problem files~\hyperlink{fmi-source-19}{[R19]}; claude-fable-5 proofs and process records~\hyperlink{fmi-source-20}{[R20]}; Published fable solver: API call, paths, limits and logging~\hyperlink{fmi-source-21}{[R21]}. \\[4pt]
\textit{6. Claude Fable 5 (Deedy) (cont.)} &
\textbf{Were model and harness clearly separated?}\enspace \textbf{Yes} --- The model and evaluation harness are clearly distinguished. Deedy states that all runs used the same minimal agent setup: the same system prompt, three tools, and a 150-minute per-problem cap, with model and reasoning settings reported separately.
\par\vspace{2pt}
\textbf{References:} Deedy: scores, methodology, caveats and provenance~\hyperlink{fmi-source-14}{[R14]}. \\[4pt]
\textit{6. Claude Fable 5 (Deedy) (cont.)} &
\textbf{Were generated proofs shared?}\enspace \textbf{Yes} --- Public per-problem proofs, logs, scratch work, and workspace trajectories are available.
\par\vspace{2pt}
\textbf{References:} claude-fable-5 proofs and process records~\hyperlink{fmi-source-20}{[R20]}. \\[4pt]
\textit{6. Claude Fable 5 (Deedy) (cont.)} &
\textbf{Were all reasoning traces shared?}\enspace \textbf{Partial} --- The released Fable harness records tool calls, outputs, and workspace activity, but not the full thinking text: it requests summarized thinking and logs only the number of thinking characters. The public trace is therefore partial.
\par\vspace{2pt}
\textbf{References:} claude-fable-5 proofs and process records~\hyperlink{fmi-source-20}{[R20]}; Published fable solver: API call, paths, limits and logging~\hyperlink{fmi-source-21}{[R21]}. \\[4pt]
\textit{6. Claude Fable 5 (Deedy) (cont.)} &
\textbf{Tool-free evaluation documented?}\enspace \textbf{No} --- The solving harness provided Bash/code execution and file read/write tools. Network access was blocked.
\par\vspace{2pt}
\textbf{References:} Deedy evaluation methodology~\hyperlink{fmi-source-14}{[R14]}. \\[4pt]
\midrule
\textbf{7. GPT-5.6 Sol xhigh (Deedy)} &
\textbf{Was the harness fully shared?}\enspace \textbf{Partial} --- The common GPT/\allowbreak{}OpenRouter solver source, prompt, tools, limits, and logging are public. However, the released script is hard-coded to the base GPT-5.6 Sol model and does not expose the xhigh effort setting used for this run, so the exact model-specific invocation is not fully preserved.
\par\vspace{2pt}
\textbf{References:} Deedy: scores, methodology, caveats and provenance~\hyperlink{fmi-source-14}{[R14]}; Published solver directory~\hyperlink{fmi-source-18}{[R18]}; Published problem files~\hyperlink{fmi-source-19}{[R19]}; gpt-5.6-sol-xhigh proofs and process records~\hyperlink{fmi-source-25}{[R25]}; Published gpt solver: API call, paths, limits and logging~\hyperlink{fmi-source-26}{[R26]}. \\[4pt]
\textit{7. GPT-5.6 Sol xhigh (Deedy) (cont.)} &
\textbf{Were model and harness clearly separated?}\enspace \textbf{Yes} --- The model and evaluation harness are clearly distinguished. Deedy states that all runs used the same minimal agent setup: the same system prompt, three tools, and a 150-minute per-problem cap, with model and reasoning settings reported separately.
\par\vspace{2pt}
\textbf{References:} Deedy: scores, methodology, caveats and provenance~\hyperlink{fmi-source-14}{[R14]}. \\[4pt]
\textit{7. GPT-5.6 Sol xhigh (Deedy) (cont.)} &
\textbf{Were generated proofs shared?}\enspace \textbf{Yes} --- Public per-problem proofs, logs, scratch work, and workspace trajectories are available.
\par\vspace{2pt}
\textbf{References:} gpt-5.6-sol-xhigh proofs and process records~\hyperlink{fmi-source-25}{[R25]}. \\[4pt]
\textit{7. GPT-5.6 Sol xhigh (Deedy) (cont.)} &
\textbf{Were all reasoning traces shared?}\enspace \textbf{Partial} --- The released GPT harness records the observable tool and workspace trajectory, but stores only a reasoning-character count rather than the reasoning text. The full hidden reasoning stream is therefore not shared.
\par\vspace{2pt}
\textbf{References:} gpt-5.6-sol-xhigh proofs and process records~\hyperlink{fmi-source-25}{[R25]}; Published gpt solver: API call, paths, limits and logging~\hyperlink{fmi-source-26}{[R26]}. \\[4pt]
\textit{7. GPT-5.6 Sol xhigh (Deedy) (cont.)} &
\textbf{Tool-free evaluation documented?}\enspace \textbf{No} --- The solving harness provided Bash/code execution and file read/write tools. Network access was blocked.
\par\vspace{2pt}
\textbf{References:} Deedy evaluation methodology~\hyperlink{fmi-source-14}{[R14]}. \\[4pt]
\midrule
\textbf{8. GPT-5.6 Sol Pro xhigh (Deedy)} &
\textbf{Was the harness fully shared?}\enspace \textbf{Partial} --- The common GPT/\allowbreak{}OpenRouter solver source, prompt, tools, limits, and logging are public. However, the released script is hard-coded to the base GPT-5.6 Sol model and does not include the Pro model identifier or xhigh request setting used here, so the exact invocation is not fully shared.
\par\vspace{2pt}
\textbf{References:} Deedy: scores, methodology, caveats and provenance~\hyperlink{fmi-source-14}{[R14]}; Published solver directory~\hyperlink{fmi-source-18}{[R18]}; Published problem files~\hyperlink{fmi-source-19}{[R19]}; gpt-5.6-sol-pro proofs and process records~\hyperlink{fmi-source-28}{[R28]}; Published gpt solver: API call, paths, limits and logging~\hyperlink{fmi-source-26}{[R26]}. \\[4pt]
\textit{8. GPT-5.6 Sol Pro xhigh (Deedy) (cont.)} &
\textbf{Were model and harness clearly separated?}\enspace \textbf{Yes} --- The model and evaluation harness are clearly distinguished. Deedy states that all runs used the same minimal agent setup: the same system prompt, three tools, and a 150-minute per-problem cap, with model and reasoning settings reported separately.
\par\vspace{2pt}
\textbf{References:} Deedy: scores, methodology, caveats and provenance~\hyperlink{fmi-source-14}{[R14]}. \\[4pt]
\textit{8. GPT-5.6 Sol Pro xhigh (Deedy) (cont.)} &
\textbf{Were generated proofs shared?}\enspace \textbf{Yes} --- Public per-problem proofs, logs, scratch work, and workspace trajectories are available.
\par\vspace{2pt}
\textbf{References:} gpt-5.6-sol-pro proofs and process records~\hyperlink{fmi-source-28}{[R28]}. \\[4pt]
\textit{8. GPT-5.6 Sol Pro xhigh (Deedy) (cont.)} &
\textbf{Were all reasoning traces shared?}\enspace \textbf{Partial} --- The released GPT harness records the observable tool and workspace trajectory, but stores only a reasoning-character count rather than the reasoning text. The full hidden reasoning stream is therefore not shared.
\par\vspace{2pt}
\textbf{References:} gpt-5.6-sol-pro proofs and process records~\hyperlink{fmi-source-28}{[R28]}; Published gpt solver: API call, paths, limits and logging~\hyperlink{fmi-source-26}{[R26]}. \\[4pt]
\textit{8. GPT-5.6 Sol Pro xhigh (Deedy) (cont.)} &
\textbf{Tool-free evaluation documented?}\enspace \textbf{No} --- The solving harness provided Bash/code execution and file read/write tools. Network access was blocked.
\par\vspace{2pt}
\textbf{References:} Deedy evaluation methodology~\hyperlink{fmi-source-14}{[R14]}. \\[4pt]
\midrule
\textbf{9. GPT-5.6 Sol max (Deedy)} &
\textbf{Was the harness fully shared?}\enspace \textbf{Partial} --- The common GPT/\allowbreak{}OpenRouter solver source, prompt, tools, limits, and logging are public. However, the published script does not include the max-effort request setting used for this run, so the exact historical invocation is not fully preserved.
\par\vspace{2pt}
\textbf{References:} Deedy: scores, methodology, caveats and provenance~\hyperlink{fmi-source-14}{[R14]}; Published solver directory~\hyperlink{fmi-source-18}{[R18]}; Published problem files~\hyperlink{fmi-source-19}{[R19]}; gpt-5.6-sol-max proofs and process records~\hyperlink{fmi-source-29}{[R29]}; Published gpt solver: API call, paths, limits and logging~\hyperlink{fmi-source-26}{[R26]}. \\[4pt]
\textit{9. GPT-5.6 Sol max (Deedy) (cont.)} &
\textbf{Were model and harness clearly separated?}\enspace \textbf{Yes} --- The model and evaluation harness are clearly distinguished. Deedy states that all runs used the same minimal agent setup: the same system prompt, three tools, and a 150-minute per-problem cap, with model and reasoning settings reported separately.
\par\vspace{2pt}
\textbf{References:} Deedy: scores, methodology, caveats and provenance~\hyperlink{fmi-source-14}{[R14]}. \\[4pt]
\textit{9. GPT-5.6 Sol max (Deedy) (cont.)} &
\textbf{Were generated proofs shared?}\enspace \textbf{Yes} --- Public per-problem proofs, logs, scratch work, and workspace trajectories are available.
\par\vspace{2pt}
\textbf{References:} gpt-5.6-sol-max proofs and process records~\hyperlink{fmi-source-29}{[R29]}. \\[4pt]
\textit{9. GPT-5.6 Sol max (Deedy) (cont.)} &
\textbf{Were all reasoning traces shared?}\enspace \textbf{Partial} --- The released GPT harness records the observable tool and workspace trajectory, but stores only a reasoning-character count rather than the reasoning text. The full hidden reasoning stream is therefore not shared.
\par\vspace{2pt}
\textbf{References:} gpt-5.6-sol-max proofs and process records~\hyperlink{fmi-source-29}{[R29]}; Published gpt solver: API call, paths, limits and logging~\hyperlink{fmi-source-26}{[R26]}. \\[4pt]
\textit{9. GPT-5.6 Sol max (Deedy) (cont.)} &
\textbf{Tool-free evaluation documented?}\enspace \textbf{No} --- The solving harness provided Bash/code execution and file read/write tools. Network access was blocked.
\par\vspace{2pt}
\textbf{References:} Deedy evaluation methodology~\hyperlink{fmi-source-14}{[R14]}. \\[4pt]
\midrule
\textbf{10. GPT-5.6 Sol default (Deedy)} &
\textbf{Was the harness fully shared?}\enspace \textbf{Yes} --- The public GPT/\allowbreak{}OpenRouter solver script corresponds to the base GPT-5.6 Sol model with no explicit effort override, matching the reported default-effort setup. It includes the prompt, tools, limits, logging, and API call; minor local-path configuration and API access are still required.
\par\vspace{2pt}
\textbf{References:} Deedy: scores, methodology, caveats and provenance~\hyperlink{fmi-source-14}{[R14]}; Published solver directory~\hyperlink{fmi-source-18}{[R18]}; Published problem files~\hyperlink{fmi-source-19}{[R19]}; gpt-5.6-sol proofs and process records~\hyperlink{fmi-source-30}{[R30]}; Published gpt solver: API call, paths, limits and logging~\hyperlink{fmi-source-26}{[R26]}. \\[4pt]
\textit{10. GPT-5.6 Sol default (Deedy) (cont.)} &
\textbf{Were model and harness clearly separated?}\enspace \textbf{Yes} --- The model and evaluation harness are clearly distinguished. Deedy states that all runs used the same minimal agent setup: the same system prompt, three tools, and a 150-minute per-problem cap, with model and reasoning settings reported separately.
\par\vspace{2pt}
\textbf{References:} Deedy: scores, methodology, caveats and provenance~\hyperlink{fmi-source-14}{[R14]}. \\[4pt]
\textit{10. GPT-5.6 Sol default (Deedy) (cont.)} &
\textbf{Were generated proofs shared?}\enspace \textbf{Yes} --- Public per-problem proofs, logs, scratch work, and workspace trajectories are available.
\par\vspace{2pt}
\textbf{References:} gpt-5.6-sol proofs and process records~\hyperlink{fmi-source-30}{[R30]}. \\[4pt]
\textit{10. GPT-5.6 Sol default (Deedy) (cont.)} &
\textbf{Were all reasoning traces shared?}\enspace \textbf{Partial} --- The released GPT harness records the observable tool and workspace trajectory, but stores only a reasoning-character count rather than the reasoning text. The full hidden reasoning stream is therefore not shared.
\par\vspace{2pt}
\textbf{References:} gpt-5.6-sol proofs and process records~\hyperlink{fmi-source-30}{[R30]}; Published gpt solver: API call, paths, limits and logging~\hyperlink{fmi-source-26}{[R26]}. \\[4pt]
\textit{10. GPT-5.6 Sol default (Deedy) (cont.)} &
\textbf{Tool-free evaluation documented?}\enspace \textbf{No} --- The solving harness provided Bash/code execution and file read/write tools. Network access was blocked.
\par\vspace{2pt}
\textbf{References:} Deedy evaluation methodology~\hyperlink{fmi-source-14}{[R14]}. \\[4pt]
\midrule
\textbf{11. Kimi K3 (Deedy)} &
\textbf{Was the harness fully shared?}\enspace \textbf{Yes} --- The model-specific Kimi solver script is public, including the model and API endpoint, system prompt, tools, limits, logging, and continuation behavior. Minor path adjustment and a Moonshot API key are still needed, but the generation-harness logic is inspectable.
\par\vspace{2pt}
\textbf{References:} Deedy: scores, methodology, caveats and provenance~\hyperlink{fmi-source-14}{[R14]}; Published solver directory~\hyperlink{fmi-source-18}{[R18]}; Published problem files~\hyperlink{fmi-source-19}{[R19]}; kimi-k3 proofs and process records~\hyperlink{fmi-source-33}{[R33]}; Published kimi solver: API call, paths, limits and logging~\hyperlink{fmi-source-34}{[R34]}. \\[4pt]
\textit{11. Kimi K3 (Deedy) (cont.)} &
\textbf{Were model and harness clearly separated?}\enspace \textbf{Yes} --- The model and evaluation harness are clearly distinguished. Deedy states that all runs used the same minimal agent setup: the same system prompt, three tools, and a 150-minute per-problem cap, with model and reasoning settings reported separately.
\par\vspace{2pt}
\textbf{References:} Deedy: scores, methodology, caveats and provenance~\hyperlink{fmi-source-14}{[R14]}. \\[4pt]
\textit{11. Kimi K3 (Deedy) (cont.)} &
\textbf{Were generated proofs shared?}\enspace \textbf{Yes} --- First-pass and repaired proofs, logs, scratch work, and workspace trajectories are available.
\par\vspace{2pt}
\textbf{References:} kimi-k3 proofs and process records~\hyperlink{fmi-source-33}{[R33]}. \\[4pt]
\textit{11. Kimi K3 (Deedy) (cont.)} &
\textbf{Were all reasoning traces shared?}\enspace \textbf{Partial} --- The released Kimi harness uses reasoning\_\allowbreak{}content during the live conversation but does not write it to logs.jsonl. The tool and workspace trajectory is retained, but the complete reasoning stream is not public.
\par\vspace{2pt}
\textbf{References:} kimi-k3 proofs and process records~\hyperlink{fmi-source-33}{[R33]}; Published kimi solver: API call, paths, limits and logging~\hyperlink{fmi-source-34}{[R34]}. \\[4pt]
\textit{11. Kimi K3 (Deedy) (cont.)} &
\textbf{Tool-free evaluation documented?}\enspace \textbf{No} --- The solving harness provided Bash/code execution and file read/write tools. Network access was blocked.
\par\vspace{2pt}
\textbf{References:} Deedy evaluation methodology~\hyperlink{fmi-source-14}{[R14]}. \\[4pt]
\midrule
\textbf{12. Meta Muse Spark 1.1 (Deedy)} &
\textbf{Was the harness fully shared?}\enspace \textbf{Partial} --- The repository publishes the common prompt, tool-loop design, limits, and the Muse run artifacts, but the harness directory contains no Muse-specific launcher or exact xhigh API request configuration. The precise model adapter is therefore not fully shared.
\par\vspace{2pt}
\textbf{References:} Deedy: scores, methodology, caveats and provenance~\hyperlink{fmi-source-14}{[R14]}; Published solver directory~\hyperlink{fmi-source-18}{[R18]}; Published problem files~\hyperlink{fmi-source-19}{[R19]}; muse-spark-1.1 proofs and process records~\hyperlink{fmi-source-35}{[R35]}. \\[4pt]
\textit{12. Meta Muse Spark 1.1 (Deedy) (cont.)} &
\textbf{Were model and harness clearly separated?}\enspace \textbf{Yes} --- The model and evaluation harness are clearly distinguished. Deedy states that all runs used the same minimal agent setup: the same system prompt, three tools, and a 150-minute per-problem cap, with model and reasoning settings reported separately.
\par\vspace{2pt}
\textbf{References:} Deedy: scores, methodology, caveats and provenance~\hyperlink{fmi-source-14}{[R14]}. \\[4pt]
\textit{12. Meta Muse Spark 1.1 (Deedy) (cont.)} &
\textbf{Were generated proofs shared?}\enspace \textbf{Yes} --- Public per-problem proofs, logs, scratch work, and workspace trajectories are available.
\par\vspace{2pt}
\textbf{References:} muse-spark-1.1 proofs and process records~\hyperlink{fmi-source-35}{[R35]}. \\[4pt]
\textit{12. Meta Muse Spark 1.1 (Deedy) (cont.)} &
\textbf{Were all reasoning traces shared?}\enspace \textbf{Partial} --- Public per-problem logs and workspace/\allowbreak{}proof artifacts expose a substantial agent trajectory. The closed model's internal reasoning stream is not included. The archived public harness directory contains no Muse-specific launcher.
\par\vspace{2pt}
References: Muse run artifacts~\hyperlink{fmi-source-35}{[R35]}; Archived Deedy harness directory~\hyperlink{fmi-source-18}{[R18]}. \\[4pt]
\textit{12. Meta Muse Spark 1.1 (Deedy) (cont.)} &
\textbf{Tool-free evaluation documented?}\enspace \textbf{No} --- The solving harness provided Bash/code execution and file read/write tools. Network access was blocked. This evaluation differs from Meta's internal Muse Spark evaluation.
\par\vspace{2pt}
\textbf{References:} Deedy evaluation methodology~\hyperlink{fmi-source-14}{[R14]}. \\[4pt]
\midrule
\textbf{13. DeepSeek V4 Pro (Deedy)} &
\textbf{Was the harness fully shared?}\enspace \textbf{Partial} --- The repository publishes the common prompt, tool-loop design, limits, and the DeepSeek run artifacts, but no DeepSeek-specific launcher or exact serving/\allowbreak{}adapter configuration is included. The model-specific harness is therefore only partly reconstructable.
\par\vspace{2pt}
\textbf{References:} Deedy: scores, methodology, caveats and provenance~\hyperlink{fmi-source-14}{[R14]}; Published solver directory~\hyperlink{fmi-source-18}{[R18]}; Published problem files~\hyperlink{fmi-source-19}{[R19]}; deepseek-v4-pro proofs and process records~\hyperlink{fmi-source-38}{[R38]}. \\[4pt]
\textit{13. DeepSeek V4 Pro (Deedy) (cont.)} &
\textbf{Were model and harness clearly separated?}\enspace \textbf{Yes} --- DeepSeek V4 Pro is identified as a separate model run, while Deedy states that all runs used the same minimal agent harness with three tools, an identical system prompt, and a 150-minute per-problem cap.
\par\vspace{2pt}
\textbf{References:} Deedy: scores, methodology, caveats and provenance~\hyperlink{fmi-source-14}{[R14]}. \\[4pt]
\textit{13. DeepSeek V4 Pro (Deedy) (cont.)} &
\textbf{Were generated proofs shared?}\enspace \textbf{Yes} --- Public per-problem proofs, logs, scratch work, and workspace trajectories are available.
\par\vspace{2pt}
\textbf{References:} deepseek-v4-pro proofs and process records~\hyperlink{fmi-source-38}{[R38]}. \\[4pt]
\textit{13. DeepSeek V4 Pro (Deedy) (cont.)} &
\textbf{Were all reasoning traces shared?}\enspace \textbf{Partial} --- Public logs and workspace/\allowbreak{}proof files expose the observable agent trajectory, but they do not include a complete model-internal reasoning stream. The archived public harness directory contains no DeepSeek-specific launcher.
\par\vspace{2pt}
References: DeepSeek run artifacts~\hyperlink{fmi-source-38}{[R38]}; Archived Deedy harness directory~\hyperlink{fmi-source-18}{[R18]}. \\[4pt]
\textit{13. DeepSeek V4 Pro (Deedy) (cont.)} &
\textbf{Tool-free evaluation documented?}\enspace \textbf{No} --- The solving harness provided Bash/code execution and file read/write tools. Network access was blocked.
\par\vspace{2pt}
\textbf{References:} Deedy evaluation methodology~\hyperlink{fmi-source-14}{[R14]}. \\[4pt]
\midrule
\textbf{14. Claude Sonnet 5 + AutoFyn} &
\textbf{Was the harness fully shared?}\enspace \textbf{Yes} --- AutoFyn's source tree, configuration system, CLI, documentation, tests, and Docker Compose stack are public. Re-running still requires access to the hosted Claude model, but the harness implementation itself is shared.
\par\vspace{2pt}
\textbf{References:} AutoFyn CLI, deployment and source-available licence~\hyperlink{fmi-source-42}{[R42]}; AutoFyn Docker Compose configuration~\hyperlink{fmi-source-44}{[R44]}; AutoFyn archive: contents and grading protocol~\hyperlink{fmi-source-39}{[R39]}; claude-sonnet-5 three runs, proof files, process logs and audits~\hyperlink{fmi-source-40}{[R40]}. \\[4pt]
\textit{14. Claude Sonnet 5 + AutoFyn (cont.)} &
\textbf{Were model and harness clearly separated?}\enspace \textbf{Yes} --- AutoFyn is a distinct agent/\allowbreak{}search harness.
\par\vspace{2pt}
\textbf{References:} AutoFyn CLI, deployment and source-available licence~\hyperlink{fmi-source-42}{[R42]}; AutoFyn Docker Compose configuration~\hyperlink{fmi-source-44}{[R44]}; AutoFyn archive: contents and grading protocol~\hyperlink{fmi-source-39}{[R39]}; claude-sonnet-5 three runs, proof files, process logs and audits~\hyperlink{fmi-source-40}{[R40]}. \\[4pt]
\textit{14. Claude Sonnet 5 + AutoFyn (cont.)} &
\textbf{Were generated proofs shared?}\enspace \textbf{Yes} --- All three Sonnet AutoFyn runs are public, with per-problem proofs, logs and audit files; many problem directories also include approaches, lemmas and scratch notes.
\par\vspace{2pt}
\textbf{References:} AutoFyn archive: contents and grading protocol~\hyperlink{fmi-source-39}{[R39]}; claude-sonnet-5 three runs, proof files, process logs and audits~\hyperlink{fmi-source-40}{[R40]}. \\[4pt]
\textit{14. Claude Sonnet 5 + AutoFyn (cont.)} &
\textbf{Were all reasoning traces shared?}\enspace \textbf{Partial} --- All three AutoFyn runs publish per-problem logs, working proof state, and, where produced, approaches, lemmas, and scratch notes. This is a detailed observable process trail, but it does not establish that every provider-internal reasoning token or hidden chain of thought was exposed.
\par\vspace{2pt}
\textbf{References:} AutoFyn archive: contents and grading protocol~\hyperlink{fmi-source-39}{[R39]}; claude-sonnet-5 three runs, proof files, process logs and audits~\hyperlink{fmi-source-40}{[R40]}. \\[4pt]
\textit{14. Claude Sonnet 5 + AutoFyn (cont.)} &
\textbf{Tool-free evaluation documented?}\enspace \textbf{No} --- The harness provided Bash/code execution, file operations and retrieval from a fixed corpus of pre-2026 olympiad problems and solution ideas. Web access was disabled.
\par\vspace{2pt}
\textbf{References:} AutoFyn report, Appendix A.1~\hyperlink{fmi-source-74}{[R74]}; AutoFyn retrieval corpus~\hyperlink{fmi-source-75}{[R75]}. \\[4pt]
\midrule
\textbf{15. GLM-5.2 + AutoFyn} &
\textbf{Was the harness fully shared?}\enspace \textbf{Yes} --- AutoFyn's source tree, configuration system, CLI, documentation, tests, and Docker Compose stack are public. Re-running still requires a compatible GLM-5.2 serving setup, but the harness implementation itself is shared.
\par\vspace{2pt}
\textbf{References:} AutoFyn CLI, deployment and source-available licence~\hyperlink{fmi-source-42}{[R42]}; AutoFyn Docker Compose configuration~\hyperlink{fmi-source-44}{[R44]}; AutoFyn archive: contents and grading protocol~\hyperlink{fmi-source-39}{[R39]}; glm-5-2 three runs, proof files, process logs and audits~\hyperlink{fmi-source-46}{[R46]}. \\[4pt]
\textit{15. GLM-5.2 + AutoFyn (cont.)} &
\textbf{Were model and harness clearly separated?}\enspace \textbf{Yes} --- AutoFyn is a separate public agent/\allowbreak{}search harness with run trajectories.
\par\vspace{2pt}
\textbf{References:} AutoFyn CLI, deployment and source-available licence~\hyperlink{fmi-source-42}{[R42]}; AutoFyn Docker Compose configuration~\hyperlink{fmi-source-44}{[R44]}; AutoFyn archive: contents and grading protocol~\hyperlink{fmi-source-39}{[R39]}; glm-5-2 three runs, proof files, process logs and audits~\hyperlink{fmi-source-46}{[R46]}. \\[4pt]
\textit{15. GLM-5.2 + AutoFyn (cont.)} &
\textbf{Were generated proofs shared?}\enspace \textbf{Yes} --- All three archived GLM-5.2 AutoFyn runs are public with per-problem logs, working/\allowbreak{}final proofs, supporting files, and audit reports.
\par\vspace{2pt}
\textbf{References:} AutoFyn archive: contents and grading protocol~\hyperlink{fmi-source-39}{[R39]}; glm-5-2 three runs, proof files, process logs and audits~\hyperlink{fmi-source-46}{[R46]}. \\[4pt]
\textit{15. GLM-5.2 + AutoFyn (cont.)} &
\textbf{Were all reasoning traces shared?}\enspace \textbf{Partial} --- All three AutoFyn runs publish per-problem logs, working proof state, and, where produced, approaches, lemmas, and scratch notes. This is a detailed observable process trail, but it does not establish that every underlying model-internal reasoning token or hidden chain of thought was exposed.
\par\vspace{2pt}
\textbf{References:} AutoFyn archive: contents and grading protocol~\hyperlink{fmi-source-39}{[R39]}; glm-5-2 three runs, proof files, process logs and audits~\hyperlink{fmi-source-46}{[R46]}. \\[4pt]
\textit{15. GLM-5.2 + AutoFyn (cont.)} &
\textbf{Tool-free evaluation documented?}\enspace \textbf{No} --- The harness provided Bash/code execution, file operations and retrieval from a fixed corpus of pre-2026 olympiad problems and solution ideas. Web access was disabled.
\par\vspace{2pt}
\textbf{References:} AutoFyn report, Appendix A.1~\hyperlink{fmi-source-74}{[R74]}; AutoFyn retrieval corpus~\hyperlink{fmi-source-75}{[R75]}. \\[4pt]
\midrule
\rowcolor{FMTableHighlight}
\textbf{16. \model{}} &
\textbf{Was the harness fully shared?}\enspace \textbf{Yes} --- The complete generate--verify--refine harness is public, together with the scheduler and run scripts, exact high-budget YAML, fixed IMO input set, pinned model revisions, Dockerfile, and a public pinned Docker image. The documented inference options are an 8\ensuremath{\times}H200 node and an 8\ensuremath{\times}B200 alternative. The B200 profile uses FlashAttention 4 with DFlash disabled; it is a different deployment configuration from the original H200 setup.
\par\vspace{2pt}
\textbf{References:} FM-Pochi harness, Docker image and inference setup~\hyperlink{fmi-source-55}{[R55]}; FM-Pochi exact high-budget configuration~\hyperlink{fmi-source-56}{[R56]}; FM-Pochi inference instructions and B200 alternative~\hyperlink{fmi-source-57}{[R57]}. \\[4pt]
\rowcolor{FMTableHighlight}
\textit{16. \model{} (cont.)} &
\textbf{Were model and harness clearly separated?}\enspace \textbf{Yes} --- The target and draft model repositories/\allowbreak{}revisions are pinned separately from the public inference harness and YAML budget configuration; the repository explicitly distinguishes model identity from harness policy.
\par\vspace{2pt}
\textbf{References:} FM-Pochi harness, Docker image and inference setup~\hyperlink{fmi-source-55}{[R55]}; FM-Pochi exact high-budget configuration~\hyperlink{fmi-source-56}{[R56]}. \\[4pt]
\rowcolor{FMTableHighlight}
\textit{16. \model{} (cont.)} &
\textbf{Were generated proofs shared?}\enspace \textbf{Yes} --- Raw submission CSVs, verbatim per-problem proofs, typeset PDFs, score files, grading prompts, and grading commentary are public.
\par\vspace{2pt}
\textbf{References:} FM-Pochi grading method, scores, proofs and reruns~\hyperlink{fmi-source-50}{[R50]}. \\[4pt]
\rowcolor{FMTableHighlight}
\textit{16. \model{} (cont.)} &
\textbf{Were all reasoning traces shared?}\enspace \textbf{Yes} --- For all six problems in the high-budget run underlying the 21/\allowbreak{}42 score, the public dataset contains prompts, generated proof candidates, verification and refinement rounds, full calls.jsonl records, and final selections---not only the submitted proofs.
\par\vspace{2pt}
\textbf{References:} FM-Pochi six-problem high-budget process archive~\hyperlink{fmi-source-58}{[R58]}. \\[4pt]
\rowcolor{FMTableHighlight}
\textit{16. \model{} (cont.)} &
\textbf{Tool-free evaluation documented?}\enspace \textbf{Yes} --- Section 4 of this paper states that the model had no access to external tools during proof search. Generation, verification, refinement and selection are performed through model calls within the harness. This paper, Section 4.
\par\vspace{2pt}
\textbf{References:} Released proof-search implementation~\hyperlink{fmi-source-76}{[R76]}. \\[4pt]
\end{longtable}
\endgroup

%% file: tables/imo2026_04_grading.tex
\begingroup
\normalsize
\setlength{\tabcolsep}{5pt}
\renewcommand{\arraystretch}{1.05}
\setlength{\LTleft}{0pt}
\setlength{\LTright}{0pt}
\setlength{\LTcapwidth}{\linewidth}
\setlength{\LTpre}{6pt}
\setlength{\LTpost}{6pt}
\setlength{\emergencystretch}{1em}
\hyphenpenalty=300
\setlength{\FMIusablewidth}{\dimexpr\linewidth-2\tabcolsep\relax}
\begin{longtable}{@{}>{\RaggedRight\arraybackslash}p{0.23\FMIusablewidth}>{\RaggedRight\arraybackslash}p{0.77\FMIusablewidth}@{}}
\caption{Grading involvement and evaluation rigor, including columns GRD + RIG from Table~\ref{tab:openness}, plus disclosure of an own problem-specific mark scheme. GRD records whether an IMO-experienced person was involved in grading, using Yes/No/Partial. The assessments must be read with their comments; they do not certify official IMO grading.}\label{tab:fmi-full-grading}\\
\toprule
\rowcolor{FMTableHeader}
\textbf{No. and model /\allowbreak{} system} & \textbf{Recorded assessments and supporting comments} \\
\midrule
\endfirsthead
\multicolumn{2}{@{}l@{}}{\textit{Table~\thetable\ (continued)}}\\[3pt]
\toprule
\rowcolor{FMTableHeader}
\textbf{No. and model /\allowbreak{} system} & \textbf{Recorded assessments and supporting comments} \\
\midrule
\endhead
\midrule
\multicolumn{2}{r@{}}{\textit{Continued on the next page}}\\
\endfoot
\bottomrule
\endlastfoot
\textbf{1. Huawei Celia} &
\textbf{Was an IMO-experienced person involved in grading?}\enspace \textbf{No} --- \textbf{Grading method:} Not publicly described
\par\vspace{2pt}
Huawei reports official-channel confirmation of the result, but does not disclose the rubric, per-problem marks, grader identities, or review procedure.
\par\vspace{2pt}
\textbf{IMO experience:} Not established; no grader identities or credentials were disclosed.
\par\vspace{2pt}
\textbf{References:} Huawei announcement~\hyperlink{fmi-source-1}{[R1]}. \\[4pt]
\textit{1. Huawei Celia (cont.)} &
\textbf{Evaluation was rigorous}\enspace \textbf{Partial} --- Huawei reports IMO-side involvement in the evaluation and a 42/\allowbreak{}42 result, but the public material does not identify the graders, state whether any grader was an IMO medalist or otherwise IMO-experienced, provide per-problem marks, or describe the rubric and review procedure. The evaluation may have been careful, but its rigor cannot be independently assessed from the available evidence.
\par\vspace{2pt}
\textbf{References (basis for this table's assessment):} Huawei announcement~\hyperlink{fmi-source-1}{[R1]}. \\[4pt]
\textit{1. Huawei Celia (cont.)} &
\textbf{Own problem-specific mark scheme shared?}\enspace \textbf{No} --- The announcement reports 42/\allowbreak{}42 and quotes the IMO president; it supplies no Huawei-authored problem-specific allocation-of-marks scheme.
\par\vspace{2pt}
\textbf{References:} Huawei announcement~\hyperlink{fmi-source-1}{[R1]}. \\[4pt]
\midrule
\textbf{2. RedNote dots-note-3.0} &
\textbf{Was an IMO-experienced person involved in grading?}\enspace \textbf{Partial} --- \textbf{Grading method:} Developer-reported IMO-organized professional grading
\par\vspace{2pt}
RedNote says official marking was organized by the IMO Organizing Committee and reports 7/\allowbreak{}7 on each problem. No detailed rubric, grader identities, or underlying official score sheet were disclosed in the reviewed material.
\par\vspace{2pt}
\textbf{IMO experience:} Not established; the developer reports professional grading, but individual grader identities and IMO experience were not disclosed.
\par\vspace{2pt}
\textbf{References:} dots IMO result, method and submitted proofs~\hyperlink{fmi-source-3}{[R3]}; Xiaohongshu results announcement~\hyperlink{fmi-source-4}{[R4]}. \\[4pt]
\textit{2. RedNote dots-note-3.0 (cont.)} &
\textbf{Evaluation was rigorous}\enspace \textbf{Partial} --- RedNote says the IMO Organizing Committee arranged a professional and rigorous evaluation, and all six submitted proofs are public with 7/\allowbreak{}7 labels. However, the formal graders, their qualifications, the rubric, and the underlying score sheet are not identified. Two CMO gold medalists are quoted discussing particular proofs, but the source does not establish that they performed the formal scoring; no IMO medalist grader is named.
\par\vspace{2pt}
\textbf{References (basis for this table's assessment):} dots IMO result, method and submitted proofs~\hyperlink{fmi-source-3}{[R3]}; Xiaohongshu results announcement~\hyperlink{fmi-source-4}{[R4]}. \\[4pt]
\textit{2. RedNote dots-note-3.0 (cont.)} &
\textbf{Own problem-specific mark scheme shared?}\enspace \textbf{No} --- The release publishes the six submitted proofs and official 7/\allowbreak{}7 scores, but supplies no separate dots-authored problem-specific marking scheme.
\par\vspace{2pt}
\textbf{References:} dots IMO result, method and submitted proofs~\hyperlink{fmi-source-3}{[R3]}. \\[4pt]
\midrule
\textbf{3. NVIDIA Nemotron 3 Ultra ensemble} &
\textbf{Was an IMO-experienced person involved in grading?}\enspace \textbf{Partial} --- NVIDIA reports that the IMO evaluation team graded the submitted solutions. Partial reflects the absence of disclosed individual grader identities and credentials in the cited materials. No grader list, problem-specific rubric or per-problem score sheet was identified in those materials.
\par\vspace{2pt}
\textbf{References:} NVIDIA IMO result announcement~\hyperlink{fmi-source-6}{[R6]}; NVIDIA technical-team account: ensemble, limits and planned release~\hyperlink{fmi-source-7}{[R7]}. \\[4pt]
\textit{3. NVIDIA Nemotron 3 Ultra ensemble (cont.)} &
\textbf{Evaluation was rigorous}\enspace \textbf{Partial} --- NVIDIA reports official IMO-team grading under the same time limit as human contestants, without internet or external tools. The cited pre-cutoff materials do not provide grader identities and credentials, submitted proofs, a rubric or per-problem marks. Rigour is assessed as Partial because this documentation does not permit an independent audit of the grading procedure.
\par\vspace{2pt}
\textbf{References (basis for this table's assessment):} NVIDIA IMO result announcement~\hyperlink{fmi-source-6}{[R6]}; NVIDIA technical-team account: ensemble, limits and planned release~\hyperlink{fmi-source-7}{[R7]}. \\[4pt]
\textit{3. NVIDIA Nemotron 3 Ultra ensemble (cont.)} &
\textbf{Own problem-specific mark scheme shared?}\enspace \textbf{No} --- NVIDIA reports grading by the IMO team. Its announcement supplies no NVIDIA-authored problem-specific mark scheme or allocation-of-marks rubric.
\par\vspace{2pt}
\textbf{References:} NVIDIA IMO result announcement~\hyperlink{fmi-source-6}{[R6]}; NVIDIA technical-team account: ensemble, limits and planned release~\hyperlink{fmi-source-7}{[R7]}. \\[4pt]
\midrule
\textbf{4. Meta internal Muse Spark} &
\textbf{Was an IMO-experienced person involved in grading?}\enspace \textbf{Partial} --- \textbf{Grading method:} Meta-reported official-judge grading
\par\vspace{2pt}
Meta says the solutions were submitted under competition conditions and graded by official judges using the same criteria as student contestants; the exact score sheet and grader identities were not published in the reviewed material.
\par\vspace{2pt}
\textbf{IMO experience:} Official grading is reported, but the listed announcement does not disclose individual grader identities or their IMO credentials.
\par\vspace{2pt}
\textbf{References:} Shuchao Bi's Meta result announcement~\hyperlink{fmi-source-12}{[R12]}. \\[4pt]
\textit{4. Meta internal Muse Spark (cont.)} &
\textbf{Evaluation was rigorous}\enspace \textbf{Partial} --- Meta says official judges graded the submission under competition conditions using the same criteria as for student contestants, which would constitute a strong human evaluation. However, Meta does not publish the exact numerical score, submitted solutions, per-problem marks, grader identities, or their medal and IMO credentials, so the process cannot be fully audited.
\par\vspace{2pt}
\textbf{References (basis for this table's assessment):} Shuchao Bi's Meta result announcement~\hyperlink{fmi-source-12}{[R12]}. \\[4pt]
\textit{4. Meta internal Muse Spark (cont.)} &
\textbf{Own problem-specific mark scheme shared?}\enspace \textbf{No} --- The announcement says official judges used the same marking criteria as for students; it does not publish a separate Meta-authored problem-specific marking scheme.
\par\vspace{2pt}
\textbf{References:} Shuchao Bi's Meta result announcement~\hyperlink{fmi-source-12}{[R12]}. \\[4pt]
\midrule
\textbf{5. Claude Opus 5 (Anthropic)} &
\textbf{Was an IMO-experienced person involved in grading?}\enspace \textbf{No} --- \textbf{Grading method:} Model-panel review + human grading
\par\vspace{2pt}
For each problem, a model wrote a rubric, which was checked against publicly available reference solutions. Gemini 3.1 Pro, Claude Opus 4.6, and Claude Mythos Preview independently judged each solution against these rubrics; an answer counted as correct only when all three agreed. Human experts graded one pre-specified solution per problem.
\par\vspace{2pt}
\textbf{IMO experience:} No disclosed human IMO grader.
\par\vspace{2pt}
\textbf{References:} Claude Opus 5 system card, \S{}8.6, pp. 152--153~\hyperlink{fmi-source-15}{[R15]}. \\[4pt]
\textit{5. Claude Opus 5 (Anthropic) (cont.)} &
\textbf{Evaluation was rigorous}\enspace \textbf{Partial} --- Anthropic used a structured and conservative procedure: problem-specific rubrics were checked against public reference solutions, three frontier models independently judged all 24 candidate solutions, and a solution counted as correct only with unanimous agreement. Human experts independently graded one pre-specified solution per problem and awarded full marks. Nevertheless, most candidate solutions were not human-graded, no human IMO-medalist or IMO-grader credentials are disclosed, and the complete proofs and rubrics are not public.
\par\vspace{2pt}
\textbf{References (basis for this table's assessment):} Claude Opus 5 system card, \S{}8.6, pp. 152--153~\hyperlink{fmi-source-15}{[R15]}. \\[4pt]
\textit{5. Claude Opus 5 (Anthropic) (cont.)} &
\textbf{Own problem-specific mark scheme shared?}\enspace \textbf{No} --- The system card describes model-written rubrics checked against reference solutions and a three-model judging panel, but does not reproduce the six problem-specific rubrics.
\par\vspace{2pt}
\textbf{References:} Claude Opus 5 system card, \S{}8.6, pp. 152--153~\hyperlink{fmi-source-15}{[R15]}. \\[4pt]
\midrule
\textbf{6. Claude Fable 5 (Deedy)} &
\textbf{Was an IMO-experienced person involved in grading?}\enspace \textbf{No} --- \textbf{Grading method:} Claude-based verifier agents, separate from the generating run
\par\vspace{2pt}
One verifier agent per problem was instructed to look for gaps, check algebra symbolically, and machine-test doubtful claims; the grader outputs are published in the repository.
\par\vspace{2pt}
\textbf{IMO experience:} No disclosed human IMO grader.
\par\vspace{2pt}
\textbf{References:} Deedy: scores, methodology, caveats and provenance~\hyperlink{fmi-source-14}{[R14]}. \\[4pt]
\textit{6. Claude Fable 5 (Deedy) (cont.)} &
\textbf{Evaluation was rigorous}\enspace \textbf{No} --- Deedy reports grading by Claude-based verifier agents, with no human grading or separate problem-specific marking scheme published. The Fields Model partial-mark spot check did not verify any 7/\allowbreak{}7 solutions, so it neither validates nor disproves Deedy's reported 42/\allowbreak{}42 for this run.
\par\vspace{2pt}
\textbf{References (basis for this table's assessment):} Deedy: scores, methodology, caveats and provenance~\hyperlink{fmi-source-14}{[R14]}; Fields Model partial-mark spot check: scope and named cases~\hyperlink{fmi-source-22}{[R22]}. \\[4pt]
\textit{6. Claude Fable 5 (Deedy) (cont.)} &
\textbf{Own problem-specific mark scheme shared?}\enspace \textbf{No} --- Published verifier reports describe scores and defects; the cited methodology supplies no separate problem-specific allocation-of-marks scheme.
\par\vspace{2pt}
\textbf{References:} Deedy: scores, methodology, caveats and provenance~\hyperlink{fmi-source-14}{[R14]}. \\[4pt]
\midrule
\textbf{7. GPT-5.6 Sol xhigh (Deedy)} &
\textbf{Was an IMO-experienced person involved in grading?}\enspace \textbf{No} --- \textbf{Grading method:} Claude-based verifier agents, separate from the generating run
\par\vspace{2pt}
One verifier agent per problem was instructed to look for gaps, check algebra symbolically, and machine-test doubtful claims; the grader outputs are published in the repository.
\par\vspace{2pt}
\textbf{IMO experience:} No disclosed human IMO grader.
\par\vspace{2pt}
\textbf{References:} Deedy: scores, methodology, caveats and provenance~\hyperlink{fmi-source-14}{[R14]}. \\[4pt]
\textit{7. GPT-5.6 Sol xhigh (Deedy) (cont.)} &
\textbf{Evaluation was rigorous}\enspace \textbf{No} --- Deedy reports grading by Claude-based verifier agents, with no human grading or separate problem-specific marking scheme published. The Fields Model partial-mark spot check did not verify any 7/\allowbreak{}7 solutions, so it neither validates nor disproves Deedy's reported 42/\allowbreak{}42 for this run.
\par\vspace{2pt}
\textbf{References (basis for this table's assessment):} Deedy: scores, methodology, caveats and provenance~\hyperlink{fmi-source-14}{[R14]}; Fields Model partial-mark spot check: scope and named cases~\hyperlink{fmi-source-22}{[R22]}. \\[4pt]
\textit{7. GPT-5.6 Sol xhigh (Deedy) (cont.)} &
\textbf{Own problem-specific mark scheme shared?}\enspace \textbf{No} --- Published verifier reports describe scores and defects; the cited methodology supplies no separate problem-specific allocation-of-marks scheme.
\par\vspace{2pt}
\textbf{References:} Deedy: scores, methodology, caveats and provenance~\hyperlink{fmi-source-14}{[R14]}. \\[4pt]
\midrule
\textbf{8. GPT-5.6 Sol Pro xhigh (Deedy)} &
\textbf{Was an IMO-experienced person involved in grading?}\enspace \textbf{No} --- \textbf{Grading method:} Claude-based verifier agents, separate from the generating run
\par\vspace{2pt}
One verifier agent per problem was instructed to look for gaps, check algebra symbolically, and machine-test doubtful claims; the grader outputs are published in the repository.
\par\vspace{2pt}
\textbf{IMO experience:} No disclosed human IMO grader.
\par\vspace{2pt}
\textbf{References:} Deedy: scores, methodology, caveats and provenance~\hyperlink{fmi-source-14}{[R14]}. \\[4pt]
\textit{8. GPT-5.6 Sol Pro xhigh (Deedy) (cont.)} &
\textbf{Evaluation was rigorous}\enspace \textbf{No} --- Deedy reports grading by Claude-based verifier agents, with no human grading or separate problem-specific marking scheme published. The Fields Model partial-mark spot check does not analyse a specific grading error for this run. Its illustrative reduction from 37/\allowbreak{}42 to 35/\allowbreak{}42 removes all partial credit; this is not a validated corrected score.
\par\vspace{2pt}
\textbf{References (basis for this table's assessment):} Deedy: scores, methodology, caveats and provenance~\hyperlink{fmi-source-14}{[R14]}; Fields Model partial-mark spot check: scope and named cases~\hyperlink{fmi-source-22}{[R22]}. \\[4pt]
\textit{8. GPT-5.6 Sol Pro xhigh (Deedy) (cont.)} &
\textbf{Own problem-specific mark scheme shared?}\enspace \textbf{No} --- Published verifier reports describe scores and defects; the cited methodology supplies no separate problem-specific allocation-of-marks scheme.
\par\vspace{2pt}
\textbf{References:} Deedy: scores, methodology, caveats and provenance~\hyperlink{fmi-source-14}{[R14]}. \\[4pt]
\midrule
\textbf{9. GPT-5.6 Sol max (Deedy)} &
\textbf{Was an IMO-experienced person involved in grading?}\enspace \textbf{No} --- \textbf{Grading method:} Claude-based verifier agents, separate from the generating run
\par\vspace{2pt}
One verifier agent per problem was instructed to look for gaps, check algebra symbolically, and machine-test doubtful claims; the grader outputs are published in the repository.
\par\vspace{2pt}
\textbf{IMO experience:} No disclosed human IMO grader.
\par\vspace{2pt}
\textbf{References:} Deedy: scores, methodology, caveats and provenance~\hyperlink{fmi-source-14}{[R14]}. \\[4pt]
\textit{9. GPT-5.6 Sol max (Deedy) (cont.)} &
\textbf{Evaluation was rigorous}\enspace \textbf{No} --- Deedy reports grading by Claude-based verifier agents, with no human grading or separate problem-specific marking scheme published. On P3, the verifier awarded 1/\allowbreak{}7 for an elementary reformulation despite acknowledging that the entire crux was absent. The Fields Model partial-mark spot check argues that this work should receive 0.
\par\vspace{2pt}
\textbf{References (basis for this table's assessment):} Deedy: scores, methodology, caveats and provenance~\hyperlink{fmi-source-14}{[R14]}; Fields Model partial-mark spot check: scope and named cases~\hyperlink{fmi-source-22}{[R22]}. \\[4pt]
\textit{9. GPT-5.6 Sol max (Deedy) (cont.)} &
\textbf{Own problem-specific mark scheme shared?}\enspace \textbf{No} --- Published verifier reports describe scores and defects; the cited methodology supplies no separate problem-specific allocation-of-marks scheme.
\par\vspace{2pt}
\textbf{References:} Deedy: scores, methodology, caveats and provenance~\hyperlink{fmi-source-14}{[R14]}. \\[4pt]
\midrule
\textbf{10. GPT-5.6 Sol default (Deedy)} &
\textbf{Was an IMO-experienced person involved in grading?}\enspace \textbf{No} --- \textbf{Grading method:} Claude-based verifier agents, separate from the generating run
\par\vspace{2pt}
One verifier agent per problem was instructed to look for gaps, check algebra symbolically, and machine-test doubtful claims; the grader outputs are published in the repository.
\par\vspace{2pt}
\textbf{IMO experience:} No disclosed human IMO grader.
\par\vspace{2pt}
\textbf{References:} Deedy: scores, methodology, caveats and provenance~\hyperlink{fmi-source-14}{[R14]}. \\[4pt]
\textit{10. GPT-5.6 Sol default (Deedy) (cont.)} &
\textbf{Evaluation was rigorous}\enspace \textbf{No} --- Deedy reports grading by Claude-based verifier agents, with no human grading or separate problem-specific marking scheme published. On P2, the verifier awarded 4/\allowbreak{}7 despite identifying an unproved central identity; the Fields Model partial-mark spot check argues for 0. The P3 award of 2/\allowbreak{}7 is also questioned, but explicitly left for further investigation.
\par\vspace{2pt}
\textbf{References (basis for this table's assessment):} Deedy: scores, methodology, caveats and provenance~\hyperlink{fmi-source-14}{[R14]}; Fields Model partial-mark spot check: scope and named cases~\hyperlink{fmi-source-22}{[R22]}. \\[4pt]
\textit{10. GPT-5.6 Sol default (Deedy) (cont.)} &
\textbf{Own problem-specific mark scheme shared?}\enspace \textbf{No} --- Published verifier reports describe scores and defects; the cited methodology supplies no separate problem-specific allocation-of-marks scheme.
\par\vspace{2pt}
\textbf{References:} Deedy: scores, methodology, caveats and provenance~\hyperlink{fmi-source-14}{[R14]}. \\[4pt]
\midrule
\textbf{11. Kimi K3 (Deedy)} &
\textbf{Was an IMO-experienced person involved in grading?}\enspace \textbf{No} --- \textbf{Grading method:} Claude-based verifier agents, separate from the generating run
\par\vspace{2pt}
One verifier agent per problem was instructed to look for gaps, check algebra symbolically, and machine-test doubtful claims; the grader outputs are published in the repository.
\par\vspace{2pt}
\textbf{IMO experience:} No disclosed human IMO grader.
\par\vspace{2pt}
\textbf{References:} Deedy: scores, methodology, caveats and provenance~\hyperlink{fmi-source-14}{[R14]}. \\[4pt]
\textit{11. Kimi K3 (Deedy) (cont.)} &
\textbf{Evaluation was rigorous}\enspace \textbf{No} --- Deedy reports grading by Claude-based verifier agents, with no human grading or separate problem-specific marking scheme published. The Fields Model partial-mark spot check did not verify any 7/\allowbreak{}7 solutions, so it neither validates nor disproves Deedy's reported 42/\allowbreak{}42 for this run.
\par\vspace{2pt}
\textbf{References (basis for this table's assessment):} Deedy: scores, methodology, caveats and provenance~\hyperlink{fmi-source-14}{[R14]}; Fields Model partial-mark spot check: scope and named cases~\hyperlink{fmi-source-22}{[R22]}. \\[4pt]
\textit{11. Kimi K3 (Deedy) (cont.)} &
\textbf{Own problem-specific mark scheme shared?}\enspace \textbf{No} --- Published verifier reports describe scores and defects; the cited methodology supplies no separate problem-specific allocation-of-marks scheme.
\par\vspace{2pt}
\textbf{References:} Deedy: scores, methodology, caveats and provenance~\hyperlink{fmi-source-14}{[R14]}. \\[4pt]
\midrule
\textbf{12. Meta Muse Spark 1.1 (Deedy)} &
\textbf{Was an IMO-experienced person involved in grading?}\enspace \textbf{No} --- \textbf{Grading method:} Claude-based verifier agents, separate from the generating run
\par\vspace{2pt}
One verifier agent per problem was instructed to look for gaps, check algebra symbolically, and machine-test doubtful claims; the grader outputs are published in the repository.
\par\vspace{2pt}
\textbf{IMO experience:} No disclosed human IMO grader.
\par\vspace{2pt}
\textbf{References:} Deedy: scores, methodology, caveats and provenance~\hyperlink{fmi-source-14}{[R14]}. \\[4pt]
\textit{12. Meta Muse Spark 1.1 (Deedy) (cont.)} &
\textbf{Evaluation was rigorous}\enspace \textbf{No} --- Deedy reports grading by Claude-based verifier agents, with no human grading or separate problem-specific marking scheme published. The Fields Model partial-mark spot check challenges P2's 2/\allowbreak{}7 for an unfinished coordinate reduction and P3's 1/\allowbreak{}7 for work containing a wrong answer and a lower-bound claim the verifier found false. It argues that both should receive 0.
\par\vspace{2pt}
\textbf{References (basis for this table's assessment):} Deedy: scores, methodology, caveats and provenance~\hyperlink{fmi-source-14}{[R14]}; Fields Model partial-mark spot check: scope and named cases~\hyperlink{fmi-source-22}{[R22]}. \\[4pt]
\textit{12. Meta Muse Spark 1.1 (Deedy) (cont.)} &
\textbf{Own problem-specific mark scheme shared?}\enspace \textbf{No} --- Published verifier reports describe scores and defects; the cited methodology supplies no separate problem-specific allocation-of-marks scheme.
\par\vspace{2pt}
\textbf{References:} Deedy: scores, methodology, caveats and provenance~\hyperlink{fmi-source-14}{[R14]}. \\[4pt]
\midrule
\textbf{13. DeepSeek V4 Pro (Deedy)} &
\textbf{Was an IMO-experienced person involved in grading?}\enspace \textbf{No} --- \textbf{Grading method:} Claude-based verifier agents, separate from the generating run
\par\vspace{2pt}
One verifier agent per problem was instructed to look for gaps, check algebra symbolically, and machine-test doubtful claims; the grader outputs are published in the repository.
\par\vspace{2pt}
\textbf{IMO experience:} No disclosed human IMO grader.
\par\vspace{2pt}
\textbf{References:} Deedy: scores, methodology, caveats and provenance~\hyperlink{fmi-source-14}{[R14]}. \\[4pt]
\textit{13. DeepSeek V4 Pro (Deedy) (cont.)} &
\textbf{Evaluation was rigorous}\enspace \textbf{No} --- Deedy reports grading by Claude-based verifier agents, with no human grading or separate problem-specific marking scheme published. The Fields Model partial-mark spot check challenges P2's 2/\allowbreak{}7 for a coordinate reduction with the proof left unfinished and P3's 1/\allowbreak{}7 for small cases and a false conjecture. It argues that both should receive 0.
\par\vspace{2pt}
\textbf{References (basis for this table's assessment):} Deedy: scores, methodology, caveats and provenance~\hyperlink{fmi-source-14}{[R14]}; Fields Model partial-mark spot check: scope and named cases~\hyperlink{fmi-source-22}{[R22]}. \\[4pt]
\textit{13. DeepSeek V4 Pro (Deedy) (cont.)} &
\textbf{Own problem-specific mark scheme shared?}\enspace \textbf{No} --- Published verifier reports describe scores and defects; the cited methodology supplies no separate problem-specific allocation-of-marks scheme.
\par\vspace{2pt}
\textbf{References:} Deedy: scores, methodology, caveats and provenance~\hyperlink{fmi-source-14}{[R14]}. \\[4pt]
\midrule
\textbf{14. Claude Sonnet 5 + AutoFyn} &
\textbf{Was an IMO-experienced person involved in grading?}\enspace \textbf{Yes} --- \textbf{Grading method:} Frontier-model audit + review by past IMO medalists.
\par\vspace{2pt}
Every run was audited by a frontier model other than the one that produced it, under a fixed reviewer prompt, and a panel of past IMO medalists then reviewed those audits.
\par\vspace{2pt}
\textbf{IMO experience:} Yes.
\par\vspace{2pt}
\textbf{References:} AutoFyn archive: contents and grading protocol~\hyperlink{fmi-source-39}{[R39]}; claude-sonnet-5 three runs, proof files, process logs and audits~\hyperlink{fmi-source-40}{[R40]}; AutoFyn report, \S{}\S{}3.3--3.4 and Tables 3--4, pp. 4--6~\hyperlink{fmi-source-41}{[R41]}. \\[4pt]
\textit{14. Claude Sonnet 5 + AutoFyn (cont.)} &
\textbf{Evaluation was rigorous}\enspace \textbf{Yes} --- Each run has public per-problem proofs and a detailed audit under a strict completion-heavy rubric. A frontier model other than the generating model checked the mathematical arguments, and a panel of past IMO medalists reviewed the audits. Three separate runs were evaluated. The process was not official IMO grading, and one Sonnet audit contains a 26/\allowbreak{}27-point reporting inconsistency, but the mathematical review itself was multi-stage and substantially documented.
\par\vspace{2pt}
\textbf{References (basis for this table's assessment):} AutoFyn archive: contents and grading protocol~\hyperlink{fmi-source-39}{[R39]}; claude-sonnet-5 three runs, proof files, process logs and audits~\hyperlink{fmi-source-40}{[R40]}; AutoFyn report, \S{}\S{}3.3--3.4 and Tables 3--4, pp. 4--6~\hyperlink{fmi-source-41}{[R41]}. \\[4pt]
\textit{14. Claude Sonnet 5 + AutoFyn (cont.)} &
\textbf{Own problem-specific mark scheme shared?}\enspace \textbf{No} --- The archive describes a fixed reviewer prompt, model audits and review by past IMO medalists. It publishes audits and scored write-ups, but supplies no separate problem-specific allocation-of-marks scheme.
\par\vspace{2pt}
\textbf{References:} AutoFyn archive: contents and grading protocol~\hyperlink{fmi-source-39}{[R39]}; claude-sonnet-5 three runs, proof files, process logs and audits~\hyperlink{fmi-source-40}{[R40]}. \\[4pt]
\midrule
\textbf{15. GLM-5.2 + AutoFyn} &
\textbf{Was an IMO-experienced person involved in grading?}\enspace \textbf{Yes} --- \textbf{Grading method:} GPT-5.6 audit + review by past IMO medalists.
\par\vspace{2pt}
Each archived run was audited by GPT-5.6 under the fixed review protocol, and a panel of past IMO medalists then reviewed the audit. The published scores reflect both stages rather than unaudited model verdicts.
\par\vspace{2pt}
\textbf{IMO experience:} Yes.
\par\vspace{2pt}
\textbf{References:} AutoFyn archive: contents and grading protocol~\hyperlink{fmi-source-39}{[R39]}; glm-5-2 three runs, proof files, process logs and audits~\hyperlink{fmi-source-46}{[R46]}; AutoFyn report, \S{}\S{}3.3--3.4 and Tables 3--4, pp. 4--6~\hyperlink{fmi-source-41}{[R41]}. \\[4pt]
\textit{15. GLM-5.2 + AutoFyn (cont.)} &
\textbf{Evaluation was rigorous}\enspace \textbf{Yes} --- All three runs have public proof and process artifacts and detailed GPT-5.6 audits using a strict IMO-style completion standard. A panel of past IMO medalists then reviewed the audits, so the scores reflect a documented model-audit plus expert-review process rather than unaudited LLM judging. The evaluation was conducted by the AutoFyn team rather than by the IMO.
\par\vspace{2pt}
\textbf{References (basis for this table's assessment):} AutoFyn archive: contents and grading protocol~\hyperlink{fmi-source-39}{[R39]}; glm-5-2 three runs, proof files, process logs and audits~\hyperlink{fmi-source-46}{[R46]}; AutoFyn report, \S{}\S{}3.3--3.4 and Tables 3--4, pp. 4--6~\hyperlink{fmi-source-41}{[R41]}. \\[4pt]
\textit{15. GLM-5.2 + AutoFyn (cont.)} &
\textbf{Own problem-specific mark scheme shared?}\enspace \textbf{No} --- The archive describes a fixed reviewer prompt, model audits and review by past IMO medalists. It publishes audits and scored write-ups, but supplies no separate problem-specific allocation-of-marks scheme.
\par\vspace{2pt}
\textbf{References:} AutoFyn archive: contents and grading protocol~\hyperlink{fmi-source-39}{[R39]}; glm-5-2 three runs, proof files, process logs and audits~\hyperlink{fmi-source-46}{[R46]}. \\[4pt]
\midrule
\rowcolor{FMTableHighlight}
\textbf{16. \model{}} &
\textbf{Was an IMO-experienced person involved in grading?}\enspace \textbf{Yes} --- \textbf{Grading method:} Expert human grading; GPT-5.6 Sol Pro cross-check
\par\vspace{2pt}
An expert human read and assessed every solution in full. GPT-5.6 Sol Pro independently checked each solution with a structured prompt, but the published final marks are the human grader's.
\par\vspace{2pt}
\textbf{IMO experience:} Yes --- the expert human had twice served on the IMO Problem Selection Committee. The public source does not state that the grader was an IMO medalist.
\par\vspace{2pt}
\textbf{References:} FM-Pochi grading method, scores, proofs and reruns~\hyperlink{fmi-source-50}{[R50]}. \\[4pt]
\rowcolor{FMTableHighlight}
\textit{16. \model{} (cont.)} &
\textbf{Evaluation was rigorous}\enspace \textbf{Yes} --- An expert human read every solution in full and assigned the final marks; the disclosed qualification is two-time service on the IMO Problem Selection Committee. GPT-5.6 Sol Pro provided a structured second-pass check rather than determining the score. Raw submissions, per-problem scores, assessment prompts, grading commentary, and uncertainty notes are public. This was not official IMO grading: no official problem-specific mark schemes were available, and the public description appears to identify one human grader. Therefore, 'Yes' means careful and auditable, not official or multi-grader judging.
\par\vspace{2pt}
\textbf{References (basis for this table's assessment):} FM-Pochi grading method, scores, proofs and reruns~\hyperlink{fmi-source-50}{[R50]}. \\[4pt]
\rowcolor{FMTableHighlight}
\textit{16. \model{} (cont.)} &
\textbf{Own problem-specific mark scheme shared?}\enspace \textbf{No} --- Broad IMO grading standards and an assessment prompt are supplied, but no own problem-specific mark scheme is supplied.
\par\vspace{2pt}
\textbf{References:} FM-Pochi grading method, scores, proofs and reruns~\hyperlink{fmi-source-50}{[R50]}. \\[4pt]
\end{longtable}
\endgroup

%% file: tables/imo2026_05_robustness.tex
\begingroup
\normalsize
\setlength{\tabcolsep}{5pt}
\renewcommand{\arraystretch}{1.05}
\setlength{\LTleft}{0pt}
\setlength{\LTright}{0pt}
\setlength{\LTcapwidth}{\linewidth}
\setlength{\LTpre}{6pt}
\setlength{\LTpost}{6pt}
\setlength{\emergencystretch}{1em}
\hyphenpenalty=300
\setlength{\FMIusablewidth}{\dimexpr\linewidth-2\tabcolsep\relax}
\begin{longtable}{@{}>{\RaggedRight\arraybackslash}p{0.23\FMIusablewidth}>{\RaggedRight\arraybackslash}p{0.77\FMIusablewidth}@{}}
\caption{Robustness and runtime: additional assessment fields omitted from Table~\ref{tab:openness}. Independent complete-paper reruns, partial reruns, repair rounds and internal search rounds remain distinct.}\label{tab:fmi-full-robustness}\\
\toprule
\rowcolor{FMTableHeader}
\textbf{No. and model /\allowbreak{} system} & \textbf{Recorded assessments and supporting comments} \\
\midrule
\endfirsthead
\multicolumn{2}{@{}l@{}}{\textit{Table~\thetable\ (continued)}}\\[3pt]
\toprule
\rowcolor{FMTableHeader}
\textbf{No. and model /\allowbreak{} system} & \textbf{Recorded assessments and supporting comments} \\
\midrule
\endhead
\midrule
\multicolumn{2}{r@{}}{\textit{Continued on the next page}}\\
\endfoot
\bottomrule
\endlastfoot
\textbf{1. Huawei Celia} &
\textbf{Multiple runs assessing robustness?}\enspace \textbf{No} --- No public end-to-end replicated runs identified.
\par\vspace{2pt}
\textbf{References:} Huawei announcement~\hyperlink{fmi-source-1}{[R1]}. \\[4pt]
\textit{1. Huawei Celia (cont.)} &
\textbf{Runtime disclosure}\enspace \textbf{No} --- \textbf{Published runtime:} Not disclosed.
\par\vspace{2pt}
No model inference runtime was disclosed.
\par\vspace{2pt}
\textbf{References:} Huawei announcement~\hyperlink{fmi-source-1}{[R1]}. \\[4pt]
\midrule
\textbf{2. RedNote dots-note-3.0} &
\textbf{Multiple runs assessing robustness?}\enspace \textbf{No} --- No independent full-paper reruns disclosed; the system did use multiple parallel Proof \ensuremath{\rightarrow} Verify \ensuremath{\rightarrow} Refine rounds internally.
\par\vspace{2pt}
\textbf{References:} dots IMO result, method and submitted proofs~\hyperlink{fmi-source-3}{[R3]}. \\[4pt]
\textit{2. RedNote dots-note-3.0 (cont.)} &
\textbf{Runtime disclosure}\enspace \textbf{No} --- \textbf{Published runtime:} Not disclosed.
\par\vspace{2pt}
No wall-clock inference runtime for the IMO run was disclosed.
\par\vspace{2pt}
\textbf{References:} dots IMO result, method and submitted proofs~\hyperlink{fmi-source-3}{[R3]}. \\[4pt]
\midrule
\textbf{3. NVIDIA Nemotron 3 Ultra ensemble} &
\textbf{Multiple runs assessing robustness?}\enspace \textbf{No} --- No public replicated contest runs; NVIDIA mentioned additional untimed post-contest runs being validated, not a published robustness distribution.
\par\vspace{2pt}
\textbf{References:} NVIDIA technical-team account: ensemble, limits and planned release~\hyperlink{fmi-source-7}{[R7]}. \\[4pt]
\textit{3. NVIDIA Nemotron 3 Ultra ensemble (cont.)} &
\textbf{Runtime disclosure}\enspace \textbf{Partial} --- \textbf{Published runtime:} NVIDIA reports using the same time limit as human contestants, but does not disclose the actual consumed inference wall-clock time.
\par\vspace{2pt}
\textbf{References:} NVIDIA technical-team account: ensemble, limits and planned release~\hyperlink{fmi-source-7}{[R7]}. \\[4pt]
\midrule
\textbf{4. Meta internal Muse Spark} &
\textbf{Multiple runs assessing robustness?}\enspace \textbf{No} --- No public replicated full-paper runs identified.
\par\vspace{2pt}
\textbf{References:} Shuchao Bi's Meta result announcement~\hyperlink{fmi-source-12}{[R12]}. \\[4pt]
\textit{4. Meta internal Muse Spark (cont.)} &
\textbf{Runtime disclosure}\enspace \textbf{No} --- \textbf{Published runtime:} Not disclosed.
\par\vspace{2pt}
Meta states that the IMO submission was made under real competition conditions, but does not report actual inference wall-clock time.
\par\vspace{2pt}
\textbf{References:} Shuchao Bi's Meta result announcement~\hyperlink{fmi-source-12}{[R12]}. \\[4pt]
\midrule
\textbf{5. Claude Opus 5 (Anthropic)} &
\textbf{Multiple runs assessing robustness?}\enspace \textbf{Partial} --- Four independent solutions per problem (24 primary solutions), rather than multiple complete six-problem contest reruns.
\par\vspace{2pt}
\textbf{References:} Claude Opus 5 system card, \S{}8.6, pp. 152--153~\hyperlink{fmi-source-15}{[R15]}. \\[4pt]
\textit{5. Claude Opus 5 (Anthropic) (cont.)} &
\textbf{Runtime disclosure}\enspace \textbf{No} --- \textbf{Published runtime:} Not disclosed.
\par\vspace{2pt}
No wall-clock runtime was reported; Anthropic instead disclosed the number of attempts and an output-token cap.
\par\vspace{2pt}
\textbf{References:} Claude Opus 5 system card, \S{}8.6, pp. 152--153~\hyperlink{fmi-source-15}{[R15]}. \\[4pt]
\midrule
\textbf{6. Claude Fable 5 (Deedy)} &
\textbf{Multiple runs assessing robustness?}\enspace \textbf{No} --- No multiple complete-paper reruns for this exact configuration; 9 total rounds /\allowbreak{} 6 productive rounds were recorded.
\par\vspace{2pt}
\textbf{References:} Deedy run report: times, rounds, tokens and costs~\hyperlink{fmi-source-23}{[R23]}; Deedy: scores, methodology, caveats and provenance~\hyperlink{fmi-source-14}{[R14]}. \\[4pt]
\textit{6. Claude Fable 5 (Deedy) (cont.)} &
\textbf{Runtime disclosure}\enspace \textbf{Yes} --- \textbf{Published runtime:} 1.8 h clean /\allowbreak{} 2.5 h total
\par\vspace{2pt}
The public report gives measured wall-clock time from the run logs: 1.8 h clean and 2.5 h total. `Clean' excludes failed infrastructure/\allowbreak{}billing rounds, while `total' includes them.
\par\vspace{2pt}
These totals sum durations across problems and rounds; they should not be interpreted as the elapsed time of a single simultaneously executed six-problem session.
\par\vspace{2pt}
\textbf{References:} Deedy run report: times, rounds, tokens and costs~\hyperlink{fmi-source-23}{[R23]}; Deedy: scores, methodology, caveats and provenance~\hyperlink{fmi-source-14}{[R14]}. \\[4pt]
\midrule
\textbf{7. GPT-5.6 Sol xhigh (Deedy)} &
\textbf{Multiple runs assessing robustness?}\enspace \textbf{No} --- No independent repeat of the exact GPT-5.6 Sol xhigh configuration was published; repair rounds and different reasoning settings are not replicated full-paper runs.
\par\vspace{2pt}
\textbf{References:} Deedy run report: times, rounds, tokens and costs~\hyperlink{fmi-source-23}{[R23]}; Deedy: scores, methodology, caveats and provenance~\hyperlink{fmi-source-14}{[R14]}. \\[4pt]
\textit{7. GPT-5.6 Sol xhigh (Deedy) (cont.)} &
\textbf{Runtime disclosure}\enspace \textbf{Yes} --- \textbf{Published runtime:} 1.6 h clean /\allowbreak{} 3.8 h total
\par\vspace{2pt}
The public report gives measured wall-clock time from the run logs; ``clean'' includes productive rounds, including productive repairs, while ``total'' includes every round, including failures.
\par\vspace{2pt}
These totals sum durations across problems and rounds; they should not be interpreted as the elapsed time of a single simultaneously executed six-problem session.
\par\vspace{2pt}
\textbf{References:} Deedy run report: times, rounds, tokens and costs~\hyperlink{fmi-source-23}{[R23]}; Deedy: scores, methodology, caveats and provenance~\hyperlink{fmi-source-14}{[R14]}. \\[4pt]
\midrule
\textbf{8. GPT-5.6 Sol Pro xhigh (Deedy)} &
\textbf{Multiple runs assessing robustness?}\enspace \textbf{No} --- No repeated complete-paper runs for this exact setting.
\par\vspace{2pt}
\textbf{References:} Deedy run report: times, rounds, tokens and costs~\hyperlink{fmi-source-23}{[R23]}; Deedy: scores, methodology, caveats and provenance~\hyperlink{fmi-source-14}{[R14]}. \\[4pt]
\textit{8. GPT-5.6 Sol Pro xhigh (Deedy) (cont.)} &
\textbf{Runtime disclosure}\enspace \textbf{Yes} --- \textbf{Published runtime:} 2.1 h clean /\allowbreak{} 3.3 h total
\par\vspace{2pt}
The report gives measured wall-clock time from the run logs; ``clean'' includes productive rounds only, while ``total'' also includes interrupted/\allowbreak{}infrastructure-failure rounds.
\par\vspace{2pt}
These totals sum durations across problems and rounds; they should not be interpreted as the elapsed time of a single simultaneously executed six-problem session.
\par\vspace{2pt}
\textbf{References:} Deedy run report: times, rounds, tokens and costs~\hyperlink{fmi-source-23}{[R23]}; Deedy: scores, methodology, caveats and provenance~\hyperlink{fmi-source-14}{[R14]}. \\[4pt]
\midrule
\textbf{9. GPT-5.6 Sol max (Deedy)} &
\textbf{Multiple runs assessing robustness?}\enspace \textbf{No} --- No repeated complete-paper runs for this exact setting.
\par\vspace{2pt}
\textbf{References:} Deedy run report: times, rounds, tokens and costs~\hyperlink{fmi-source-23}{[R23]}; Deedy: scores, methodology, caveats and provenance~\hyperlink{fmi-source-14}{[R14]}. \\[4pt]
\textit{9. GPT-5.6 Sol max (Deedy) (cont.)} &
\textbf{Runtime disclosure}\enspace \textbf{Yes} --- \textbf{Published runtime:} 2.1 h clean /\allowbreak{} 2.1 h total
\par\vspace{2pt}
The report rounds both clean and total wall-clock time to 2.1 h. It also records 10 sessions, of which 6 were productive, and slightly different clean and total costs, so the rounded equality should not be read as zero overhead.
\par\vspace{2pt}
These totals sum durations across problems and rounds; they should not be interpreted as the elapsed time of a single simultaneously executed six-problem session.
\par\vspace{2pt}
\textbf{References:} Deedy run report: times, rounds, tokens and costs~\hyperlink{fmi-source-23}{[R23]}; Deedy: scores, methodology, caveats and provenance~\hyperlink{fmi-source-14}{[R14]}. \\[4pt]
\midrule
\textbf{10. GPT-5.6 Sol default (Deedy)} &
\textbf{Multiple runs assessing robustness?}\enspace \textbf{No} --- No repeated complete-paper runs for this exact setting.
\par\vspace{2pt}
\textbf{References:} Deedy run report: times, rounds, tokens and costs~\hyperlink{fmi-source-23}{[R23]}; Deedy: scores, methodology, caveats and provenance~\hyperlink{fmi-source-14}{[R14]}. \\[4pt]
\textit{10. GPT-5.6 Sol default (Deedy) (cont.)} &
\textbf{Runtime disclosure}\enspace \textbf{Yes} --- \textbf{Published runtime:} 1.0 h clean /\allowbreak{} 1.0 h total
\par\vspace{2pt}
The report gives measured wall-clock time from the run logs; default effort was a clean single-pass run with one productive round per problem.
\par\vspace{2pt}
These totals sum durations across problems and rounds; they should not be interpreted as the elapsed time of a single simultaneously executed six-problem session.
\par\vspace{2pt}
\textbf{References:} Deedy run report: times, rounds, tokens and costs~\hyperlink{fmi-source-23}{[R23]}; Deedy: scores, methodology, caveats and provenance~\hyperlink{fmi-source-14}{[R14]}. \\[4pt]
\midrule
\textbf{11. Kimi K3 (Deedy)} &
\textbf{Multiple runs assessing robustness?}\enspace \textbf{No} --- No independent complete-paper rerun; repair rounds test corrigibility rather than run-to-run robustness.
\par\vspace{2pt}
\textbf{References:} Deedy run report: times, rounds, tokens and costs~\hyperlink{fmi-source-23}{[R23]}; Deedy: scores, methodology, caveats and provenance~\hyperlink{fmi-source-14}{[R14]}. \\[4pt]
\textit{11. Kimi K3 (Deedy) (cont.)} &
\textbf{Runtime disclosure}\enspace \textbf{Yes} --- \textbf{Published runtime:} 6.5 h clean /\allowbreak{} 17.4 h total
\par\vspace{2pt}
The report gives measured wall-clock time from the run logs; ``clean'' includes productive rounds, including productive repairs, while ``total'' includes every round, including failures.
\par\vspace{2pt}
These totals sum durations across problems and rounds; they should not be interpreted as the elapsed time of a single simultaneously executed six-problem session.
\par\vspace{2pt}
\textbf{References:} Deedy run report: times, rounds, tokens and costs~\hyperlink{fmi-source-23}{[R23]}; Deedy: scores, methodology, caveats and provenance~\hyperlink{fmi-source-14}{[R14]}. \\[4pt]
\midrule
\textbf{12. Meta Muse Spark 1.1 (Deedy)} &
\textbf{Multiple runs assessing robustness?}\enspace \textbf{No} --- No repeated complete-paper runs for this exact configuration.
\par\vspace{2pt}
\textbf{References:} Deedy run report: times, rounds, tokens and costs~\hyperlink{fmi-source-23}{[R23]}; Deedy: scores, methodology, caveats and provenance~\hyperlink{fmi-source-14}{[R14]}. \\[4pt]
\textit{12. Meta Muse Spark 1.1 (Deedy) (cont.)} &
\textbf{Runtime disclosure}\enspace \textbf{Yes} --- \textbf{Published runtime:} 2.3 h clean /\allowbreak{} 2.3 h total
\par\vspace{2pt}
The report gives measured wall-clock time from the run logs; Muse Spark 1.1 was a clean single-pass run, so clean and total runtime are identical.
\par\vspace{2pt}
These totals sum durations across problems and rounds; they should not be interpreted as the elapsed time of a single simultaneously executed six-problem session.
\par\vspace{2pt}
\textbf{References:} Deedy run report: times, rounds, tokens and costs~\hyperlink{fmi-source-23}{[R23]}; Deedy: scores, methodology, caveats and provenance~\hyperlink{fmi-source-14}{[R14]}. \\[4pt]
\midrule
\textbf{13. DeepSeek V4 Pro (Deedy)} &
\textbf{Multiple runs assessing robustness?}\enspace \textbf{No} --- No independent full rerun disclosed.
\par\vspace{2pt}
\textbf{References:} Deedy run report: times, rounds, tokens and costs~\hyperlink{fmi-source-23}{[R23]}; Deedy: scores, methodology, caveats and provenance~\hyperlink{fmi-source-14}{[R14]}. \\[4pt]
\textit{13. DeepSeek V4 Pro (Deedy) (cont.)} &
\textbf{Runtime disclosure}\enspace \textbf{Yes} --- \textbf{Published runtime:} 8.9 h clean /\allowbreak{} 8.9 h total (534 minutes)
\par\vspace{2pt}
The report gives measured wall-clock time from the run logs; DeepSeek had one productive round per problem, so clean and total runtime are identical.
\par\vspace{2pt}
These totals sum durations across problems and rounds; they should not be interpreted as the elapsed time of a single simultaneously executed six-problem session.
\par\vspace{2pt}
\textbf{References:} Deedy run report: times, rounds, tokens and costs~\hyperlink{fmi-source-23}{[R23]}; Deedy: scores, methodology, caveats and provenance~\hyperlink{fmi-source-14}{[R14]}. \\[4pt]
\midrule
\textbf{14. Claude Sonnet 5 + AutoFyn} &
\textbf{Multiple runs assessing robustness?}\enspace \textbf{Yes} --- Three separate archived AutoFyn runs are public: 35/\allowbreak{}42, 26/\allowbreak{}42 by the per-problem executive table, and 28/\allowbreak{}42. The run-02 audit's closing sentence instead says 27/\allowbreak{}42, so that file is internally inconsistent.
\par\vspace{2pt}
\textbf{References:} AutoFyn archive: contents and grading protocol~\hyperlink{fmi-source-39}{[R39]}; claude-sonnet-5 three runs, proof files, process logs and audits~\hyperlink{fmi-source-40}{[R40]}; AutoFyn report, \S{}\S{}3.3--3.4 and Tables 3--4, pp. 4--6~\hyperlink{fmi-source-41}{[R41]}. \\[4pt]
\textit{14. Claude Sonnet 5 + AutoFyn (cont.)} &
\textbf{Runtime disclosure}\enspace \textbf{Partial} --- \textbf{Published runtime:} The report gives 2,200 minutes (36 h 40 min) as the sum of the six mean problem episode lengths for Claude Sonnet 5 + AutoFyn, averaged over three runs. Idle time awaiting rate-limit resets is excluded. The protocol imposes a 20-hour budget per problem, checked between rounds; one P6 episode overran it. This is not a separately reported elapsed runtime for the particular 35/\allowbreak{}42 run. Per-problem process logs also contain timestamps and operation durations.
\par\vspace{2pt}
\textbf{References:} AutoFyn archive: contents and grading protocol~\hyperlink{fmi-source-39}{[R39]}; claude-sonnet-5 three runs, proof files, process logs and audits~\hyperlink{fmi-source-40}{[R40]}; AutoFyn report, \S{}\S{}3.3--3.4 and Tables 3--4, pp. 4--6~\hyperlink{fmi-source-41}{[R41]}. \\[4pt]
\midrule
\textbf{15. GLM-5.2 + AutoFyn} &
\textbf{Multiple runs assessing robustness?}\enspace \textbf{Yes} --- Three separate archived AutoFyn runs are public: 34/\allowbreak{}42, 34/\allowbreak{}42, and 28/\allowbreak{}42, showing substantial run-to-run variation.
\par\vspace{2pt}
\textbf{References:} AutoFyn archive: contents and grading protocol~\hyperlink{fmi-source-39}{[R39]}; glm-5-2 three runs, proof files, process logs and audits~\hyperlink{fmi-source-46}{[R46]}; AutoFyn report, \S{}\S{}3.3--3.4 and Tables 3--4, pp. 4--6~\hyperlink{fmi-source-41}{[R41]}. \\[4pt]
\textit{15. GLM-5.2 + AutoFyn (cont.)} &
\textbf{Runtime disclosure}\enspace \textbf{Partial} --- \textbf{Published runtime:} The report gives 984 minutes (16 h 24 min) as the sum of the six mean problem episode lengths for GLM-5.2 + AutoFyn, averaged over three runs. Idle time awaiting rate-limit resets is excluded. The protocol imposes a 20-hour budget per problem, checked between rounds. This average is not a separate elapsed wall-clock total for each of the three individual runs. Per-problem process logs also contain timestamps and operation durations.
\par\vspace{2pt}
\textbf{References:} AutoFyn archive: contents and grading protocol~\hyperlink{fmi-source-39}{[R39]}; glm-5-2 three runs, proof files, process logs and audits~\hyperlink{fmi-source-46}{[R46]}; AutoFyn report, \S{}\S{}3.3--3.4 and Tables 3--4, pp. 4--6~\hyperlink{fmi-source-41}{[R41]}. \\[4pt]
\midrule
\rowcolor{FMTableHighlight}
\textbf{16. \model{}} &
\textbf{Multiple runs assessing robustness?}\enspace \textbf{Partial} --- The high-budget run of \model{} covered all six problems. Separate xhigh reruns reproduced full-credit solutions for P1, P4, and P5, and P5 was reproduced once more in a third run; P2, P3, and P6 were not rerun in the released robustness set.
\par\vspace{2pt}
\textbf{References:} FM-Pochi grading method, scores, proofs and reruns~\hyperlink{fmi-source-50}{[R50]}. \\[4pt]
\rowcolor{FMTableHighlight}
\textit{16. \model{} (cont.)} &
\textbf{Runtime disclosure}\enspace \textbf{Partial} --- \textbf{\model{}, High (main 21/\allowbreak{}42 evaluation):} The compute report publishes per-call timing statistics, but does not give a consolidated end-to-end elapsed runtime for the complete six-problem evaluation.
The author-supplied scheduler replay report gives 18~h 24~min of
reconstructed active inference time for the complete six-problem
\model{}, High evaluation (21/42), with per-problem times in
Table~\ref{tab:imo2026-inference-runtime} of
Appendix~\ref{app:inference-token-usage}.
\par\vspace{4pt}
\textbf{\deploy{}, High:} The report reconstructs 88,972.895 seconds (approximately 24 h 43 min) of active model-call time from scheduler replay and gives an independent Hugging Face folder span of 24 h 52 min 50 s. The P6 trace ends during round 7 verification, so these describe observed work in an incomplete \deploy{} evaluation, not six completed searches or the elapsed runtime of the \model{}'s 21/\allowbreak{}42 evaluation. Prompt prefill and server-side queuing occurring within a timed
request are included in that request's recorded duration.
The reconstruction excludes startup, work outside timed requests,
uploads, downtime and calls absent from the saved traces.
It therefore does not establish exact end-to-end elapsed time.
\par\vspace{4pt}
\textbf{Configured limit:} The 86,400-second request timeout is a per-request limit, not measured elapsed evaluation time.
\par\vspace{2pt}
\textbf{References:} \model{}, High compute-efficiency report~\hyperlink{fmi-source-59}{[R59]}; \deploy{}, High compute-efficiency report~\hyperlink{fmi-source-60}{[R60]}; FM-Pochi exact high-budget configuration~\hyperlink{fmi-source-56}{[R56]}; author-supplied report \emph{Scheduler replay algorithm for the IMO 2026 high runs}, Sections~2, 5.1--5.3 and~8
(see Appendix~\ref{app:inference-token-usage}). \\[4pt]
\end{longtable}
\endgroup

%% file: tables/imo2026_06_usage.tex
\begingroup
\normalsize
\setlength{\tabcolsep}{5pt}
\renewcommand{\arraystretch}{1.05}
\setlength{\LTleft}{0pt}
\setlength{\LTright}{0pt}
\setlength{\LTcapwidth}{\linewidth}
\setlength{\LTpre}{6pt}
\setlength{\LTpost}{6pt}
\setlength{\emergencystretch}{1em}
\hyphenpenalty=300
\setlength{\FMIusablewidth}{\dimexpr\linewidth-2\tabcolsep\relax}
\begin{longtable}{@{}>{\RaggedRight\arraybackslash}p{0.23\FMIusablewidth}>{\RaggedRight\arraybackslash}p{0.77\FMIusablewidth}@{}}
\caption{Token usage and evaluation cost: additional assessment columns represented by the omission marker in Table~\ref{tab:openness}. Output-token disclosure, prompt-token traffic, aggregate token disclosure and cost are recorded separately. Configured limits are distinguished from actual recorded usage.}\label{tab:fmi-full-usage}\\
\toprule
\rowcolor{FMTableHeader}
\textbf{No. and model /\allowbreak{} system} & \textbf{Recorded assessments and supporting comments} \\
\midrule
\endfirsthead
\multicolumn{2}{@{}l@{}}{\textit{Table~\thetable\ (continued)}}\\[3pt]
\toprule
\rowcolor{FMTableHeader}
\textbf{No. and model /\allowbreak{} system} & \textbf{Recorded assessments and supporting comments} \\
\midrule
\endhead
\midrule
\multicolumn{2}{r@{}}{\textit{Continued on the next page}}\\
\endfoot
\bottomrule
\endlastfoot
\textbf{1. Huawei Celia} &
\textbf{Output /\allowbreak{} generated token disclosure}\enspace \textbf{No} --- The announcement reports the result but gives no generated-token count, per-call token usage or output-token budget for the evaluated system.
\par\vspace{2pt}
\textbf{References:} Huawei announcement~\hyperlink{fmi-source-1}{[R1]}. \\[4pt]
\textit{1. Huawei Celia (cont.)} &
\textbf{Prompt-token traffic}\enspace Aggregate prompt-token usage is not disclosed in the cited evaluation source.
\par\vspace{2pt}
References: Huawei IMO announcement~\hyperlink{fmi-source-1}{[R1]}. \\[4pt]
\textit{1. Huawei Celia (cont.)} &
\textbf{Tokens: disclosure and comment}\enspace \textbf{No} --- No prompt- or output-token counts for the IMO 2026 evaluation were disclosed.
\par\vspace{2pt}
\textbf{References:} Huawei announcement~\hyperlink{fmi-source-1}{[R1]}. \\[4pt]
\textit{1. Huawei Celia (cont.)} &
\textbf{Published evaluation cost}\enspace \textbf{No} --- No evaluation or inference cost was disclosed.
\par\vspace{2pt}
\textbf{References:} Huawei announcement~\hyperlink{fmi-source-1}{[R1]}. \\[4pt]
\midrule
\textbf{2. RedNote dots-note-3.0} &
\textbf{Output /\allowbreak{} generated token disclosure}\enspace \textbf{No} --- The release describes iterative proof generation, review and refinement and publishes final proofs; it gives no generated-token total or output-token budget.
\par\vspace{2pt}
\textbf{References:} dots IMO result, method and submitted proofs~\hyperlink{fmi-source-3}{[R3]}. \\[4pt]
\textit{2. RedNote dots-note-3.0 (cont.)} &
\textbf{Prompt-token traffic}\enspace Aggregate prompt-token usage is not disclosed in the cited evaluation source.
\par\vspace{2pt}
References: dots IMO announcement~\hyperlink{fmi-source-3}{[R3]}. \\[4pt]
\textit{2. RedNote dots-note-3.0 (cont.)} &
\textbf{Tokens: disclosure and comment}\enspace \textbf{No} --- No prompt- or output-token counts for the IMO evaluation were disclosed.
\par\vspace{2pt}
\textbf{References:} dots IMO result, method and submitted proofs~\hyperlink{fmi-source-3}{[R3]}. \\[4pt]
\textit{2. RedNote dots-note-3.0 (cont.)} &
\textbf{Published evaluation cost}\enspace \textbf{No} --- No evaluation or inference cost was disclosed.
\par\vspace{2pt}
\textbf{References:} dots IMO result, method and submitted proofs~\hyperlink{fmi-source-3}{[R3]}. \\[4pt]
\midrule
\textbf{3. NVIDIA Nemotron 3 Ultra ensemble} &
\textbf{Output /\allowbreak{} generated token disclosure}\enspace \textbf{No} --- The announcement specifies the competition time limit and IMO-team grading, but gives no generated-token count or output-token budget.
\par\vspace{2pt}
\textbf{References:} NVIDIA IMO result announcement~\hyperlink{fmi-source-6}{[R6]}; NVIDIA technical-team account: ensemble, limits and planned release~\hyperlink{fmi-source-7}{[R7]}. \\[4pt]
\textit{3. NVIDIA Nemotron 3 Ultra ensemble (cont.)} &
\textbf{Prompt-token traffic}\enspace Aggregate prompt-token usage is not disclosed in the cited evaluation sources.
\par\vspace{2pt}
References: NVIDIA evaluation announcement~\hyperlink{fmi-source-7}{[R7]}; NVIDIA official announcement~\hyperlink{fmi-source-6}{[R6]}. \\[4pt]
\textit{3. NVIDIA Nemotron 3 Ultra ensemble (cont.)} &
\textbf{Tokens: disclosure and comment}\enspace \textbf{No} --- No prompt- or output-token counts for the IMO 2026 evaluation were disclosed.
\par\vspace{2pt}
\textbf{References:} NVIDIA technical-team account: ensemble, limits and planned release~\hyperlink{fmi-source-7}{[R7]}. \\[4pt]
\textit{3. NVIDIA Nemotron 3 Ultra ensemble (cont.)} &
\textbf{Published evaluation cost}\enspace \textbf{No} --- No evaluation or inference cost was disclosed.
\par\vspace{2pt}
\textbf{References:} NVIDIA technical-team account: ensemble, limits and planned release~\hyperlink{fmi-source-7}{[R7]}. \\[4pt]
\midrule
\textbf{4. Meta internal Muse Spark} &
\textbf{Output /\allowbreak{} generated token disclosure}\enspace \textbf{No} --- The announcement describes multi-agent parallel reasoning without tools, but reports neither output-token usage nor an output-token limit for the IMO evaluation.
\par\vspace{2pt}
\textbf{References:} Shuchao Bi's Meta result announcement~\hyperlink{fmi-source-12}{[R12]}. \\[4pt]
\textit{4. Meta internal Muse Spark (cont.)} &
\textbf{Prompt-token traffic}\enspace Aggregate prompt-token usage is not disclosed in the cited evaluation source.
\par\vspace{2pt}
References: Meta internal-model IMO announcement~\hyperlink{fmi-source-12}{[R12]}. \\[4pt]
\textit{4. Meta internal Muse Spark (cont.)} &
\textbf{Tokens: disclosure and comment}\enspace \textbf{No} --- No prompt- or output-token usage figures for the internal IMO evaluation were disclosed.
\par\vspace{2pt}
\textbf{References:} Shuchao Bi's Meta result announcement~\hyperlink{fmi-source-12}{[R12]}. \\[4pt]
\textit{4. Meta internal Muse Spark (cont.)} &
\textbf{Published evaluation cost}\enspace \textbf{No} --- No inference or evaluation cost for the internal IMO run was disclosed.
\par\vspace{2pt}
\textbf{References:} Shuchao Bi's Meta result announcement~\hyperlink{fmi-source-12}{[R12]}. \\[4pt]
\midrule
\textbf{5. Claude Opus 5 (Anthropic)} &
\textbf{Output /\allowbreak{} generated token disclosure}\enspace \textbf{Partial} --- The system card specifies a 256,000-token output cap and four solutions per problem. Attempts reaching the cap were resampled at lower effort; actual total generated-token consumption is not reported.
\par\vspace{2pt}
\textbf{References:} Claude Opus 5 system card, \S{}8.6, pp. 152--153~\hyperlink{fmi-source-15}{[R15]}. \\[4pt]
\textit{5. Claude Opus 5 (Anthropic) (cont.)} &
\textbf{Prompt-token traffic}\enspace Aggregate prompt-token usage is not disclosed in the cited evaluation source.
\par\vspace{2pt}
References: Anthropic Opus 5 system card~\hyperlink{fmi-source-15}{[R15]}. \\[4pt]
\textit{5. Claude Opus 5 (Anthropic) (cont.)} &
\textbf{Tokens: disclosure and comment}\enspace \textbf{Partial} --- A 256,000-token output limit per attempt was disclosed, but actual prompt- and output-token usage was not.
\par\vspace{2pt}
\textbf{References:} Claude Opus 5 system card, \S{}8.6, pp. 152--153~\hyperlink{fmi-source-15}{[R15]}. \\[4pt]
\textit{5. Claude Opus 5 (Anthropic) (cont.)} &
\textbf{Published evaluation cost}\enspace \textbf{No} --- No total inference/\allowbreak{}evaluation cost for the IMO run was published.
\par\vspace{2pt}
\textbf{References:} Claude Opus 5 system card, \S{}8.6, pp. 152--153~\hyperlink{fmi-source-15}{[R15]}. \\[4pt]
\midrule
\textbf{6. Claude Fable 5 (Deedy)} &
\textbf{Output /\allowbreak{} generated token disclosure}\enspace \textbf{Yes} --- 705,277 output tokens. The published total includes reasoning tokens where billed as output.
\par\vspace{2pt}
\textbf{References:} Deedy run report: times, rounds, tokens and costs~\hyperlink{fmi-source-23}{[R23]}; Deedy: scores, methodology, caveats and provenance~\hyperlink{fmi-source-14}{[R14]}. \\[4pt]
\textit{6. Claude Fable 5 (Deedy) (cont.)} &
\textbf{Prompt-token traffic}\enspace 5.453M prompt-token traffic (includes repeated/\allowbreak{}cached conversation traffic; not unique input content)
\par\vspace{2pt}
References: Deedy compute report~\hyperlink{fmi-source-23}{[R23]}. \\[4pt]
\textit{6. Claude Fable 5 (Deedy) (cont.)} &
\textbf{Tokens: disclosure and comment}\enspace \textbf{Yes} --- 705,277 output tokens and 5.453M prompt-token traffic were reported; prompt traffic includes repeated/\allowbreak{}cache-read conversation traffic rather than only unique input.
\par\vspace{2pt}
\textbf{References:} Deedy run report: times, rounds, tokens and costs~\hyperlink{fmi-source-23}{[R23]}; Deedy: scores, methodology, caveats and provenance~\hyperlink{fmi-source-14}{[R14]}. \\[4pt]
\textit{6. Claude Fable 5 (Deedy) (cont.)} &
\textbf{Published evaluation cost}\enspace \textbf{Yes} --- \$51.05 total /\allowbreak{} \$38.83 clean
\par\vspace{2pt}
\textbf{References:} Deedy run report: times, rounds, tokens and costs~\hyperlink{fmi-source-23}{[R23]}; Deedy: scores, methodology, caveats and provenance~\hyperlink{fmi-source-14}{[R14]}. \\[4pt]
\midrule
\textbf{7. GPT-5.6 Sol xhigh (Deedy)} &
\textbf{Output /\allowbreak{} generated token disclosure}\enspace \textbf{Yes} --- 236,172 output tokens. The published total includes reasoning tokens where billed as output.
\par\vspace{2pt}
\textbf{References:} Deedy run report: times, rounds, tokens and costs~\hyperlink{fmi-source-23}{[R23]}; Deedy: scores, methodology, caveats and provenance~\hyperlink{fmi-source-14}{[R14]}. \\[4pt]
\textit{7. GPT-5.6 Sol xhigh (Deedy) (cont.)} &
\textbf{Prompt-token traffic}\enspace 2.690M prompt-token traffic
\par\vspace{2pt}
References: Deedy compute report~\hyperlink{fmi-source-23}{[R23]}. \\[4pt]
\textit{7. GPT-5.6 Sol xhigh (Deedy) (cont.)} &
\textbf{Tokens: disclosure and comment}\enspace \textbf{Yes} --- 236,172 output tokens and 2.690M prompt-token traffic were reported; prompt traffic includes repeated/\allowbreak{}cache-read conversation traffic rather than only unique input.
\par\vspace{2pt}
\textbf{References:} Deedy run report: times, rounds, tokens and costs~\hyperlink{fmi-source-23}{[R23]}; Deedy: scores, methodology, caveats and provenance~\hyperlink{fmi-source-14}{[R14]}. \\[4pt]
\textit{7. GPT-5.6 Sol xhigh (Deedy) (cont.)} &
\textbf{Published evaluation cost}\enspace \textbf{Yes} --- Estimated \$20.54 total /\allowbreak{} \$9.74 clean. The evaluator estimates cost from logged tokens and the listed API pricing; this is not a disclosed provider invoice.
\par\vspace{2pt}
\textbf{References:} Deedy run report: times, rounds, tokens and costs~\hyperlink{fmi-source-23}{[R23]}; Deedy: scores, methodology, caveats and provenance~\hyperlink{fmi-source-14}{[R14]}. \\[4pt]
\midrule
\textbf{8. GPT-5.6 Sol Pro xhigh (Deedy)} &
\textbf{Output /\allowbreak{} generated token disclosure}\enspace \textbf{Yes} --- 620,552 output tokens. The published total includes reasoning tokens where billed as output.
\par\vspace{2pt}
\textbf{References:} Deedy run report: times, rounds, tokens and costs~\hyperlink{fmi-source-23}{[R23]}; Deedy: scores, methodology, caveats and provenance~\hyperlink{fmi-source-14}{[R14]}. \\[4pt]
\textit{8. GPT-5.6 Sol Pro xhigh (Deedy) (cont.)} &
\textbf{Prompt-token traffic}\enspace 5.565M prompt-token traffic
\par\vspace{2pt}
References: Deedy compute report~\hyperlink{fmi-source-23}{[R23]}. \\[4pt]
\textit{8. GPT-5.6 Sol Pro xhigh (Deedy) (cont.)} &
\textbf{Tokens: disclosure and comment}\enspace \textbf{Yes} --- 620,552 output tokens and 5.565M prompt-token traffic were reported; prompt traffic is dominated by repeated/\allowbreak{}cache-read accumulated context rather than unique input.
\par\vspace{2pt}
\textbf{References:} Deedy run report: times, rounds, tokens and costs~\hyperlink{fmi-source-23}{[R23]}; Deedy: scores, methodology, caveats and provenance~\hyperlink{fmi-source-14}{[R14]}. \\[4pt]
\textit{8. GPT-5.6 Sol Pro xhigh (Deedy) (cont.)} &
\textbf{Published evaluation cost}\enspace \textbf{Yes} --- Estimated \$46.44 total /\allowbreak{} \$42.32 clean. The evaluator estimates cost from logged tokens and the listed API pricing; this is not a disclosed provider invoice.
\par\vspace{2pt}
\textbf{References:} Deedy run report: times, rounds, tokens and costs~\hyperlink{fmi-source-23}{[R23]}; Deedy: scores, methodology, caveats and provenance~\hyperlink{fmi-source-14}{[R14]}. \\[4pt]
\midrule
\textbf{9. GPT-5.6 Sol max (Deedy)} &
\textbf{Output /\allowbreak{} generated token disclosure}\enspace \textbf{Yes} --- 204,254 output tokens. The published total includes reasoning tokens where billed as output.
\par\vspace{2pt}
\textbf{References:} Deedy run report: times, rounds, tokens and costs~\hyperlink{fmi-source-23}{[R23]}; Deedy: scores, methodology, caveats and provenance~\hyperlink{fmi-source-14}{[R14]}. \\[4pt]
\textit{9. GPT-5.6 Sol max (Deedy) (cont.)} &
\textbf{Prompt-token traffic}\enspace 3.459M prompt-token traffic
\par\vspace{2pt}
References: Deedy compute report~\hyperlink{fmi-source-23}{[R23]}. \\[4pt]
\textit{9. GPT-5.6 Sol max (Deedy) (cont.)} &
\textbf{Tokens: disclosure and comment}\enspace \textbf{Yes} --- 204,254 output tokens and 3.459M prompt-token traffic were reported; prompt traffic is dominated by repeated/\allowbreak{}cache-read conversation context rather than unique input.
\par\vspace{2pt}
\textbf{References:} Deedy run report: times, rounds, tokens and costs~\hyperlink{fmi-source-23}{[R23]}; Deedy: scores, methodology, caveats and provenance~\hyperlink{fmi-source-14}{[R14]}. \\[4pt]
\textit{9. GPT-5.6 Sol max (Deedy) (cont.)} &
\textbf{Published evaluation cost}\enspace \textbf{Yes} --- Estimated \$23.42 total/\allowbreak{} \$22.30 clean. The evaluator estimates cost from logged tokens and the listed API pricing; this is not a disclosed provider invoice.
\par\vspace{2pt}
\textbf{References:} Deedy run report: times, rounds, tokens and costs~\hyperlink{fmi-source-23}{[R23]}; Deedy: scores, methodology, caveats and provenance~\hyperlink{fmi-source-14}{[R14]}. \\[4pt]
\midrule
\textbf{10. GPT-5.6 Sol default (Deedy)} &
\textbf{Output /\allowbreak{} generated token disclosure}\enspace \textbf{Yes} --- 80,215 output tokens. The published total includes reasoning tokens where billed as output.
\par\vspace{2pt}
\textbf{References:} Deedy run report: times, rounds, tokens and costs~\hyperlink{fmi-source-23}{[R23]}; Deedy: scores, methodology, caveats and provenance~\hyperlink{fmi-source-14}{[R14]}. \\[4pt]
\textit{10. GPT-5.6 Sol default (Deedy) (cont.)} &
\textbf{Prompt-token traffic}\enspace 326k prompt-token traffic
\par\vspace{2pt}
References: Deedy compute report~\hyperlink{fmi-source-23}{[R23]}. \\[4pt]
\textit{10. GPT-5.6 Sol default (Deedy) (cont.)} &
\textbf{Tokens: disclosure and comment}\enspace \textbf{Yes} --- 80,215 output tokens and 326k prompt-token traffic were reported; prompt traffic includes repeated/\allowbreak{}cache-read conversation context rather than only unique input.
\par\vspace{2pt}
\textbf{References:} Deedy run report: times, rounds, tokens and costs~\hyperlink{fmi-source-23}{[R23]}; Deedy: scores, methodology, caveats and provenance~\hyperlink{fmi-source-14}{[R14]}. \\[4pt]
\textit{10. GPT-5.6 Sol default (Deedy) (cont.)} &
\textbf{Published evaluation cost}\enspace \textbf{Yes} --- Estimated \$4.04 total /\allowbreak{} \$4.04 clean. The evaluator estimates cost from logged tokens and the listed API pricing; this is not a disclosed provider invoice.
\par\vspace{2pt}
\textbf{References:} Deedy run report: times, rounds, tokens and costs~\hyperlink{fmi-source-23}{[R23]}; Deedy: scores, methodology, caveats and provenance~\hyperlink{fmi-source-14}{[R14]}. \\[4pt]
\midrule
\textbf{11. Kimi K3 (Deedy)} &
\textbf{Output /\allowbreak{} generated token disclosure}\enspace \textbf{Yes} --- 1,544,783 output tokens. The published total includes reasoning tokens where billed as output.
\par\vspace{2pt}
\textbf{References:} Deedy run report: times, rounds, tokens and costs~\hyperlink{fmi-source-23}{[R23]}; Deedy: scores, methodology, caveats and provenance~\hyperlink{fmi-source-14}{[R14]}. \\[4pt]
\textit{11. Kimi K3 (Deedy) (cont.)} &
\textbf{Prompt-token traffic}\enspace 16.817M prompt-token traffic
\par\vspace{2pt}
References: Deedy compute report~\hyperlink{fmi-source-23}{[R23]}. \\[4pt]
\textit{11. Kimi K3 (Deedy) (cont.)} &
\textbf{Tokens: disclosure and comment}\enspace \textbf{Yes} --- 1,544,783 output tokens and 16.817M prompt-token traffic were reported; prompt traffic includes repeated/\allowbreak{}cache-read accumulated context rather than only unique input.
\par\vspace{2pt}
\textbf{References:} Deedy run report: times, rounds, tokens and costs~\hyperlink{fmi-source-23}{[R23]}; Deedy: scores, methodology, caveats and provenance~\hyperlink{fmi-source-14}{[R14]}. \\[4pt]
\textit{11. Kimi K3 (Deedy) (cont.)} &
\textbf{Published evaluation cost}\enspace \textbf{Yes} --- Estimated \$31.40 total /\allowbreak{} \$14.49 clean. Kimi cost is estimated from logged tokens at list prices, assuming a 93\% cache-hit rate.
\par\vspace{2pt}
\textbf{References:} Deedy run report: times, rounds, tokens and costs~\hyperlink{fmi-source-23}{[R23]}; Deedy: scores, methodology, caveats and provenance~\hyperlink{fmi-source-14}{[R14]}. \\[4pt]
\midrule
\textbf{12. Meta Muse Spark 1.1 (Deedy)} &
\textbf{Output /\allowbreak{} generated token disclosure}\enspace \textbf{Yes} --- 760,825 output tokens. The published total includes reasoning tokens where billed as output.
\par\vspace{2pt}
\textbf{References:} Deedy run report: times, rounds, tokens and costs~\hyperlink{fmi-source-23}{[R23]}; Deedy: scores, methodology, caveats and provenance~\hyperlink{fmi-source-14}{[R14]}. \\[4pt]
\textit{12. Meta Muse Spark 1.1 (Deedy) (cont.)} &
\textbf{Prompt-token traffic}\enspace 976k prompt-token traffic
\par\vspace{2pt}
References: Deedy compute report~\hyperlink{fmi-source-23}{[R23]}. \\[4pt]
\textit{12. Meta Muse Spark 1.1 (Deedy) (cont.)} &
\textbf{Tokens: disclosure and comment}\enspace \textbf{Yes} --- 760,825 output tokens and 976k prompt-token traffic were reported; prompt traffic includes repeated/\allowbreak{}cache-read conversation context rather than only unique input.
\par\vspace{2pt}
\textbf{References:} Deedy run report: times, rounds, tokens and costs~\hyperlink{fmi-source-23}{[R23]}; Deedy: scores, methodology, caveats and provenance~\hyperlink{fmi-source-14}{[R14]}. \\[4pt]
\textit{12. Meta Muse Spark 1.1 (Deedy) (cont.)} &
\textbf{Published evaluation cost}\enspace \textbf{Yes} --- Estimated \$4.45 total /\allowbreak{} \$4.45 clean. The evaluator estimates cost from logged tokens and the listed API pricing; this is not a disclosed provider invoice.
\par\vspace{2pt}
\textbf{References:} Deedy run report: times, rounds, tokens and costs~\hyperlink{fmi-source-23}{[R23]}; Deedy: scores, methodology, caveats and provenance~\hyperlink{fmi-source-14}{[R14]}. \\[4pt]
\midrule
\textbf{13. DeepSeek V4 Pro (Deedy)} &
\textbf{Output /\allowbreak{} generated token disclosure}\enspace \textbf{Yes} --- 2,012,695 output tokens. The published total includes reasoning tokens where billed as output.
\par\vspace{2pt}
\textbf{References:} Deedy run report: times, rounds, tokens and costs~\hyperlink{fmi-source-23}{[R23]}; Deedy: scores, methodology, caveats and provenance~\hyperlink{fmi-source-14}{[R14]}. \\[4pt]
\textit{13. DeepSeek V4 Pro (Deedy) (cont.)} &
\textbf{Prompt-token traffic}\enspace 9.880M prompt-token traffic
\par\vspace{2pt}
References: Deedy compute report~\hyperlink{fmi-source-23}{[R23]}. \\[4pt]
\textit{13. DeepSeek V4 Pro (Deedy) (cont.)} &
\textbf{Tokens: disclosure and comment}\enspace \textbf{Yes} --- 2,012,695 output tokens and 9.880M prompt-token traffic were reported; prompt traffic includes repeated/\allowbreak{}cache-read conversation context rather than only unique input.
\par\vspace{2pt}
\textbf{References:} Deedy run report: times, rounds, tokens and costs~\hyperlink{fmi-source-23}{[R23]}; Deedy: scores, methodology, caveats and provenance~\hyperlink{fmi-source-14}{[R14]}. \\[4pt]
\textit{13. DeepSeek V4 Pro (Deedy) (cont.)} &
\textbf{Published evaluation cost}\enspace \textbf{Yes} --- Estimated \$6.05 total /\allowbreak{} \$6.05 clean. The evaluator estimates cost from logged tokens and the listed API pricing; this is not a disclosed provider invoice.
\par\vspace{2pt}
\textbf{References:} Deedy run report: times, rounds, tokens and costs~\hyperlink{fmi-source-23}{[R23]}; Deedy: scores, methodology, caveats and provenance~\hyperlink{fmi-source-14}{[R14]}. \\[4pt]
\midrule
\textbf{14. Claude Sonnet 5 + AutoFyn} &
\textbf{Output /\allowbreak{} generated token disclosure}\enspace \textbf{Partial} --- Process logs include per-call output-token usage. The dated archive overview gives no consolidated generated-token total for the six-problem evaluation, so the disclosure remains partial.
\par\vspace{2pt}
\textbf{References:} AutoFyn archive: contents and grading protocol~\hyperlink{fmi-source-39}{[R39]}; claude-sonnet-5 three runs, proof files, process logs and audits~\hyperlink{fmi-source-40}{[R40]}. \\[4pt]
\textit{14. Claude Sonnet 5 + AutoFyn (cont.)} &
\textbf{Prompt-token traffic}\enspace Per-call input/\allowbreak{}cache usage is logged; no aggregate prompt-token total was found in the cited evaluation archive.
\par\vspace{2pt}
References: AutoFyn evaluation archive~\hyperlink{fmi-source-39}{[R39]}; Sonnet run logs~\hyperlink{fmi-source-40}{[R40]}. \\[4pt]
\textit{14. Claude Sonnet 5 + AutoFyn (cont.)} &
\textbf{Tokens: disclosure and comment}\enspace \textbf{Partial} --- Public process logs include per-call input, output and cache-token usage, but no aggregate token total for the exact 35/\allowbreak{}42 run was identified.
\par\vspace{2pt}
\textbf{References:} AutoFyn archive: contents and grading protocol~\hyperlink{fmi-source-39}{[R39]}; claude-sonnet-5 three runs, proof files, process logs and audits~\hyperlink{fmi-source-40}{[R40]}. \\[4pt]
\textit{14. Claude Sonnet 5 + AutoFyn (cont.)} &
\textbf{Published evaluation cost}\enspace \textbf{No} --- No total evaluation cost for the exact Sonnet AutoFyn run was identified.
\par\vspace{2pt}
\textbf{References:} AutoFyn archive: contents and grading protocol~\hyperlink{fmi-source-39}{[R39]}; claude-sonnet-5 three runs, proof files, process logs and audits~\hyperlink{fmi-source-40}{[R40]}. \\[4pt]
\midrule
\textbf{15. GLM-5.2 + AutoFyn} &
\textbf{Output /\allowbreak{} generated token disclosure}\enspace \textbf{Partial} --- Process logs include per-call output-token usage. The dated archive overview gives no consolidated generated-token total for the six-problem evaluation, so the disclosure remains partial.
\par\vspace{2pt}
\textbf{References:} AutoFyn archive: contents and grading protocol~\hyperlink{fmi-source-39}{[R39]}; glm-5-2 three runs, proof files, process logs and audits~\hyperlink{fmi-source-46}{[R46]}. \\[4pt]
\textit{15. GLM-5.2 + AutoFyn (cont.)} &
\textbf{Prompt-token traffic}\enspace Per-call input/\allowbreak{}cache-token usage is logged; no aggregate prompt-token total was found in the cited evaluation archive.
\par\vspace{2pt}
References: AutoFyn evaluation archive~\hyperlink{fmi-source-39}{[R39]}; GLM run logs~\hyperlink{fmi-source-46}{[R46]}. \\[4pt]
\textit{15. GLM-5.2 + AutoFyn (cont.)} &
\textbf{Tokens: disclosure and comment}\enspace \textbf{Partial} --- Public process logs include per-call input, output and cache-token usage, but no consolidated token total for the three complete IMO runs was identified.
\par\vspace{2pt}
\textbf{References:} AutoFyn archive: contents and grading protocol~\hyperlink{fmi-source-39}{[R39]}; glm-5-2 three runs, proof files, process logs and audits~\hyperlink{fmi-source-46}{[R46]}. \\[4pt]
\textit{15. GLM-5.2 + AutoFyn (cont.)} &
\textbf{Published evaluation cost}\enspace \textbf{Partial} --- A developer post described GLM-5.2 as roughly 10\ensuremath{\times} cheaper than Fable 5, but no absolute archived-run cost was published and the comparison was not independently recalculated.
\par\vspace{2pt}
\textbf{References:} Tarik Adnan Moon's AutoFyn results and relative-cost post~\hyperlink{fmi-source-43}{[R43]}; AutoFyn report, \S{}\S{}3.3--3.4 and Tables 3--4, pp. 4--6~\hyperlink{fmi-source-41}{[R41]}. \\[4pt]
\midrule
\rowcolor{FMTableHighlight}
\textbf{16. \model{}} &
\textbf{Output /\allowbreak{} generated token disclosure}\enspace \textbf{Yes} --- \model{}, High (main 21/\allowbreak{}42 evaluation): 523.48M recorded generated output tokens across the six problems.
\par\vspace{2pt}
Per-problem output: P1: 21.69M; P2: 115.34M; P3: 153.31M; P4: 34.11M; P5: 40.83M; P6: 158.20M.
\par\vspace{4pt}
\deploy{}, High: 707.47M recorded generated output tokens. Its P6 trace is incomplete, so this is an observed-work total, not the cost of six completed searches.
\par\vspace{4pt}
Coverage documented in the reports: Counts include all recorded inference stages---generation, verification, refinement and selection where available---and continuations.
\par\vspace{2pt}
References for the recorded counts and coverage: STEP225\_\allowbreak{}COMPUTE\_\allowbreak{}EFFICIENCY.md~\hyperlink{fmi-source-61}{[R61]}; DEPLOY\_\allowbreak{}COMPUTE\_\allowbreak{}EFFICIENCY.md~\hyperlink{fmi-source-62}{[R62]}. \\[4pt]
\rowcolor{FMTableHighlight}
\textit{16. \model{} (cont.)} &
\textbf{Prompt-token traffic}\enspace \model{}, High: 158.41M recorded prompt tokens. \deploy{}, High: 204.55M recorded prompt tokens, including the incomplete P6 trace. Both include recorded continuation prompts.
\par\vspace{2pt}
References: STEP225\_\allowbreak{}COMPUTE\_\allowbreak{}EFFICIENCY.md~\hyperlink{fmi-source-61}{[R61]}; DEPLOY\_\allowbreak{}COMPUTE\_\allowbreak{}EFFICIENCY.md~\hyperlink{fmi-source-62}{[R62]}. \\[4pt]
\rowcolor{FMTableHighlight}
\textit{16. \model{} (cont.)} &
\textbf{Tokens: disclosure and comment}\enspace \textbf{Yes} --- Actual recorded usage --- \model{}, High (main 21/\allowbreak{}42 evaluation): 158.41M prompt tokens + 523.48M output tokens; the report gives 681.90M total recorded tokens. These are reported rounded figures, so the displayed components need not sum exactly to the reported rounded total.
\par\vspace{4pt}
Actual recorded usage --- \deploy{}, High: 204.55M prompt tokens + 707.47M output tokens = 912.02M total recorded tokens. P6 is incomplete; this is observed work across the saved traces, not six completed searches.
\par\vspace{4pt}
Coverage documented in the reports: Prompt totals include recorded continuation prompts. Output totals include all recorded generation, verification, refinement and selection stages where available, plus continuations.
\par\vspace{2pt}
References for actual recorded usage and coverage: STEP225\_\allowbreak{}COMPUTE\_\allowbreak{}EFFICIENCY.md~\hyperlink{fmi-source-61}{[R61]}; DEPLOY\_\allowbreak{}COMPUTE\_\allowbreak{}EFFICIENCY.md~\hyperlink{fmi-source-62}{[R62]}.
\par\vspace{4pt}
Supplementary configuration limits: 262,144-token context; 128,000-token initial-completion cap; 16,384-token proof/\allowbreak{}verifier continuation caps. These are configured limits, distinct from actual recorded usage.
\par\vspace{2pt}
Reference for configuration limits: High-budget configuration~\hyperlink{fmi-source-63}{[R63]}. \\[4pt]
\rowcolor{FMTableHighlight}
\textit{16. \model{} (cont.)} &
\textbf{Published evaluation cost}\enspace \textbf{No} --- No evaluation cost was published.
\par\vspace{2pt}
\textbf{References:} FM-Pochi grading method, scores, proofs and reruns~\hyperlink{fmi-source-50}{[R50]}. \\[4pt]
\end{longtable}
\endgroup

%% file: tables/imo2026_07_reproduction.tex
\begingroup
\normalsize
\setlength{\tabcolsep}{5pt}
\renewcommand{\arraystretch}{1.05}
\setlength{\LTleft}{0pt}
\setlength{\LTright}{0pt}
\setlength{\LTcapwidth}{\linewidth}
\setlength{\LTpre}{6pt}
\setlength{\LTpost}{6pt}
\setlength{\emergencystretch}{1em}
\hyphenpenalty=300
\setlength{\FMIusablewidth}{\dimexpr\linewidth-2\tabcolsep\relax}
\begin{longtable}{@{}>{\RaggedRight\arraybackslash}p{0.23\FMIusablewidth}>{\RaggedRight\arraybackslash}p{0.77\FMIusablewidth}@{}}
\caption{Hardware disclosure, ease of reproducing and interpretation caveats, including column REP from Table~\ref{tab:openness}. Hardware comments consolidate training hardware, released inference setups and hardware of the claimed IMO run where available. Letter ratings and their supporting explanations are retained.}\label{tab:fmi-full-reproduction}\\
\toprule
\rowcolor{FMTableHeader}
\textbf{No. and model /\allowbreak{} system} & \textbf{Recorded assessments and supporting comments} \\
\midrule
\endfirsthead
\multicolumn{2}{@{}l@{}}{\textit{Table~\thetable\ (continued)}}\\[3pt]
\toprule
\rowcolor{FMTableHeader}
\textbf{No. and model /\allowbreak{} system} & \textbf{Recorded assessments and supporting comments} \\
\midrule
\endhead
\midrule
\multicolumn{2}{r@{}}{\textit{Continued on the next page}}\\
\endfoot
\bottomrule
\endlastfoot
\textbf{1. Huawei Celia} &
\textbf{Hardware disclosed?}\enspace \textbf{No} --- \textbf{1) Training hardware:} Not specified for this model in the listed pre-cutoff sources.
\par\vspace{4pt}
\textbf{2) General inference /\allowbreak{} deployment hardware:} No general inference accelerator configuration is specified in the listed pre-cutoff sources.
\par\vspace{4pt}
\textbf{3) Hardware used for the claimed IMO run:} No hardware used for the IMO evaluation was disclosed.
\par\vspace{4pt}
\textbf{Model-scale and hardware context:} No IMO-run hardware or model-scale figure identified in the reviewed announcement.
\par\vspace{4pt}
\textbf{Other quantitative effort indicators:} An advertiser-supplied article describes six specialised agent roles; neither it nor Huawei's primary announcement reports model-call counts, samples, tokens, runtime, or compute.
\par\vspace{2pt}
\textbf{References:} Huawei announcement~\hyperlink{fmi-source-1}{[R1]}; Advertiser-supplied Celia account~\hyperlink{fmi-source-2}{[R2]}. \\[4pt]
\textit{1. Huawei Celia (cont.)} &
\textbf{Ease of reproducing}\enspace \textbf{E} --- E --- Effectively non-reproducible. Single container: No. No public exact checkpoint, inference code, prompt/\allowbreak{}harness, or packaged evaluation environment was found for the claimed IMO run. A third party can inspect the announcement and reported result, but there is no public path to regenerate the system output.
\par\vspace{2pt}
\textbf{References (basis for this table's assessment):} Huawei announcement~\hyperlink{fmi-source-1}{[R1]}. \\[4pt]
\textit{1. Huawei Celia (cont.)} &
\textbf{Key caveats /\allowbreak{} interpretation}\enspace The 42/\allowbreak{}42 result is developer-reported. No public per-problem marks, proofs, grader identities, token/\allowbreak{}runtime data, exact checkpoint, or evaluation harness were identified.
\par\vspace{2pt}
\textbf{References (basis for this table's assessment):} Huawei announcement~\hyperlink{fmi-source-1}{[R1]}. \\[4pt]
\midrule
\textbf{2. RedNote dots-note-3.0} &
\textbf{Hardware disclosed?}\enspace \textbf{No} --- \textbf{1) Training hardware:} Not specified for this model in the listed pre-cutoff sources.
\par\vspace{4pt}
\textbf{2) General inference /\allowbreak{} deployment hardware:} The related dots3-note preview repository gives an FP8 deployment example on 8\ensuremath{\times} NVIDIA H100 GPUs (TP8 with expert parallelism). It describes the preview as 280B total /\allowbreak{} 16B active parameters; this does not identify the exact internal IMO checkpoint or the hardware used for its run.
\par\vspace{4pt}
\textbf{3) Hardware used for the claimed IMO run:} No hardware configuration for the IMO evaluation was disclosed.
\par\vspace{4pt}
\textbf{Model-scale and hardware context:} Exact model size and IMO-run hardware were not disclosed.
\par\vspace{4pt}
\textbf{Other quantitative effort indicators:} Final submitted proofs were reported as 31 pages total: 3 + 10 + 6 + 5 + 4 + 3 pages across P1--P6.
\par\vspace{2pt}
\textbf{References:} dots IMO result, method and submitted proofs~\hyperlink{fmi-source-3}{[R3]}; dots3-note preview: architecture and deployment~\hyperlink{fmi-source-5}{[R5]}. \\[4pt]
\textit{2. RedNote dots-note-3.0 (cont.)} &
\textbf{Ease of reproducing}\enspace \textbf{E} --- E --- Generation is not reproducible, although the submitted proofs can be inspected. Single container: No. The public release contains proof PDFs and editorial material, but not the dots-note-3.0 model or its Proof \ensuremath{\rightarrow} Verify \ensuremath{\rightarrow} Refine harness. The evaluated checkpoint was internal, so the output can be reviewed but the generator cannot be rerun.
\par\vspace{2pt}
\textbf{References (basis for this table's assessment):} dots IMO result, method and submitted proofs~\hyperlink{fmi-source-3}{[R3]}; dots3-note preview: architecture and deployment~\hyperlink{fmi-source-5}{[R5]}. \\[4pt]
\textit{2. RedNote dots-note-3.0 (cont.)} &
\textbf{Key caveats /\allowbreak{} interpretation}\enspace The disclosed parallel refinement process shows the result was not a simple one-shot, but the actual search budget is unknown.
\par\vspace{2pt}
\textbf{References (basis for this table's assessment):} dots IMO result, method and submitted proofs~\hyperlink{fmi-source-3}{[R3]}. \\[4pt]
\midrule
\textbf{3. NVIDIA Nemotron 3 Ultra ensemble} &
\textbf{Hardware disclosed?}\enspace \textbf{No} --- The No rating concerns disclosure of the hardware used for the scored IMO run. The public model's training and general deployment hardware are described below.
\par\vspace{4pt}
\textbf{1) Training hardware:} For the public Nemotron 3 Ultra model, the June 2026 technical report describes post-training on NVIDIA GB200 nodes, including GB200 NVL72 topology. Training hardware for the specially trained IMO ensemble members is not separately identified.
\par\vspace{4pt}
\textbf{2) General inference /\allowbreak{} deployment hardware:} Each Nemotron 3 Ultra architecture is reported as \textasciitilde{}550B total /\allowbreak{} 55B active parameters. For the public NVFP4 checkpoint, the deployment guide lists 4\ensuremath{\times} GB200/\allowbreak{}B200/\allowbreak{}B300/\allowbreak{}GB300 or 8\ensuremath{\times} H100. For BF16, it lists 8\ensuremath{\times} GB200/\allowbreak{}B200/\allowbreak{}B300, 16\ensuremath{\times} H100, or 8\ensuremath{\times} H200. These are general deployment options and do not establish the IMO-run hardware.
\par\vspace{4pt}
\textbf{3) Hardware used for the claimed IMO run:} No exact IMO-run accelerator configuration disclosed.
\par\vspace{4pt}
\textbf{Other quantitative effort indicators:} Three-model ensemble operating under the same time limit as human contestants; actual elapsed inference time is not reported.
\par\vspace{2pt}
\textbf{References:} Nemotron 3 Ultra technical report, \S{}3.6.2, pp. 32--33~\hyperlink{fmi-source-10}{[R10]}; Nemotron 3 Ultra release and model scale~\hyperlink{fmi-source-8}{[R8]}; Nemotron deployment guide: BF16 and NVFP4 hardware~\hyperlink{fmi-source-11}{[R11]}; NVIDIA technical-team account: ensemble, limits and planned release~\hyperlink{fmi-source-7}{[R7]}. \\[4pt]
\textit{3. NVIDIA Nemotron 3 Ultra ensemble (cont.)} &
\textbf{Ease of reproducing}\enspace \textbf{E} --- E --- No public route to rerun the exact system supporting the 30/\allowbreak{}42 claim was identified in the cited materials available by 2 September 2026. No complete reproduction package was identified containing the three exact checkpoints, ensemble and selection logic, contest prompts and evaluation harness. Single-container reproduction of the scored system was not documented. The public Nemotron model family can be deployed separately.
\par\vspace{2pt}
\textbf{References (basis for this table's assessment):} NVIDIA technical-team account: ensemble, limits and planned release~\hyperlink{fmi-source-7}{[R7]}; Nemotron repository~\hyperlink{fmi-source-9}{[R9]}. \\[4pt]
\textit{3. NVIDIA Nemotron 3 Ultra ensemble (cont.)} &
\textbf{Key caveats /\allowbreak{} interpretation}\enspace Model-scale and generic deployment requirements are only proxies; without actual token counts, ensemble-call counts, and hardware, IMO inference FLOPs cannot be reconstructed reliably.
\par\vspace{2pt}
\textbf{References (basis for this table's assessment):} NVIDIA technical-team account: ensemble, limits and planned release~\hyperlink{fmi-source-7}{[R7]}. \\[4pt]
\midrule
\textbf{4. Meta internal Muse Spark} &
\textbf{Hardware disclosed?}\enspace \textbf{No} --- \textbf{1) Training hardware:} Not specified for this model in the listed pre-cutoff sources.
\par\vspace{4pt}
\textbf{2) General inference /\allowbreak{} deployment hardware:} No general inference accelerator configuration is specified in the listed pre-cutoff sources.
\par\vspace{4pt}
\textbf{3) Hardware used for the claimed IMO run:} No IMO-run hardware configuration was disclosed.
\par\vspace{4pt}
\textbf{Model-scale and hardware context:} No IMO-specific hardware figure identified.
\par\vspace{4pt}
\textbf{Other quantitative effort indicators:} No IMO-specific effort metric identified beyond the medal-level announcement.
\par\vspace{2pt}
\textbf{References:} Shuchao Bi's Meta result announcement~\hyperlink{fmi-source-12}{[R12]}. \\[4pt]
\textit{4. Meta internal Muse Spark (cont.)} &
\textbf{Ease of reproducing}\enspace \textbf{E} --- E --- Effectively non-reproducible. Single container: No. The claimed gold result used an internal Muse Spark-family system. No public exact checkpoint, IMO launcher, orchestration configuration, or frozen evaluation package corresponding to that run was identified. Public Meta AI access or the separate Muse Spark 1.1 Deedy evaluation would not reproduce the same system.
\par\vspace{2pt}
\textbf{References (basis for this table's assessment):} Shuchao Bi's Meta result announcement~\hyperlink{fmi-source-12}{[R12]}; Muse Spark 1.1 public API preview~\hyperlink{fmi-source-13}{[R13]}; Deedy: scores, methodology, caveats and provenance~\hyperlink{fmi-source-14}{[R14]}. \\[4pt]
\textit{4. Meta internal Muse Spark (cont.)} &
\textbf{Key caveats /\allowbreak{} interpretation}\enspace Do not confuse this internal Meta gold claim with the independently evaluated Muse Spark 1.1 result below.
\par\vspace{2pt}
\textbf{References (basis for this table's assessment):} Shuchao Bi's Meta result announcement~\hyperlink{fmi-source-12}{[R12]}; Muse Spark 1.1 public API preview~\hyperlink{fmi-source-13}{[R13]}; Deedy: scores, methodology, caveats and provenance~\hyperlink{fmi-source-14}{[R14]}. \\[4pt]
\midrule
\textbf{5. Claude Opus 5 (Anthropic)} &
\textbf{Hardware disclosed?}\enspace \textbf{No} --- \textbf{1) Training hardware:} Not specified for this model in the listed pre-cutoff sources.
\par\vspace{4pt}
\textbf{2) General inference /\allowbreak{} deployment hardware:} No general inference accelerator configuration is specified in the listed pre-cutoff sources.
\par\vspace{4pt}
\textbf{3) Hardware used for the claimed IMO run:} No IMO-specific inference hardware or accelerator configuration was disclosed.
\par\vspace{4pt}
\textbf{Model-scale and hardware context:} No IMO-run hardware disclosed.
\par\vspace{4pt}
\textbf{Other quantitative effort indicators:} Four independent solutions per problem (24 primary solutions); 256k output-token cap per attempt; adaptive thinking at max effort.
\par\vspace{2pt}
\textbf{References:} Claude Opus 5 system card, \S{}8.6, pp. 152--153~\hyperlink{fmi-source-15}{[R15]}. \\[4pt]
\textit{5. Claude Opus 5 (Anthropic) (cont.)} &
\textbf{Ease of reproducing}\enspace \textbf{C} --- C --- Approximate rerun is feasible, but exact reproduction is not packaged. Anthropic specifies direct no-tool/\allowbreak{}no-agent-harness generation, four independent solutions per problem, a 256k output cap, max-effort reasoning, the three judge models, unanimity-based judging, and human grading of one pre-specified solution per problem. However, no frozen end-to-end IMO package containing the exact evaluation artifacts, all generated solutions, grading outputs, token logs and human-grading records was released.
\par\vspace{2pt}
\textbf{References (basis for this table's assessment):} Claude Opus 5 system card, \S{}8.6, pp. 152--153~\hyperlink{fmi-source-15}{[R15]}. \\[4pt]
\textit{5. Claude Opus 5 (Anthropic) (cont.)} &
\textbf{Key caveats /\allowbreak{} interpretation}\enspace Despite no runtime, this is one of the more informative self-reported search-budget disclosures because the number of independent attempts and per-attempt output cap are explicit.
\par\vspace{2pt}
\textbf{References (basis for this table's assessment):} Claude Opus 5 system card, \S{}8.6, pp. 152--153~\hyperlink{fmi-source-15}{[R15]}. \\[4pt]
\midrule
\textbf{6. Claude Fable 5 (Deedy)} &
\textbf{Hardware disclosed?}\enspace \textbf{No} --- \textbf{1) Training hardware:} Not specified for this model in the listed pre-cutoff sources.
\par\vspace{4pt}
\textbf{2) General inference /\allowbreak{} deployment hardware:} Closed provider infrastructure.
\par\vspace{4pt}
\textbf{3) Hardware used for the claimed IMO run:} The listed evaluation materials do not disclose the provider-side accelerator configuration.
\par\vspace{4pt}
\textbf{Other quantitative effort indicators:} Per-problem timing/\allowbreak{}logs available in the public report.
\par\vspace{2pt}
\textbf{References:} Deedy: scores, methodology, caveats and provenance~\hyperlink{fmi-source-14}{[R14]}; Deedy run report: times, rounds, tokens and costs~\hyperlink{fmi-source-23}{[R23]}; claude-fable-5 proofs and process records~\hyperlink{fmi-source-20}{[R20]}. \\[4pt]
\textit{6. Claude Fable 5 (Deedy) (cont.)} &
\textbf{Ease of reproducing}\enspace \textbf{C} --- C --- Moderate reproducibility, not turnkey. Single container: No. The public repository has the Fable solver script, prompt/\allowbreak{}tools/\allowbreak{}time caps, complete outputs/\allowbreak{}logs and grades, and documents a uv + Anthropic-SDK invocation. However, the script hard-codes the author's local RESULTS\_\allowbreak{}ROOT and expects harness/\allowbreak{}imo2026\_\allowbreak{}problems.json, while the public problem metadata is problems/\allowbreak{}problems.json. No benchmark Docker image/\allowbreak{}fully pinned environment is supplied, and the verifier/\allowbreak{}grading launcher is not packaged with the solver scripts. A technical user can patch and rerun it with an API key, but this is not one-command exact reproduction.
\par\vspace{2pt}
\textbf{References (basis for this table's assessment):} Deedy: scores, methodology, caveats and provenance~\hyperlink{fmi-source-14}{[R14]}; Published solver directory~\hyperlink{fmi-source-18}{[R18]}; Published problem files~\hyperlink{fmi-source-19}{[R19]}; claude-fable-5 proofs and process records~\hyperlink{fmi-source-20}{[R20]}; Published fable solver: API call, paths, limits and logging~\hyperlink{fmi-source-21}{[R21]}. \\[4pt]
\textit{6. Claude Fable 5 (Deedy) (cont.)} &
\textbf{Key caveats /\allowbreak{} interpretation}\enspace Strong effort disclosure. Prompt-token traffic should not be naively added to output tokens as unique reasoning compute.
\par\vspace{2pt}
\textbf{References (basis for this table's assessment):} Deedy run report: times, rounds, tokens and costs~\hyperlink{fmi-source-23}{[R23]}; Deedy: scores, methodology, caveats and provenance~\hyperlink{fmi-source-14}{[R14]}. \\[4pt]
\midrule
\textbf{7. GPT-5.6 Sol xhigh (Deedy)} &
\textbf{Hardware disclosed?}\enspace \textbf{No} --- \textbf{1) Training hardware:} Not specified for this model in the listed pre-cutoff sources.
\par\vspace{4pt}
\textbf{2) General inference /\allowbreak{} deployment hardware:} Closed provider infrastructure.
\par\vspace{4pt}
\textbf{3) Hardware used for the claimed IMO run:} No provider-side hardware configuration for the evaluation was disclosed.
\par\vspace{4pt}
\textbf{Other quantitative effort indicators:} 11 total rounds /\allowbreak{} 10 productive rounds; 80-turn maximum and 150-minute per-session cap; per-problem timing and logs published.
\par\vspace{2pt}
\textbf{References:} Deedy: scores, methodology, caveats and provenance~\hyperlink{fmi-source-14}{[R14]}; Deedy run report: times, rounds, tokens and costs~\hyperlink{fmi-source-23}{[R23]}; gpt-5.6-sol-xhigh proofs and process records~\hyperlink{fmi-source-25}{[R25]}. \\[4pt]
\textit{7. GPT-5.6 Sol xhigh (Deedy) (cont.)} &
\textbf{Ease of reproducing}\enspace \textbf{C} --- C --- Moderate reproducibility, not turnkey. Single container: No. The public repo provides the GPT/\allowbreak{}OpenRouter solver harness plus exact run logs, proofs, score artifacts, prompt/\allowbreak{}tools and caps. But the script contains a hard-coded author-local output path and references a problem JSON filename/\allowbreak{}location not present as written; no benchmark Docker/\allowbreak{}lockfile or packaged grading launcher is supplied. The exact hosted model and xhigh behavior must also remain available. Manual patching/\allowbreak{}configuration is required.
\par\vspace{2pt}
\textbf{References (basis for this table's assessment):} Deedy: scores, methodology, caveats and provenance~\hyperlink{fmi-source-14}{[R14]}; Published solver directory~\hyperlink{fmi-source-18}{[R18]}; Published problem files~\hyperlink{fmi-source-19}{[R19]}; gpt-5.6-sol-xhigh proofs and process records~\hyperlink{fmi-source-25}{[R25]}; Published gpt solver: API call, paths, limits and logging~\hyperlink{fmi-source-26}{[R26]}. \\[4pt]
\textit{7. GPT-5.6 Sol xhigh (Deedy) (cont.)} &
\textbf{Key caveats /\allowbreak{} interpretation}\enspace 42/\allowbreak{}42 is the post-repair score; 39/\allowbreak{}42 is the cleaner first-pass figure.
\par\vspace{2pt}
\textbf{References (basis for this table's assessment):} Deedy run report: times, rounds, tokens and costs~\hyperlink{fmi-source-23}{[R23]}; Deedy: scores, methodology, caveats and provenance~\hyperlink{fmi-source-14}{[R14]}. \\[4pt]
\midrule
\textbf{8. GPT-5.6 Sol Pro xhigh (Deedy)} &
\textbf{Hardware disclosed?}\enspace \textbf{No} --- \textbf{1) Training hardware:} Not specified for this model in the listed pre-cutoff sources.
\par\vspace{4pt}
\textbf{2) General inference /\allowbreak{} deployment hardware:} Closed provider infrastructure.
\par\vspace{4pt}
\textbf{3) Hardware used for the claimed IMO run:} No provider-side hardware configuration for the evaluation was disclosed.
\par\vspace{4pt}
\textbf{Other quantitative effort indicators:} P2 example: \textasciitilde{}4.56M prompt-token traffic and \textasciitilde{}253k completion tokens in one productive session.
\par\vspace{2pt}
\textbf{References:} Deedy: scores, methodology, caveats and provenance~\hyperlink{fmi-source-14}{[R14]}; Deedy run report: times, rounds, tokens and costs~\hyperlink{fmi-source-23}{[R23]}; gpt-5.6-sol-pro proofs and process records~\hyperlink{fmi-source-28}{[R28]}. \\[4pt]
\textit{8. GPT-5.6 Sol Pro xhigh (Deedy) (cont.)} &
\textbf{Ease of reproducing}\enspace \textbf{C} --- C --- Moderate reproducibility, not turnkey. Single container: No. The GPT/\allowbreak{}OpenRouter harness and complete audit trail make the protocol reconstructable, but the released script needs local-path/\allowbreak{}problem-file fixes and does not package the whole evaluation+grading environment. Reproducing the Pro/\allowbreak{}xhigh run also depends on the same hosted model tier and effort behavior remaining available. Manual assembly is required.
\par\vspace{2pt}
\textbf{References (basis for this table's assessment):} Deedy: scores, methodology, caveats and provenance~\hyperlink{fmi-source-14}{[R14]}; Published solver directory~\hyperlink{fmi-source-18}{[R18]}; Published problem files~\hyperlink{fmi-source-19}{[R19]}; gpt-5.6-sol-pro proofs and process records~\hyperlink{fmi-source-28}{[R28]}; Published gpt solver: API call, paths, limits and logging~\hyperlink{fmi-source-26}{[R26]}. \\[4pt]
\textit{8. GPT-5.6 Sol Pro xhigh (Deedy) (cont.)} &
\textbf{Key caveats /\allowbreak{} interpretation}\enspace Prompt-token traffic is dominated by re-sent/\allowbreak{}cached accumulated context and is not unique input content.
\par\vspace{2pt}
\textbf{References (basis for this table's assessment):} Deedy run report: times, rounds, tokens and costs~\hyperlink{fmi-source-23}{[R23]}; Deedy: scores, methodology, caveats and provenance~\hyperlink{fmi-source-14}{[R14]}. \\[4pt]
\midrule
\textbf{9. GPT-5.6 Sol max (Deedy)} &
\textbf{Hardware disclosed?}\enspace \textbf{No} --- \textbf{1) Training hardware:} Not specified for this model in the listed pre-cutoff sources.
\par\vspace{4pt}
\textbf{2) General inference /\allowbreak{} deployment hardware:} Closed provider infrastructure.
\par\vspace{4pt}
\textbf{3) Hardware used for the claimed IMO run:} No provider-side hardware configuration for the evaluation was disclosed.
\par\vspace{4pt}
\textbf{Other quantitative effort indicators:} P2 reportedly ran 54 minutes and generated \textasciitilde{}3.3M prompt-token traffic.
\par\vspace{2pt}
\textbf{References:} Deedy: scores, methodology, caveats and provenance~\hyperlink{fmi-source-14}{[R14]}; Deedy run report: times, rounds, tokens and costs~\hyperlink{fmi-source-23}{[R23]}; gpt-5.6-sol-max proofs and process records~\hyperlink{fmi-source-29}{[R29]}. \\[4pt]
\textit{9. GPT-5.6 Sol max (Deedy) (cont.)} &
\textbf{Ease of reproducing}\enspace \textbf{C} --- C --- Moderate reproducibility, not turnkey. Single container: No. The protocol and full audit trail are public and a GPT/\allowbreak{}OpenRouter harness is available, but the published script needs local path/\allowbreak{}problem-metadata fixes, has no packaged benchmark Docker environment, and does not include the verifier/\allowbreak{}grader launcher. The exact max-effort hosted behavior must remain available.
\par\vspace{2pt}
\textbf{References (basis for this table's assessment):} Deedy: scores, methodology, caveats and provenance~\hyperlink{fmi-source-14}{[R14]}; Published solver directory~\hyperlink{fmi-source-18}{[R18]}; Published problem files~\hyperlink{fmi-source-19}{[R19]}; gpt-5.6-sol-max proofs and process records~\hyperlink{fmi-source-29}{[R29]}; Published gpt solver: API call, paths, limits and logging~\hyperlink{fmi-source-26}{[R26]}. \\[4pt]
\textit{9. GPT-5.6 Sol max (Deedy) (cont.)} &
\textbf{Key caveats /\allowbreak{} interpretation}\enspace Separate reasoning setting from xhigh/\allowbreak{}default; useful as a within-family test-time-effort comparison.
\par\vspace{2pt}
\textbf{References (basis for this table's assessment):} Deedy run report: times, rounds, tokens and costs~\hyperlink{fmi-source-23}{[R23]}; Deedy: scores, methodology, caveats and provenance~\hyperlink{fmi-source-14}{[R14]}. \\[4pt]
\midrule
\textbf{10. GPT-5.6 Sol default (Deedy)} &
\textbf{Hardware disclosed?}\enspace \textbf{No} --- \textbf{1) Training hardware:} Not specified for this model in the listed pre-cutoff sources.
\par\vspace{4pt}
\textbf{2) General inference /\allowbreak{} deployment hardware:} Closed provider infrastructure.
\par\vspace{4pt}
\textbf{3) Hardware used for the claimed IMO run:} No provider-side hardware configuration for the evaluation was disclosed.
\par\vspace{4pt}
\textbf{Other quantitative effort indicators:} Lower reported output-token total and summed runtime than the other GPT-5.6 settings in this comparison; these are effort indicators, not a measurement of FLOPs.
\par\vspace{2pt}
\textbf{References:} Deedy: scores, methodology, caveats and provenance~\hyperlink{fmi-source-14}{[R14]}; Deedy run report: times, rounds, tokens and costs~\hyperlink{fmi-source-23}{[R23]}; gpt-5.6-sol proofs and process records~\hyperlink{fmi-source-30}{[R30]}. \\[4pt]
\textit{10. GPT-5.6 Sol default (Deedy) (cont.)} &
\textbf{Ease of reproducing}\enspace \textbf{C} --- C --- Moderate reproducibility, not turnkey. Single container: No. The protocol, audit trail and GPT/\allowbreak{}OpenRouter solver harness are public. The same packaging defects remain: hard-coded local output path, expected problem JSON at a non-existent published location/\allowbreak{}name, no benchmark Docker image, and no packaged grading harness. After manual patching and API configuration, a similar rerun is straightforward.
\par\vspace{2pt}
\textbf{References (basis for this table's assessment):} Deedy: scores, methodology, caveats and provenance~\hyperlink{fmi-source-14}{[R14]}; Published solver directory~\hyperlink{fmi-source-18}{[R18]}; Published problem files~\hyperlink{fmi-source-19}{[R19]}; gpt-5.6-sol proofs and process records~\hyperlink{fmi-source-30}{[R30]}; Published gpt solver: API call, paths, limits and logging~\hyperlink{fmi-source-26}{[R26]}. \\[4pt]
\textit{10. GPT-5.6 Sol default (Deedy) (cont.)} &
\textbf{Key caveats /\allowbreak{} interpretation}\enspace Especially useful for separating model-family capability from additional test-time effort.
\par\vspace{2pt}
\textbf{References (basis for this table's assessment):} Deedy run report: times, rounds, tokens and costs~\hyperlink{fmi-source-23}{[R23]}; Deedy: scores, methodology, caveats and provenance~\hyperlink{fmi-source-14}{[R14]}. \\[4pt]
\midrule
\textbf{11. Kimi K3 (Deedy)} &
\textbf{Hardware disclosed?}\enspace \textbf{No} --- \textbf{1) Training hardware:} Not specified for this model in the listed pre-cutoff sources.
\par\vspace{4pt}
\textbf{2) General inference /\allowbreak{} deployment hardware:} No general inference accelerator configuration is specified in the listed pre-cutoff sources.
\par\vspace{4pt}
\textbf{3) Hardware used for the claimed IMO run:} API provider hardware undisclosed.
\par\vspace{4pt}
\textbf{Model-scale and hardware context:} Model reported as \textasciitilde{}2.8T total /\allowbreak{} 104B active parameters, with 16 of 896 routed experts active per token; this is model architecture, not IMO-run hardware.
\par\vspace{4pt}
\textbf{Other quantitative effort indicators:} P3 alone occupied 491 wall-clock minutes across its rounds.
\par\vspace{2pt}
\textbf{References:} Deedy: scores, methodology, caveats and provenance~\hyperlink{fmi-source-14}{[R14]}; Deedy run report: times, rounds, tokens and costs~\hyperlink{fmi-source-23}{[R23]}; kimi-k3 proofs and process records~\hyperlink{fmi-source-33}{[R33]}; kimi model card and deployment information~\hyperlink{fmi-source-32}{[R32]}; kimi release history~\hyperlink{fmi-source-31}{[R31]}. \\[4pt]
\textit{11. Kimi K3 (Deedy) (cont.)} &
\textbf{Ease of reproducing}\enspace \textbf{C} --- C --- Moderate reproducibility, not turnkey. Single container: No. The repo publishes the Kimi/\allowbreak{}Moonshot solver script, prompt/\allowbreak{}tools/\allowbreak{}caps and complete audit trail. But the script hard-codes the author's results path and expects harness/\allowbreak{}imo2026\_\allowbreak{}problems.json rather than the published problems/\allowbreak{}problems.json; no complete containerized environment or grading launcher is provided. It calls the Moonshot hosted API, so even though Kimi weights were later released, reproducing the original hosted serving stack/\allowbreak{}snapshot is not guaranteed.
\par\vspace{2pt}
\textbf{References (basis for this table's assessment):} Deedy: scores, methodology, caveats and provenance~\hyperlink{fmi-source-14}{[R14]}; Published solver directory~\hyperlink{fmi-source-18}{[R18]}; Published problem files~\hyperlink{fmi-source-19}{[R19]}; kimi-k3 proofs and process records~\hyperlink{fmi-source-33}{[R33]}; Published kimi solver: API call, paths, limits and logging~\hyperlink{fmi-source-34}{[R34]}. \\[4pt]
\textit{11. Kimi K3 (Deedy) (cont.)} &
\textbf{Key caveats /\allowbreak{} interpretation}\enspace The 42/\allowbreak{}42 score includes repair. This was much more inference-heavy than several other perfect-score Deedy runs.
\par\vspace{2pt}
\textbf{References (basis for this table's assessment):} Deedy run report: times, rounds, tokens and costs~\hyperlink{fmi-source-23}{[R23]}; Deedy: scores, methodology, caveats and provenance~\hyperlink{fmi-source-14}{[R14]}. \\[4pt]
\midrule
\textbf{12. Meta Muse Spark 1.1 (Deedy)} &
\textbf{Hardware disclosed?}\enspace \textbf{No} --- \textbf{1) Training hardware:} Not specified for this model in the listed pre-cutoff sources.
\par\vspace{4pt}
\textbf{2) General inference /\allowbreak{} deployment hardware:} Closed provider infrastructure.
\par\vspace{4pt}
\textbf{3) Hardware used for the claimed IMO run:} No provider-side hardware configuration for the Deedy Muse Spark 1.1 evaluation was disclosed.
\par\vspace{4pt}
\textbf{Other quantitative effort indicators:} Measured wall-clock, token counts, cost, and per-problem logs are public.
\par\vspace{2pt}
\textbf{References:} Deedy: scores, methodology, caveats and provenance~\hyperlink{fmi-source-14}{[R14]}; Deedy run report: times, rounds, tokens and costs~\hyperlink{fmi-source-23}{[R23]}; muse-spark-1.1 proofs and process records~\hyperlink{fmi-source-35}{[R35]}. \\[4pt]
\textit{12. Meta Muse Spark 1.1 (Deedy) (cont.)} &
\textbf{Ease of reproducing}\enspace \textbf{D} --- D --- Low-to-moderate generation reproducibility; excellent output auditability. Single container: No. The public repo contains the Muse run's proofs/\allowbreak{}logs/\allowbreak{}grades and states that all runs used the same minimal harness, but the published harness directory contains only Fable-, GPT/\allowbreak{}OpenRouter- and Kimi-specific solver scripts---no Muse-specific launcher. A reproducer must adapt/\allowbreak{}reconstruct the API invocation and exact xhigh settings, and the model is closed/\allowbreak{}hosted. The historical output is easy to audit; regenerating it is not plug-and-play.
\par\vspace{2pt}
\textbf{References (basis for this table's assessment):} Deedy: scores, methodology, caveats and provenance~\hyperlink{fmi-source-14}{[R14]}; Published solver directory~\hyperlink{fmi-source-18}{[R18]}; Published problem files~\hyperlink{fmi-source-19}{[R19]}; muse-spark-1.1 proofs and process records~\hyperlink{fmi-source-35}{[R35]}. \\[4pt]
\textit{12. Meta Muse Spark 1.1 (Deedy) (cont.)} &
\textbf{Key caveats /\allowbreak{} interpretation}\enspace Distinct from Meta's later internal Muse Spark gold claim.
\par\vspace{2pt}
\textbf{References (basis for this table's assessment):} Deedy run report: times, rounds, tokens and costs~\hyperlink{fmi-source-23}{[R23]}; Deedy: scores, methodology, caveats and provenance~\hyperlink{fmi-source-14}{[R14]}; Meta internal-model IMO announcement~\hyperlink{fmi-source-12}{[R12]}. \\[4pt]
\midrule
\textbf{13. DeepSeek V4 Pro (Deedy)} &
\textbf{Hardware disclosed?}\enspace \textbf{No} --- \textbf{1) Training hardware:} Not specified for this model in the listed pre-cutoff sources.
\par\vspace{4pt}
\textbf{2) General inference /\allowbreak{} deployment hardware:} No general inference accelerator configuration is specified in the listed pre-cutoff sources.
\par\vspace{4pt}
\textbf{3) Hardware used for the claimed IMO run:} The evaluation used provider/\allowbreak{}API infrastructure whose exact hardware was not disclosed.
\par\vspace{4pt}
\textbf{Model-scale and hardware context:} DeepSeek V4-Pro: 1.6T total /\allowbreak{} 49B active parameters; exact IMO-run serving hardware was not disclosed.
\par\vspace{4pt}
\textbf{Other quantitative effort indicators:} Largest output-token total among the Deedy runs discussed, despite a bronze score.
\par\vspace{2pt}
\textbf{References:} Deedy: scores, methodology, caveats and provenance~\hyperlink{fmi-source-14}{[R14]}; Deedy run report: times, rounds, tokens and costs~\hyperlink{fmi-source-23}{[R23]}; deepseek-v4-pro proofs and process records~\hyperlink{fmi-source-38}{[R38]}; deepseek model card and deployment information~\hyperlink{fmi-source-37}{[R37]}; deepseek release history~\hyperlink{fmi-source-36}{[R36]}. \\[4pt]
\textit{13. DeepSeek V4 Pro (Deedy) (cont.)} &
\textbf{Ease of reproducing}\enspace \textbf{C} --- C --- Moderate generation reproducibility. Full proofs, logs, and grades are public and the model weights are open, but the published harness directory has no DeepSeek-specific launcher. The original API/\allowbreak{}serving setup, model-adapter glue, and tool-adherence guard must be reconstructed manually; output auditing is easier than exact generation replay.
\par\vspace{2pt}
\textbf{References (basis for this table's assessment):} Deedy: scores, methodology, caveats and provenance~\hyperlink{fmi-source-14}{[R14]}; Published solver directory~\hyperlink{fmi-source-18}{[R18]}; Published problem files~\hyperlink{fmi-source-19}{[R19]}; deepseek-v4-pro proofs and process records~\hyperlink{fmi-source-38}{[R38]}; DeepSeek-V4-Pro model card~\hyperlink{fmi-source-37}{[R37]}. \\[4pt]
\textit{13. DeepSeek V4 Pro (Deedy) (cont.)} &
\textbf{Key caveats /\allowbreak{} interpretation}\enspace A useful example showing that raw test-time effort does not map monotonically to final score.
\par\vspace{2pt}
\textbf{References (basis for this table's assessment):} Deedy run report: times, rounds, tokens and costs~\hyperlink{fmi-source-23}{[R23]}; Deedy: scores, methodology, caveats and provenance~\hyperlink{fmi-source-14}{[R14]}. \\[4pt]
\midrule
\textbf{14. Claude Sonnet 5 + AutoFyn} &
\textbf{Hardware disclosed?}\enspace \textbf{No} --- \textbf{1) Training hardware:} Not specified for this model in the listed pre-cutoff sources.
\par\vspace{4pt}
\textbf{2) General inference /\allowbreak{} deployment hardware:} API/\allowbreak{}provider hardware undisclosed.
\par\vspace{4pt}
\textbf{3) Hardware used for the claimed IMO run:} No provider-side hardware configuration for the Claude Sonnet 5 inference calls was disclosed.
\par\vspace{4pt}
\textbf{Other quantitative effort indicators:} AutoFyn is explicitly a search/\allowbreak{}orchestration system, so the 35/\allowbreak{}42 result is a harness-level result rather than plain model decoding.
\par\vspace{2pt}
\textbf{References:} AutoFyn archive: contents and grading protocol~\hyperlink{fmi-source-39}{[R39]}; claude-sonnet-5 three runs, proof files, process logs and audits~\hyperlink{fmi-source-40}{[R40]}. \\[4pt]
\textit{14. Claude Sonnet 5 + AutoFyn (cont.)} &
\textbf{Ease of reproducing}\enspace \textbf{C} --- C --- Moderate reproducibility, but not exact model reproducibility. AutoFyn is source-available under BSL 1.1 and provides a documented CLI and Docker Compose stack. Exact replay still requires access to the closed, hosted Claude Sonnet 5 service and may depend on provider-side behavior.
\par\vspace{2pt}
\textbf{References (basis for this table's assessment):} AutoFyn CLI, deployment and source-available licence~\hyperlink{fmi-source-42}{[R42]}; AutoFyn Docker Compose configuration~\hyperlink{fmi-source-44}{[R44]}; AutoFyn archive: contents and grading protocol~\hyperlink{fmi-source-39}{[R39]}; claude-sonnet-5 three runs, proof files, process logs and audits~\hyperlink{fmi-source-40}{[R40]}; AutoFyn Business Source License 1.1~\hyperlink{fmi-source-45}{[R45]}. \\[4pt]
\textit{14. Claude Sonnet 5 + AutoFyn (cont.)} &
\textbf{Key caveats /\allowbreak{} interpretation}\enspace 35/\allowbreak{}42 is the best of three archived AutoFyn Sonnet runs. The run-02 audit is internally inconsistent (26/\allowbreak{}42 in its per-problem table, 27/\allowbreak{}42 in its closing line), and the scores are from the published audit-plus-medalist-review process rather than official IMO grading.
\par\vspace{2pt}
\textbf{References (basis for this table's assessment):} AutoFyn archive: contents and grading protocol~\hyperlink{fmi-source-39}{[R39]}; claude-sonnet-5 three runs, proof files, process logs and audits~\hyperlink{fmi-source-40}{[R40]}; AutoFyn report, \S{}\S{}3.3--3.4 and Tables 3--4, pp. 4--6~\hyperlink{fmi-source-41}{[R41]}. \\[4pt]
\midrule
\textbf{15. GLM-5.2 + AutoFyn} &
\textbf{Hardware disclosed?}\enspace \textbf{No} --- \textbf{1) Training hardware:} Not specified for this model in the listed pre-cutoff sources.
\par\vspace{4pt}
\textbf{2) General inference /\allowbreak{} deployment hardware:} The model card documents local serving with SGLang, vLLM and other frameworks, including support for Ascend NPUs. It does not specify the accelerator layout used for these AutoFyn runs.
\par\vspace{4pt}
\textbf{3) Hardware used for the claimed IMO run:} No exact accelerator configuration used for the archived AutoFyn GLM-5.2 runs was disclosed.
\par\vspace{4pt}
\textbf{Model-scale and hardware context:} GLM-5.2: 744B total /\allowbreak{} 40B active parameters; exact IMO-run hardware not disclosed.
\par\vspace{4pt}
\textbf{Other quantitative effort indicators:} Three archived end-to-end runs provide direct evidence of run-to-run score variation.
\par\vspace{2pt}
\textbf{References:} AutoFyn archive: contents and grading protocol~\hyperlink{fmi-source-39}{[R39]}; glm-5-2 three runs, proof files, process logs and audits~\hyperlink{fmi-source-46}{[R46]}; glm model card and deployment information~\hyperlink{fmi-source-47}{[R47]}; Official GLM-5.2 model-size table: 744B-A40B~\hyperlink{fmi-source-49}{[R49]}. \\[4pt]
\textit{15. GLM-5.2 + AutoFyn (cont.)} &
\textbf{Ease of reproducing}\enspace \textbf{C} --- C --- Moderate reproducibility. All three AutoFyn IMO runs have public proofs, process logs, and audit reports. Re-running them is still not one-click: it requires a compatible GLM-5.2 serving environment and reconstruction of the historical run configuration.
\par\vspace{2pt}
\textbf{References (basis for this table's assessment):} AutoFyn CLI, deployment and source-available licence~\hyperlink{fmi-source-42}{[R42]}; AutoFyn Docker Compose configuration~\hyperlink{fmi-source-44}{[R44]}; AutoFyn archive: contents and grading protocol~\hyperlink{fmi-source-39}{[R39]}; glm-5-2 three runs, proof files, process logs and audits~\hyperlink{fmi-source-46}{[R46]}; AutoFyn Business Source License 1.1~\hyperlink{fmi-source-45}{[R45]}. \\[4pt]
\textit{15. GLM-5.2 + AutoFyn (cont.)} &
\textbf{Key caveats /\allowbreak{} interpretation}\enspace The 34/\allowbreak{}34/\allowbreak{}28 scores come from a frontier-model audit followed by review from past IMO medalists; they are not official IMO results.
\par\vspace{2pt}
\textbf{References (basis for this table's assessment):} AutoFyn archive: contents and grading protocol~\hyperlink{fmi-source-39}{[R39]}; glm-5-2 three runs, proof files, process logs and audits~\hyperlink{fmi-source-46}{[R46]}; AutoFyn report, \S{}\S{}3.3--3.4 and Tables 3--4, pp. 4--6~\hyperlink{fmi-source-41}{[R41]}. \\[4pt]
\midrule
\rowcolor{FMTableHighlight}
\textbf{16. \model{}} &
\textbf{Hardware disclosed?}\enspace \textbf{Yes} --- \textbf{1) Training hardware:} The on-policy-distillation continuation that produced the FM-Pochi IMO checkpoints ran on 64\ensuremath{\times} NVIDIA B200 GPUs, warm-started from the preceding \deploy{}. The preceding ProofPilot on-policy-distillation run used 64\ensuremath{\times} NVIDIA H200 GPUs. These disclosures identify specific training stages, not all training of the underlying OLMo model.
\par\vspace{2pt}
\textbf{References for training hardware and lineage:} FM-Pochi training pipeline and model lineage~\hyperlink{fmi-source-64}{[R64]}; OPD training launchers and H200/\allowbreak{}B200 hardware~\hyperlink{fmi-source-65}{[R65]}.
\par\vspace{4pt}
\textbf{2) General inference /\allowbreak{} deployment hardware:} The released setup uses 8\ensuremath{\times} NVIDIA H200 GPUs arranged as TP2 \ensuremath{\times} DP4, with a BF16 target model, a DFlash draft model, and FlashAttention 3. The inference documentation also supports an 8\ensuremath{\times} NVIDIA B200 alternative using FlashAttention 4 with DFlash disabled. This is a general deployment option and does not change the hardware attributed to the original 21/\allowbreak{}42 run.
\par\vspace{2pt}
\textbf{References for the released inference setup:} FM-Pochi harness, Docker image and inference setup~\hyperlink{fmi-source-55}{[R55]}; FM-Pochi exact high-budget configuration~\hyperlink{fmi-source-56}{[R56]}; FM-Pochi inference instructions and B200 alternative~\hyperlink{fmi-source-57}{[R57]}.
\par\vspace{4pt}
\textbf{3) Hardware used for the claimed IMO run:} The paper's authors confirm that the 21/\allowbreak{}42 run used 8\ensuremath{\times} NVIDIA H200 GPUs (TP2 \ensuremath{\times} DP4). The archived configuration accompanying the graded submission records TP2 \ensuremath{\times} DP4 but does not identify the GPU model.
\par\vspace{2pt}
\textbf{References for the scored run's parallelism and submission identity; these do not identify its GPU model:} Archived configuration of the scored high-budget run of \model{}: TP2 \ensuremath{\times} DP4~\hyperlink{fmi-source-66}{[R66]}; FM-Pochi grading method, scores, proofs and reruns~\hyperlink{fmi-source-50}{[R50]}.
\par\vspace{4pt}
\textbf{Model scale:} 32B dense model; 8\ensuremath{\times} NVIDIA H200 (TP2 \ensuremath{\times} DP4).
\par\vspace{2pt}
\textbf{References for model scale and the released setup:} FM-Pochi model card: licence, architecture, training and checkpoints~\hyperlink{fmi-source-53}{[R53]}; FM-Pochi harness, Docker image and inference setup~\hyperlink{fmi-source-55}{[R55]}.
\par\vspace{4pt}
\textbf{Other quantitative effort indicators:} High budget: 64 proofs per round; 32 verifications per proof; top 16 retained; 4 refinement parents \ensuremath{\times} 3 reviews; up to 8 rounds. The selector uses 16 ordinary votes, or 64 tournament rounds when the verifier-score saturation condition is triggered.
\par\vspace{2pt}
\textbf{References for configured search effort:} Archived configuration of the scored high-budget run of \model{}: TP2 \ensuremath{\times} DP4~\hyperlink{fmi-source-66}{[R66]}; FM-Pochi exact high-budget configuration~\hyperlink{fmi-source-56}{[R56]}. \\[4pt]
\rowcolor{FMTableHighlight}
\textit{16. \model{} (cont.)} &
\textbf{Ease of reproducing}\enspace \textbf{A} --- A --- The evaluation is highly reproducible from end to end. The exact checkpoint and revisions, inference harness, prompts, search-budget settings, IMO inputs, final proofs, reasoning traces, grading materials, hardware setup, and a pinned Docker image are available. Because inference uses sampling and is explicitly non-deterministic, reruns should be faithful but may not produce identical outputs.
\par\vspace{2pt}
\textbf{References (basis for this table's assessment):} FM-Pochi model card: licence, architecture, training and checkpoints~\hyperlink{fmi-source-53}{[R53]}; FM-Pochi harness, Docker image and inference setup~\hyperlink{fmi-source-55}{[R55]}; FM-Pochi exact high-budget configuration~\hyperlink{fmi-source-56}{[R56]}; FM-Pochi six-problem high-budget process archive~\hyperlink{fmi-source-58}{[R58]}; FM-Pochi grading method, scores, proofs and reruns~\hyperlink{fmi-source-50}{[R50]}. \\[4pt]
\rowcolor{FMTableHighlight}
\textit{16. \model{} (cont.)} &
\textbf{Key caveats /\allowbreak{} interpretation}\enspace \textbf{Post-cutoff additions (after 2 September 2026):} Actual prompt, output and total token counts, plus timing analyses, were added from the compute-efficiency reports dated 2 November 2026. These reports summarize earlier evaluations. The Yes labels for Output tokens /\allowbreak{} generated tokens and Tokens, and hence the total points, incorporate this later disclosure. Training-hardware details and the B200 deployment option also use post-cutoff documentation.
\par\vspace{2pt}
\textbf{References for these additions:} STEP225\_\allowbreak{}COMPUTE\_\allowbreak{}EFFICIENCY.md~\hyperlink{fmi-source-61}{[R61]}; DEPLOY\_\allowbreak{}COMPUTE\_\allowbreak{}EFFICIENCY.md~\hyperlink{fmi-source-62}{[R62]}; Training documentation release~\hyperlink{fmi-source-67}{[R67]}; B200 deployment instructions~\hyperlink{fmi-source-68}{[R68]}.
\par\vspace{4pt}
The reported 21/\allowbreak{}42 score used high budget of \model{}. The repository now recommends xhigh as its maximum-compute reproduction setting, but xhigh was used only for the released reruns of P1, P4, and P5, not for the original 21/\allowbreak{}42 total. The score is self-reported and was not official IMO grading; no own problem specific mark schemes are available. The public evidence supports 'IMO-experienced grader' but not the stronger claim 'former IMO medalist.' The model weights are Apache-2.0. The harness code and Docker image are public, but no top-level LICENSE (or LICENSE.md) is present in the GitHub repository.
\par\vspace{2pt}
\textbf{References (basis for this table's assessment):} FM-Pochi grading method, scores, proofs and reruns~\hyperlink{fmi-source-50}{[R50]}; FM-Pochi exact high-budget configuration~\hyperlink{fmi-source-56}{[R56]}; FM-Pochi model card: licence, architecture, training and checkpoints~\hyperlink{fmi-source-53}{[R53]}; FM-Pochi repository contents~\hyperlink{fmi-source-69}{[R69]}; AIMO-Proof-Pilot README~\hyperlink{fmi-source-55}{[R55]}. \\[4pt]
\end{longtable}
\endgroup

%% file: tables/imo2026_08_source_map.tex
\begingroup
\providecolor{FMRed}{HTML}{D95459}
\providecolor{FMGold}{HTML}{D7AA27}
\providecolor{FMGreen}{HTML}{369B66}
\colorlet{FMIptsLow}{FMRed!32!white}
\colorlet{FMIptsMiddle}{FMGold!45!white}
\colorlet{FMIptsHigh}{FMGreen!38!white}
\newcommand{\FMIptsCell}[1]{%
  \ifdim#1pt<6pt\relax
    \cellcolor{FMIptsLow}%
  \else\ifdim#1pt<13pt\relax
    \cellcolor{FMIptsMiddle}%
  \else
    \cellcolor{FMIptsHigh}%
  \fi\fi
  \textbf{#1}%
}
\normalsize
\setlength{\tabcolsep}{4pt}
\renewcommand{\arraystretch}{1.05}
\setlength{\LTleft}{0pt}
\setlength{\LTright}{0pt}
\setlength{\LTcapwidth}{\linewidth}
\setlength{\LTpre}{6pt}
\setlength{\LTpost}{6pt}
\setlength{\emergencystretch}{1em}
\hyphenpenalty=300
\setlength{\FMIusablewidth}{\dimexpr\linewidth-6\tabcolsep\relax}
\begin{longtable}{@{}>{\RaggedRight\arraybackslash}p{0.32\FMIusablewidth}>{\RaggedRight\arraybackslash}p{0.08\FMIusablewidth}>{\RaggedRight\arraybackslash}p{0.11\FMIusablewidth}>{\RaggedRight\arraybackslash}p{0.49\FMIusablewidth}@{}}
\caption{Assessment totals, IMO year and source map, including column PTS from Table~\ref{tab:openness}. PTS sums all 20 Yes/No/Partial assessment fields in the expanded comparison, including self-reporting and TF: Yes = 1, No = 0 and Partial = 0.5 (maximum 20). Reported IMO scores and ease-of-reproducing letter ratings are excluded. Source labels aggregate the references attached to the individual cells for each system; their placement in the preceding panels identifies the claims they support.}\label{tab:fmi-full-source-map}\\
\toprule
\rowcolor{FMTableHeader}
\textbf{No. and model /\allowbreak{} system} & \textbf{IMO year} & \textbf{PTS/20} & \textbf{Sources cited for this system} \\
\midrule
\endfirsthead
\multicolumn{4}{@{}l@{}}{\textit{Table~\thetable\ (continued)}}\\[3pt]
\toprule
\rowcolor{FMTableHeader}
\textbf{No. and model /\allowbreak{} system} & \textbf{IMO year} & \textbf{PTS/20} & \textbf{Sources cited for this system} \\
\midrule
\endhead
\midrule
\multicolumn{4}{r@{}}{\textit{Continued on the next page}}\\
\endfoot
\bottomrule
\endlastfoot
\textbf{1. Huawei Celia} & 2026 & 1.5 &
\hyperlink{fmi-source-1}{[R1]}, \hyperlink{fmi-source-2}{[R2]}, \hyperlink{fmi-source-70}{[R70]} \\[4pt]
\midrule
\textbf{2. RedNote /\allowbreak{} Xiaohongshu dots-note-3.0} & 2026 & 4 &
\hyperlink{fmi-source-3}{[R3]}, \hyperlink{fmi-source-4}{[R4]}, \hyperlink{fmi-source-5}{[R5]}, \hyperlink{fmi-source-71}{[R71]} \\[4pt]
\midrule
\textbf{3. NVIDIA Nemotron 3 Ultra--based ensemble} & 2026 & 5 &
\hyperlink{fmi-source-6}{[R6]}, \hyperlink{fmi-source-7}{[R7]}, \hyperlink{fmi-source-8}{[R8]}, \hyperlink{fmi-source-9}{[R9]}, \hyperlink{fmi-source-10}{[R10]}, \hyperlink{fmi-source-11}{[R11]} \\[4pt]
\midrule
\textbf{4. Meta internal Muse Spark-family model/\allowbreak{}system} & 2026 & 3.5 &
\hyperlink{fmi-source-12}{[R12]}, \hyperlink{fmi-source-13}{[R13]}, \hyperlink{fmi-source-14}{[R14]} \\[4pt]
\midrule
\textbf{5. Claude Opus 5 --- Anthropic evaluation} & 2026 & 5.5 &
\hyperlink{fmi-source-15}{[R15]}, \hyperlink{fmi-source-16}{[R16]}, \hyperlink{fmi-source-73}{[R73]} \\[4pt]
\midrule
\textbf{6. Claude Fable 5 --- Deedy evaluation} & 2026 & 8.5 &
\hyperlink{fmi-source-14}{[R14]}, \hyperlink{fmi-source-17}{[R17]}, \hyperlink{fmi-source-18}{[R18]}, \hyperlink{fmi-source-19}{[R19]}, \hyperlink{fmi-source-20}{[R20]}, \hyperlink{fmi-source-21}{[R21]}, \hyperlink{fmi-source-22}{[R22]}, \hyperlink{fmi-source-23}{[R23]} \\[4pt]
\midrule
\textbf{7. GPT-5.6 Sol xhigh --- Deedy evaluation} & 2026 & 8 &
\hyperlink{fmi-source-14}{[R14]}, \hyperlink{fmi-source-24}{[R24]}, \hyperlink{fmi-source-18}{[R18]}, \hyperlink{fmi-source-19}{[R19]}, \hyperlink{fmi-source-25}{[R25]}, \hyperlink{fmi-source-26}{[R26]}, \hyperlink{fmi-source-22}{[R22]}, \hyperlink{fmi-source-23}{[R23]} \\[4pt]
\midrule
\textbf{8. GPT-5.6 Sol Pro xhigh --- Deedy evaluation} & 2026 & 8 &
\hyperlink{fmi-source-14}{[R14]}, \hyperlink{fmi-source-27}{[R27]}, \hyperlink{fmi-source-18}{[R18]}, \hyperlink{fmi-source-19}{[R19]}, \hyperlink{fmi-source-28}{[R28]}, \hyperlink{fmi-source-26}{[R26]}, \hyperlink{fmi-source-22}{[R22]}, \hyperlink{fmi-source-23}{[R23]} \\[4pt]
\midrule
\textbf{9. GPT-5.6 Sol max --- Deedy evaluation} & 2026 & 8 &
\hyperlink{fmi-source-14}{[R14]}, \hyperlink{fmi-source-24}{[R24]}, \hyperlink{fmi-source-18}{[R18]}, \hyperlink{fmi-source-19}{[R19]}, \hyperlink{fmi-source-29}{[R29]}, \hyperlink{fmi-source-26}{[R26]}, \hyperlink{fmi-source-22}{[R22]}, \hyperlink{fmi-source-23}{[R23]} \\[4pt]
\midrule
\textbf{10. GPT-5.6 Sol default --- Deedy evaluation} & 2026 & 8.5 &
\hyperlink{fmi-source-14}{[R14]}, \hyperlink{fmi-source-24}{[R24]}, \hyperlink{fmi-source-18}{[R18]}, \hyperlink{fmi-source-19}{[R19]}, \hyperlink{fmi-source-30}{[R30]}, \hyperlink{fmi-source-26}{[R26]}, \hyperlink{fmi-source-22}{[R22]}, \hyperlink{fmi-source-23}{[R23]} \\[4pt]
\midrule
\textbf{11. Kimi K3 --- Deedy evaluation} & 2026 & 9.5 &
\hyperlink{fmi-source-14}{[R14]}, \hyperlink{fmi-source-31}{[R31]}, \hyperlink{fmi-source-32}{[R32]}, \hyperlink{fmi-source-18}{[R18]}, \hyperlink{fmi-source-19}{[R19]}, \hyperlink{fmi-source-33}{[R33]}, \hyperlink{fmi-source-34}{[R34]}, \hyperlink{fmi-source-22}{[R22]}, \hyperlink{fmi-source-23}{[R23]} \\[4pt]
\midrule
\textbf{12. Meta Muse Spark 1.1 --- Deedy evaluation} & 2026 & 8 &
\hyperlink{fmi-source-14}{[R14]}, \hyperlink{fmi-source-13}{[R13]}, \hyperlink{fmi-source-18}{[R18]}, \hyperlink{fmi-source-19}{[R19]}, \hyperlink{fmi-source-35}{[R35]}, \hyperlink{fmi-source-22}{[R22]}, \hyperlink{fmi-source-23}{[R23]}, \hyperlink{fmi-source-12}{[R12]} \\[4pt]
\midrule
\textbf{13. DeepSeek V4 Pro --- Deedy evaluation} & 2026 & 10 &
\hyperlink{fmi-source-14}{[R14]}, \hyperlink{fmi-source-36}{[R36]}, \hyperlink{fmi-source-37}{[R37]}, \hyperlink{fmi-source-18}{[R18]}, \hyperlink{fmi-source-19}{[R19]}, \hyperlink{fmi-source-38}{[R38]}, \hyperlink{fmi-source-22}{[R22]}, \hyperlink{fmi-source-23}{[R23]} \\[4pt]
\midrule
\textbf{14. Claude Sonnet 5 + AutoFyn} & 2026 & 9.5 &
\hyperlink{fmi-source-39}{[R39]}, \hyperlink{fmi-source-40}{[R40]}, \hyperlink{fmi-source-41}{[R41]}, \hyperlink{fmi-source-42}{[R42]}, \hyperlink{fmi-source-43}{[R43]}, \hyperlink{fmi-source-44}{[R44]}, \hyperlink{fmi-source-45}{[R45]}, \hyperlink{fmi-source-74}{[R74]}, \hyperlink{fmi-source-75}{[R75]} \\[4pt]
\midrule
\textbf{15. GLM-5.2 + AutoFyn} & 2026 & 12 &
\hyperlink{fmi-source-39}{[R39]}, \hyperlink{fmi-source-46}{[R46]}, \hyperlink{fmi-source-41}{[R41]}, \hyperlink{fmi-source-47}{[R47]}, \hyperlink{fmi-source-48}{[R48]}, \hyperlink{fmi-source-42}{[R42]}, \hyperlink{fmi-source-44}{[R44]}, \hyperlink{fmi-source-43}{[R43]}, \hyperlink{fmi-source-49}{[R49]}, \hyperlink{fmi-source-45}{[R45]}, \hyperlink{fmi-source-74}{[R74]}, \hyperlink{fmi-source-75}{[R75]} \\[4pt]
\midrule
\rowcolor{FMTableHighlight}
\textbf{16. FM-Pochi-32B (Olmo-3.1-32B-Think-OPD-IMO)} & 2026 & 17 &
\hyperlink{fmi-source-50}{[R50]}, \hyperlink{fmi-source-51}{[R51]}, \hyperlink{fmi-source-52}{[R52]}, \hyperlink{fmi-source-53}{[R53]}, \hyperlink{fmi-source-54}{[R54]}, \hyperlink{fmi-source-55}{[R55]}, \hyperlink{fmi-source-56}{[R56]}, \hyperlink{fmi-source-57}{[R57]}, \hyperlink{fmi-source-58}{[R58]}, \hyperlink{fmi-source-59}{[R59]}, \hyperlink{fmi-source-60}{[R60]}, \hyperlink{fmi-source-61}{[R61]}, \hyperlink{fmi-source-62}{[R62]}, \hyperlink{fmi-source-63}{[R63]}, \hyperlink{fmi-source-64}{[R64]}, \hyperlink{fmi-source-65}{[R65]}, \hyperlink{fmi-source-66}{[R66]}, \hyperlink{fmi-source-67}{[R67]}, \hyperlink{fmi-source-68}{[R68]}, \hyperlink{fmi-source-69}{[R69]}, \hyperlink{fmi-source-76}{[R76]} \\[4pt]
\end{longtable}
\endgroup

%% file: tables/imo2026_09_source_register.tex
\begingroup
\normalsize
\setlength{\tabcolsep}{4pt}
\renewcommand{\arraystretch}{1.05}
\setlength{\LTleft}{0pt}
\setlength{\LTright}{0pt}
\setlength{\LTcapwidth}{\linewidth}
\setlength{\LTpre}{6pt}
\setlength{\LTpost}{6pt}
\setlength{\emergencystretch}{1em}
\hyphenpenalty=300
\setlength{\FMIusablewidth}{\dimexpr\linewidth-2\tabcolsep\relax}
\begin{longtable}{@{}>{\RaggedRight\arraybackslash}p{0.09\FMIusablewidth}>{\RaggedRight\arraybackslash}p{0.91\FMIusablewidth}@{}}
\caption{Source register for all assessment panels. Each compact source label links to the exact URL cited in the latest comparison spreadsheet. The register includes the later FM-Pochi disclosures identified in the caveats; revision identifiers within URLs are retained.}\label{tab:fmi-full-source-register}\\
\toprule
\rowcolor{FMTableHeader}
\textbf{Ref.} & \textbf{URL} \\
\midrule
\endfirsthead
\multicolumn{2}{@{}l@{}}{\textit{Table~\thetable\ (continued)}}\\[3pt]
\toprule
\rowcolor{FMTableHeader}
\textbf{Ref.} & \textbf{URL} \\
\midrule
\endhead
\midrule
\multicolumn{2}{r@{}}{\textit{Continued on the next page}}\\
\endfoot
\bottomrule
\endlastfoot
\hypertarget{fmi-source-1}{\textbf{R1}} &
\url{https://consumer.huawei.com/cn/press/news/2026/celia-imo-2026-gold-medal/} \\[0pt]
\addlinespace[2pt]
\hypertarget{fmi-source-2}{\textbf{R2}} &
\url{https://news.e23.cn/caijing/2026-07-24/2026072400123.html} \\[0pt]
\addlinespace[2pt]
\hypertarget{fmi-source-3}{\textbf{R3}} &
\url{https://github.com/studio-dots-ai/dots_imo_2026/blob/4b3ca51ad1782c234ceb6172869fe535b03dfc42/en.html} \\[0pt]
\addlinespace[2pt]
\hypertarget{fmi-source-4}{\textbf{R4}} &
\url{https://www.linkedin.com/posts/xiaohongshu_the-dots-model-earns-an-officially-certified-activity-7485524065206554626-vn04} \\[0pt]
\addlinespace[2pt]
\hypertarget{fmi-source-5}{\textbf{R5}} &
\url{https://github.com/studio-dots-ai/dots3-note-prev/blob/09f730174785999779e4997c24427c2c91ad2ab1/README.md} \\[0pt]
\addlinespace[2pt]
\hypertarget{fmi-source-6}{\textbf{R6}} &
\url{https://www.linkedin.com/posts/nvidia-ai_congratulations-to-the-students-who-competed-activity-7485408648454782976-LzVb} \\[0pt]
\addlinespace[2pt]
\hypertarget{fmi-source-7}{\textbf{R7}} &
\url{https://www.linkedin.com/posts/igor-a-gitman_were-happy-to-announce-that-our-nemotron-based-activity-7485415126364282880-_PeR} \\[0pt]
\addlinespace[2pt]
\hypertarget{fmi-source-8}{\textbf{R8}} &
\url{https://research.nvidia.com/labs/nemotron/Nemotron-3-Ultra/} \\[0pt]
\addlinespace[2pt]
\hypertarget{fmi-source-9}{\textbf{R9}} &
\url{https://github.com/NVIDIA-NeMo/Nemotron/tree/38728b3ca775a19b9a0c977abab32c5faa8f7872} \\[0pt]
\addlinespace[2pt]
\hypertarget{fmi-source-10}{\textbf{R10}} &
\url{https://research.nvidia.com/labs/nemotron/files/NVIDIA-Nemotron-3-Ultra-Technical-Report.pdf} \\[0pt]
\addlinespace[2pt]
\hypertarget{fmi-source-11}{\textbf{R11}} &
\url{https://github.com/NVIDIA-NeMo/Nemotron/blob/38728b3ca775a19b9a0c977abab32c5faa8f7872/usage-cookbook/Nemotron-3-Ultra/vllm_cookbook.ipynb} \\[0pt]
\addlinespace[2pt]
\hypertarget{fmi-source-12}{\textbf{R12}} &
\url{https://x.com/shuchaobi/status/2085386404805374100} \\[0pt]
\addlinespace[2pt]
\hypertarget{fmi-source-13}{\textbf{R13}} &
\url{https://research.meta.ai/blog/introducing-muse-spark-meta-model-api} \\[0pt]
\addlinespace[2pt]
\hypertarget{fmi-source-14}{\textbf{R14}} &
\url{https://github.com/deedy/imo-2026/blob/dbe872307883296c5f06bf8bcb90e6bfd0879364/README.md} \\[0pt]
\addlinespace[2pt]
\hypertarget{fmi-source-15}{\textbf{R15}} &
\url{https://data.systemcards.org/raw/fed3c0e6d150a6ba855f0f117a632d2b27dbb5886fd42815caa92e3e20db1d25.pdf} \\[0pt]
\addlinespace[2pt]
\hypertarget{fmi-source-16}{\textbf{R16}} &
\url{https://www.anthropic.com/news/claude-opus-5} \\[0pt]
\addlinespace[2pt]
\hypertarget{fmi-source-17}{\textbf{R17}} &
\url{https://www.anthropic.com/news/redeploying-fable-5} \\[0pt]
\addlinespace[2pt]
\hypertarget{fmi-source-18}{\textbf{R18}} &
\url{https://github.com/deedy/imo-2026/tree/dbe872307883296c5f06bf8bcb90e6bfd0879364/harness} \\[0pt]
\addlinespace[2pt]
\hypertarget{fmi-source-19}{\textbf{R19}} &
\url{https://github.com/deedy/imo-2026/tree/dbe872307883296c5f06bf8bcb90e6bfd0879364/problems} \\[0pt]
\addlinespace[2pt]
\hypertarget{fmi-source-20}{\textbf{R20}} &
\url{https://github.com/deedy/imo-2026/tree/dbe872307883296c5f06bf8bcb90e6bfd0879364/results/claude-fable-5} \\[0pt]
\addlinespace[2pt]
\hypertarget{fmi-source-21}{\textbf{R21}} &
\url{https://github.com/deedy/imo-2026/blob/dbe872307883296c5f06bf8bcb90e6bfd0879364/harness/imo_agent_fable.py} \\[0pt]
\addlinespace[2pt]
\hypertarget{fmi-source-22}{\textbf{R22}} &
\url{https://github.com/fieldsmodelorg/pochi-imo26/blob/a5a9e18902b4011ea121621199e18a83904d8e54/imo_2026_eval/llm_partial_marks_report.md} \\[0pt]
\addlinespace[2pt]
\hypertarget{fmi-source-23}{\textbf{R23}} &
\url{https://github.com/deedy/imo-2026/blob/dbe872307883296c5f06bf8bcb90e6bfd0879364/REPORT.md} \\[0pt]
\addlinespace[2pt]
\hypertarget{fmi-source-24}{\textbf{R24}} &
\url{https://openai.com/index/gpt-5-6/} \\[0pt]
\addlinespace[2pt]
\hypertarget{fmi-source-25}{\textbf{R25}} &
\url{https://github.com/deedy/imo-2026/tree/dbe872307883296c5f06bf8bcb90e6bfd0879364/results/gpt-5.6-sol-xhigh} \\[0pt]
\addlinespace[2pt]
\hypertarget{fmi-source-26}{\textbf{R26}} &
\url{https://github.com/deedy/imo-2026/blob/dbe872307883296c5f06bf8bcb90e6bfd0879364/harness/imo_agent_gpt.py} \\[0pt]
\addlinespace[2pt]
\hypertarget{fmi-source-27}{\textbf{R27}} &
\url{https://openrouter.ai/openai/gpt-5.6-sol-pro-20260709} \\[0pt]
\addlinespace[2pt]
\hypertarget{fmi-source-28}{\textbf{R28}} &
\url{https://github.com/deedy/imo-2026/tree/dbe872307883296c5f06bf8bcb90e6bfd0879364/results/gpt-5.6-sol-pro} \\[0pt]
\addlinespace[2pt]
\hypertarget{fmi-source-29}{\textbf{R29}} &
\url{https://github.com/deedy/imo-2026/tree/dbe872307883296c5f06bf8bcb90e6bfd0879364/results/gpt-5.6-sol-max} \\[0pt]
\addlinespace[2pt]
\hypertarget{fmi-source-30}{\textbf{R30}} &
\url{https://github.com/deedy/imo-2026/tree/dbe872307883296c5f06bf8bcb90e6bfd0879364/results/gpt-5.6-sol} \\[0pt]
\addlinespace[2pt]
\hypertarget{fmi-source-31}{\textbf{R31}} &
\url{https://huggingface.co/moonshotai/Kimi-K3/commits/a590ce090cb049c93a33dfe8c208ec652aa20503} \\[0pt]
\addlinespace[2pt]
\hypertarget{fmi-source-32}{\textbf{R32}} &
\url{https://huggingface.co/moonshotai/Kimi-K3/blob/a590ce090cb049c93a33dfe8c208ec652aa20503/README.md} \\[0pt]
\addlinespace[2pt]
\hypertarget{fmi-source-33}{\textbf{R33}} &
\url{https://github.com/deedy/imo-2026/tree/dbe872307883296c5f06bf8bcb90e6bfd0879364/results/kimi-k3} \\[0pt]
\addlinespace[2pt]
\hypertarget{fmi-source-34}{\textbf{R34}} &
\url{https://github.com/deedy/imo-2026/blob/dbe872307883296c5f06bf8bcb90e6bfd0879364/harness/imo_agent_kimi.py} \\[0pt]
\addlinespace[2pt]
\hypertarget{fmi-source-35}{\textbf{R35}} &
\url{https://github.com/deedy/imo-2026/tree/dbe872307883296c5f06bf8bcb90e6bfd0879364/results/muse-spark-1.1} \\[0pt]
\addlinespace[2pt]
\hypertarget{fmi-source-36}{\textbf{R36}} &
\url{https://huggingface.co/deepseek-ai/DeepSeek-V4-Pro/commits/b5968e9190ef611bbf34a7229255be88a0e937c1} \\[0pt]
\addlinespace[2pt]
\hypertarget{fmi-source-37}{\textbf{R37}} &
\url{https://huggingface.co/deepseek-ai/DeepSeek-V4-Pro/blob/b5968e9190ef611bbf34a7229255be88a0e937c1/README.md} \\[0pt]
\addlinespace[2pt]
\hypertarget{fmi-source-38}{\textbf{R38}} &
\url{https://github.com/deedy/imo-2026/tree/dbe872307883296c5f06bf8bcb90e6bfd0879364/results/deepseek-v4-pro} \\[0pt]
\addlinespace[2pt]
\hypertarget{fmi-source-39}{\textbf{R39}} &
\url{https://github.com/SignalPilot-Labs/IMO-2026/blob/102cfccb2d16c7ac61ab2e952dd9a05b962023f5/README.md} \\[0pt]
\addlinespace[2pt]
\hypertarget{fmi-source-40}{\textbf{R40}} &
\url{https://github.com/SignalPilot-Labs/IMO-2026/tree/102cfccb2d16c7ac61ab2e952dd9a05b962023f5/autofyn/claude-sonnet-5} \\[0pt]
\addlinespace[2pt]
\hypertarget{fmi-source-41}{\textbf{R41}} &
\url{https://github.com/SignalPilot-Labs/AutoFyn/blob/e1543c1daff443e570e25f4325d3e2863be7dd53/results/imo-2026/pdfs/autofyn-beyond-model-imo26-report.pdf} \\[0pt]
\addlinespace[2pt]
\hypertarget{fmi-source-42}{\textbf{R42}} &
\url{https://github.com/SignalPilot-Labs/AutoFyn/blob/e1543c1daff443e570e25f4325d3e2863be7dd53/README.md} \\[0pt]
\addlinespace[2pt]
\hypertarget{fmi-source-43}{\textbf{R43}} &
\url{https://www.linkedin.com/posts/tarik-moon_we-spent-the-last-few-days-running-five-llms-activity-7486572689273552896-fURx} \\[0pt]
\addlinespace[2pt]
\hypertarget{fmi-source-44}{\textbf{R44}} &
\url{https://github.com/SignalPilot-Labs/AutoFyn/blob/e1543c1daff443e570e25f4325d3e2863be7dd53/docker-compose.yml} \\[0pt]
\addlinespace[2pt]
\hypertarget{fmi-source-45}{\textbf{R45}} &
\url{https://github.com/SignalPilot-Labs/AutoFyn/blob/e1543c1daff443e570e25f4325d3e2863be7dd53/LICENSE} \\[0pt]
\addlinespace[2pt]
\hypertarget{fmi-source-46}{\textbf{R46}} &
\url{https://github.com/SignalPilot-Labs/IMO-2026/tree/102cfccb2d16c7ac61ab2e952dd9a05b962023f5/autofyn/glm-5-2} \\[0pt]
\addlinespace[2pt]
\hypertarget{fmi-source-47}{\textbf{R47}} &
\url{https://huggingface.co/zai-org/GLM-5.2/blob/cf457fa734ab149ffef225f80893eb38c6ff5cdc/README.md} \\[0pt]
\addlinespace[2pt]
\hypertarget{fmi-source-48}{\textbf{R48}} &
\url{https://huggingface.co/zai-org/GLM-5.2/commits/cf457fa734ab149ffef225f80893eb38c6ff5cdc} \\[0pt]
\addlinespace[2pt]
\hypertarget{fmi-source-49}{\textbf{R49}} &
\url{https://github.com/zai-org/GLM-5/blob/0e29acc8884b689ce2ec0e1abafecb160defb469/README.md#download-model} \\[0pt]
\addlinespace[2pt]
\hypertarget{fmi-source-50}{\textbf{R50}} &
\url{https://github.com/fieldsmodelorg/pochi-imo26/tree/a5a9e18902b4011ea121621199e18a83904d8e54/imo_2026_eval} \\[0pt]
\addlinespace[2pt]
\hypertarget{fmi-source-51}{\textbf{R51}} &
\url{https://huggingface.co/fieldsmodelorg/FM-Pochi-32B-IMO26/tree/bcc8e4f5d8c9535ef5e8de33ff8dc3d0bceb9f15/opd-32b-bf16-step-225} \\[0pt]
\addlinespace[2pt]
\hypertarget{fmi-source-52}{\textbf{R52}} &
\url{https://huggingface.co/fieldsmodelorg/FM-Pochi-32B-IMO26/commit/bcc8e4f5d8c9535ef5e8de33ff8dc3d0bceb9f15} \\[0pt]
\addlinespace[2pt]
\hypertarget{fmi-source-53}{\textbf{R53}} &
\url{https://huggingface.co/fieldsmodelorg/Olmo-3.1-32B-Think-OPD-IMO/blob/dba668c0abe0d2d209e6cd676ea3e00794bd2240/README.md} \\[0pt]
\addlinespace[2pt]
\hypertarget{fmi-source-54}{\textbf{R54}} &
\url{https://huggingface.co/fieldsmodelorg/Olmo-3.1-32B-Think-OPD-IMO/commits/dba668c0abe0d2d209e6cd676ea3e00794bd2240} \\[0pt]
\addlinespace[2pt]
\hypertarget{fmi-source-55}{\textbf{R55}} &
\url{https://github.com/fieldsmodelorg/pochi-imo26/blob/a5a9e18902b4011ea121621199e18a83904d8e54/README.md} \\[0pt]
\addlinespace[2pt]
\hypertarget{fmi-source-56}{\textbf{R56}} &
\url{https://github.com/fieldsmodelorg/pochi-imo26/blob/a5a9e18902b4011ea121621199e18a83904d8e54/config-model-step225-budget-high.yaml} \\[0pt]
\addlinespace[2pt]
\hypertarget{fmi-source-57}{\textbf{R57}} &
\url{https://github.com/fieldsmodelorg/pochi-imo26/blob/4b74d98ef1f31363c53f0dd0b2d7fbeed42bffc8/README.md#b200-alternative} \\[0pt]
\addlinespace[2pt]
\hypertarget{fmi-source-58}{\textbf{R58}} &
\url{https://huggingface.co/datasets/fieldsmodelorg/FM-Pochi-32B-Reasoning-Traces/tree/553110a909d029be6506c872e0089393e01eb1f4/imo2026-step225-budget-high} \\[0pt]
\addlinespace[2pt]
\hypertarget{fmi-source-59}{\textbf{R59}} &
\url{https://huggingface.co/datasets/fieldsmodelorg/FM-Pochi-32B-Reasoning-Traces/blob/main/STEP225_COMPUTE_EFFICIENCY.md} \\[0pt]
\addlinespace[2pt]
\hypertarget{fmi-source-60}{\textbf{R60}} &
\url{https://huggingface.co/datasets/fieldsmodelorg/FM-Pochi-32B-Reasoning-Traces/blob/main/DEPLOY_COMPUTE_EFFICIENCY.md} \\[0pt]
\addlinespace[2pt]
\hypertarget{fmi-source-61}{\textbf{R61}} &
\url{https://huggingface.co/datasets/fieldsmodelorg/FM-Pochi-32B-Reasoning-Traces/blob/4294d17a27285b044e5b5846fd8ad9d3220b7cf5/STEP225_COMPUTE_EFFICIENCY.md} \\[0pt]
\addlinespace[2pt]
\hypertarget{fmi-source-62}{\textbf{R62}} &
\url{https://huggingface.co/datasets/fieldsmodelorg/FM-Pochi-32B-Reasoning-Traces/blob/4294d17a27285b044e5b5846fd8ad9d3220b7cf5/DEPLOY_COMPUTE_EFFICIENCY.md} \\[0pt]
\addlinespace[2pt]
\hypertarget{fmi-source-63}{\textbf{R63}} &
\url{https://github.com/fieldsmodelorg/AIMO-Proof-Pilot/blob/main/config-model-step225-budget-high.yaml} \\[0pt]
\addlinespace[2pt]
\hypertarget{fmi-source-64}{\textbf{R64}} &
\url{https://github.com/fieldsmodelorg/pochi-imo26/blob/4b74d98ef1f31363c53f0dd0b2d7fbeed42bffc8/training/README.md} \\[0pt]
\addlinespace[2pt]
\hypertarget{fmi-source-65}{\textbf{R65}} &
\url{https://github.com/fieldsmodelorg/pochi-imo26/blob/4b74d98ef1f31363c53f0dd0b2d7fbeed42bffc8/training/docker/launch/README.md} \\[0pt]
\addlinespace[2pt]
\hypertarget{fmi-source-66}{\textbf{R66}} &
\url{https://huggingface.co/datasets/fieldsmodelorg/FM-Pochi-32B-Reasoning-Traces/blob/553110a909d029be6506c872e0089393e01eb1f4/imo2026-step225-budget-high/config.yaml} \\[0pt]
\addlinespace[2pt]
\hypertarget{fmi-source-67}{\textbf{R67}} &
\url{https://github.com/fieldsmodelorg/pochi-imo26/commit/ac675097027323df9bb764115a3e9266c7205891} \\[0pt]
\addlinespace[2pt]
\hypertarget{fmi-source-68}{\textbf{R68}} &
\url{https://github.com/fieldsmodelorg/pochi-imo26/commit/daa3506997f7bc63d6f4e5970420aa24a99d2892} \\[0pt]
\addlinespace[2pt]
\hypertarget{fmi-source-69}{\textbf{R69}} &
\url{https://github.com/fieldsmodelorg/pochi-imo26/tree/a5a9e18902b4011ea121621199e18a83904d8e54} \\[0pt]
\addlinespace[2pt]
\hypertarget{fmi-source-70}{\textbf{R70}} &
\url{https://www.huaweicloud.com/partners/support/news/latestnews/20260722.html} \\[0pt]
\addlinespace[2pt]
\hypertarget{fmi-source-71}{\textbf{R71}} &
\url{https://github.com/studio-dots-ai/dots_imo_2026/blob/main/en.html} \\[0pt]
\addlinespace[2pt]
\hypertarget{fmi-source-73}{\textbf{R73}} &
\url{https://assets.claude.com/c5fbac3f0b1280a933ebd26d3cb8bb9f5bdeaf48.pdf#page=153} \\[0pt]
\addlinespace[2pt]
\hypertarget{fmi-source-74}{\textbf{R74}} &
\url{https://github.com/SignalPilot-Labs/AutoFyn/blob/production/results/imo-2026/pdfs/autofyn-beyond-model-imo26-report.pdf} \\[0pt]
\addlinespace[2pt]
\hypertarget{fmi-source-75}{\textbf{R75}} &
\url{https://github.com/SignalPilot-Labs/IMO-2026#retrieval-corpus} \\[0pt]
\addlinespace[2pt]
\hypertarget{fmi-source-76}{\textbf{R76}} &
\url{https://github.com/fieldsmodelorg/pochi-imo26/blob/main/evaluation/harness/proof_search.py} \\[0pt]
\end{longtable}
\endgroup

%% file: figures/opd_overview.tex
\usetikzlibrary{calc,decorations.pathreplacing}
\begingroup
\setlength{\parskip}{0pt}\sffamily
\definecolor{ink}{HTML}{14131A}
\definecolor{muted}{HTML}{8F8463}
\definecolor{line}{HTML}{E6D9B0}
\definecolor{panel}{HTML}{FAF5E6}
\definecolor{prover}{HTML}{14131A}
\definecolor{verifier}{HTML}{B39236}
\definecolor{refiner}{HTML}{A0602E}
\definecolor{selector}{HTML}{6B6CA8}
\definecolor{teacher}{HTML}{8A6D1F}
\definecolor{train}{HTML}{3A3946}

\def\small{\fontsize{5.9}{7.1}\selectfont}
\def\tiny{\fontsize{5}{6}\selectfont}
\def\head{\fontsize{6.8}{8}\selectfont\bfseries}
\def\sub{\fontsize{6}{7.2}\selectfont\bfseries}

\tikzset{
  x=1pt, y=1pt, font=\small, text=ink,
  bg/.style={fill=panel, draw=line, line width=0.4pt, rounded corners=3pt},
  box/.style={draw=#1, rounded corners=2pt, line width=0.6pt, fill=white, align=center,
              inner sep=1pt, minimum height=19pt, font=\tiny},
  arr/.style={-{Stealth[length=2.8pt,width=2.4pt]}, line width=0.55pt, draw=ink},
  lab/.style={font=\tiny, text=muted, inner sep=1.2pt},
  brace/.style={decorate, decoration={brace, amplitude=2pt, mirror}, draw=muted, line width=0.4pt},
}
\def\lane#1#2{%
  \node[lab, anchor=east] at (27,#1) {#2};
  \draw[line, line width=0.4pt] (29,#1) -- (194,#1);}
\tikzset{tgrid/.style={shift={(29-42*0.6762,0)}, xscale=0.6762}}
\def\blk#1#2#3#4{\path[fill=#4, rounded corners=0.9pt] (#1,#2-3) rectangle ++(#3,6);}
\def\stp#1#2#3{\path[fill=train!18, draw=train, line width=0.4pt, rounded corners=0.9pt] (#1,#2-3) rectangle ++(#3,6);}
\def\swatch#1#2#3{\path[fill=#2, rounded corners=0.7pt] (#1,-2.2) rectangle ++(4.8,4.4);
  \node[lab, text=ink, anchor=west] at (#1+5.6,0) {#3};}

\resizebox{\textwidth}{!}{%
\begin{tikzpicture}

\node[font=\head, anchor=west] at (0,0) {(a) Multi-agent artifact pool};
\begin{scope}[shift={(0,-9)}]
  \swatch{2}{prover}{prove} \swatch{30}{verifier}{verify} \swatch{60}{refiner}{refine} \swatch{89}{selector}{select}
  \path[fill=train!18, draw=train, line width=0.4pt, rounded corners=0.7pt] (119,-2.2) rectangle ++(4.8,4.4);
  \node[lab, text=ink, anchor=west] at (124.6,0) {trainer step};
\end{scope}

\draw[bg] (0,-15) rectangle (198,-68);
\node[font=\sub, anchor=west] at (3,-21) {Baseline: run the full harness, then train};
\lane{-31}{slot 1} \lane{-39}{slot 2} \lane{-47}{slot 3} \lane{-58}{trainer}
\begin{scope}[tgrid]
  \foreach \x in {101,140,183,211}
    \draw[dash pattern=on 1.4pt off 1.1pt, draw=ink!60, line width=0.45pt] (\x,-27) -- (\x,-51);
  \blk{42}{-31}{44}{prover}   \blk{42}{-39}{58}{prover}   \blk{42}{-47}{50}{prover}
  \blk{104}{-31}{26}{verifier}\blk{104}{-39}{34}{verifier}\blk{104}{-47}{30}{verifier}
  \blk{143}{-31}{34}{refiner} \blk{143}{-39}{28}{refiner} \blk{143}{-47}{38}{refiner}
  \blk{186}{-31}{18}{selector}\blk{186}{-39}{23}{selector}\blk{186}{-47}{16}{selector}
  \stp{214}{-58}{22} \stp{238}{-58}{22} \stp{262}{-58}{22}
\end{scope}
\node[lab, anchor=west, text=ink!75, align=left] at (145,-39) {stage barriers:\\wait for slowest};
\node[lab, fill=panel, inner xsep=2pt] at (85,-58) {idle until the whole harness ends};

\draw[bg] (0,-73) rectangle (198,-139);
\node[font=\sub, anchor=west] at (3,-79) {Ours: sample any role whose context is in the pool};
\lane{-89}{slot 1} \lane{-97}{slot 2} \lane{-105}{slot 3} \lane{-116}{trainer}
\begin{scope}[tgrid]
  \blk{42}{-89}{26}{verifier} \blk{70}{-89}{46}{prover} \blk{118}{-89}{22}{verifier} \blk{142}{-89}{34}{refiner}
  \blk{178}{-89}{24}{verifier}\blk{204}{-89}{18}{selector}\blk{224}{-89}{62}{prover}
  \blk{42}{-97}{38}{refiner} \blk{82}{-97}{20}{verifier} \blk{104}{-97}{16}{selector} \blk{122}{-97}{52}{prover}
  \blk{176}{-97}{26}{verifier}\blk{204}{-97}{36}{refiner} \blk{242}{-97}{44}{verifier}
  \blk{42}{-105}{50}{prover}  \blk{94}{-105}{24}{verifier} \blk{120}{-105}{28}{verifier} \blk{150}{-105}{38}{refiner}
  \blk{190}{-105}{22}{verifier}\blk{214}{-105}{18}{selector}\blk{234}{-105}{52}{prover}
  \foreach \i in {0,...,9} {\stp{68+22*\i}{-116}{20}}
\end{scope}
\draw[line, line width=0.4pt] (4,-122.5) -- (194,-122.5);
\foreach \i/\c/\f in {0/prover/white,1/prover/prover,2/verifier/white,3/verifier/verifier,4/refiner/white,5/refiner/refiner}
  \path[draw=\c, fill=\f, line width=0.45pt] (5+\i*5.2,-130) rectangle ++(3.8,3.8);
\node[lab, text=ink, anchor=west] at (37,-128.1) {\textbf{pool}: seeded by the teacher (\,\tikz[baseline=-0.5ex]\path[draw=ink, line width=0.35pt] (0,0) rectangle (3,3);\,), refilled with student answers (\,\tikz[baseline=-0.5ex]\path[fill=ink] (0,0) rectangle (3,3);\,)};
\node[lab, text=ink, anchor=west] at (4,-134.6)
  {context: \textcolor{verifier}{verify} $\leftarrow$ 1 proof \;$\cdot$\; \textcolor{refiner}{refine} $\leftarrow$ top-4 proofs + reviews \;$\cdot$\; \textcolor{selector}{select} $\leftarrow$ refined};

\draw[-{Stealth[length=2.4pt,width=2.2pt]}, draw=muted, line width=0.45pt] (29,-144) -- (194,-144);
\node[lab, anchor=east] at (27,-144) {time};

\begin{scope}[shift={(207,0)}]
\node[font=\head, anchor=west] at (0,0) {(b) int6 teacher hidden states};

\node[box=teacher, minimum width=41pt] (t) at (20.5,-22) {\textcolor{teacher}{\textbf{Teacher}} $h_T$\\BF16, 4,096-d};
\node[box=ink,     minimum width=37pt] (r) at (68.5,-22) {random signs\\+ Hadamard};
\node[box=teacher, minimum width=42pt, line width=1pt, fill=teacher!6] (q) at (117,-22) {\textbf{int6} blocks\\+ FP16 scales};
\node[box=train,   minimum width=44pt] (tr) at (168,-22) {\textcolor{train}{\textbf{Trainer}}\\logits $=\hat h_T W_{\mathrm{rot}}^{\top}$};
\draw[arr] (t) -- (r); \draw[arr] (r) -- (q); \draw[arr] (q) -- (tr);
\node[lab, anchor=north] at (68.5,-32) {spreads outliers};
\node[lab, anchor=north, text=teacher] at (117,-32) {\textbf{3,328 B / token}};
\node[lab, anchor=north, align=center] at (168,-32) {2,048-token chunks;\\rotation folded in};

\draw[bg] (0,-47) rectangle (190,-95);
\node[font=\sub, anchor=west] at (3,-53) {Teacher signal, one 131K-token trajectory};
\foreach \y/\l/\w/\v/\c in {-64/BF16 logits/112/33.9 GB/muted, -74/BF16 hidden/3.5/1.07 GB/muted, -84/int6 hidden/1.5/0.44 GB/teacher} {
  \node[lab, text=ink, anchor=east] at (38,\y) {\l};
  \path[fill=\c, rounded corners=0.5pt] (40,\y-3) rectangle ++(\w,6);
  \node[lab, text=ink, anchor=west] at (40+\w+1.2,\y) {\v};
}
\node[lab, anchor=west] at (78,-74) {31.7$\times$: store $h_T$, apply the head later};
\node[font=\tiny\bfseries, text=teacher, anchor=west] at (78,-84) {78$\times$ below logits, 2.5$\times$ below BF16};

\draw[bg] (0,-100) rectangle (190,-139);
\node[font=\sub, anchor=west] at (3,-106) {One token $=$ 128 blocks of 32 dims};
\begin{scope}[shift={(8,-117)}]
  \foreach \i in {0,...,31} \path[fill=teacher!55, draw=white, line width=0.25pt] (\i*3.1,-3.5) rectangle ++(3.1,7);
  \path[fill=teacher, draw=white, line width=0.25pt] (99.2,-3.5) rectangle ++(8,7);
  \node[font=\tiny, text=white] at (103.2,0) {s};
  \node[lab] at (117,0) {$\times$\,128};
  \draw[brace] (0,-4.8) -- (99.2,-4.8) node[midway, below=1.2pt, lab, text=ink] {32 $\times$ 6 bit = 24 B};
  \draw[brace] (99.2,-4.8) -- (107.2,-4.8) node[midway, below=1.2pt, lab, text=ink, xshift=6pt] {scale 2 B};
\end{scope}
\node[lab, text=ink, anchor=west] at (4,-134) {128 $\times$ (24 + 2) B = \textcolor{teacher}{\textbf{3,328 B}} \quad vs.\ BF16: 4,096 $\times$ 2 B = 8,192 B};

\node[lab, anchor=west] at (0,-144) {Quantization: reconstructed-logit KL $\approx$ 1/7 of teacher rerun noise.};
\end{scope}

\end{tikzpicture}%
}
\endgroup

%% file: figures/proof-search-algorithm.tex
\begin{algorithm}[htbp]
\caption{Generate--Verify--Refine--Select Search}
\label{alg:proof-search}
\small
\begin{algorithmic}[1]
\Require Problem $x$ and budget parameters $(N,V,K,R)$ as defined above.
\Statex \textbf{Helper procedures:}
\Statex \Call{Generate}{$x,N$}: sample $N$ candidate proofs.
\Statex \Call{Verify}{$\mathcal{S},V$}: score each proof with $V$ judgments; require at least four valid.
\Statex \Call{Refine}{$x,\mathcal{T},N$}: generate $N$ refinements from parent pool $\mathcal{T}$.
\Statex \Call{Select}{$\mathcal{F},B$}: return a sole finalist or the winner of $B$ ballots.
\Statex
\State $\mathcal{P}\gets$ \Call{Generate}{$x,N$}.
\State $\mathcal{P}\gets$ \textsc{Rank}(\Call{Verify}{$\mathcal{P},V$}) by mean valid verifier score.
\For{$r=2,\ldots,R$ \textbf{and} $\operatorname{score}(\mathcal{P}[1])\leq0.99999$}
    \State $\mathcal{T}\gets$ \Call{TopK}{$\mathcal{P},K$}.
    \State $\mathcal{S}\gets$ \Call{Refine}{$x,\mathcal{T},N$}.
    \State $\mathcal{S}\gets$ \Call{Verify}{$\mathcal{S},V$}.
    \State $\mathcal{P}\gets$ \Call{Rank}{$\mathcal{P}\cup\mathcal{S}$} by mean valid verifier score.
\EndFor
\State Set $(\tau,L,B)=(0.95,10,B_{\mathrm{sat}})$ if more than four proofs score $\geq0.95$; otherwise set $(\tau,L,B)=(0.8\operatorname{score}(\mathcal{P}[1]),4,16)$.
\State $\mathcal{F}\gets$ top $L$ proofs in $\mathcal{P}$ with score $\geq\tau$.
\State \Return \Call{Select}{$\mathcal{F},B$}.
\Statex \emph{Selection uses proof texts only; refinement also uses critiques.}
\end{algorithmic}
\end{algorithm}